Associate Professorship Simulation of Nanosystems for Energy Conversion
TUM School of Computation, Information and Technology
Technical University of Munich

# Machine learning aided material design

## A deterministic and bayesian algorithm fusion

**Ioannis Kouroudis, M.Sc.**

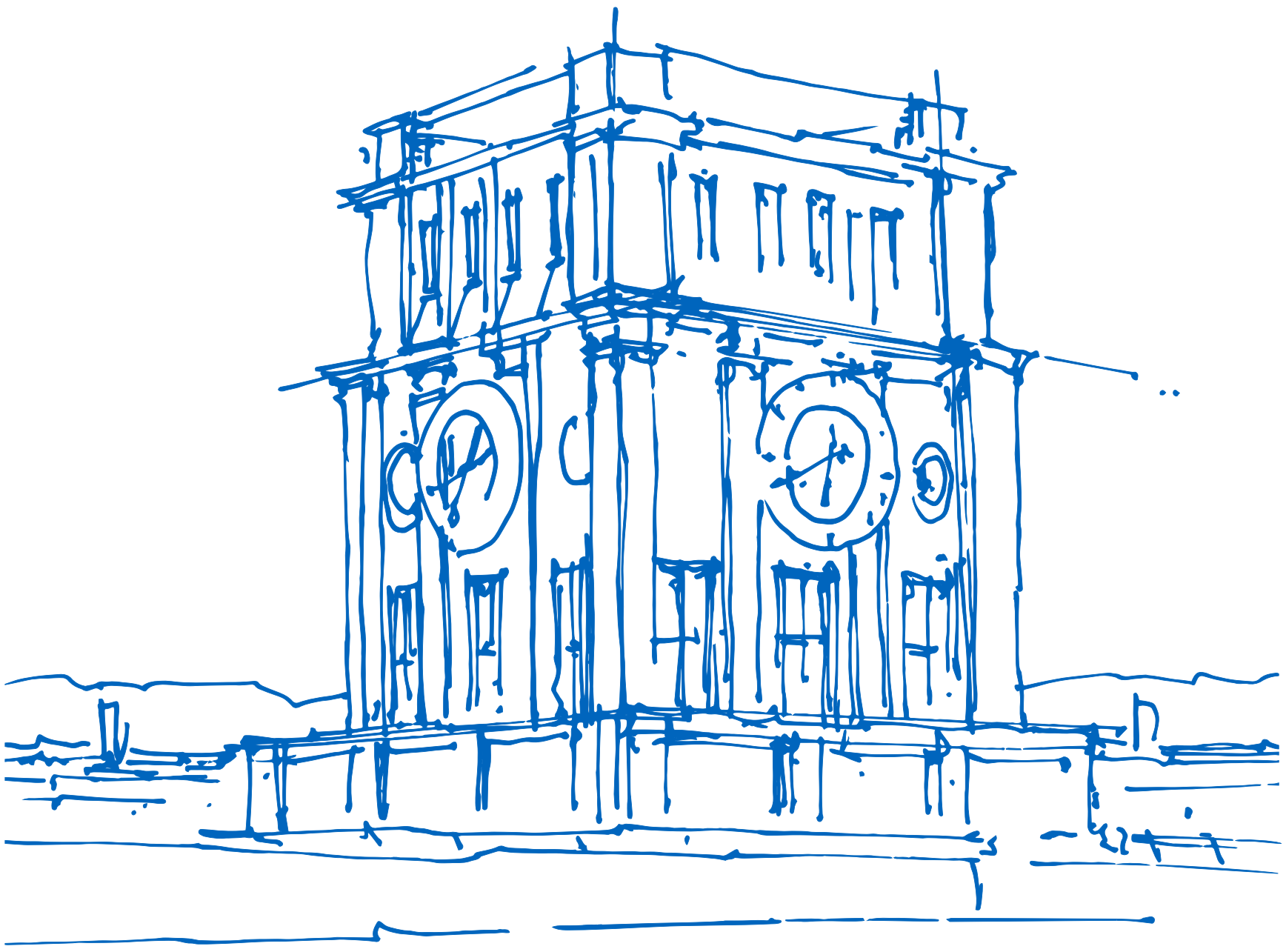

TUM School of Computation, Information and Technology
Technische Universität München

# Machine learning aided material design

## A deterministic and bayesian algorithm fusion

**Ioannis Kouroudis, M.Sc.**

Vollständiger Abdruck der von der TUM School of Computation, Information and Technology der Technischen Universität München zur Erlangung des akademischen Grades eines

**Doktors der Ingenieurwissenschaften (Dr.-Ing.)**

genehmigten Dissertation.

**Vorsitz:**

Prof. Dr. Bernhard Wolfrum

**Prüfende der Dissertation:**

1. Prof. Dr. Alessio Gagliardi
2. Prof. Dr. Aliaksandr Bandarenka
3. Prof. Dr. Bartolomeo Civalleri

Die Dissertation wurde am 28.01.2026 bei der Technischen Universität München eingereicht und durch die TUM School of Computation, Information and Technology am 06.07.2026 angenommen.

*Notre vie est un voyage*

*Dans l’Hiver et dans la Nuit*

*Nous cherchons notre passage*

*Dans le Ciel où rien ne luit*

# Preface

This thesis is a publication-based dissertation. It represents a concise summary of the cumulative scientific outcome from articles which have already been published in international peer-reviewed journals. The introduction outlines the motivation and broader context of the work regarding previous scientific contributions on the ways machine learning can aid the discovery and understanding of novel materials, as well as their adoption in large scale operational conditions. The emphasis is given on uncertainty aware machine learning to operate as a surrogate, and robust optimization approaches to expedite the achievement of the desired goal. The methods section provides a summary of the developed concepts, methodologies and models for the surrogation of synthesis, molecular and real world properties. The article summaries and the corresponding cross-article discussion demonstrate the contribution of the cumulative scientific results to progress in the associated research field. Concluding, the perspectives section discusses how the presented methods and models could be extended.

# Scientific Contributions

## Publications in International Peer-Reviewed Journals

### Core Publications

Carola Lampe*, Ioannis Kouroudis*, Milan Harth*, Stefan Martin, Alessio Gagliardi, Alexander S Urban, Rapid data efficient optimization of perovskite nanocrystal syntheses through machine learning algorithm fusion. *J. of Advanced Materials* **2023**, *35(16)*,2208772. core factor [0.34]

Henke, Nina* A , Luber, Leo* , Kouroudis Ioannis* ,Paul, Jonathan Schuhbeck, Alexander Rescher, Lukas M Lorenzen, Tizian Mayer, Veronika Muller-Caspary, Knut Nickel, Bert , Alessio Gagliardi and Alexander Urban, Synthesizer: Chemistry-Aware Machine Learning for Precision Control of Nanocrystal Growth *J. Advanced Materials* **2025**, e09472. core factor [0.33]

Kouroudis I*.; Gößwein* M.; Gagliardi A. Utilizing Data-Driven Optimization to Automate the Parametrization of Kinetic Monte Carlo Models *J. Phys. Chem. A* **2023**, *127 (28)*, 5967-5978. core factor [0.5]

I Kouroudis*, Poonam*, N Misciasci, F Mayr, L Müller, Z Gu, A Gagliardi, AUGUR, a flexible and efficient optimization algorithm for identification of optimal adsorption sites, at Nature Computational Materials (npj), volume 11, issue 1 pages 136 core factor [0.5]

Ioannis Kouroudis*, Kenedy Tabah Tanko*, Masoud Karimipour, Aziz Ben Ali, D Kishore Kumar, Vediappan Sudhakar, Ritesh Kant Gupta, Iris Visoly-Fisher, Monica Lira-Cantu, Alessio Gagliardi in Artificial intelligence-based, wavelet-aided prediction of long-term outdoor performance of perovskite solar cells , ACS energy letters Volume 9 Issue 4 2024 Pages 1581-1586 core factor [0.5]

*These authors contributed equally

### Additional Publications

M Harth*, L Vesce*, I Kouroudis*, M Stefanelli, A Di Carlo, A Gagliardi, Optoelectronic perovskite film characterization via machine vision at Solar Energy, volume 262, pages 117002, 2023

F Mayr*, M Harth*, I Kouroudis*, M Rinderle, A Gagliardi at Machine learning and optoelectronic materials discovery: a growing synergy published in The Journal of Physical Chemistry Letters, volume 13, issue 8, pages 1940-1951

Carolin A Rickert, Elif N Hayta, Daniel M Selle, Ioannis Kouroudis, Milan Harth, Alessio Gagliardi, Oliver Lieleg, Machine learning approach to analyze the surface properties of biological materials published at ACS Biomaterials Science and Engineering, volume 7 issue 9, pages 4614-4625

## International Conference Contributions

Kouroudis I., Gößwein M., Gagliardi A. Rationalizing Space Charge Layer Formation in $Li^+$ Solid-State Electrolytes: Data-Driven Surrogate and Bayesian Optimized Inverse Problem. MRS Spring Meeting & Exhibit, San Francisco, USA, April 10-14, 2023, *Oral Presentation*.

Michael Rinderle,Neel Misciasci,Ioannis Kouroudis,Alessio Gagliardi A Generalized Model for Charge Transfer Integral Predictions Using Graphs and Transfer Learning . MRS Spring Meeting & Exhibit, San Francisco, USA, April 10-14, 2023, *Oral Presentation*.

Nina Henke, Carola Lampe,Stefan Martin,Ioannis Kouroudis,Milan Harth,Alessio Gagliardi,Alexander Urban Machine Learning and Ligand Modification Enhances the Optical Performance of Perovskite Nanoplatelets . MRS Spring Meeting & Exhibit, Hawai, USA, May 10-12 2022 , *Oral Presentation*.

Ioannis Kouroudis, Kenedy Tabah Tanko, Masoud Karimipour, Aziz Ben Ali, D Kishore Kumar, Vediappan Sudhakar, Ritesh Kant Gupta, Iris Visoly-Fisher, Monica Lira-Cantu, Alessio Gagliardi AI predicted device degradation paves the way for further industrialization of PV technologies ,

IPEROP 2024, Tokyo, Japan 15-17th October 2024*Oral Presentation*.

Alessio Gagliardi, Gohar Ali Siddiqui, Ioannis Kouroudis, Angela Casini.Machine learning-enhanced material dynamics simulations using generative methods integrated with experimental data for applications in Energy and Drug Discovery ,AI4X 2025 International Conference, Singapore(Poster)

## Miscellaneous Academic Contributions

Ioannis Kouroudis, Computational Material Design, Elective Course, Technical University of Munich, Design and Delivery of Course.

# Abstract

Environmental protection is an increasingly important aspect of modern material science research. The development of new materials and technologies can have significant impacts on the environment, both positive and negative. Nevertheless, the sheer size of the chemical space, complexity of material systems and their simulations, not to mention their operations under real world conditions, often makes the development of new materials a time-consuming and resource-intensive process. Machine learning has emerged as a powerful tool for accelerating material discovery and optimization, enabling researchers to explore vast chemical spaces and identify promising candidates more efficiently. In this thesis we have presented a comprehensive framework for the use of machine learning in every aspect of material investigation, from laboratory synthesis optimization, to simulation accceleration and finally, to real world behaviour prediction. The first major pillar of this work is focused on the optimization of the synthesis process. We specifically demonstrate how machine learning can be used to optimize the synthesis of cutting edge quantum dot perovskites for the goal of improved optical properties. In the first publication presented in this thesis, we developed a Bayesian optimization pipeline that leverages uncertainty-aware machine learning models to efficiently explore the optimal precursor ratios for the synthesis of $CsPbBr_3$ perovskite quantum dots. The goal was to achieve narrow and symmetric photoluminescence spectra. To this end, we trained a combination of Gaussian Processes, Random Forests and Neural Networks to predict the figure of merit based on precursor rations, as well as the peak emission position and probability of crystalization. The resulting models were then used in a constrained Bayesian optimization loop to suggest new precursor ratios. The use of multiple model based constraits lead to a significant improvement of the end material. Additionally, of high note was the synthesis of high quality quantum dots at wavelength windows that were not experimentally synthesized before, showcasing the extrapolative powers of Gaussian Processes when combined with Bayesian optimization. This work was subsequently expanded in the second publication. We expanded our model with the aim not only to optimize the precursor ratios, but also to freely choose the antisolvent used from a wide field of possible candidates. Furthermore, we added an additional target to the optimization, namely the photoluminescence quantum yield (PLQY) of the synthesized nanocrystals, a crucial element for the efficiency of the final product. The model performed well, and having now access to higher degrees of freedom yielded materials of even higher quality. Further, we demonstrated the versatility of our approach by applying it to the synthesis of $CsPbI_3$ nanocrystals, quickly identifying optimal synthesis conditions despite the novelty of this system. The second major pillar of this thesis focuses on the acceleration of simulations for material investigation. While synthesis optimization can yield high quality materials, understanding their properties and behaviour often requires computational models that can accurately model material behavior. The two subsequent publications presented in this thesis address this need, approaching it by two distinct angles. Even a well established, accurate simulation method such as Kinetic Monte Carlo (kMC) requires careful parametrization to faithfully replicate experimental observations. Since many of the parameters are unmeasurables or difficult to obtain experimentally, the parametrization process is often tedious and intuition-based, requiring a large number of trial-and-error simulation runs. In the third publication presented in this thesis, we developed a data-driven optimization pipeline that couples the original kMC algorithm with a feedback loop consisting of a surrogate model based on Gaussian processes and Bayesian optimization. This allowed us to accurately and efficiently parametrize and eventually fully surrogate the Kinetic Monte Carlo model. In keeping with the theme of energy materials, we applied this model to the formation of space-charge layers in solid-state electrolytes as it can be observed in all-solid-state batteries. This work not only showcased the effectiveness of our data-driven optimization pipeline but also highlighted its potential for extrapolation outside the training data set with a remarkably low error margin. We in fact demonstrated that we can recreate an experimental observation on the high computational cost parameter regime by using a surrogate model trained exclusively on low cost simulations alone. This pipeline provided the correct parameters for a variety of experimental conditions with high accuracy, while requiring at least two orders of magnitude fewer kMC simulations compared to established methods. Once we have established a robust framework for correct system parametrization, there still remains the question of identifying the optimal system configurations to achieve desired material properties. We chose to investigate this question from the perspective of adsorption site optimization, as this is an application of high relevance for catalysis, sensor technology and, most crucially, harmful gas capture for environmental protection. In the fourth publication presented in this thesis, we developed AUGUR (Aware of Uncertainty Graph Unit Regression), a flexible and efficient optimization algorithm. So far, we have been using Gaussian Process models as surrogates for Bayesian optimization. However, these models are limited in their ability to directly handle molecular structures without violating rotation and translation invariance, or encoding symmetry. The available method is the use of hand crafted atomic descriptors, who can be inflexible to new problems or fail to encompass the entire information load of the system. To this end, we created a fusion model that combines the strengths of Gaussian Processes with the capabilities of Graph Neural Networks (GNNs). The combined system of adsorbing structure and adsorbate are encoded as one graph structure, which is then processed by the GNN to extract relevant features. These features are then used as input to the Gaussian Process model. The combination of the two models is trained end-to-end to minimize the negative log marginal likelihood of the observed adsorption energies. In this way, we combine the desirable graph processing abilities of a GNN with the uncertainty awareness of the gaussian processes. The resulting model was then used as a surrogate in a Bayesian optimization loop to identify optimal adsorption sites on a variety of surfaces, with a variety of adsorbates. The surface complexity ranged from simple metal clusters to complex periodic structures, while the adsorbates ranged from single atoms to small molecules. In all cases, AUGUR successfully identified the optimal adsorption sites with significantly fewer DFT calculations compared to traditional methods, including chemical intuition and other state of the art machine learning methods. Lastly, the third major pillar of this thesis focuses on the prediction of real world behaviour of energy materials under operational conditions. Once we have established a robust framework for optimizing the synthesis process and an efficient method for speeding up simulations to investigate the material behaviour and mechanisms, we turn our attention to the prediction of real world behaviour of energy materials under operational conditions. In the fifth publication presented in this thesis, we predicted the long term outdoor degradation of full perovskite solar cells. We used accelerated indoor aging protocols as inputs, along with the recorded weather conditions, and defined the outdoor energy yield as the target. The result was a robust and interpretable model that was able to extrapolate months of outdoor degradation from a set of accelerated indoor aging protocols, lasting only a few days. The application of this model is crucial for the development of perovskite solar cells, as long term stability remains one of the main challenges for their commercial viability. By accurately predicting the outdoor performance of PSCs, we can scan through a far larger design space of fabrication and encapsulation conditions, ultimately leading to the identification of more stable and efficient devices. Further, by interpreting the results of the model, we were able to identify the most influential accelerated tests affecting the outdoor performance of PSCs. This information can prove invaluable for informing future research and development efforts in this field.

# Zusammenfassung

Der Umweltschutz ist ein zunehmend wichtiger Aspekt der modernen materialwissenschaftlichen Forschung. Die Entwicklung neuer Materialien und Technologien kann sowohl positive als auch negative Auswirkungen auf die Umwelt haben. Dennoch führt die enorme Größe des chemischen Raums, die Komplexität von Materialsystemen und ihrer Simulationen sowie ihr Verhalten unter realen Bedingungen dazu, dass die Entwicklung neuer Materialien häufig zeitaufwändig und ressourcenintensiv ist. Maschinelles Lernen hat sich als leistungsstarkes Werkzeug erwiesen, um die Materialentdeckung und -optimierung zu beschleunigen, indem es Forscherinnen und Forschern ermöglicht, weitläufige chemische Räume effizient zu erkunden und vielversprechende Kandidaten schneller zu identifizieren.

In dieser Dissertation haben wir ein umfassendes Rahmenwerk für den Einsatz von maschinellem Lernen in allen Aspekten der Materialuntersuchung vorgestellt – von der Optimierung der Laborsynthese über die Beschleunigung von Simulationen bis hin zur Vorhersage des realen Verhaltens.

Der erste große Pfeiler dieser Arbeit konzentriert sich auf die Optimierung des Syntheseprozesses. Wir zeigen insbesondere, wie maschinelles Lernen genutzt werden kann, um die Synthese modernster Perowskit-Quantendots mit dem Ziel verbesserter optischer Eigenschaften zu optimieren. In der ersten in dieser Dissertation präsentierten Veröffentlichung entwickelten wir eine Bayesian-Optimization-Pipeline, die unsicherheitsbewusste Modelle des maschinellen Lernens nutzt, um effizient optimale Precursor-Verhältnisse für die Synthese von $CsPbBr_3$-Perowskit-Quantendots zu bestimmen. Das Ziel bestand darin, schmale und symmetrische Photolumineszenzspektren zu erreichen. Zu diesem Zweck trainierten wir eine Kombination aus Gaußprozessen, Random Forests und neuronalen Netzen, um die Gütekennzahl basierend auf den Precursor-Verhältnissen sowie die Peak-Position der Emission und die Kristallisationswahrscheinlichkeit vorherzusagen. Die resultierenden Modelle wurden anschließend in einem Bayes’schen Optimierungszyklus mit Nebenbedingungen eingesetzt, um neue Precursor-Verhältnisse vorzuschlagen. Der Einsatz mehrerer modellbasierter Nebenbedingungen führte zu einer deutlichen Verbesserung des Endmaterials. Besonders hervorzuheben ist die Synthese hochqualitativer Quantendots in Wellenlängenbereichen, die zuvor experimentell nicht zugänglich waren, was die extrapolative Leistungsfähigkeit von Gaußprozessen in Kombination mit Bayesian Optimization unterstreicht.

Diese Arbeit wurde in der zweiten Veröffentlichung erweitert. Unser Modell wurde nun dahingehend ausgebaut, nicht nur die Precursor-Verhältnisse zu optimieren, sondern auch das Antisolvens aus einem breiten Feld möglicher Kandidaten frei zu wählen. Zudem wurde ein weiteres Optimierungsziel hinzugefügt – die Photolumineszenz-Quantenausbeute (PLQY) der syn-thetisierten Nanokristalle, ein entscheidender Faktor für die Effizienz des Endprodukts. Das Modell performte gut, und der zusätzliche Freiheitsgrad führte zu Materialien von noch höherer Qualität. Weiterhin demonstrierten wir die Vielseitigkeit unseres Ansatzes, indem wir ihn auf die Synthese von $CsPbI_3$-Nanokristallen anwendeten und trotz der Neuartigkeit des Systems schnell optimale Synthesebedingungen identifizierten.

Der zweite große Pfeiler dieser Dissertation widmet sich der Beschleunigung von Simulationen zur Materialuntersuchung. Während Syntheseoptimierung hochwertige Materialien liefern kann, erfordert das Verständnis ihrer Eigenschaften und ihres Verhaltens oft computergestützte Modelle, die das Materialverhalten präzise abbilden können. Die beiden folgenden Veröffentlichungen in dieser Dissertation adressieren diesen Bedarf aus zwei unterschiedlichen Blickwinkeln.

Selbst ein gut etabliertes, genaues Simulationsverfahren wie die Kinetische Monte-Carlo-Methode (kMC) benötigt eine sorgfältige Parametrisierung, um experimentelle Beobachtungen realitätsgetreu wiederzugeben. Da viele Parameter nicht messbar oder experimentell nur schwer zugänglich sind, ist der Parametrisierungsprozess häufig mühsam und intuitionsbasiert und erfordert eine große Anzahl von Trial-and-Error-Simulationsläufen. In der dritten Veröffentlichung dieser Dissertation entwickelten wir eine datengetriebene Optimierungspipeline, die den ursprünglichen kMC-Algorithmus mit einem Feedback-Loop aus einem auf Gaußprozessen basierenden Surrogatmodell und Bayesian Optimization koppelt. Dies ermöglichte eine präzise und effiziente Parametrisierung und schließlich sogar eine vollständige Surrogatisierung des kMC-Modells.

In Übereinstimmung mit dem Thema der Energiematerialien wendeten wir dieses Modell auf die Bildung von Raumladungszonen in Festkörperelektrolyten an, wie sie in Festkörperbatterien auftreten. Diese Arbeit zeigte nicht nur die Effektivität unserer datengetriebenen Optimierungspipeline, sondern auch ihr extrapolatives Potenzial außerhalb des Trainingsdatensatzes mit bemerkenswert geringem Fehler. Wir demonstrierten, dass sich eine experimentelle Beobachtung im hochrechenintensiven Parameterraum mithilfe eines Surrogatmodells reproduzieren lässt, das ausschließlich auf kostengünstigen Simulationen trainiert wurde. Diese Pipeline lieferte für eine Vielzahl experimenteller Bedingungen hochgenaue Parameter und benötigte dabei mindestens zwei Größenordnungen weniger kMC-Simulationen als etablierte Methoden.

Nachdem wir ein robustes Rahmenwerk für die korrekte Systemparametrisierung etabliert hatten, blieb die Frage bestehen, wie die optimalen Systemkonfigurationen zur Erreichung gewünschter Materialeigenschaften identifiziert werden können. Wir untersuchten diese Frage aus der Perspektive der Optimierung von Adsorptionsstellen – eine hochrelevante Anwendung für Katalyse, Sensortechnologie und insbesondere die Abscheidung schädlicher Gase zum Umweltschutz.

In der vierten Veröffentlichung dieser Dissertation entwickelten wir AUGUR (Aware of Uncertainty Graph Unit Regression), einen flexiblen und effizienten Optimierungsalgorithmus. Bislang hatten wir Gaußprozessmodelle als Surrogate für Bayesian Optimization verwendet. Diese Modelle sind jedoch in ihrer Fähigkeit eingeschränkt, molekulare Strukturen direkt zu verarbeiten, ohne Rotations- und Translationsinvarianz zu verletzen oder Symmetrien fehlerhaft zu codieren.

Die gängige Alternative – handgefertigte atomare Deskriptoren – kann unflexibel sein oder die gesamte Informationsfülle des Systems nicht erfassen. Daher entwickelten wir ein Fusionsmodell, das die Stärken von Gaußprozessen mit den Fähigkeiten von Graph-Neuronalen Netzen (GNNs) kombiniert. Das kombinierte System aus adsorbierender Struktur und Adsorbat wird als ein Graph codiert, der vom GNN verarbeitet wird, um relevante Merkmale zu extrahieren. Diese Merkmale dienen anschließend als Eingabe für das Gaußprozessmodell. Das kombinierte System wird end-to-end darauf trainiert, die negative log-marginale Likelihood der beobachteten Adsorptionsenergien zu minimieren. Auf diese Weise verbinden wir die leistungsfähige Graphverarbeitung eines GNN mit der Unsicherheitsquantifizierung von Gaußprozessen.

Das resultierende Modell wurde dann als Surrogat in einem Bayes’schen Optimierungsloop eingesetzt, um optimale Adsorptionsstellen auf einer Vielzahl von Oberflächen und für unterschiedliche Adsorbate zu identifizieren. Die untersuchten Oberflächen reichten dabei von einfachen Metallclustern bis hin zu komplexen periodischen Strukturen, während die Adsorbate von einzelnen Atomen bis hin zu kleinen Molekülen variierten. In allen Fällen identifizierte AUGUR die optimalen Adsorptionsstellen mit deutlich weniger DFT-Berechnungen als herkömmliche Methoden, einschließlich chemischer Intuition und anderer moderner maschineller Lernverfahren.

Der dritte große Pfeiler dieser Dissertation befasst sich schließlich mit der Vorhersage des realweltlichen Verhaltens von Energiematerialien unter Betriebsbedingungen. Nachdem wir robuste Rahmenwerke für die Optimierung des Syntheseprozesses und für die Beschleunigung von Simulationen entwickelt haben, wenden wir uns nun der Vorhersage des Langzeitverhaltens unter realen Anwendungsbedingungen zu.

In der fünften Veröffentlichung dieser Dissertation sagten wir die langfristige Outdoor-Degradation vollständiger Perowskit-Solarzellen vorher. Wir nutzten beschleunigte Indoor-Aging-Protokolle als Eingaben, ergänzt durch aufgezeichnete Wetterbedingungen, und definierten den Outdoor-Energieertrag als Zielgröße. Das Ergebnis war ein robustes und interpretierbares Modell, das in der Lage war, Monate realer Outdoor-Degradation anhand weniger Tage beschleunigter Indoor-Tests zu extrapolieren.

Die Anwendung dieses Modells ist entscheidend für die Weiterentwicklung von Perowskit-Solarzellen, da deren Langzeitstabilität weiterhin eine der größten Herausforderungen für die kommerzielle Nutzung darstellt. Durch die präzise Vorhersage der Outdoor-Performance können wir einen deutlich größeren Designraum an Herstellungs- und Einkapselungsbedingungen untersuchen, was letztlich zur Identifizierung stabilerer und effizienterer Geräte führt. Darüber hinaus ermöglichte uns die Interpretation der Modellergebnisse, die einflussreichsten beschleunigten Tests zu identifizieren, die die Outdoor-Performance von PSCs bestimmen – eine Erkenntnis von erheblicher Bedeutung für zukünftige Forschungs- und Entwicklungsarbeiten in diesem Bereich.

# Contents

# List of Figures

# List of Tables

# 1 Introduction

## 1.1 Machine Learning for Laboratory Process Optimization

The following summary is adapted and in parts reprinted from ref. 1, *J.Advanced Materials* **2025**, e09472. Copyright 2023, the authors. This is an open access article under the terms of the Attribution 4.0 International Licence.

The transition to renewable energies reduced energy consumption, and increasing sustainability are ever more critical issues in light of accelerating global temperatures and frequent severe weather events. Nanomaterials, with unique size-dependent properties, already play a prominent part in this endeavour, for example, by enhancing the efficiency and durability of solar cells, batteries, and fuel cells through improved charge transport, light absorption, and catalytic activity [2, 3, 4, 5]. One material that has recently gained significant attention, lead halide perovskite nanocrystals, holds great potential for applications in photocatalysis, photovoltaics and lighting, and in particular for light-emitting diodes (LEDs) [6, 7, 8, 9, 10]. Perovskite nanocrystals demonstrate colour tunability in the entire visible range by adjusting their composition, size or shape [11, 12, 13, 14], achieve high photoluminescence quantum yields (PLQYs) [11, 6, 15] and allow for facile, scalable synthesis and processing methods. Yet, widespread integration of these materials has been hindered by several issues, including low stability, reduced efficiency in critical regions of the spectral range and insufficient control over the size and shape of anisotropic nanocrystals [16, 17, 18]. Moreover, perovskite nanocrystal growth is still insufficiently understood, and insights into the reaction mechanism are hard to obtain due to swift reaction kinetics [19]. While systematic correlations between precursors, synthesis parameters and the eventual size, shape, crystal structure and optical properties of resulting nanocrystal ensembles have been established, the absence of mechanistic understanding stymies the fabrication of tailored perovskite nanocrystals. Conventional approaches to material optimization still rely on empirical synthesis strategies and often involve time-consuming synthesis parameter screenings, varying one parameter at a time in a complex parameter space.[20]

Machine learning has proven effective in the discovery of new materials, predicting material properties and accelerating material synthesis optimization, thus significantly reducing the time from inception to realization of the final application, as has been demonstrated for halide perovskites [21, 22, 20, 23]. Good results have been achieved with algorithms developed in the 50s as well as state-of-the-art artificial neural networks and random forests [24, 25] and both function as adequate models for physical and chemical processes, achieving good predictive accuracy when given an appropriate choice of parameters. However, these methods often require large datasets for training and lack any inherent uncertainty quantification, making them less suitable for guiding synthesis optimization with limited experimental data sets. In contrast, Gaussian Processes and their query through Bayesian optimization [26] provide full uncertainty awareness and are particularly well-suited to the low-data regime. Merged with additional chemical and physical understanding of the synthesis mechanism, they form a versatile framework for material optimization with minimal experimental effort. Another critical aspect is the transferability and generality of such a machine learning-guided approach for synthesis optimization. Constructing an accessible and versatile platform facilitates expansion to alternative materials and applications. Combined efforts can expand databases, and improved models can accelerate material development much more rapidly than a singular approach.

Here, we present such a platform, combining a machine learning model based on Gaussian Processes with chemical and physical insights to optimize specified optical properties of a chosen model system, namely $CsPbBr_3$ nanocrystals synthesized in ambient conditions. Specifically, we evaluate the impact of precursor ratios and the use of different antisolvents on photoluminescence (PL) peak position, peak narrowness and PLQY of the resulting nanocrystal dispersions. In conjunction with chemistry-informed data augmentation and experimental sampling in the reduced, two-dimensional parameter space, given by the critical $n_{Cs}/n_{PbBr_2}$ precursor ratio and $n_{as}/n_{PbBr_2}$ ratio ($as$ denotes antisolvent), we achieve few nanometer-accuracy in predicting the PL peak position of colloidal $CsPbBr_3$ nanocrystals, and thus fine-control of the emission colour between 430-520 nm. Our approach leverages the encoding of antisolvent geometry within a transfer learning framework to map the parameter space for unknown antisolvents, thereby reducing the required number of syntheses by an order of magnitude. A systematic selection of antisolvents results in a reduced peak narrowness and excellent size homogeneity of blue-green emitting $CsPbBr_3$ nanocrystals. Moreover, the first-ever report of controlled lateral size tuning in the quantum-confined regime yields some of the narrowest PL profiles reported for blue-emitting NPLs. We find that the PLQY of $CsPbBr_3$ nanocrystals is antisolvent-independent and instead shows a strong correlation with the nanocrystal surface-to-volume ratio, providing statistical evidence for the established correlation between surface defects and PLQY in lead halide perovskite materials. Lastly, we highlight how this approach to synthesis optimization can be extended to incorporate additional synthesis parameters or be applied to related material systems, such as $CsPbI_3$.

## 1.2 Machine Learning for real world processes

The following summary is adapted and in parts reprinted with permission from ref. 21, *ACS Energy Letters* **2024**, *9 (4)*, 51581-1586. Copyright © 2024 The Authors. Published by American Chemical Society. This publication is licensed under CC-BY 4.0 . Once the laboratory process has been established and optimized, it is of paramount importance to ensure that the resulting materials behave stably under operational conditions. Single-junction perovskite-based solar cells (PSCs) have demonstrated certified power conversion efficiencies (PCEs) above 26% [27]. With PCEs en par with those of well-established commercial PV technologies, the research focus is now aimed at improving PSCs' operational stability, which is approximately 20 years for commercial Silicon PV. Although a consensus on accelerated stability tests including various stress factors has been published[28], a strategy that permits the prediction of the PSCs' outdoor performance and lifetime from accelerated indoor ageing tests is currently missing. Operational conditions outdoors include diurnal light/ dark cycling, and varying temperatures, illumination intensity and spectrum during sunlight hours. While the PSC performance dependence on each of these factors was determined, it is highly sensitive to combinations of them [29],making predictions of outdoor daily energy yield rather complex [30]. Further complication arises from well-known PSC transient performance variations on time scales from seconds to days, super-imposed on non-reversible, long-term degradation[31, 32, 33].

Several attempts to predict PSC lifetimes based on indoor tests have been published, such as testing under constant illumination[34], a combination of continued 1 sun illumination (ISOS-L1 protocol) tests and dark storage (ISOS-D protocol) tests[35], or damp heat testing at 85 and 85 % relative humidity[36]. These works predicted lifetimes of 5-20 years for PSCs of various architectures, demonstrating the need for accelerated testing. A recent publication described good correlation between modelling based on PSC indoor tests of light intensity and temperature-dependent performance dynamics and its long-term, non-reversible outdoor degradation[37]. Several studies simulated outdoor conditions in lab-tests [38, 39]. However, direct predictions of the detailed time- and climate conditions- dependent outdoor PSC performance including both daily power output and non-reversible degradation, based on accelerated indoor tests, are currently lacking.

Machine learning (ML) is a specialized area within artificial intelligence that focuses on the development of algorithms that acquire knowledge and make predictions or decisions by discerning patterns and insights within the data used for their training. ML can be applied to the development of solar cells, including PSCs, in predicting material composition -properties relations, optimization of device structure and fabrication processes, and reconstruction of measurement data[40, 41, 42, 43, 44, 45, 46, 47, 48, 49, 50, 51]. Few published works utilized ML tools to study factors affecting PSC stability[52, 53, 53].Herein we apply multiple ML algorithms for correlating indoor and outdoor performance testing of PSCs, successfully predicting outdoor time- and weather- dependent PCE patterns based on indoor constant illumination (ISOS-L). The crucial aspect of the pipeline lies in training the algorithm with a different combination of indoor tests. In this thesis, we demonstrate a robust and generalizable approach for predicting outdoor performance of PSCs based on indoor tests, which can be adapted to various PSC architectures and compositions.

## 1.3 Machine Learning for In Silico Acceleration

The following text is adapted and in parts reprinted with permission from ref. 1, J. Phys. Chem. A 2023, 127 (28), 5967-5978. Copyright 2023 American Chemical Society (ACS). Nevertheless, even if a process is optimized and a material is shown to be stable under operational conditions, it is still of great interest to understand the underlying mechanisms at play. This is especially true for novel materials, where the synthesis process is not yet fully understood. In these cases, computer simulations can help shed light on the system behaviour. Even though finite element methods [54] (FEM) simulations are widely used to model various physical systems, they often fall short when it comes to simulating processes that involve a wide range of time scales or stochastic events. For such a task, Kinetic Monte Carlo (kMC) simulations have proven to be a powerful tool to model the dynamic behavior of a broad range of non-deterministic processes and systems.

The term *Monte Carlo method* denotes a variety of different computer-aided algorithms which apply random numbers to obtain a numerical solution for real world problems. A particular relevant subclass are kinetic Monte Carlo (kMC) simulations. They have been used extensively to model the dynamic behavior of a broad range of non-deterministic processes and systems such as crystal growth[55, 56], vacancy diffusion[57, 58, 59], charge transport in disordered materials[60, 61, 62, 63], catalysis[64, 65, 66], organic solar cells[67, 68, 69, 70] and electrochemical devices[71, 72, 73, 74]. The popularity of kMC is due to several favorable intrinsic properties:

- As a mesoscopic approach, kMC often provides a good tradeoff in spatio-temporal resolution.

- Individual particle-based processes can be included to investigate their time-/frequency-dependent behavior.

- Arbitrarily complex morphologies/geometries can be incorporated without facing potential convergency issues.

- kMC simulations are no mean-field approximations but inherently discrete, and therefore enable to take into account local structural effects and the influence of particle-particle interactions.

However, one major limitation of kMC models are their comparatively high computational costs. Due to the stochastic nature of the kMC algorithm a sufficient number of independent simulation runs is required to make reliable statements about the average time-evolution of output quantities. For stationary quantities this issue is at least partially alleviated as it is sufficient to perform block-averaging over steady-state configurations of a single simulation run.[68]. Another potential computational bottleneck arises from the inclusion of particle-particle interactions as their algorithmic complexity inherently scales as $\mathcal{O}(N^2)$ where $N$ is the number of particles. In lit-erature, there are numerous different approaches for the efficient treatment of particle-particle interactions ranging from the classical Ewald Summation[75, 76] with $\mathcal{O}(N^{\frac{3}{2}})$ to more advanced strategies such as the fast multipole method[77, 78] with $\mathcal{O}(N)$. Additional improvements in runtime efficiency can be achieved by applying precalculations[68] and local caching schemes[79]. Finally, large computational costs occur in kMC models which feature large time-scale disparaties between two or more implemented processes.[80] The kMC algorithm naturally favors the execution of fast processes due to their higher relative probabilities. Consequently, a system with fast processes on time scale $t_\text{f}$ and slow processes on time scale $t_\text{s} \gg t_\text{f}$ requires approximately $t_\text{s}/t_\text{f}$ kMC steps to sample the slow process only once. insufficient sampling of slow processes is in particular problematic if they represent the critical transition to obtain certain system properties. The most common approach to bridge time scale disparaties are so-called temporal acceleration schemes[81, 82, 83, 84]. In essence, such algorithms define (heuristic) criteria to artificially scale down the transition rates of fast processes to enable a more frequent sampling of the crucial slow processes. Despite the aforementioned improvements and optimizations, kMC simulations remain computationally expensive. This is especially an issue when kMC models require systematic input parametrization. In particular complex systems with several unknown input parameters would highly profit from a data-efficient parametrization scheme. Otherwise, kMC models remain restricted a basic mechanistic analysis of the system dynamics. Exact reproduction of experimental results, device optimization and material screening require streamlined guidance in input parameter search to become feasible. So far, different methodologies have been proposed to parametrize kMC models. The most common choice in the research community is still the straightforward parameter sweep[85, 86] supported by a literature review for existing parameters[87]. Other methods automate parametrization via the utilization of a random walk[88, 89] or a genetic algorithm such as particle swarm optimization[90]. More advanced approaches are based on replacing the kMC simulation by a corresponding surrogate model. For instance, Sestito *et al.* applied multi-objective Bayesian optimization (BO) in the context of a dimensionality reduction scheme for kMC diffusion models to calibrate the parameters of a simplified one-dimensional kMC diffusion model.[91] Another surrogate-assisted kinetic Monte Carlo method utilizes Gaussian processes (GPs) to predict the stationary shape in kinetically controlled copper electrodeposition.[92] However, the combination of BO and GPs in terms of a strong, data-driven surrogate model is yet relatively unexplored. It has been proven to be powerful in the field of compositional engineering[93, 94], for high throughput laboratories[95], the optimization of quantum cascade detectors[96] and in kMC models for structural prediction.[97]

To address these challenges, we present an innovative data-driven optimization pipeline to enable an automated parametrization of kinetic Monte Carlo models. Our methodology couples kinetic Monte Carlo simulations with a feedback loop consisting of Gaussian processes and Bayesian optimization which enables a prediction-guided and data-efficient selection of input parameters. We generate a database from the output of fast-converging kMC simulations to train a cheap-to-evaluate surrogate model based on Gaussian processes. By combining the surrogate model with a system-specific acquisition function we may apply Bayesian optimization for the systematic prediction of appropriate input parameters. Establishing a data-driven feedback loop considerably reduces the amount of trial simulations required for system parametrization, and therefore facilitates an efficient utilization of kMC in particular for complex systems. The effectiveness of our data-driven kMC method is showcased via a process of growing industrial relevance: the formation of space-charge layers in solid-state electrolytes as it can be observed in all-solid-state batteries. Relying on an efficient parametrization framework, we require only one to two iterations to accurately the input parameters from different baseline simulations within the training data set. Further, we demonstrate that our methodology has remarkable extrapolation capabilities for regions outside the training data set. This feature is particularly relevant when the direct kMC simulation of such regions is computationally expensive. Finally, we perform a full parameter space investigation to emphasize the high accuracy of the underlying surrogate model which eventually may fully replace the original kMC simulation in many practical use cases. We are highly convinced that equipping kMC with a data-driven feedback loop provides a direct pathway for an efficient utilization of kinetic Monte Carlo models independent of the considered system.

The following summary is adapted and in parts reprinted with permission from ref. 98, *Nature Computational material.* **2025**, *11 (1)*, 136. This article is licensed under a Creative Commons Attribution 4.0 International License.[¶]

Once the parametrization of a simulation has been efficiently performed, it is of great interest to reduce the number of required simulations for optimization of a target property. For example, in the case of harmful gas capture or catalysis, identifying the optimal adsorption sites on surfaces is essential for understanding and improving material performance. Novel, functional structures at the nanoscale could be crucial for transforming a broad spectrum of economically significant processes into greener and more sustainable solutions. For instance, nanostructured materials hold the potential to significantly enhance the cost-effectiveness of fuel-cell devices [99], enable the creation of highly efficient quantum-dot LEDs [100], and pave the way for generating atom-precise efficient nanocatalysts for studying novel catalytic pathways in electrochemical applications [101, 102].

As performance is highly dependent on specific structural characteristics which often can not easily be resolved in lab experiments, computational chemistry - most often by using Density Functional Theory (DFT) based approaches - can be used to generate in-silico insights. Typical questions range from elucidating which feature of a given nanoparticle might improve catalytic performance to mechanistic explanations for key synthesis procedures, allowing tailored experiments to drive up experimental yields for optimal structures.

Commonly, these questions are associated with finding energetically favorable configurations for the potential energy surface (PES) of a system, which is a property relevant to solving a wide range of problems in computational chemistry.

The established methodology allows finding "docking" mechanisms between small molecules and large biomolecules, which is relevant for drug development [103]. Additionally, a large area of research revolves around the sensing of harmful gases by novel nanomaterials chosen according to their strength of interactions. In the field of catalysis, identifying and maximizing relevant catalytic sites with the lowest number of atoms results in highly efficient and financially viable catalysts [104].

[¶] https://creativecommons.org/licenses/by/4.0/

For the latter, the primary approach starts by finding symmetry points of a surface crystal plane and sampling a small area of the configuration space around them [105] to find a minimal energy configuration. All system constituents are usually kept rigid in this approach, and only the final configurational pick is subject to a relaxation procedure and further study. Over time, several physics-based optimization techniques have evolved to allow for a more elaborate study of the PES moving beyond simple sampling of enumerated configurations: the Nudged Elastic Band (NEB) method allows the description of catalysis pathways [106]. With Minima-Hopping and genetic algorithms, new stable material conformations can be explored [107, 108], and metadynamics could be used to examine the thermodynamics of a given system [109, 110]. Despite these methodological improvements, the high number of necessary energy evaluations has relegated those to niche and specialist applications. At the same time, the original sampling-based workflows for configurational search are still in everyday use and can be performed in a highly automated fashion [111, 112]. However, when applied to novel systems incorporating irregularly shaped nanostructures or more complex adsorbents, exhaustive sampling quickly reaches the computational limits of the average project. Here, data-driven machine learning techniques such as neural networks have been highly utilized [22] and could be used to describe the PES and subsequently allow for more efficient exploration. While early research showed that this approach could successfully reproduce even complex PES [113, 114], the practical application requires that this can be achieved without exhaustively sampling the PES of the system under examination for data generation.

One approach is using a large, pre-trained model describing the system and using that to significantly speed up an exhaustive sampling and relaxation procedure, as has been done to model adsorption dynamics [115, 116]. However, this relies on the availability of a large-scale dataset to create a model with suitable generalization power towards the research problem. Without such prerequisites, one can also iteratively build up an uncertainty-quantifying model for the PES of a specific system using techniques such as active learning (AL) or Bayesian optimization (BO). The "classic" approach to this problem would be a Gaussian-process (GP) based regression model for the PES. The inputs would be features extracted from the atomistic structure [117, 118], with newer research suggesting the usage of end-to-end-trained graph-neural-network models [119]. These kinds of machine-learning models have been used to find stable crystal structures [120, 121, 122], learn adsorbate-surface PES [123] and have been integrated into techniques like NEB [124, 125] or minima-hopping [126] resulting in significant computational speedup.

The basic problem of finding energetically minimal configurations for a variety of systems using BO has been extensively studied under the BOSS-handle using problem-specific features and Gaussian process-based PES surrogates. Starting by demonstrating that energetical minimal molecular structures can be found by optimizing a model based on dihedral angles [127], the method was further demonstrated for adsorption problems by finding the optimal placement of large, rigid molecules on inorganic surfaces [128, 129] and has been refined to determine optimal adsorption structures for partly-flexible molecules on gold-clusters [130]. They, however, rely on hand-crafted feature extraction functions, which can restrict the potential expressibility of the model and require a high level of prior physical understanding that might not be present in more complex systems. . Further, this approach isn't transferable as it relies on a fixed, molecule-dependent size of input features.

To address these challenges, we present AUGUR, a novel machine-learning-driven framework for the efficient exploration of potential energy surfaces (PES) in complex adsorption systems. It combines Bayesian optimization with a graph-neural-network-based kernel for a Gaussian process surrogate model to iteratively determine the optimal adsorption configurations of molecules on nanostructured surfaces or clusters. The resulting framework allows for an efficient and automated exploration of complex PES with minimal computational resources and outeperforms traditional sampling-based approaches and intuition-driven workflows.

# 2 Methods

## 2.1 Kinetic Monte Carlo (kMC)

The following summary is adapted and in parts reprinted with permission from ref. 1, J. Phys. Chem. A 2023, 127 (28), 5967-5978. Copyright 2023 American Chemical Society (ACS).

The kinetic Monte Carlo method is a numerical algorithm to sequentially propagate a system through different states within its configuration space. Fundamental contributions to the modern kMC algorithm have been made by Bortz *et al.* in 1975 [131] and Gillespie in the late 1970s [132, 133]. In general, the kMC method is based on *coarse-graining* the system dynamics into a set of long-term states $\{i\}$ which are interconnected by discrete transitions. Given an arbitrary initial state $i$ the system may transition into a set of potential final states $\{j\}$. Each transition $i \to j$ is linked to a transition rate, $k_{ij}$, which is proportional to the relative execution probability, $p_{ij}$, of the underlying physical process:

$$p_{ij} = \frac{k_{ij}}{k_{\text{tot}}} = \frac{k_{ij}}{\sum_j k_{ij}} \tag{2.1}$$

where $k_{\text{tot}}$ is the cumulative transition rate. The transition rates are a subset of the input parameters required by the kMC model. Usually, they are taken from experimental measurements or underlying physical models. The stochastic time-evolution of the system is computed in the so-called *Monte Carlo step*. In each simulation step, two uniform random numbers $r_1,\, r_2 \in (0, 1)$ are drawn to determine which transition, $\mu$, is executed and how much simulated time, $\tau$, elapsed before the execution of the transition. In the $n$-fold or direct method as outlined in Ref. 133, we may use $r_1$ to pick $\mu$ from the set $\{p_{ij}\}$ via

$$\sum_{j=1}^{\mu-1} p_{ij} < r_1 \leq \sum_{j=1}^{\mu} p_{ij} \tag{2.2}$$

and $r_2$ to calculate a corresponding time-step

$$\tau = -\frac{\log\left(r_2\right)}{k_{\text{tot}}}. \tag{2.3}$$

Based on (2.2) and (2.3) the system state $i \to j$ and the simulated time $t_i \to t_j = t_i + \tau$ are updated. To perform the next Monte Carlo step the transition rates must be recomputed in the new system state. The stochastic time-evolution of the investigated system results from repeated execution of the outlined procedure often denoted as the so-called *Monte Carlo loop*. The simulation is terminated when a user-defined condition is fulfilled, *e.g.* a stationary state is reached or the simulated time exceeds a certain predefined threshold, $t \geq t_{\text{stop}}$.

**Table 2.1** Summary of the input parameters used to generate the original data set. Note that only a subset of the possible parameter permutations was simulated.

| Input Parameter | Values |
| --- | --- |
| $c_{\text{bulk}}$ $(\text{cm}^{-3})$ | $5 \times 10^{17}$, $3 \times 10^{18}$, $10^{19}$ |
| $c_{\text{max}}$ $(c_{\text{bulk}})$ | 1.25, 1.5, 2 |
| $\varepsilon_{\text{r}}$ | 100, 677, 1400 |
| $\phi_{\text{bias}}$ (V) | 0.05, 0.1, 0.2, 0.25, 0.5, 0.75, 1, 1.5, 2.5, 3.5, 4.5 |

To simulate the SCL formation in SSEs the general kMC algorithm has to be adjusted accordingly, see right hand side of Figure 3.5 for a detailed flowchart, which results in 6 fundamental steps:

**1** *System Parametrization:* Selection of appropriate input parameters to generate given output quantities.

**2** *System Initialization:* Generation of a discrete grid with geometrical and physical information (*e.g.* positions and static energies); population of the grid with mobile $Li^+$ according to $c_{\text{bulk}}$.

**3** *Update of Potential Energy Surface:* Recalculation of Coulomb interactions of each Li-ion with all other mobile cations according to current system configuration.

**4** *Calculation of Transition Rates:* Computation of the local hopping rates of each Li-ion to all unoccupied nearest-neighbor vacancies based on the updated potential energy surface.

**5** *Execution of Monte Carlo Step:* Generation of two uniform random numbers to select an $Li^+$-hopping transition via (2.2) and a corresponding time-step via (2.3). Return to **3** if simulated time $t$ is less than steady-state time $t_{\text{stop}}$.

**6** *Output Calculation:* Calculation of output quantities (*cf.* Table 2.2) from the raw tracking data of the kMC simulation.

For the given system of the solid state electrolyte, the regular update of the potential energy surface (step **3**) may impose a computational bottleneck. The crucial factor is the the number of mobile Li-ions, $N$, imposed by the chosen value for $c_{\text{bulk}}$. While the computational effort connected to the recalculation of Coulomb energies can be optimized to $\mathcal{O}(N)$ (*cf.* Ref. 134) the simulation times for $c_{\text{bulk}} > 10^{19}\,\text{cm}^{-3}$ become practically unfeasible. For $c_{\text{bulk}} \in [10^{17}\,\text{cm}^{-3}, \ldots, 10^{20}\,\text{cm}^{-3}]$ the corresponding linearly increasing simulation times $t_{\text{sim}} \in [1\,\text{h}, \ldots, 1000\,\text{h}]$ can be obtained. Thus, it would be highly desirable to replace simulations with high particle densities by an accurate surrogate model which has been trained via a data set generated from the output of fast-converging kMC runs.

**Table 2.2** Summary of input parameters and output quantities.

| Input Parameters | | Output Quantities | |
| --- | --- | --- | --- |
| $c_{\text{bulk}}$ | bulk concentration | $d_{\text{n-scl}}$ | depletion layer thickness |
| $c_{\text{max}}$ | maximum concentration | $d_{\text{p-scl}}$ | accumulation layer thickness |
| $\varepsilon_{\text{r}}$ | bulk permittivity | $\mathcal{V}$ | potential ratio |
| $\phi_{\text{bias}}$ | bias potential | $\mathcal{D}$ | thickness ratio |

In the scope of this work, we constructed a data set from the output of 279 kMC simulations from which 153 were conducted in our reference study [134]. Table 2.1 presents a summary of the input parameters to generate this original data set. From the additional data points, 106 were gained from fast-converging simulations with $c_{\text{bulk}} \leq 4 \times 10^{18}\,\text{cm}^{-3}$ and another 5 for $c_{\text{bulk}} = 1 \times 10^{19}\,\text{cm}^{-3}$. The remaining 15 data points were generated for $c_{\text{bulk}} = 1 \times 10^{20}\,\text{cm}^{-3}$ to assess the extrapolative qualities of the surrogate model.

### 2.1.1 Bayesian Optimization

The following summary is adapted and in parts reprinted with permission from ref. 1, J. Phys. Chem. A 2023, 127 (28), 5967-5978. Copyright 2023 American Chemical Society (ACS).

In a majority of cases, the optimization of a scientifically relevant process relies on a combination of literature review, physical intuition and brute force (*e.g.* parameter sweeps). main goal of this work is to make the process of input parametrization *prediction-guided* via an efficient Bayesian optimization scheme, see step **8** in Figure 3.5. BO is a global optimization pipeline which has proven to be both data efficient and robust in non-covex/concave problems. Considering an arbitrary optimization problem with a costly-to-query target quantity such as time-consuming experimental measurements or computationally expensive *ab initio* simulations, optimization is among the most suitable algorithms as it requires only a minimal amount of target querying and may reach a *global* minimum. The two main components of BO are a surrogate model and an acquisition function, see steps **7** and **9** in Figure 3.5. The surrogate model can be any probabilistic algorithm that provides a prediction and an uncertainty quantification, for instance Gaussian processes (GPs), deep GPs or Bayesian neural networks. The acquisition function defines the function that will be directly optimized. It should be as convex/concave as possible, computationally efficient to evaluate and incorporate both the prediction of the original process and the uncertainty of the model on this point. A very intuitive example of an acquisition function is given by the so-called upper confidence bound (UCB):

$$\mathbf{x_{opt}} = \arg\max_{\mathbf{x_{opt}}} \mu(\mathbf{x_{opt}}) + \epsilon\sigma(\mathbf{x_{opt}}) \tag{2.4}$$

where $\mu$ and $\sigma$ are the predictions for the mean and standard deviation, respectively, of the predictor on the corresponding point $\mathbf{x_{opt}}$ and $\epsilon$ is a trade-off parameter. The parameter $\epsilon$ is directly linked to the *exploration* and *exploitation* phase of the optimization process. In the beginning of the process the model does not have enough information about the whole parameter space. Thus, it is more important to acquire observations which improve the model than to optimize the original problem. This initial stage is denoted as exploration and becomes manifest in high values of $\epsilon$. As the model improves progressively the focus of the optimization process begins to shift on optimal points. This stage is denoted as exploitation and reflected by decreasing values of $\epsilon$. In general, there are numerous potential acquisition functions with different convexity properties and prioritizations. In this work, the so-called expected improvement acquisition function was utilized:

$$EI(x) = \mathbb{E} \max \left( f(\mathbf{x}) - f(\mathbf{x}^+),\, 0 \right) \tag{2.5}$$

where the superscript $+$ denotes the best point so far and the function $f$ is the trained surrogate model based on Gaussian processes. A complete derivation of Equation (2.5) can be found in Ref. 135 along with resources on additional acquisition functions. For completeness we note that other acquisition functions such as probability of improvement and UCB were also implemented but yielded inferior results compared to expected improvement.

The generic acquisition function outlined above has to be modified to match with the require-ments of the investigated electrochemical process. Our goal is to reconstruct the depletion layer thickness as function of the applied bias potential, that is $d_{\text{n-scl}}\,(\phi_{\text{bias}})$. For this purpose, we define the objective function

$$\mu_{\text{obj}} = -\frac{1}{N_{\phi_{\text{bias}}}} \sum_{\phi_{\text{bias}}} \frac{|d^{\star}_{\text{n-scl}}\,(\phi_{\text{bias}}) - d_{\text{n-scl}}\,(\phi_{\text{bias}})|}{d_{\text{n-scl}}\,(\phi_{\text{bias}})}, \tag{2.6}$$

where the superscript $\star$ denotes the mean of the predicted values and $N_{\phi_{\text{bias}}}$ is the number of investigated potential points. In principle, we are considering a minimization problem, as we wish to minimize the distance between the predicted values and a baseline. However, in the context of Bayesian Optimization it is more intuitive to reformulate the task as a maximization problem indicated by the negative sign in (2.6). The corresponding standard deviation is given by

$$\sigma_{\text{obj}} = \frac{1}{N_{\phi_{\text{bias}}}} \sum_{\phi_{\text{bias}}} \frac{\sigma\,(\phi_{\text{bias}})}{d_{\text{n-scl}}\,(\phi_{\text{bias}})} \tag{2.7}$$

where $\sigma(\phi_{\text{bias}})$ corresponds to the standard deviation of a prediction with respect to a specific value of $\phi_{\text{bias}}$. The final form of the acquisition function can be constructed by combining (2.6) and (2.7) with (2.5):

$$EI = \begin{cases} (f_{\text{obj}}(\mathbf{x}) - f(\mathbf{x}^+) - \xi)\Phi(\mathbf{Z}) + \sigma_{\text{obj}}(\mathbf{x})(\mathbf{Z}) & \text{if} \quad \sigma_{\text{obj}}(\mathbf{x}) \geq 0 \\ 0 & \text{if} \quad \sigma_{\text{obj}}(\mathbf{x}) = 0 \end{cases} \tag{2.8}$$

where

$$f(x) = \begin{cases} \dfrac{f_{\text{obj}}(\mathbf{x}) - f(\mathbf{x}^+) - \xi}{\sigma_{\text{obj}}(\mathbf{x})} & \text{if} \quad \sigma_{\text{obj}}(\mathbf{x}) \geq 0 \\ 0 & \text{if} \quad \sigma_{\text{obj}}(\mathbf{x}) = 0 \end{cases} \tag{2.9}$$

with $\phi$ and $\Phi$ denoting the probability and the cumulative distribution functions respectively.

## 2.2 Gaussian Processes (GPs)

The following summary is adapted and in parts reprinted with permission from ref. 1, J. Phys. Chem. A 2023, 127 (28), 5967-5978. Copyright 2023 American Chemical Society (ACS). As outlined above Bayesian optimization requires a robust and computationally efficient surrogate model. In the scope of this work, we selected Gaussian processes - a data-driven stochastic prediction algorithm that models predictions as Gaussian distributions whose parameters are determined by the distance to already measured samples. Therefore, the algorithm inherently provides an uncertainty quantification for its predictions, which can be crucial in applications with small datasets. Gaussian processes rely on the fundamental assumption that a true process $\mathbf{y}$ can be modeled by a model $\mathbf{f}$ on a set of points $\mathbf{X}$ using a multivariate Gaussian distribution centered around zero, denoted as the so-called prior distribution:

$$\mathbf{f}|\mathbf{X} \sim \mathcal{N}(0, \mathbf{K}_{\mathbf{x},\mathbf{x}}) \tag{2.10}$$

where $\mathbf{K}_{\mathbf{x},\mathbf{x}}$ is the covariance matrix which encodes the correlation between two points and is defined by a user chosen kernel function. Additionally, the likelihood of the observations given the model can be represented as a noisy normal distribution around the model predictions:

$$\mathbf{y}|\mathbf{f} \sim \mathcal{N}(\mathbf{f}, \sigma^{\mathbf{2}}\mathbf{I}) \tag{2.11}$$

Equation (2.10) and Equation (2.11) can be manipulated to create the so-called posterior distribution which will be used for prediction and is given by

$$P(\theta|\textbf{D}) = \frac{P(\textbf{D}|\theta)P(\theta)}{P(\textbf{D})}. \tag{2.12}$$

Solving the above process analytically yields

$$\mu_{\mathbf{x}^\star} = \mathbf{K}_{\mathbf{f}^\star,\mathbf{f}}[\mathbf{K}_{\mathbf{f},\mathbf{f}} + \sigma^{\mathbf{2}}\mathbf{I}]^{-1}\mathbf{y} \tag{2.13a}$$

$$\sigma^{\mathbf{2}}_{\mathbf{x}^\star} = \mathbf{K}_{\mathbf{x}^\star,\mathbf{x}^\star} - \mathbf{K}_{\mathbf{x}^\star,\mathbf{x}}[\mathbf{K}_{\mathbf{f},\mathbf{f}} + \sigma^{\mathbf{2}}\mathbf{I}]^{-1}\mathbf{K}_{\mathbf{x},\mathbf{x}^\star} \tag{2.13b}$$

where the points for prediction and training are denoted with and without the superscript $\star$, respectively. One crucial aspect is given by the parameter values, $\theta$, of the kernel function $\mathbf{K}$. In principle, the prior distribution must be defined in such a way that it is uncorrelated with the observations. However, in practice better results are achieved if the kernel parameters are chosen to maximize the log marginal likelihood (LML)

$$\log \mathrm{p}\left(\mathbf{y}|\mathbf{X}, \theta\right) = -\frac{1}{2}\mathbf{y}^T\left[\mathbf{K}_{\mathbf{f},\mathbf{f}} + \sigma^2\mathbf{I}\right]^{-1}\mathbf{y} - \frac{1}{2}\log\left[\mathbf{K}_{\mathbf{f},\mathbf{f}} + \sigma^2\mathbf{I}\right] - \frac{N}{2}\log\left(2\pi\right) \tag{2.14}$$

for a given number of points $N$. Here, the first term captures the quality of the model fit, the second term indicates that complex models are less probable and the third term expresses that points become less probable in larger datasets. In essence, the LML maximization attempts to define the simplest model that describes the observations. Note, that a complete mathematical analysis of Gaussian processes and their derivation is beyond the scope of this work. A comprehensive description can be found in Ref. 136.

## 2.3 Graph Neural Networks: (GNNs)

A *Graph Neural Network* (GNN) is a neural architecture explicitly designed to process data structured as graphs—mathematical objects composed of nodes and edges representing pairwise relationships. Unlike traditional neural networks that operate on Euclidean domains (e.g., images or sequences), GNNs generalize learning methods to non-Euclidean domains where spatial and relational structures are irregular.

### 2.3.1 Graph Representation

A graph is typically defined as $G = (V, E)$, where $V$ is the set of nodes with $|V| = N$, and $E$ is the set of edges $(u, v)$. The graph may include additional features such as node attributes $X \in \mathbb{R}^{N \times d}$, edge attributes $e_{uv} \in \mathbb{R}^{d_e}$, and possible graph-level features. GNNs exploit this structure to model dependencies not capturable by simple vector-based inputs.

### 2.3.2 Message Passing Framework

The theoretical backbone of most modern GNNs is the *Message Passing Neural Network* (MPNN) framework. Each message passing layer operates in two main phases: message computation and node state update.

#### Message Computation

For a node $u$ sending information to a node $v$, the message at layer $k$ is defined as

$$m_{u \to v}^{(k)} = \psi^{(k)}\big(h_u^{(k-1)}, h_v^{(k-1)}, e_{uv}\big),$$

where $h_u^{(k-1)}$ is the node state at the previous layer, $e_{uv}$ is the edge feature, and $\psi^{(k)}$ is a learnable function such as a multilayer perceptron.

#### Message Aggregation

Node $v$ aggregates all incoming messages using a permutation-invariant operator:

$$M_v^{(k)} = \square_{u \in \mathcal{N}(v)} m_{u \to v}^{(k)},$$

where $\square$ denotes an aggregation operator such as sum, mean, max, or attention-weighted combination. Permutation invariance is essential given the lack of canonical node ordering in graphs.

## 2.4 Nanocrystal Synthesis and Characterization

The following text is adapted and in parts reprinted from ref. 1, *J.Advanced Materials* **2025**, e09472. Copyright 2023, the authors. This is an open access article under the terms of the Attribution 4.0 International Licence.

### 2.4.1 Cs-oleate Precursor Solution

The Cs-oleate precursor (0.02 M) was prepared by dissolving Cs2CO3 (0.1 mmol, 32.6 mg) in oleic acid (10 mL) while stirring at 85 °C for up to three hours until a clear solution was obtained. A higher concentration Cs-oleate precursor (0.2 M) was prepared by dissolving Cs2CO3 (1.0 mmol, 326 mg) in oleic acid (10 mL) while stirring at 85 °C for up to three hours until a clear solution was obtained. Depending on the synthesis parameters, the Cs-oleate precursor was used as prepared or diluted with additional oleic acid to adjust the Cs-oleate concentration as required.

### 2.4.2 PbBr2 Precursor Solution

Similarly, the PbBr2 precursor (0.01 M) was prepared by dissolving PbBr2 (0.1 mmol, 36.7 mg) in toluene (9.8 mL), oleic acid, and oleylamine (100 $\mu$L each) under stirring at 85 °C for up to three hours until a clear solution was obtained. A higher concentration PbBr2 precursor (0.1 M) was prepared by dissolving PbBr2 (0.1 mmol, 367 mg) in toluene (8 mL), oleic acid, and oleylamine (1 mL each) under stirring at 85 °C for up to three hours until a clear solution was obtained. Precursors were stored under ambient conditions. Depending on the synthesis parameters, the PbBr2 precursor was used as prepared or diluted with additional toluene to adjust the PbBr2 concentration as required.

### 2.4.3 Synthesis of Perovskite Nanocrystals

Syntheses were carried out in ambient conditions (air, 2040% humidity and T = 2025 °C). A glass vial was charged with PbBr2 precursor and Cs-oleate was injected while stirring vigorously. Then, the antisolvent is added after 10-15 s. The reaction mixture was stirred until precipitation of perovskite nanocrystals occurs and was then centrifuged (3 minutes, 2097 g). The supernatant was decanted or, if emissive, kept for further characterization. The yellow precipitate, containing

CsPbBr3 nanocrystals, was redispersed in 1 mL n-hexane and kept for further characterization. Unsoluble side products or bulk perovskite material were removed in a second centrifugation step (3 minutes, 2097 g), if necessary.

### 2.4.4 Photoluminescence Spectroscopy

Optical characterisation was carried out immediately after synthesis and purification to prevent potential post-synthesis degradation and ripening effects from skewing the results. UV-Vis absorbance and photoluminescence (PL) spectra of diluted CsPbBr3 nanocrystals were measured in a commercial FluoroMax-4Plus spectrometer equipped with a xenon arc lamp and an F-3031 transmission accessory (HORIBA Scientific). For PL measurements, the excitation wavelength was set to 380 nm and spectra were recorded in the range between 400600 nm. Absolute photoluminescence quantum yield (PLQY) values were determined with a Quanta-$\phi$ F-3029 integrating sphere (HORIBA Scientific) following the direct excitation method. The optical density of colloidal samples was adjusted to OD = 0.1 at the excitation wavelength of 380 nm.

### 2.4.5 Electron Microscopy

TEM images were recorded on a JEOL JEM-1100 microscope operated at an acceleration voltage of 80 kV. Specimen preparation was carried out by drop casting 510 $\mu$L of colloidal perovskite sample onto TEM grids (Electron Microscopy Sciences, Cu with 10/1 nm Formvar/carbon). For determination of nanocrystal sizes, the open-source program Fiji was used.

## 2.5 Photovoltaic device fabrication, encapsulation and characterization

The following text is adapted and in parts reprinted with permission from ref. 21, *ACS Energy Letters* **2024**, *9 (4)*, 51581-1586.

### 2.5.1 Preparation of triple cation perovskite precursor solution

At BGU Precursors FK209 Co(III) TFSI salt 99% was obtained from Lumtec, Spiro- OMeTAD 99%, Bistrifluoromethanesulfonimide lithium salt (LiTFSi, 99.95%), tert-butyl pyridine tBP, 98% were obtained from Merck. Formamidinium iodide FAI, 99.99%, methylammonium bromide (MABr, 99.99%) were obtained from Greatcell, Cesium iodode CsI, 99.0%, lead iodide PbI2, 99.99
from TCI. These materials were used without further purification. Dry solvents (over molecular sieves): 99.8 % dimethylformamide was purchased from Acros Organics, 99.8 % cholorobenzene, 99.9 % Acetonitrile and 99.7+ % dimethyl sulfoxide (DMSO) were purchased from Thermo Scientific. A 1.5M solution of PbI2 was prepared by adding 691.5 mg of PbI2 to 1000 $\mu$L of 4:1 vol. ratio of DMF and DMSO. A 1.5 M solution of PbBr2 was prepared by adding 110.1 mg of PbBr2 to 200 $\mu$L of 4:1 vol. ratio of DMF and DMSO. Subsequently, the vials were heated to 180 ºC for 30 minutes. After cooling, 236.63 mg of FAI was added to the vial containing PbI2, and 30.81 mg of MABr was added to the vial containing PbBr2. These mixtures were stirred at 70 ºC for 10 minutes. Next, the formamidinium lead iodide (FAPbI3) solution was added to the vial containing methylammonium lead bromide (MAPbBr3). The resulting mixture was stirred at 70 ºC for 10 minutes. 5vol% of a 1.5M cesium iodide (CsI) solution in DMSO (60 $\mu$L), preheated to 150 ºC for 10 minutes, was added to the double cation perovskite precursor solution (1.2 mL). Finally, the triple cation perovskite precursor solution was stirred at 70 ºC for two hours before further usage. These procedures were performed in a N2-filled glovebox, following a previously published protocol.1 At ICN2: Materials. N, N-dimethylformamide (DMF, anhydrous, 99.8%), dimethyl sulfoxide (DMSO, anhydrous, 99.8%), chlorobenzene (anhydrous, 99.8%), acetonitrile (anhydrous, 99.8%), isopropanol (99.97%, anhydrous), and 4-tert-butylpyridine (TBP, 96%) were received from Merck Co. lead (II) bromide (PbBr2, 99.99%), lead (II) iodide (PbI2, 99.99%), formamidinium iodide (FAI), methylammonium iodide (MAI), and cesium iodide (CsI, 99.99%) were purchased from TCI chemicals. Spiro-OMeTAD (Spiro) was purchased from Xi’an Polymer Light Technology Corp. All chemicals are used as received without any further purification. Firstly, PbI2/PbBr2 precursor solution was prepared by dissolving 548.6 mg of PbI2, and 57.06 mg of PbBr2 in 1mL of DMF:DMSO (4:1 volume ratio) at 150ºC for 5 min, then allowed to cool to room temperature. Thereafter, 27.02 mg of CsI, 178.94 mg of FAI, and 17.41 mg of MABr were weighed into a separate vial and dissolved in the PbI2/PbBr2 solution at 75ºC for 15 minutes to form the perovskite Cs0.08MA0.12FA0.8Pb(I0.88Br0.12)3. For the hole transport layer, 2,2’,7,7’-Tetrakis[N,N-di(4-methoxyphenyl)amino]-9,9’- spirobifluorene (Spiro-OMeTAD, 60 mg, Aldrich) was dissolved in chlorobenzene (0.596 mL, CB). 4-tert-Butylpyridine (23$\mu$l, TBP) and tris(2-(1Hpyrazol-1-yl)-4-tert-butylpyridine) cobalt(III) tri[bis- (trifluoromethane)sulfonimide] (FK209, Aldrich) precursor solution (4.5 $\mu$l from 375 mg in 1 mL acetonitrile) and Lithium bis(13.5 $\mu$l, trifluoromethanesulfonyl) imide (Li- TFSI, Aldrich) precursor solution (100 mg in 378 mL acetonitrile) was added to the solution just before the deposition.

### 2.5.2 Perovskite solar cell fabrication

At BGU: Prior to the spin coating, fluorine-doped tin oxide (FTO) substrates (TEC 7, Pilkington, UK), were cleaned with a 2% Hellmanex-III solution, followed by deionized water, acetone, and isopropanol by ultrasonication. Subsequently, the FTO substrates were dried and exposed to UV- Ozone treatment for 30 minutes. The compact TiO2 layer on the FTO substrate was spin-coated using Ti-Nanoxide (Solaronix) at 5000 rpm for 30 seconds, followed by annealing in air at 550 ºC for 1 hour. The subsequent mesoporous TiO2 layer was prepared by mixing 150 mg (TiO2 Paste - DSL 30NR-D, Greatcell) in 1 mL of ethanol and stirring at room temperature overnight. After cooling, it was spin-coated at 4000 rpm for 10 seconds. The substrates were then annealed in a stepwise manner, at 125 °C for 5 minutes, 325 °C for 5 minutes, 375 °C for 5 minutes, and finally 450 °C for 30 minutes in air, followed by cooling to room temperature. 10 mg LiTFSi were dissolved in 1 mL of acetonitrile, spin-coated at 3000 rpm for 10 seconds and subjected to sequential annealing steps at 125 °C for 5 minutes, 325 °C for 5 minutes, 375 °C for 5 minutes, and 450 °C for 30 minutes. Finally, the substrates were treated with UV-Ozone for 5 minutes and immediately transferred into a nitrogen-filled glove-box. All further steps were carried out in a nitrogen-filled glove-box. The perovskite precursor solution was spin-coated initially at 400 rpm for 10 seconds, followed by 4000 rpm for 30 seconds. The anti-solvent, chlorobenzene, was introduced by dripping it onto the substrate 10 seconds before the completion of the second spin-coating step. After spin-coating, the substrates were annealed at 100 °C for 60 min in the glovebox. Spiextracted_info_third_roundro- OMETAD solution was prepared by dissolving 122 mg of Spiro-OMETAD in 1 mL of chlorobenzene. 28.5 $\mu$L of tBP, 18 $\mu$L of LiTFSi, and 8 $\mu$L of FK209 Co(II)/Co (III) complex were added to this solution and thoroughly mixed. After cooling, the hole transport layer (HTL) was spin-coated at 4000 rpm for 20 seconds, by dripping onto the substrate 12 seconds before the completion of the spin-coating process. 80 nm thick gold electrode was deposited by thermal evaporation at a growth rate of 0.2-0.3 Å/s for the first 2 nm followed by 1.0-1.2 Å/s for the remaining 78 nm. At ICN2: 24 FTO (16 $\Omega/cm2$ ) substrates (2.5 cm×1.5 cm) were etched using Zinc powder and HCl 2M, then they were cleaned with 10% Hellmanex solution and then placed in bath sonicator with sequential cleaning using 2% Hellmanex solution, acetone, and isopropanol, for 30 min, 10 min, and 15 min, respectively. Then the substrates were exposed to UV/Ozone cleaner for 20 min and placed on hotplate, followed with heating up to 450 oC for TiO2 blocking layer deposition. TiO2 precursor solution was prepared by mixing 9 mL ethanol (96%), 0.4 mL of acetyl acetone, and 0.6 mL of Titanuim diisopropoxide bis-acetyl acetonate, and it was sprayed directly on the pre-heated substrates during 6-8 minutes, then they were kept at 450 oC for 30 min and thereafter were cooled down to room temperature. The mesoporous TiO2 layer as electron transport layer (ETL) was also deposited using a solution containing 1mg of TiO2 nanoparticles (30 nm) paste diluted in 6 g of ethanol. The solution was spin coated at 5000 rpm for 20 sec. and then substrates dried at 85 oC and thereafter were annealed at 450 oC for 30 min and cooled down naturally. At last, the substrates were exposed to UV-Ozone for 25 min and transferred immediately to the controlled N2 atmosphere glove box maintained at 18-20 oC (H2O: 1-1.5 ppm, O2:1-3 ppm) for perovskite, interface modification and HTL layer deposition. 0.050 mL perovskite solution was spread over the substrates and span at 2000 rpm for 10 s and 6000 rpm for 30 s, and after 15 s of the second step, 0.01 mL ofextracted_info_third_round CB was injected instantly to the center of the substrate and after spinning, the film was quickly annealed. Here, six annealing temperatures were used: 100ºC (60 min), 110 ºC (50 min), 120 ºC (40 min), 130 ºC (25 min), 140 ºC (15 min), and 150 ºC (10 min), generating six device sets for stability testing. HTL layer was deposited by drop casting 45 $\mu$L of Spiro solution spinning at 3700 rpm for 20 sec. The 80 nm gold contact was deposited using a high vacuum PVD system with pressure below 8×10-7 atm.

### 2.5.3 Encapsulation

At BGU: Encapsulation was performed in ambient lab atmosphere. The perovskite and HTL layers were mechanically removed from the substrate edges. The contacts to the top and bottom electrodes were made with copper ribbons using silver paste and allowed to dry. The cells were shielded with Kapton tape so that the epoxy will not damage either perovskite or HTL. The epoxy and hardener (2,2 bis(4-(2,3epoxypropoxy)phenyl) propane (Nalmat-Trzebinia) were mixed at the ratio of 1:1 and applied to cover the entire cell. A glass slide of thickness 1 mm (Isolab, Germany) was then placed on the top and allowed to dry for 24h in dark. After curing, the metal pins were soldered to the copper ribbons as shown in the figure below. At ICN2: The devices were encapsulated using our previously reported glass to glass encapsulation procedure.2 Briefly, the active area of the solar cell was covered with a UV-curing epoxy and then the top glass was placed and exposed to a UV light source (254 nm) for 45 min and then copper tape was connected to the gold contacts without any other additive or epoxy and was used for the stability study. For the outdoor performance of the PSCs, 3-4 devices for each category were encapsulated and used the ISOS-O protocol study. The collected data was analyzed through obtained averaged values and standard errors for more clarity. Figure S1. Devices fabricated at BGU (left) and at ICN2 (right).

### 2.5.4 Indoor and outdoor photostability studies

The cells were subjected to indoor and outdoor photostability tests at maximum power point (MPP) conditions using a MPP tracker (MP0205M6, University of Ljubljana, Faculty of Electrical Engineering, Laboratory of Photovoltaics and Optoelectronics). For every test (indoor and outdoor) 4 identical devices were fabricated by ICN2 per annealing temperature and 6 different annealing temperatures were tested which were used to train the model in a cross- validation method. Subsequently, four identical devices were tested outdoor in BGU. The curves were averaged, and the result was compared to that predicted using the environmental conditions and the average of the seven indoor measurements as inputs. In total, the data from stability testing of more than 100 PSC devices from two laboratories was used in this study.As will be detailed below, samples measured indoors were not encapsulated but placed on a cell holder under selected atmosphere (Air or N2), while samples for the outdoor analyses were always encapsulated. Indoor Stability under ISOS-L Protocol: At BGU: Encapsulated cells were mounted on a temperature-controlled (by water circulation) metal plate set at 50 ºC or 15 ºC. The cells were connected to the MPP tracker and the current and voltage data was collected at intervals of 300 s. During this experiment, the cells were illuminated continuously by a solar simulator (SolarConstant MHG 4000/2500 solar simulator, K.H. Steuernagel Lichttechnik GmbH) with an intensity of 100 mW/cm2. At ICN2: Unencapsulated devices were set under constant illumination (calibrated LED lamp, no UV) and continuous N2 gas or air flow at maximum power point tracking (MPPT). Stability measurements were carried out at different light intensities. Outdoor Stability under ISOS-O Protocol: At BGU: The encapsulated cells were connected to the MPPT and mounted on a dual-axis solar tracker, and the current and voltage data was collected at 30-300 s intervals. The incident solar irradiation and temperature were continuously recorded. The location of the test site was Sede Boqer, Israel (30.8523° N, 34.7834° E) and the dates were 23.02.2023 – 26.03.2023. At ICN2: Outdoor MPP tracking was performed in Barcelona, Spain (41.3°N, 2.1°W). Encpasulated PSCs covered by a commercia UV filter adhesive film, were mounted on dual-axis trackers, solar intensity was measured with ISO 9060 / IEC 61724 Class A pyranometers while temperature was detected using RK330-01 Atmospheric Temperature, Humidity and Pressure Sensors. All sensors were mounted on the same sun tracker as the PSCs.

# 3 Publications

## 3.1 Rapid data efficient optimization of perovskite nanocrystal syntheses through machine learning algorithm fusion

**Published By** Carola Lampe*, Ioannis Kouroudis*, Milan Harth*, Stefan Martin, Alessio Gagliardi, Alexander S Urban, Rapid data efficient optimization of perovskite nanocrystal syntheses through machine learning algorithm fusion. *J. of Advanced Materials* **2023**, *35(16)*,2208772.

The following summary is adapted and in parts reprinted from ref. 100, *J. Advamced Materials* **2023**, *35(16)*, 2208772.Copyright 2023, the authors. This is an open access article under the terms of the Creative Commons Attribution-NonCommercial License.

**Summary** In this work, we utilize uncertainty aware machine learning to accelerate the discovery of novel perovskite compositions that exhibit highly targeted properties. We specifically chose to focus on the optimization of quantum dot synthesis. The material we chose to focus on was perovskite with $CsPbBr_3$ and the degrees of freedom were the ratios of the precursors. The aim was the tailoring and optimization of the photoluminescence (PL) properties of the synthesized quantum dots (QDs), specifically achieving narrow and symmetric spectra at a specified and desired wavelength. This translates to LEDs of pure and concentrated colour. Given the relatively limited dataset we had at our disposal, we integrated further constraints to guide the optimization process. Specifically, we constructed a random forest model to predict the chance of successful crystalization given the precursor ratios. A neural network model was trained to predict the maximum emission wavelength. This is especially crucial, as this metric has a direct correlation to the number of nanoplatelets, and more significantly, the LED colour. Lastly, a Gaussian Process Regression (GPR) model was trained to predict a combination of symmetry and narrowness of the PL spectra, which was to serve as our objective function. The narrowness was quantified via the full width at half maximum (FWHM) of the PL spectra, while the symmetry was quantified via the skewness of the PL spectra. After training and validating the models, we proceeded to use Bayesian Optimization (BO) to suggest new experiments to be performed. The acquisition function was constructed to maximize the symmetry and narrowness while. We integrated hard Langrangian multipliers to account for the chance of successful crystalization and both soft and hard ones for the distance from the desired wavelength window. The optimization was achieved by generating a grid of possible precursor ratios and evaluating the acquisition function on each point of the grid. To further increase the efficiency of the optimization, we constrained the grid with additional ratio constraints achieved via chemical intuition. The suggested experiments were performed and the results were fed back to the models for retraining. This process was repeated until a satisfactory result was achieved.

*These authors contributed equally

The full pipeline can be seen in fig. 3.1.

**Individual Contributions** I substantially contributed to the ideas and concepts of machine learning and optimization. I developed and implemented the machine learning and optimization pipelines. Lastly, i analyzed assessed and rationalized the algorithm results and transfered the scientific results of that area into coherent figures.

## 3.2 Paper Figures of Note

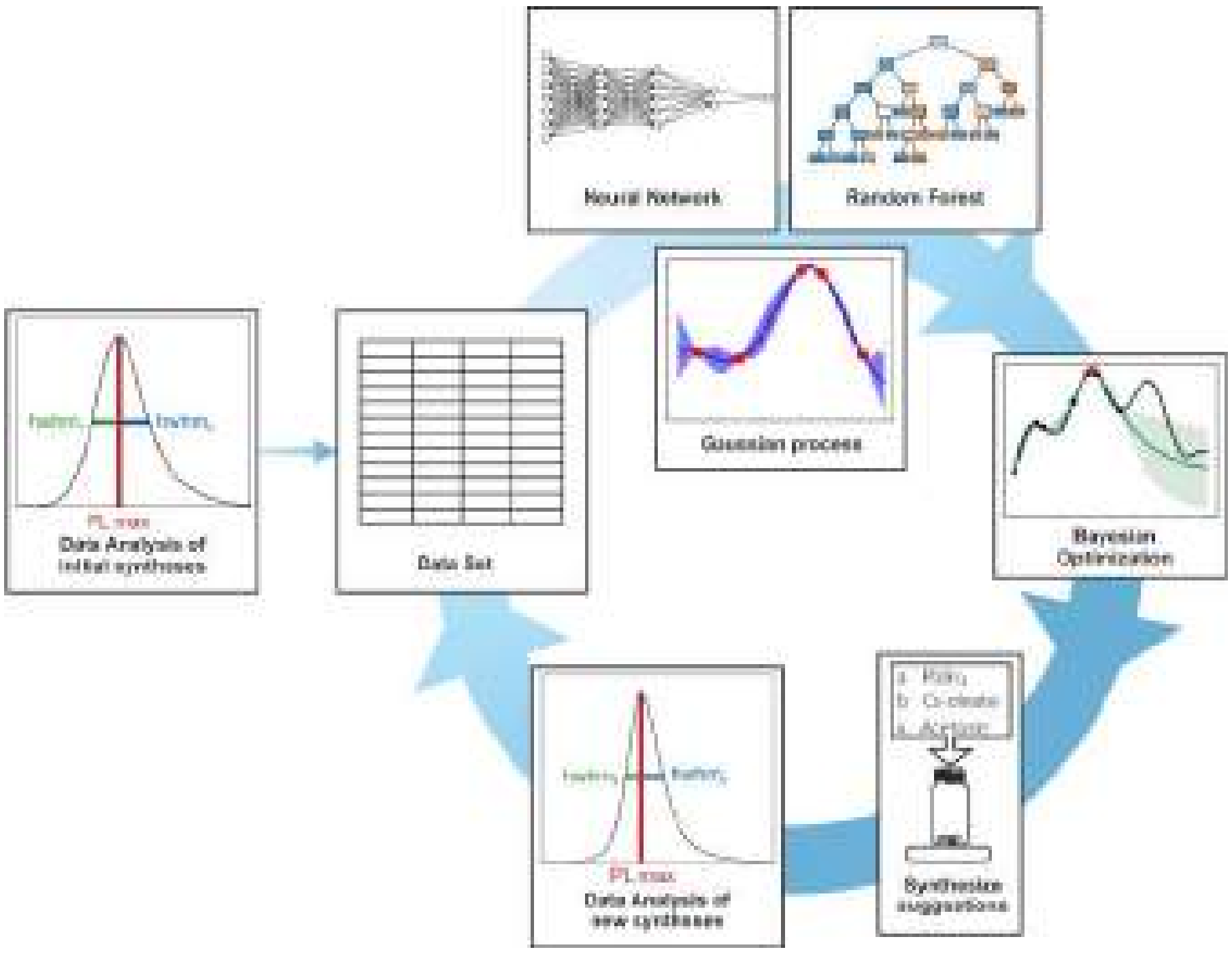

**Figure 3.1** Scheme of the optimization process: Initially existing data points (syntheses) were analyzed and used to predict a spectral figure of merit (FoM) based on the narrowness and symmetry of their PL spectra using Gaussian Processes in combination with a Random Forest and a Neural Network. Constrained Bayesian optimization subsequently leverages the information of the artificial intelligence step to provided suggestions for new compositions. For each cycle, 14 new syntheses were carried out and characterized. The ammended dataset is subjected to a new optimization cycle.

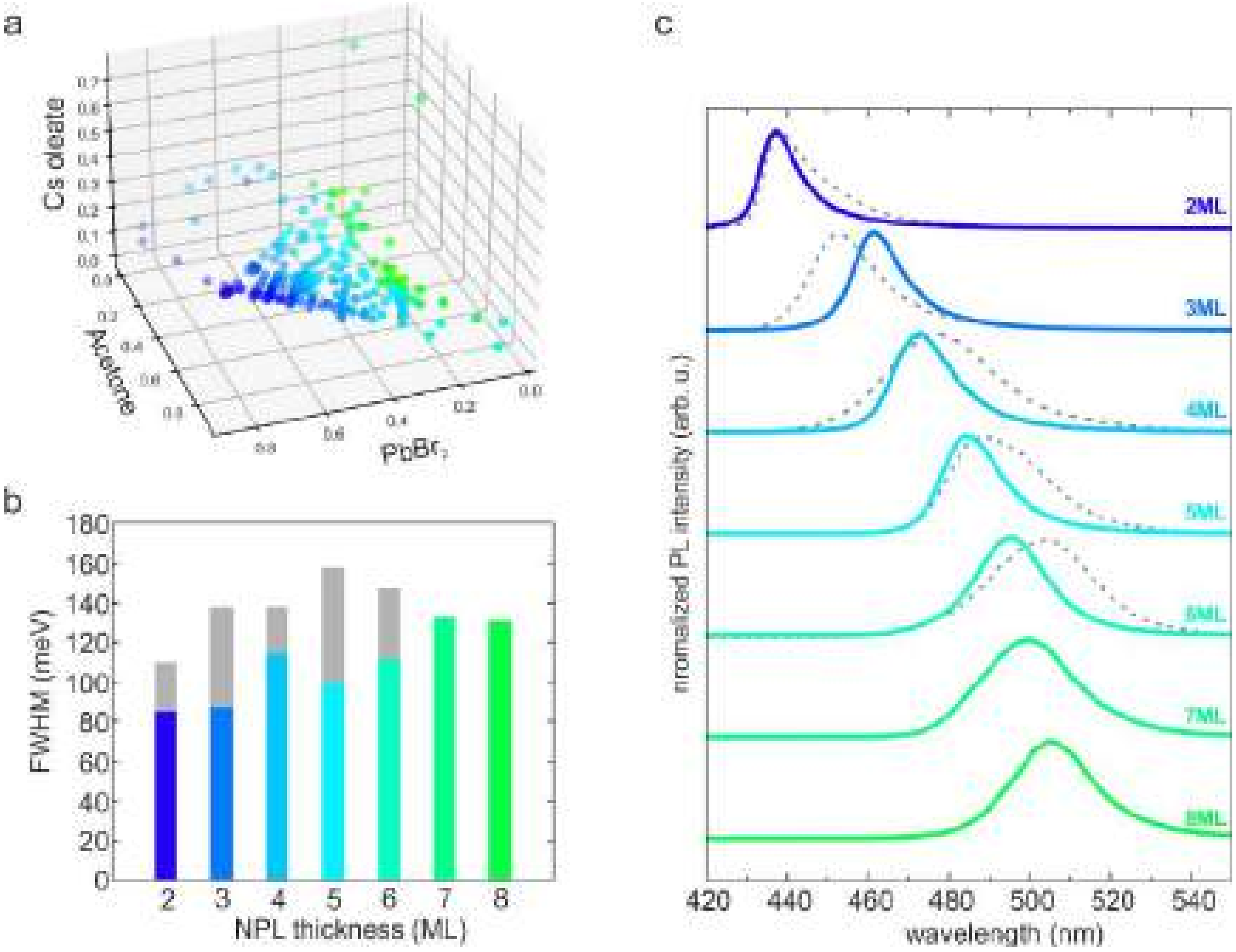

**Figure 3.2** (a) Results of all synthesized NPL dispersions displayed in the three-dimensional precursor parameter space. The points are colored according to their respective PL emission maximum. (b) The narrowness of NPL spectra was measured by fwhm values (in meV) before optimization (gray bars) and after optimization (colored bars). A clear improvement is observed for all samples. (c) Optimized PL spectra for all NPL thicknesses (colored lines) compared to initial, typical PL spectra (dashed gray). the 7 and 8 ML NPLs were only obtained through optimization, there are no initial spectra.

## 3.3 Synthesizer: Chemistry-Aware Machine Learning for Precision Control of Nanocrystal Growth

**Published By** Henke, Nina A* , Luber, Leo* , Kouroudis Ioannis* ,Paul, Jonathan Schuhbeck, Alexander Rescher, Lukas M Lorenzen, Tizian Mayer, Veronika Muller-Caspary, Knut Nickel, Bert , Alessio Gagliardi and Alexander Urban *J. Advanced Materials* **2025**, e09472.

The following summary is adapted and in parts reprinted from ref. 1, *J.Advanced Materials* **2025**, e09472. Copyright 2023, the authors. This is an open access article under the terms of the Attribution 4.0 International Licence.

**Summary** In this work we expanded the capabilities of our previously developed machine learning framework to include the effect of different antisolvents in the synthesis of $CsPbBr_3$ nanocrystals. By incorporating chemistry-aware features into our model, we were able to achieve precise control over nanocrystal growth and properties. Further, additionally to the previous target of symmetry and narrowness of peaks for specific peak emission ranges, we now also optimized for high photoluminescence quantum yield (PLQY), which is a critical parameter for many optoelectronic applications. As before, we employed Bayesian optimization (BO) to efficiently explore the synthesis parameter space and identify optimal conditions for nanocrystal growth. Additionally however, we enhanced our machine learning model to account for the different structural properties of diverse antisolvents used in the synthesis process. In this way, we were able to optimize not only the synthesis parameters but also the choice of antisolvent, leading to improved control over nanocrystal properties. The bayesian optimization pipeline was also improved, transitioning from a sample based approach to a gradient based one, which allowed for a more efficient optimization process. Our results demonstrate that the incorporation of chemistry-aware features into the machine learning framework significantly improves the model's ability to predict and optimize nanocrystal growth. This is validated by the improved results achieved in comparison to the previous study, where we only considered a single antisolvent. The updated pipeline can be seen in fig. 3.3. Thus, we achieved a much higher control over the PLQY of the synthesized nanocrystals, which wasnt feasible in the previous study. Further to the improved synthesis of $CsPbBr_3$ nanocrystals, we deployed our method to the synthesis of $CsPbI_3$ nanocrystals. Despite the novelty of this system, our model was able to quickly identify optimal synthesis conditions, demonstrating the versatility and robustness of our approach.

**Individual Contributions** I substantially contributed to the ideas and concepts of the machine learning and optimization schemes presented in this study. I helped analyze the results and author the manuscript

*These authors contributed equally

## 3.4 Paper Figures of Note

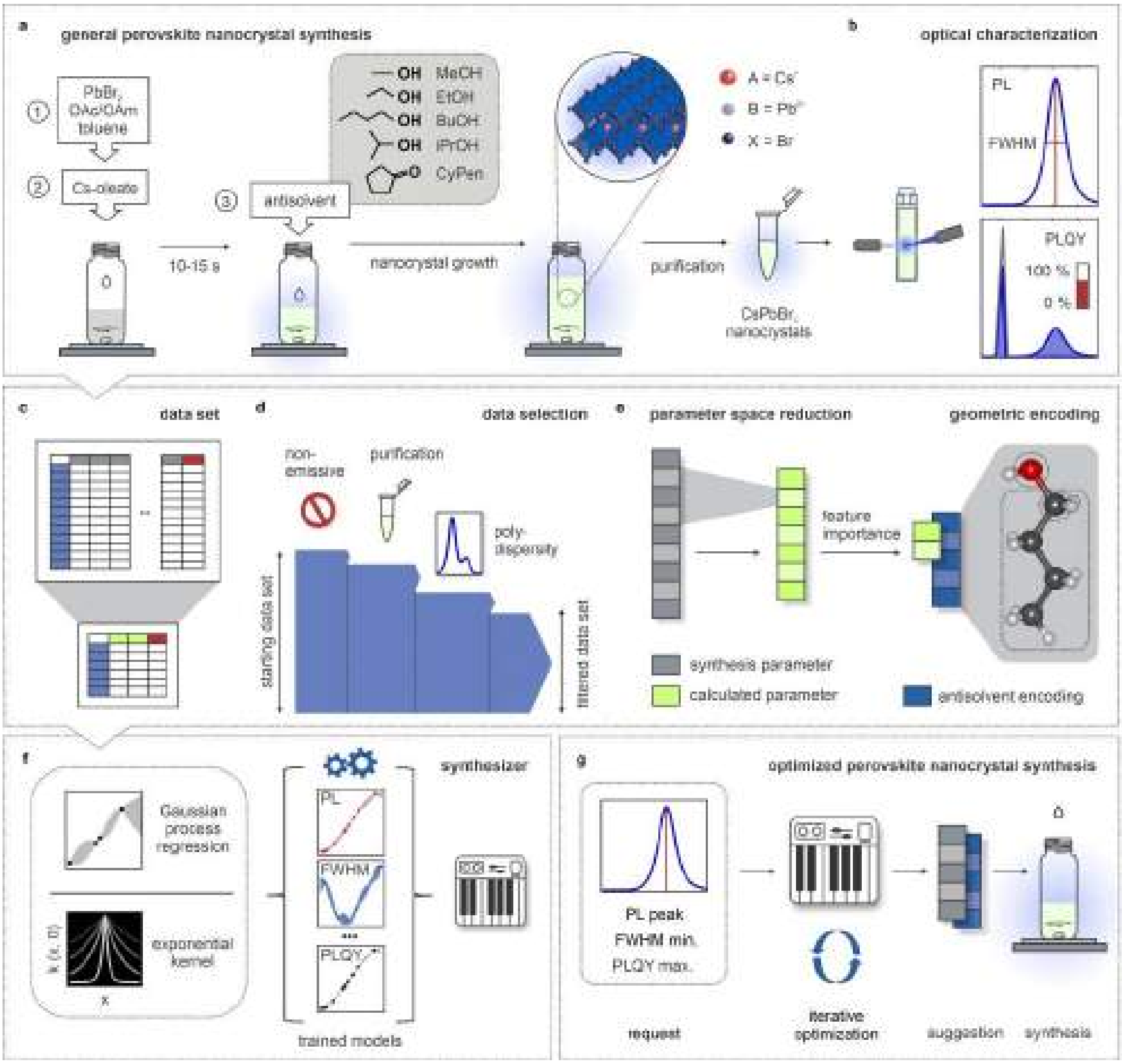

**Figure 3.3 Synthesis, optical characterisation and machine-learning workflow. a,** Synthesis of $CsPbBr_3$ perovskite nanocrystals by spontaneous crystallization in nonpolar solvents. Mixing of the $PbBr_2$ and Cs-oleate precursor is followed by the addition of antisolvent and results in the growth and precipitation of perovskite nanocrystals. **b,** The purified product is characterized by steady-state optical spectroscopy; PL peak position and full-width half maximum (FWHM) are extracted from PL spectra and the absolute PLQY of each colloidal sample is determined. **c,** The initial dataset is reduced in dimension and size through a 2-step selection process. **d,** Datapoints that don't meet predefined criteria (emissive product, purification, low polydispersity) are excluded, and **e,** the measured feature space consisting of all available synthesis parameters is reduced through alternate feature importance and calculation of relevant quantities. Characteristic antisolvent information is included by appending a 5-dimensional encoding of the molecule geometry. **f,** The reduced dataset is used to train Gaussian Process regression models with an exponential kernel on a selection of relevant targets (PL peak position, FWHM, PLQY). **g,** Workflow of the *Synthesizer* optimization; an initial request contains the requested PL peak position and additional demands that fully define the objective function of the following iterative optimization. Ideal synthesis parameters for the particular request are found and returned in the appropriate units for synthesis.

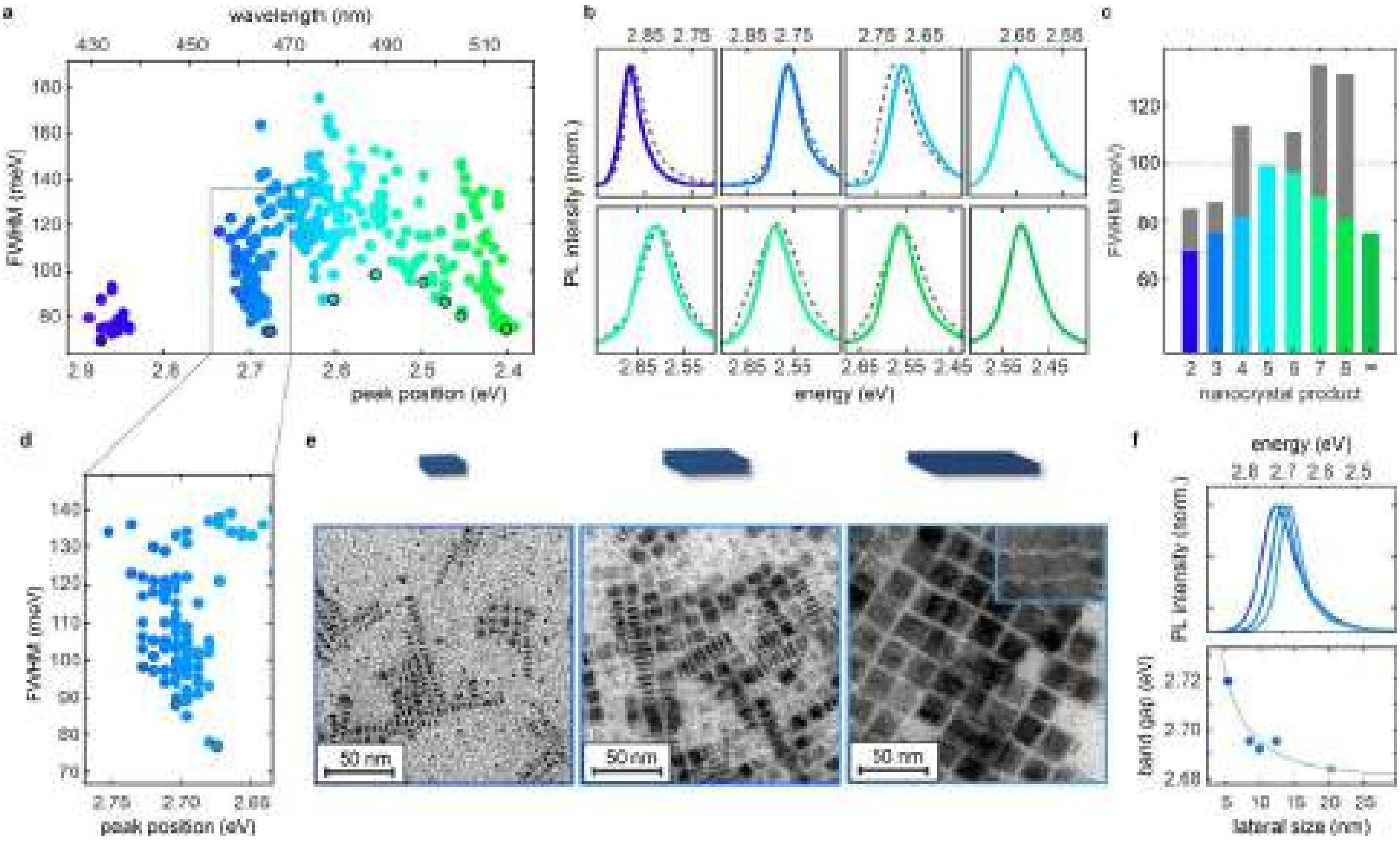

**Figure 3.4 Optimization of FWHM in $CsPbBr_3$ nanocrystals**. **a,** Peak narrowness, described by full width half maximum (FWHM), of perovskite nanocrystals synthesized in this work. Optimized samples for each nanocrystal product are circled in black. **b,** Comparison of optimized PL spectra from this work (color) with optimized PL spectra from the initial synthesis approach without variation of antisolvent (dashed grey lines). $CsPbBr_3$ nanocrystals with green emission were only achieved through antisolvent variation. **c,** FWHM of PL spectra shown in **b**, a notable improvement is observed for nearly all nanocrystal products, resulting in nanocrystals with extremely narrow (FWHM 70-100 meV) and colorpure emission in the entire blue to green spectral range. **d,** Enlarged section of the pure blue emission range. The FWHM of PL peaks decreases linearly with the peak position. **e,** Transmission electron microscopy (TEM) images of nanocrystal samples in **e**, showing $CsPbBr_3$ nanoplatelets (NPLs) with 3 monolayer (ML) thickness and lateral sizes of 5 nm, 12 nm and 20 nm. **f,** Photoluminescence spectra of 3ML $CsPbBr_3$ NPLs, corresponding to the three data points circled in black. The bandgap of 3ML NPLs decreases slightly with increasing lateral size.

## 3.5 Utilizing Data-Driven Optimization to Automate the Parametrization of Kinetic Monte Carlo Models

**Published By** Kouroudis I.*; Gößwein M.*; Gagliardi A. Utilizing Data-Driven Optimization to Automate the Parametrization of Kinetic Monte Carlo Models. *J. Phys. Chem. A* **2023**, *127 (28)*, 5967-5978.

The following summary is adapted and in parts reprinted with permission from ref. 1, J. Phys. Chem. A 2023, 127 (28), 5967-5978. Copyright 2023 American Chemical Society (ACS).

**Summary** Simulations can give a deeper insight into complex physical and chemical processes. However, the accuracy of the obtained results strongly depends on the underlying model parameters. The parametrization of such models is often a tedious and intuition-based process which may require a large number of trial-and-error simulation runs. This is particularly true for kinetic Monte Carlo (kMC) simulations which are widely used to investigate processes occurring at time and length scales. In this work, we present and innovative and robust parametrization pipeline that couples the original kMC algorithm with a feedback loop consisting of a surrogate model based on Gaussian processes and Bayesian optimization. We showcase the effectiveness of our data-driven optimization pipeline via the formation of space-charge layers in solid-state electrolytes as it can be observed in all-solid-state batteries. We demonstrate that our method is not only highly accurate but also data-efficient and can extrapolate outside the training data set with a remarkably low error margin. This is a crucial feature as it allows the model to be trained on fast-converging kMC simulations and subsequently applied to potentially expensive scenarios. Lastly, the accuracy of the parametrization pipeline returns a highly surrogate model which can replace expensive kMC simulations in many practical use cases.

The pipeline, presented in fig. 3.5 can be described in the following steps:

**1** Perform a set of fast-converging kMC simulations to generate a database of input-output pairs.

**2** Train a Gaussian process surrogate model on the generated database to approximate the kMC model.

**3** Utilize Bayesian optimization with a system-specific acquisition function to predict suitable input parameters that will result in the observed space-charge layer thickness.

**4** Perform new kMC simulations with the predicted input parameters to validate and refine the surrogate model.

*These authors contributed equally

**5** Iterate the process until convergence is achieved, ensuring accurate parametrization of the kMC model.

**Individual Contributions** I substantially contributed to the ideas and concepts of the data-driven optimization pipeline and implemented them fully. I analyzed, assessed and rationalized the simulation data and transfered the scientific results into coherent figures considering the broad expertise on Kinetic Monte Carlo by the co-authors. I authored the relevant sections of the manuscript and interfaced with the co-authors to ensure a smooth thematic and stylistic flow throughout the manuscript.

## 3.6 Paper Figures of Note

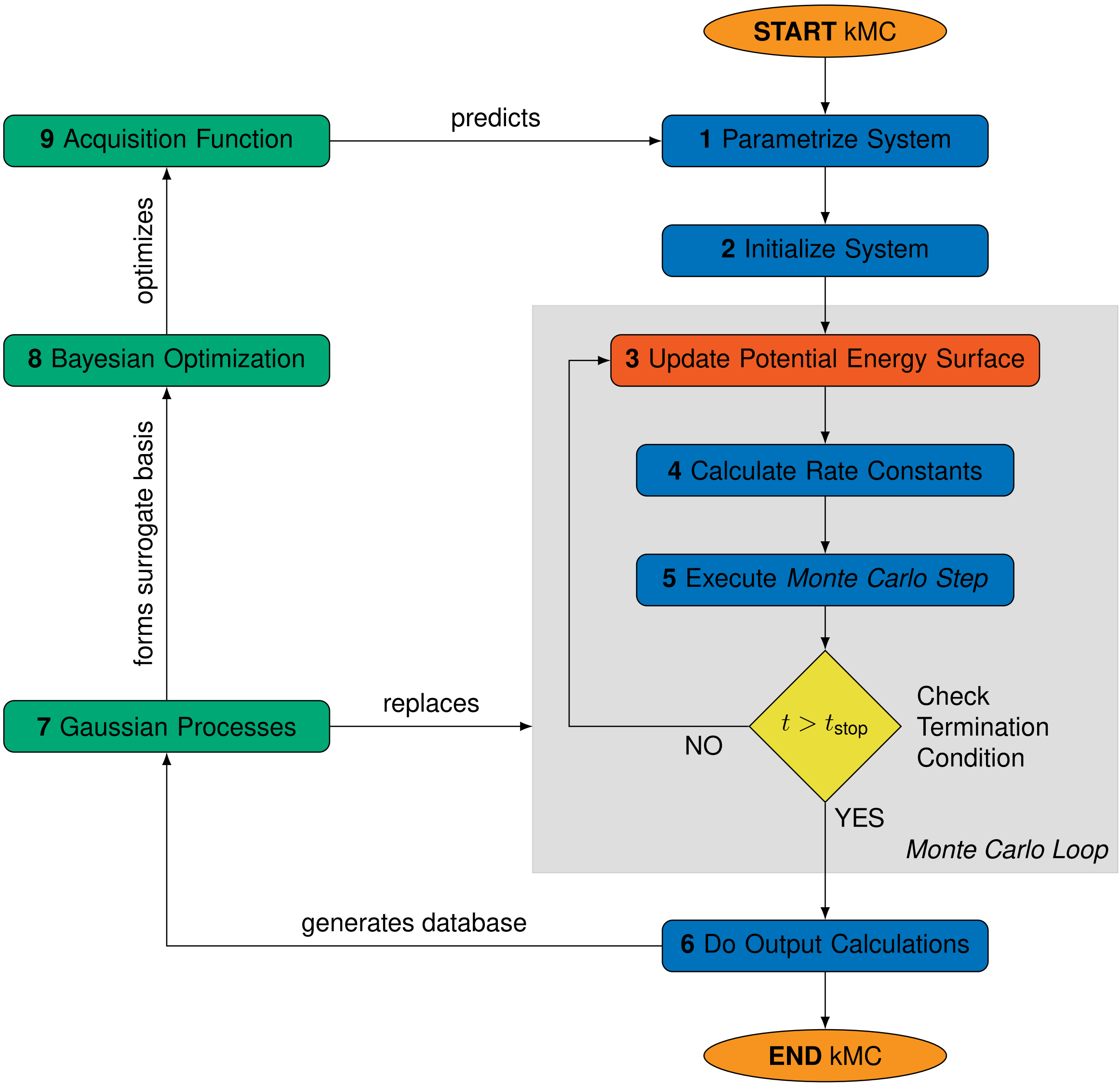

**Figure 3.5** Schematic representation of the data-driven optimization pipeline for the parametrization of kinetic Monte Carlo models. The left-hand side illustrates the Bayesian optimization loop, while the right-hand side depicts the kMC simulation workflow. The two components are interconnected through the exchange of input parameters and output quantities.

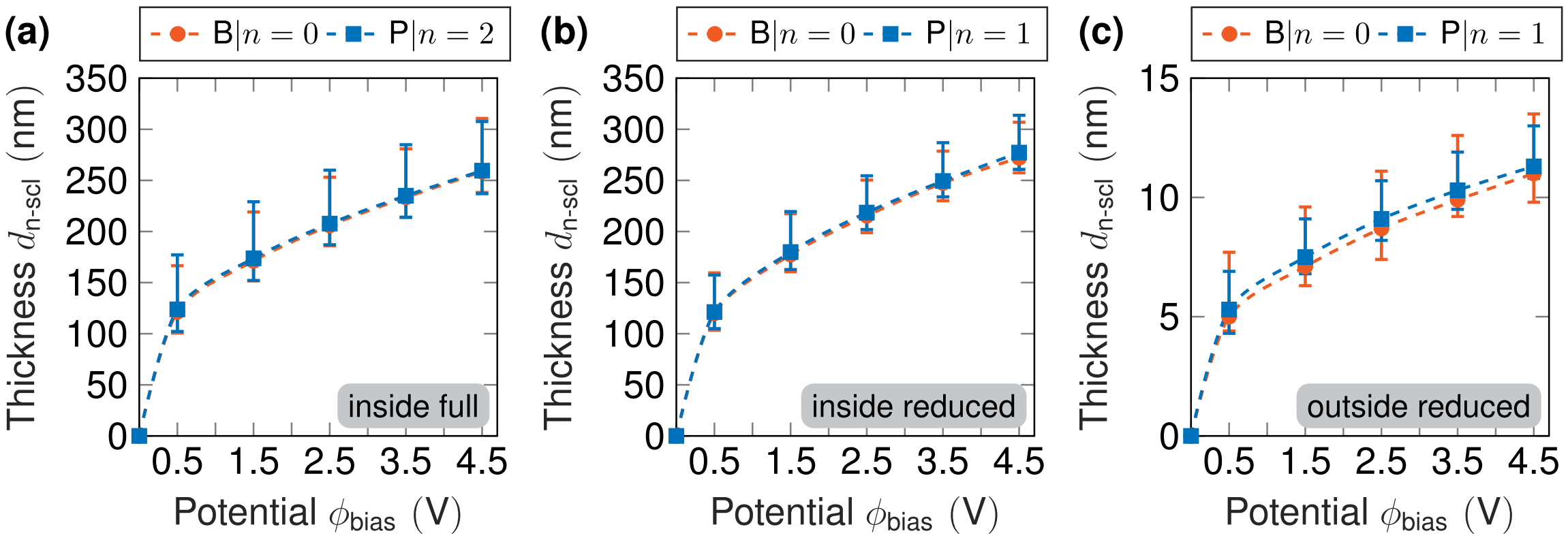

**Figure 3.6** Results of baseline fitting **(a)** inside the full, **(b)** inside the reduced training data set and **(c)** *outside* the reduced training data set. In each case, we obtain perfect overlap with respect to the calculated error bars after a maximum of 2 iterations. B|$n = 0$ corresponds to the baseline simulations whereas P|$n = x$ with $x = 1, 2$ denotes the first/second iteration of the prediction-guided simulation runs.Our pipeline was able to parametrize the model almost perfectly recreating the observed space-charge layer thicknesses within two optimization rounds, even on parameter regimes far outside the training data set.

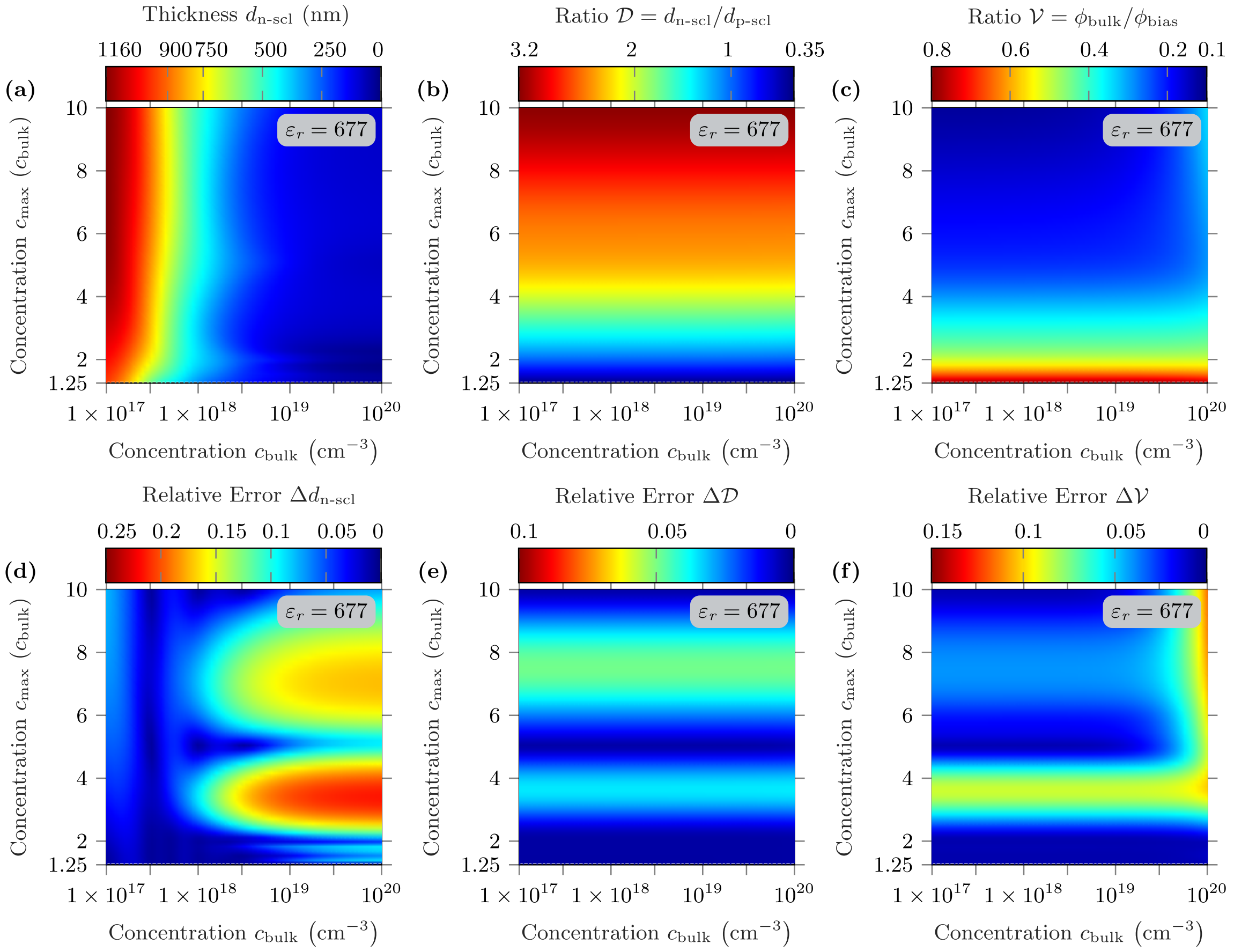

**Figure 3.7** Full parameter space investigation for a fixed permittivity of $\varepsilon_{\text{r}} = 677$ and a fixed potential of $\phi_{\text{bias}} = 2.5\,\text{V}$: **(a)** Depletion layer thickness, $d_{\text{n-scl}}$, **(b)** thickness ratio $\mathcal{D}$ and **(c)** potential ratio $\mathcal{V}$. The corresponding relative uncertainty $\Delta d_{\text{n-scl}}$, $\Delta\mathcal{D}$ and $\Delta\mathcal{V}$ are shown in **(d)**, **(e)** and **(f)**, respectively. Regions with $c_{\text{bulk}} > 10^{19}\,\text{cm}^{-3}$ were fully extrapolated by the surrogate model.

## 3.7 AUGUR, a flexible and efficient optimization algorithm for identification of optimal adsorption sites

**Published By** I Kouroudis[*], Poonam[*], N Misciasci, F Mayr, L Müller, Z Gu, A Gagliardi at Nature Computational Materials (npj), volume 11, issue 1 pages 136 The following summary is adapted and in parts reprinted with permission from ref. 98, *Nature Computational material.* **2025**, *11 (1)*, 136. This article is licensed under a Creative Commons Attribution 4.0 International License.[¶]

**Summary** Interactions between materials play a crucial role in determining their suitability for various applications, such as energy storage, harmful gas capture, or catalysis. In particular, the adsorption of atoms and molecules on surfaces is a key process in many of these applications. Identifying the optimal adsorption sites on surfaces is essential for understanding and improving material performance. This task, however, is often challenging due to the complexity of surface structures and the vast number of possible adsorption configurations. The traditional methods for finding optimal adsorption sites, such as exhaustive search or manual inspection, are often time-consuming and inefficient. Additionally, using computational techniques like density functional theory (DFT) to evaluate each possible configuration can be prohibitively expensive. Machine learning approaches have been explored to accelerate this process, but they often require large datasets for training or generic molecular descriptors and may not generalize well to new systems.

To address this challenge, we present AUGUR (Adsorption site Optimization via aUtomated Genetic algoRithm), a flexible and efficient optimization algorithm designed to identify optimal adsorption sites on surfaces. We used Bayesian Optimization (BO) as the core optimization technique, which allows for efficient exploration of the adsorption configuration space by iteratively selecting promising candidates based on a surrogate model. Promising candidates initially refer to configurations of relatively unexplored regions. Eventually, as the algorithm progresses, promising candidates are those configurations that are predicted to yield lower adsorption energies. This approach significantly reduces the number of required DFT calculations, making it feasible to explore complex surface structures. The surrogate model is built using Gaussian Process Regression (GPR), which provides a probabilistic framework for modeling the adsorption energy landscape. Nevertheless, the GPR model cannot handle graph structures directly without losing the rotational invariance and size independence. To this end, we developed a Graph Neural Network that processes the adsorption configurations that captures the essential features of the surface-adsorbate system while preserving these important properties. The output of this Graph Neural Network is used as input to the GPR model, and the combined model weights are trained to minimize the negative log marginal likelihood of the observed adsorption energies. To demonstrate the effectiveness of AUGUR, we applied it to a variety of surface-adsorbate systems, including metal surfaces, semiconductor surfaces, and complex oxide surfaces. In each case, AUGUR successfully identified the optimal adsorption sites with significantly fewer DFT calculations compared to traditional methods. Indicative results can be seen in fig. 3.8.

[*] These authors contributed equally

[¶] https://creativecommons.org/licenses/by/4.0/

**Individual Contributions** I was responsible for conceptualizing the project and shaping and implementing the bulk of the machine learning part, including the model architecture and coding. Further, i analyzed the data, created the figures, and wrote the majority of the manuscript. Lastly, I coordinated the collaboration between all authors and structured the code in a usable and extendable package to streamline future applications.

## 3.8 Paper Figures of Note

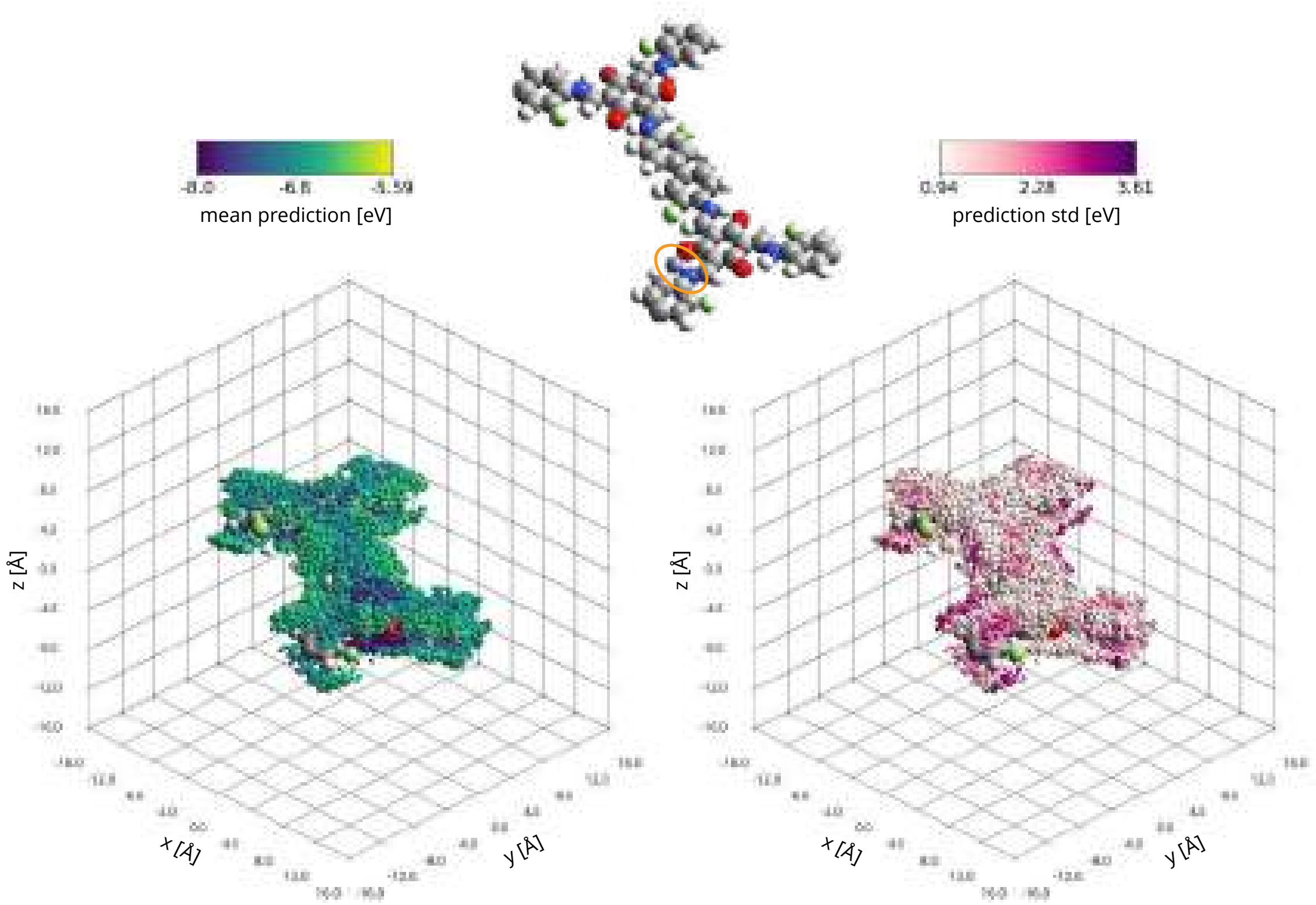

**Figure 3.8** Results for the energy surface of the TpBD-FF COF layer (left), the most favorable adsorption position (middle up), and the corresponding uncertainty (right). The orange circle pinpoints the site of most stable interaction. The color scheme used is as follows: O (red); C (light grey); N (Blue), F(Fluorine), H(light pink), Zn(Steal Blue)

## 3.9 Artificial intelligence-based, wavelet-aided prediction of long-term outdoor performance of perovskite solar cells

**Published By** Ioannis Kouroudis[*], Kenedy Tabah Tanko [*], Masoud Karimipour, Aziz Ben Ali, D Kishore Kumar, Vediappan Sudhakar, Ritesh Kant Gupta, Iris Visoly-Fisher, Monica Lira-Cantu, Alessio Gagliardi in Artificial intelligence-based, wavelet-aided prediction of long-term outdoor performance of perovskite solar cells , ACS energy letters Volume 9 Issue 4 2024 Pages 1581-1586

**Summary** Perovskite solar cells (PSCs) have emerged as a promising photovoltaic technology due to their high power conversion efficiencies and low fabrication costs. However, the long-term outdoor stability of PSCs remains a significant challenge, hindering their commercial viability. Predicting the outdoor performance of PSCs is complex due to the multitude of factors influencing their degradation, including environmental conditions such as temperature, humidity, and light exposure. There exist several accelerated aging protocols to estimate the long-term stability of PSCs, but these methods often fail to accurately replicate real-world outdoor conditions. In this work, we present a data driven model that uses various accelerated aging protocols, along with the outdoor conditions as inputs to predict the long-term outdoor performance of PSCs. Our collaborators created a dataset of devices under different fabrication conditions and tested them under various indoor aging tests, as well as diverse outdoor weather conditions. To effectively highlight the temporal features of the degradation data, we employ wavelet transforms, which allow us to capture both frequency and time-domain information. This approach enables us to extract meaningful patterns from the degradation data that are crucial for accurate predictions. We compared multiple model architectures, from robust but simple tree based and Kernel based models to more complex deep learning architectures such as bidirectional Long Short-Term Memory (LSTM) networks and Transformers. Due to the limited size of the available dataset, we found that simpler models, such as Kernel Ridge Regression (KRR) and Random Forest (RF), outperformed more complex deep learning models. The results can be seen in fig. 3.9. An additional advantage of the proposed model is its interpretability, allowing us to identify the most influential factors affecting the outdoor performance of PSCs. We achieve this by training various models with different accelerated aging protocols and comparing the outdoor behaviour reconstruction error. The aging protocols that lead to the largest increase in error when omitted from the training data are identified as the most critical for accurate outdoor performance prediction. To validate this approach, we included aging under air conditions and under nitrogen atmosphere. The model trained with input data from the air aged devices showed a significantly higher prediction error. This finding confirms the principle of the approach, as the outdoor aged panels were encapsulated and thus not exposed to oxygen. Ultimately, our work demonstrates the potential of combining wavelet transforms with machine learning techniques to predict the long-term outdoor performance of PSCs and determine the most relevant accelerated aging protocols and degradation mechanisms.

[*]These authors contributed equally

**Individual Contributions** I substantially contributed to the conceptualization of the project and the design of the machine learning model. I implemented the model architecture and coding, analyzed the data, created the figures, and wrote a significant portion of the manuscript.

## 3.10 Paper Figures of Note

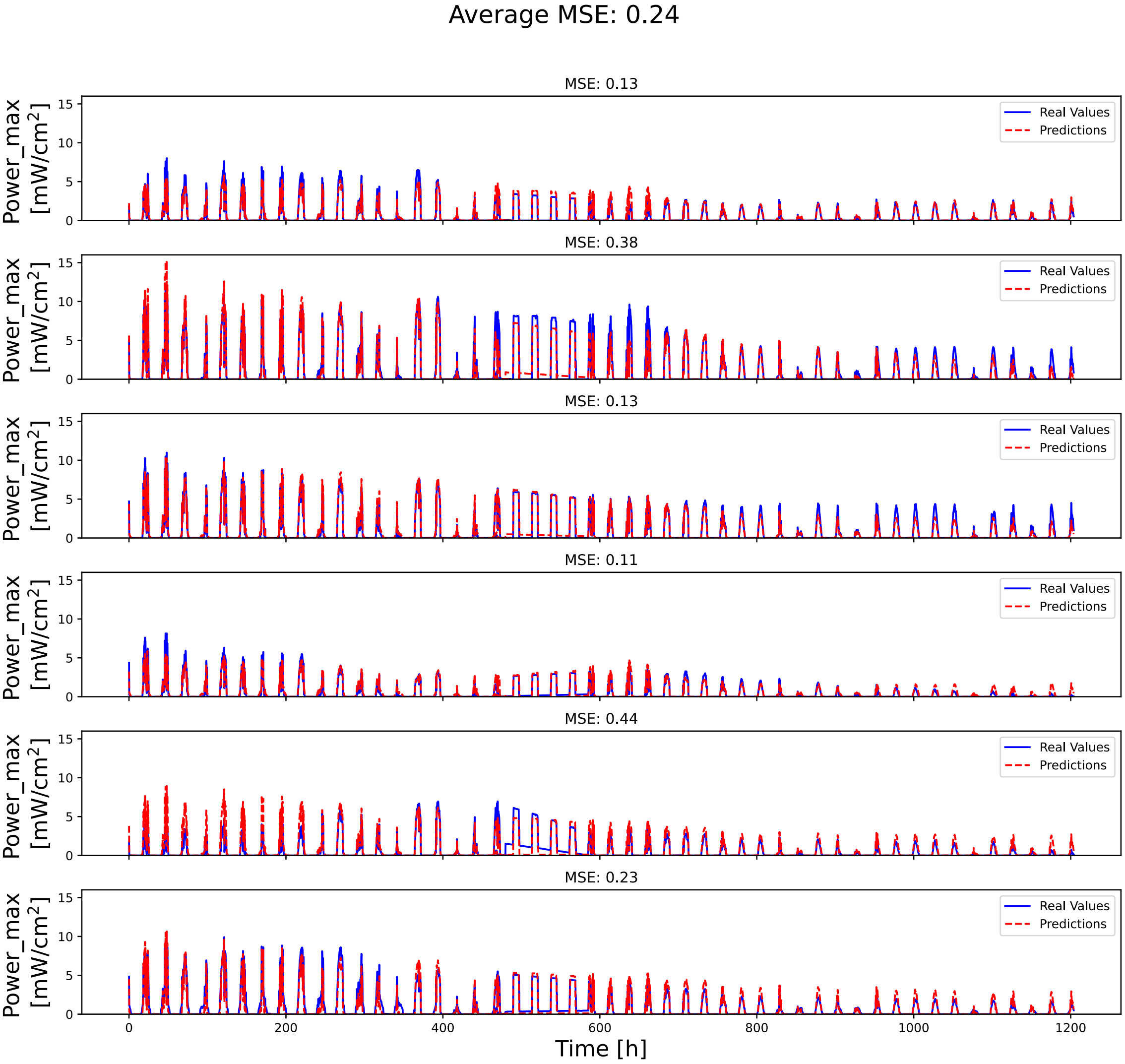

**Figure 3.9** Predicted vs actual outdoor performance for different devices

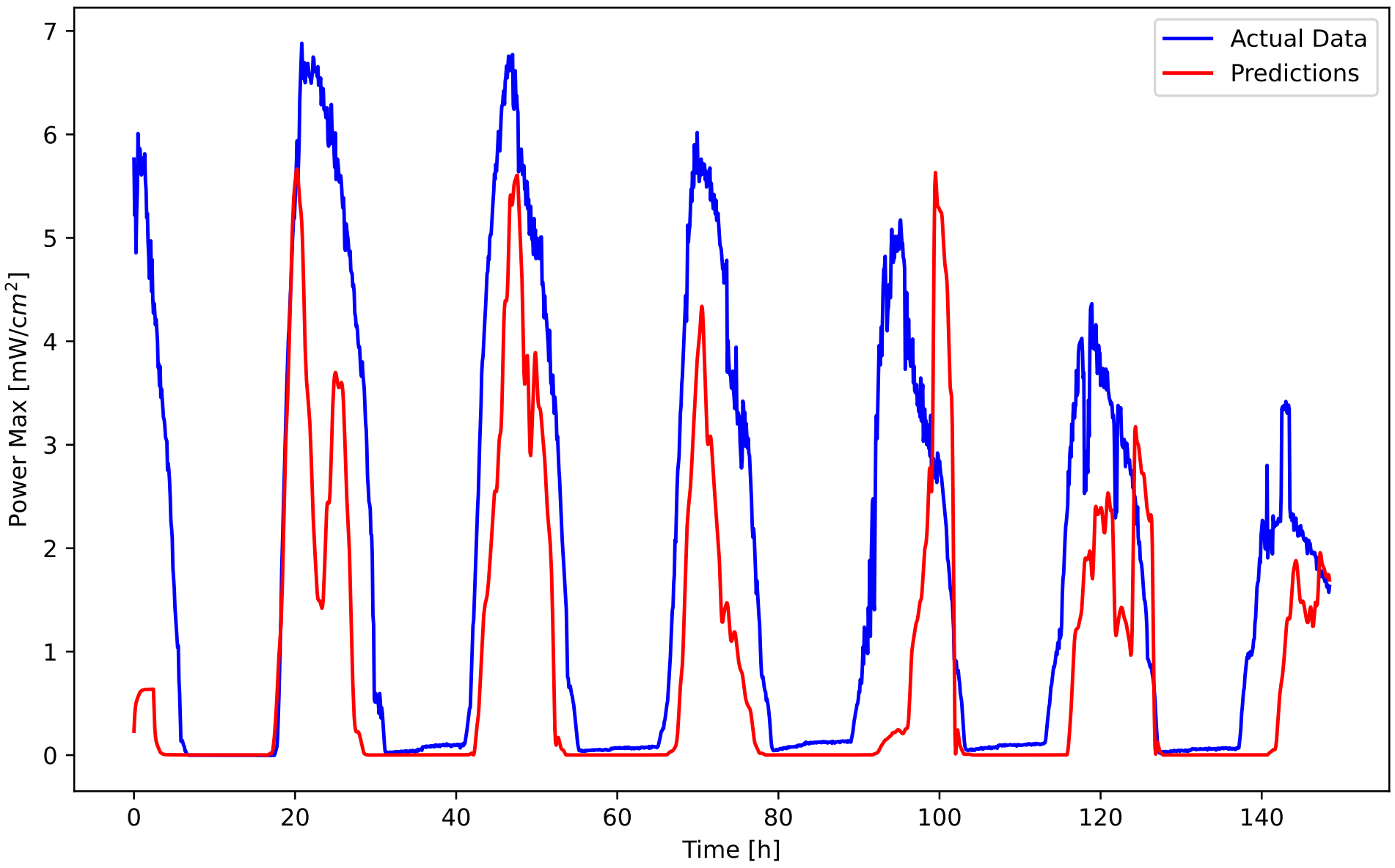

**Figure 3.10** Predicted vs actual outdoor performance for devices.Crucially, when we deploy the model, we find that it can generalize well across different environmental conditions and encapsulation methods. The results presented in fig. 3.10 are particularly noteworthy, as they demonstrate the model's ability to accurately predict outdoor performance for devices aged in desertic conditions trained on mediterranean measurements.

# 4 Cross-Article Discussion and Conclusions

In this thesis we have presented a comprehensive framework for the use of machine learning in every aspect of material investigation, with special focus on energy materials and environmental protection. We specifically demonstrate how machine learning can be used to optimize the synthesis of cutting edge quantum dot perovskites by using a mixture of bayesian optimization and a variety of data driven stochastic models. These work spanned in two parts and showed a continuous improvement over chemical intuition based synthesis. Nevertheless, synthesis alone is not sufficient to fully understand the properties of materials, and thus there is a need for computational models that can accurately predict material behavior. The two subsequent publications presented in this thesis address this need by introducing Machine learning methods that can efficiently speed up the deployment of simulations for the investigation of material properties. Specifically, we approached this topic from two different angles. In [99] we tackled the question of replicating the experimental observations using a Kinetic Monte Carlo simulation. The parametrization of such models is often a tedious and intuition-based process which may require a large number of trial-and-error simulation runs. With the use of a data-driven optimization pipeline however, we were able to accurately and efficiently parametrize and eventually fully surrogate the Kinetic Monte Carlo model. In keeping with the theme of energy materials, we applied this model to the formation of space-charge layers in solid-state electrolytes as it can be observed in all-solid-state batteries. This work not only showcased the effectiveness of our data-driven optimization pipeline but also highlighted its potential for extrapolation outside the training data set with a remarkably low error margin. After parametrization of the simulation, we turned our focus to the question of using properly parametrized simulations to identify the optimal adsorption positions. This is a crucial step in understanding material interactions and properties. We presented AUGUR, a flexible and efficient optimization algorithm which extends the Gaussian Process model used so far with a Graph Neural Network based kernel. This allowed the direct handling of molecular structures without violating rotation and translation invariance, while at the same time accounting for symmetry and processing of molecules of various sizes simultaneously. We demonstrated the effectiveness of AUGUR by predicting the expected interaction between a variety of molecular systems and surfaces. The stated goal was the identification of optimal adsorption sites, a task that is often challenging due to the complexity of surface structures and the vast number of possible adsorption configurations. Our pipeline however was able to identify the optimal adsorption sites with significantly fewer DFT calculations, compared to both chemical intuition or other state of the art machine learning methods. This can greatly accelerate the investigation of material interactions and properties, which is essential for the development of new materials with improved performance. Lastly, Once we have established a robust framework for optimizing the synthesis process and an efficient method for speeding up simulations to investigate the material behaviour and mechanisms, we turn our attention to the prediction of real world behaviour of energy materials under operational conditions. In [21] we predicted the long term outdoor degradation of full perovskite solar cells by using a combination of wavelet transforms and machine learning models. The result was a robust and interpretable model that was able to extrapolate months of outdoor degradation from a set of accelerated indoor aging protocols. The application of this model is crucial for the development of perovskite solar cells, as long term stability remains one of the main challenges for their commercial viability. By accurately predicting the outdoor performance of PSCs, we can scan through a far larger design space of fabrication and encapsulation conditions, ultimately leading to the identification of more stable and efficient devices. Further, the interpretability of the model allowed us to identify the most influential factors affecting the outdoor performance of PSCs, which can inform future research and development efforts in this field.

# 5 Perspectives

It is the nature of research to always open more questions than it answers. In the following we will outline potential future research directions that stem from the work presented in this thesis. We are currently working on extending the synthesis optimization pipeline to include full structural information of all the precursor molecules involved in the synthesis process. This would allow further extend the chemical awareness of the model, potentially leading to even better synthesis results and higher degrees of extrapolation. Another interesting approach would be to include real time feedback from in-situ measurements during the synthesis process, Utilizing high throughput setups that can monitor the growth of nanocrystals in real time. This would provide a wealth of data that could be used to further refine the optimization process, potentially leading to even more efficient and effective synthesis protocols. However, Gaussian Processes suffer from scalability issues as the dataset size increases, due to their cubic scaling with the number of data points. Future work could focus on integrating sparse or approximate Gaussian Process methods into the pipeline, allowing it to handle larger datasets without sacrificing performance. Failing that, integrating alternative surrogate models that can handle larger datasets, such as bayesian neural networks or ensemble methods, could be explored. On the reverse of this issue, if the dataset remains limited, we could employ the so called deep gaussian processes. These methods use the posterior of a trained gaussian process as the prior distribution of a new gaussian process, thus extending their complexity and expressibility, though possibly at the cost of their extrapolative abilities. Finally, it is imperative to explore two under-represented aspects of machine learning. Energy efficiency and transferability. The energy consumption of training machine learning models is often overlooked, yet it has significant environmental implications, with the current load of training large models being comparable to the lifetime emissions of multiple cars. Future work could focus on integrating Spiking Neural Networks or other energy efficient architectures into the optimization pipeline, reducing its environmental impact. Furthermore, machine learning techniques require relatively large datasets, typically ranging from at least hundreds to thousands of data points. This requirement can be a significant barrier for its utilization in the field of novel materials, where data is often scarce and expensive to obtain. Neverthless, containing Machine Learning in the realm of explored materials is a missed opportunity, as it can greatly accelerate the discovery and optimization of new materials. By leveraging transfer learning techniques, we can utilize knowledge gained from existing materials to inform the exploration of new ones thus exponentially reducing the required data. This could involve pre-training models on large datasets of known materials and then fine-tuning them on smaller datasets of novel materials or similar approaches. Lastly, the integration of active learning strategies into the optimization pipeline could be explored, as well as the use of more involved evolutionary algorithms. If all these aspects are taken into account, we can create a robust, efficient, and environmentally friendly machine learning pipeline that can significantly accelerate the discovery and optimization of new materials, even before their first synthesis takes place.

# Acknowledgement

I am very grateful to my PhD supervisor Alessio Gagliardi for giving me many exciting opportunities in diverse research programmes and working with collaborators on interdisciplinary projects. While his supervision made this thesis possible, his philosophical discussions made it eminenently bearable.

My colleagues at the chair have been a continuous source of bonding through shared pain.

Special mention goes to Manuel who is so spherically competent that I am willing to forgive his lamentable preference of Friedrick the Great over Napoleon the Greater. He also asked that I mention Horatio Nelson, but I refuse to dignify that request.

Michael who is, the grumpiest, kind, most competent person I have ever met, without whom this chair would be forced to use an abacus for simulations long ago.

Poonam who never failed to bring indian sweets and joy to the office.

Gohar, who brought much needed practicality in every project and who, for a brief and shining moment, was the northermost Pakistani in mainland Europe.

Eduardo and Matteo, who despite not being part of the chair have provided much needed intelectual stimulation, merriment and cat photos.

A very special thanks goes to my friends from Greece have been a consistent source of joy and distraction, especially in the last year of the PhD.

Nikos, and Andreas specifically have never failed to consistently motivate me, not with their words, that Paolo Coehlo also claims to do, but with their actions and brilliance.

Prodromos, was always a great source of support, even in the darkest of times.

Thodoris, whom I hold close to my heart and whose craziness is more rational then most people's logic.

Giannis, whose frequent calls convinced me that the phd rhythm is not a sprint, but a marathon.

and Stella, who despite having an intense life herself, always found time to listen to mine.

A big thanks goes to the legions of students that I had the honour to supervise. Without your competent, enthusiastic and underpaid work, this thesis would have been less than what it is. It has been an honour working with you and I hope you all have a great career ahead of you. I can't name all of you, but special mention goes to Neel, Leon and Marko. It is always hard to supervise people more hard working than yourself, but you made it easy.

No acknowledgement would be complete without thanking my parents without whom I would not be where I am today, both in the metaphorical and biological sense.

And of course Corina, who has been a source of joy, commas and much needed whimsy in my life and made me rewrite this sentence three times. Without all of you, this thesis would have been completed faster, but so much less enjoyably.

Lastly, I would like to thank my cyniscism for allowing me to ignore the existential dread that comes with a PhD, and my sarcasm for allowing me to confront it.

There are probably more people that deserve a mention here, but they live in my heart, not my brain. And since the point of a cummulative thesis is the reduced text size, I will not negate that principle in the acknowledgement.

# 6 Original Publications and Reuse Permissions

## 6.1 Rapid data-efficient optimization of perovskite nanocrystal syntheses through machine learning algorithm fusion

The following publication is reprinted with permission from ref. 100, *J. Advamced Materials* **2023**, *35(16)*, 2208772.Copyright 2023, the authors. This is an open access article under the terms of the Creative Commons Attribution-NonCommercial License, .

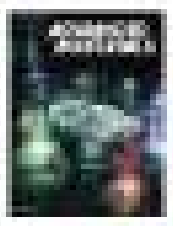

## Rapid Data-Efficient Optimization of Perovskite Nanocrystal Syntheses through Machine Learning Algorithm Fusion

# Rapid Data-Efficient Optimization of Perovskite Nanocrystal Syntheses through Machine Learning Algorithm Fusion

*Carola Lampe, Ioannis Kouroudis, Milan Harth, Stefan Martin, Alessio Gagliardi, and Alexander S. Urban**

**With the demand for renewable energy and efficient devices rapidly increasing, a need arises to find and optimize novel (nano)materials. With sheer limitless possibilities for material combinations and synthetic procedures, obtaining novel, highly functional materials has been a tedious trial and error process. Recently, machine learning has emerged as a powerful tool to help optimize syntheses; however, most approaches require a substantial amount of input data, limiting their pertinence. Here, three well-known machine-learning models are merged with Bayesian optimization into one to optimize the synthesis of $CsPbBr_3$ nanoplatelets with limited data demand. The algorithm can accurately predict the photoluminescence emission maxima of nanoplatelet dispersions using only the three precursor ratios as input parameters. This allows us to fabricate previously unobtainable seven and eight monolayer-thick nanoplatelets. Moreover, the algorithm dramatically improves the homogeneity of 2–6-monolayer-thick nanoplatelet dispersions, as evidenced by narrower and more symmetric photoluminescence spectra. Decisively, only 200 total syntheses are required to achieve this vast improvement, highlighting how rapidly material properties can be optimized. The algorithm is highly versatile and can incorporate additional synthetic parameters. Accordingly, it is readily applicable to other less-explored nanocrystal syntheses and can help rapidly identify and improve exciting compositions’ quality.**

C. Lampe, S. Martin, A. S. Urban
Nanospectroscopy Group and Center for NanoScience
Nano-Institute Munich
Faculty of Physics
Ludwig-Maximilians-Universität München
80539 Munich, Germany
E-mail: urban@lmu.de

I. Kouroudis, M. Harth, A. Gagliardi
Department of Electrical and Computer Engineering
Technical University of Munich
Hans-Piloty-Straße 1, 85748 Garching bei München, Germany

The ORCID identification number(s) for the author(s) of this article can be found under https://doi.org/10.1002/adma.202208772.

## 1. Introduction

Halide perovskite nanocrystals (PNCs), first demonstrated in 2014, have been rapidly improved, yielding tunability throughout the visible spectrum, quantum yields approaching 100%, and diverse geometries and sizes.[1] Due to their exceptional properties, PNCs have already been incorporated into diverse applications, focusing on optoelectronics such as LEDs, solar cells, and photodetectors, but also in field-effect transistors and, even more recently, photocatalysis.[2–6] Despite these impressive improvements, several issues impede widespread commercialization, such as stability, lead toxicity, and spectral efficiency in the blue region of the visible spectrum.[7–9] This latter effect is due to the chloride-perovskites being far from defect tolerant, resulting in extremely poor efficiencies compared to bromide- and iodide-based perovskites.[10] Another way to tune the spectral response in PNCs is through quantum confinement. Especially, 2D nanoplatelets (NPLs) are ideal in this regard, as they exhibit no inhomogeneous broadening in the confined dimension, with only incremental thickness values possible—currently between two and six monolayers (MLs).[11] Analogous to the bulk-like Ruddlesden–Popper perovskites,[12] their strong confinement can enable directional emission, boosting maximum theoretical external quantum efficiencies to 28%.[13] The quality of these colloidal quantum wells has improved significantly; however, their photoluminescence quantum yields are still far from unity, and reproducibility is an issue. Improving the NPL quality or that of any nanocrystal (NC) dispersion is an arduous task, involving a vast possible number of parameters relating to composition and fabrication. Synthesizing all of these is both infeasible and unnecessary, as it is possible to create robust and data-efficient predictors to describe the outcome of changes in fabrication parameters.[14]

The process of synthesis optimization, however is a daunting task if undertaken purely with experimental intuition. To this end, it is imperative to incorporate artificial intelligence into the pipeline. Artificial intelligence and machine learning have become substantially more prominent in the field of materials science, both for discovering new material combinations and also for optimizing their fabrication.[15,16] Various approaches have emerged, such as artificial neural networks[17,18] or random forests and support vector machines.[19,20] However, no algorithm is universally superior, with certain ones more suited for specific applications.[21] Moreover, combining different algorithms can merge their individual capabilities. One such example involves Gaussian processes (GPs) and Bayesian optimization. GPs, with their inbuilt uncertainty quantification functionalities, are especially attractive given their data efficiency and robustness against overfitting.[22–24] Even if the predictor is robust, however, the optimization algorithm must be of equal strength for a viable pipeline to be constructed. Bayesian optimization has shown its value in determining the optimal values of predictors, which elucidate the effect that different fabrication and chemical parameters have on the resulting material properties. This is accomplished by balancing the exploration of new areas in input parameter space against the exploitation of already acquired information.[16,25] However, this has required a massive experimental effort to achieve impressive results, limiting the applicability of this method for rapid material discovery.

In this study, we develop an algorithm to rapidly optimize material synthesis as illustrated in **Figure 1**. We demonstrate the capabilities of the algorithm, comprising Gaussian processing with a neural network and a random forest classifier, by applying it to a synthesis of 2D $CsPbBr_3$-based NPLs with which we already have significant experience. The algorithm uses three precursor amounts to predict the emission wavelength of the resulting NPLs and the quality, that is, the homogeneity of the photoluminescence (PL) spectra. Starting from a pool of 100 initial syntheses, we carried out seven rounds of optimization. The algorithm produced 14 new precursor combinations, which were then used for synthesis and the PL of the resulting dispersions measured. For all previously synthesized NPL thicknesses (2–6 ML), we significantly reduced the width and asymmetry of the PL emission, signifying higher homogeneity and thus improved emission quality. Additionally, the algorithm effectively predicted precursor combinations leading to hitherto unobtained, thicker NPLs (seven and eight MLs). The algorithm's performance was strong, especially considering the small amount of necessary experimental synthesizing. Importantly, it can easily be adapted to other less-known syntheses and incorporate additional synthetic input parameters, such as temperature and humidity.

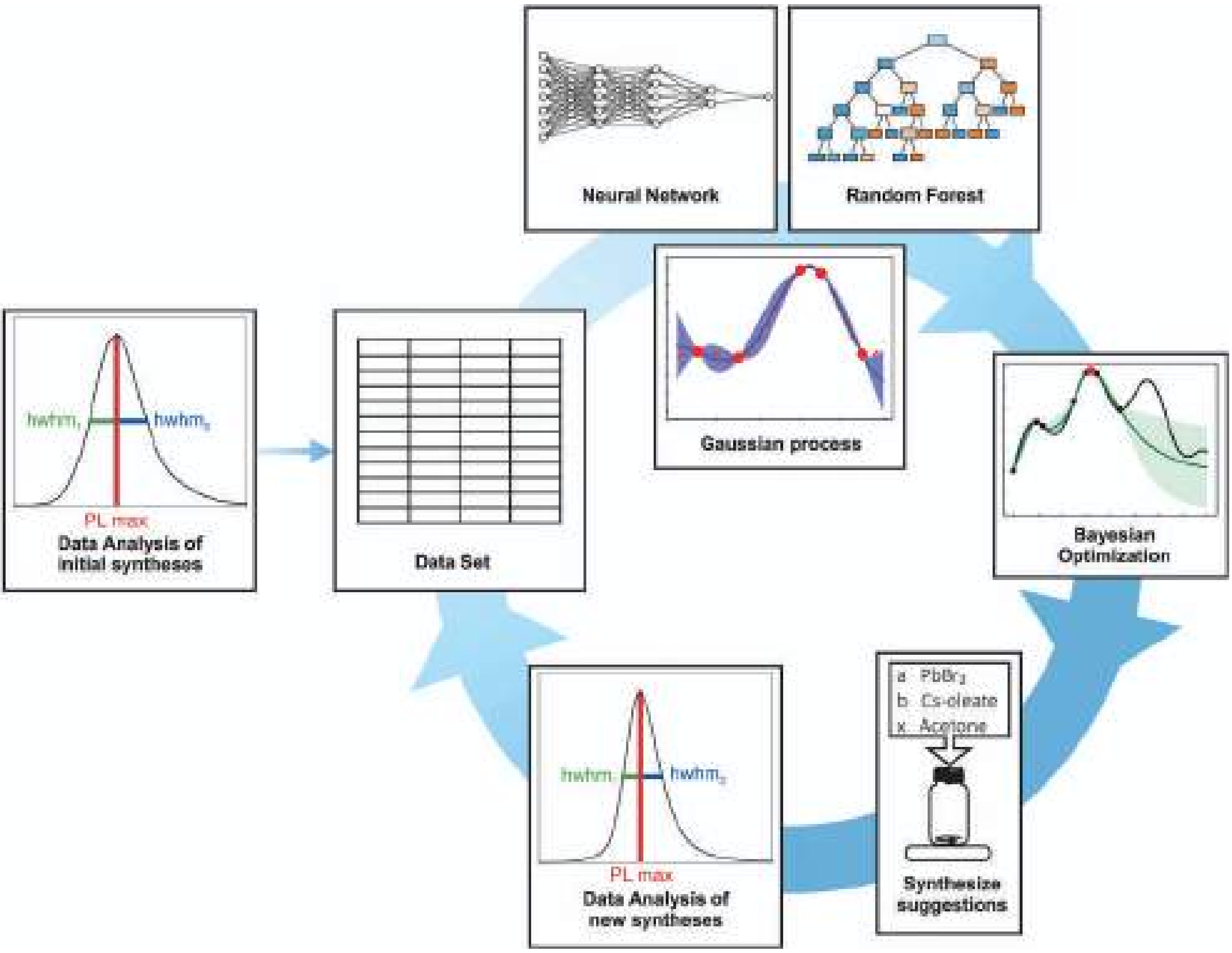

**Figure 1.** Scheme of the optimization process: Initially existing data points (syntheses) were analyzed and used to predict a spectral figure of merit (FoM) based on the narrowness and symmetry of their PL spectra using Gaussian processes in combination with a random forest and a neural network. Constrained Bayesian optimization subsequently leverages the information of the artificial intelligence step to provide suggestions for new compositions. For each cycle, 14 new syntheses were carried out and characterized. The amended dataset is subjected to a new optimization cycle.

## 2. Results and Discussion

### 2.1. Synthesis and Optical Characterization

In contrast to typical inorganic semiconductor NC syntheses and halide perovskite quantum dots, which rely on the hot-injection method, our synthesis is based on the ligand-assisted reprecipitation (LARP) method.[2,11,26] Importantly, it is conducted at room temperature in ambient atmospheres.[11,27,28] Briefly, a cesium-oleate precursor is injected into a $PbBr_2$-ligand (comprising oleylamine and oleic acid) solution. After ≈10 s, acetone, which acts as an antisolvent, is injected into the solution to induce NPL formation. After 60 s of vigorous stirring, the reaction is terminated by centrifugation at 1800 g for 3 min. The supernatant is discarded, and the precipitate is redispersed in hexane. Our previous studies determined that NPLs form when the amount of the A-site cation, in this case, cesium, is restricted.[27] By fine-tuning the volumes of the cesium and lead-precursors and the anti-solvent, acetone, we were able to obtain nearly homogeneous dispersions of NPLs from two to six MLs.[11] Accordingly, we chose these three parameters as the input parameters for the learning algorithm while keeping all others, for example, synthesis time, temperature, and humidity, essentially constant. To quantify the quality of the synthesis, we acquired and analyzed PL spectra of the resulting dispersions. We chose not to focus on the PL intensity but rather on the narrowness and the spectral position of the PL emission. Accordingly, we determined the narrowness $f_{nar}$ by the usual half width at half maximum (HWHM) metric,[29] while the symmetry, $f_{sym}$ was given by interpreting the spectrum as a distribution and calculating its skewness.[30] As these two metrics have different ranges, they were normalized separately with the min–max method between zero and one and subsequently added. A more detailed derivation can be found in Supporting Information.

### 2.2. Designing the Algorithm

Accordingly, small values of $f_{nar}$ and $f_{sym}$ indicate good samples with a resulting FoM of one being a perfect spectrum and zero a very poor one. Examples of poor spectra are shown in **Figure 2**a,b, and the best spectrum according to the metric obtained in Figure 2c. The goal of the machine learning-powered process is thus the maximization of the FoM. Several aspects must be considered when developing the full framework for guiding the NPL synthesis. Starting from a limited number of syntheses (100), we have to be sure to prevent overfitting. Therefore, to predict which precursor ratios yield the highest FoM values, we adopted a Gaussian process predictor using the python package GPy.[31] This choice was made because Gaussian processes are generally more robust than others with a limited number of data. Our goal was to obtain ideal spectra for a given NPL thickness; hence, we needed a way to determine how many MLs the resulting NPLs would have. Due to the strong confinement of the NPLs, there is a robust correlation between thickness and PL emission wavelength.[11] We implemented a neural network through the tensorflow library[32] to predict the PL peak position based on the precursor ratios, starting from the pool of initial syntheses. We incorporated this into the overall FoM optimization pipeline as soft or hard Lagrange multipliers, constraining the PL to a given spectral window (see **Table 1**). In the soft case, we only incentivize and do not fully constrain PL emission near the mean of the spectral range. In contrast, in the hard case, the peak position is forced to fall on the mean, under the rationale that the suggestions will be least affected by the peak position prediction error. The hard constraints gave the best results in the initial stages of the optimization, when the peak position was still inaccurate, with the soft constraints giving better flexibility and therefore results when the peak position could be more accurately predicted. More details are given in the Supporting Information.

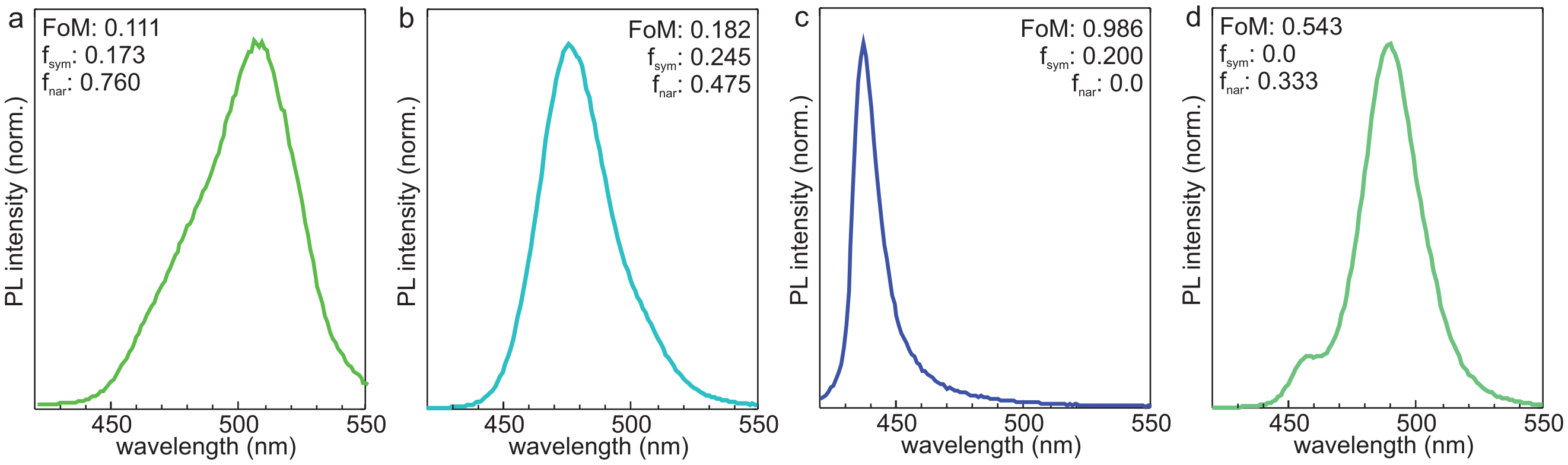

**Figure 2.** Examples of synthesized spectra with the classification of their merit according to narrowness ($f_{nar}$), symmetry ($f_{sym}$), and overall quality (FoM). a,b) Examples of poor spectra with (a) being extremely broad and (b) being quite asymmetric. c) PL spectrum from the synthesis with the highest obtained FoM value. An extremely narrow spectrum compensates for the slight asymmetry. d) The FoM calculation classifies this PL spectrum as very good due to a near-perfect symmetry. However, the short wavelength shoulder is a clear indicator of multiple thicknesses. This feature is predicted and preempted with the random forest classifier.

**Table 1.** NPL thickness and constraints for upper and lower limits.

| NPL thickness [ML] | 2 | 3 | 4 | 5 | 6 | 7 | 8 |
| --- | --- | --- | --- | --- | --- | --- | --- |
| Lower limit [nm] | 427 | 455 | 472 | 484 | 491 | 499 | 504 |
| Upper limit [nm] | 438 | 467 | 479 | 489 | 498 | 503 | 507 |

In some syntheses, the PL spectrum revealed secondary peaks, which were not identified through the HWHM method, yet signify polydispersity, see Figure 2d. For this synthesis, the FoM is relatively high at 0.543; however, the shoulder at 455 nm is a clear sign of an inhomogeneous NPL population. To increase the data efficiency of the optimization pipeline, we trained a random forest classifier with the aid of the library scikit-learn to identify the conditions leading to polydisperse NPL distributions (see Experimental Section for details). Importantly, while the classifier could identify roughly half of the combinations resulting in multiple peaks, it only erroneously excluded less than 5% of the combinations yielding single peaks (see Supporting Information, for more details). Consequently, viable compositions are hardly prevented from being evaluated while large areas of infeasible compositional space are cordoned off, significantly improving the algorithm's efficiency. The final set of considerations results from heuristic laboratory rules garnered from experience. Among these are minimum precursor volumes, the condition that the concentration of the Cs-precursor must be larger than the lead precursor to ensure NPL formation, and that the acetone volume is at least 30% of the total precursor volume to ensure the function as an antisolvent.

These individual contributions were merged into a Bayesian optimization framework to deliver suggestions for promising precursor ratios for new syntheses. This approach generates suggestions focusing initially on points with high uncertainty and gradually shifting toward known areas with a high payoff. The advantage of this method is that it exploits known space and explores potentially promising points, but it completely neglects areas with a low payoff and low uncertainty. This results in a very data-efficient scheme, as only a fraction of the parameter space is explored to reveal local maxima and minima. The tradeoff between exploitation and exploration is merged into a surrogate function which is then optimized. Not many data points are initially available, so the algorithm favors exploration at the cost of exploitation. However, over time, this balance shifts with further exploitation leading to a faster optimization of the surrogate function. In this phase, already acquired data points are exploited to refine suggestions and obtain optimized peaks. In this work, we used the expected improvement acquisition function to define the balance between exploration and exploitation (see Supporting Information for additional details).

## 2.3. Optimization Process

Specifically, we generated 100 000 random 3D vectors (representing the precursor ratios), adhering to the heuristic constraints as mentioned earlier. For each NPL thickness, we determined the vectors with the highest overall optimization goal not predicted to exhibit a double peak, and synthesized NPLs with these precursor settings. Overall, we ran seven cycles with 14 syntheses per cycle for a total of 220 syntheses, including the initial ones. An overview of all the syntheses is given in **Figure 3**a, where eachone is located in the 3D input parameter space (given by the volumetric ratios of the precursor solutions with the total volume normalized to 1) with the color signifying the emission wavelength. The overall trend is similar, with smaller Cs:Pb ratios leading to shorter emission wavelengths emanating from thinner NPLs. Note that the point density deviates significantly throughout the parameter space. This constitutes a visual representation of the algorithm initially exploring wide areas loosely and focusing on specific areas of high interest once it has developed a good understanding of the space. The quality of the PL spectra improved noticeably, as can be seen in Figure S1, Supporting Information, for the case of five ML NPLs. The FWHM narrows considerably from 38 to 19 nm (193 to 99 meV), while the $f_{\text{sym}}$ is reduced by 1.607 to 0, achieving perfect symmetry. Additionally, the spectral position of the PL maximum shifts gradually from 490 to 486 nm. In terms of the FoM, this corresponds to an improvement from 0.429 to 0.916. Similar improvement was achieved for all previously established NPL thicknesses, as shown in Figure 3b, where the FWHM before (gray bars) and after optimization (colored) are shown for all thicknesses. The optimized spectra are displayed as colored curves in Figure 3c, where the dashed gray ones are from typical initial syntheses. All optimized spectra are significantly narrower and less asymmetric. All peak maxima exhibited a blueshift with the sole exception of the three ML NPLs. The improvement can also be seen in the FoM values, which increased substantially for all thicknesses. These are displayed in **Table 2** along with the precursor amounts (both new and old). While there are only subtle shifts in the precursor amounts for some thicknesses, there are also significant deviations, such as for the four ML and six ML NPLs. This demonstrates the advantage of the employed approach, as it is unlikely these precursor ratios would have been heuristically selected. The quality of the spectra is noticeable even when compared to the best spectra obtained from the initial NPL synthesis (see Figure S2, Supporting Information).[11]

## 2.4. Results of the Optimized NPL Syntheses

The algorithm performed very well, as shown in **Figure 4**. With every new synthesis added to the training sets, the error in predicting the quality factor decreased substantially (Figure 4a). As the downward trend is still steep at the end of the implemented training data, the algorithm would probably improve further with more syntheses. Nevertheless, even this level of accuracy was sufficient for the purposes of the application. In contrast, the predictor for the resulting PL emission wavelength improved rapidly for the first 30–40 syntheses, continued by a slower improvement (Figure 4b). This shows how well the precursor amounts define the PL emission of the resulting NPLs and that the algorithm could adapt quickly. The difference between predicted and measured PL emission maxima is highlighted in Figure 4c. Here, there is a very strong grouping of the points along the diagonal (indicated as the gray line), indicative of very high accuracy. Interestingly, the algorithm predicted several precursor combinations to result in spectra with emission maxima at wavelengths longer than 494 nm, which corresponds to six ML NPLs. While not all of these resulted in NPLs, we were able to obtain two separate dispersions with distinct emission maxima at 501 and 505 nm, which we could assign to seven ML and eight ML NPLs, respectively and confirm through TEM imaging (see Figure S3, Supporting Information). We must note that the eight ML NPL dispersion also contains small amounts of slightly thicker NPLs. Nevertheless, the algorithm enabled us to obtain specific NPL thicknesses for the first time, which also helped determine important excitonic properties of the strongly confined asymmetric nanocrystals.[33] This is very impressive considering: a) the significantly low amount of data (i.e., syntheses) being fed into the algorithm and b) the fact that no data points in this spectral region were provided, proving the strong extrapolative abilities of our pipeline. We carried out only 220 syntheses, which is more than an order of magnitude less than in similar studies[16] and our previous experience with the synthesis certainly helped streamline the process. Accordingly, in the next step, we will apply the algorithm to a novel synthesis, which we have not yet had experience with, and test how well it performs in this case and which parts might need further optimization. As is, our code and data are freely available for method evaluation, reproduction, and repurposing (see Experimental Section). Also, to further increase turnaround time and enhance reproducibility, we will look into merging the algorithm with high throughput, automated synthesis via microfluidics with temperature control.[34,35]

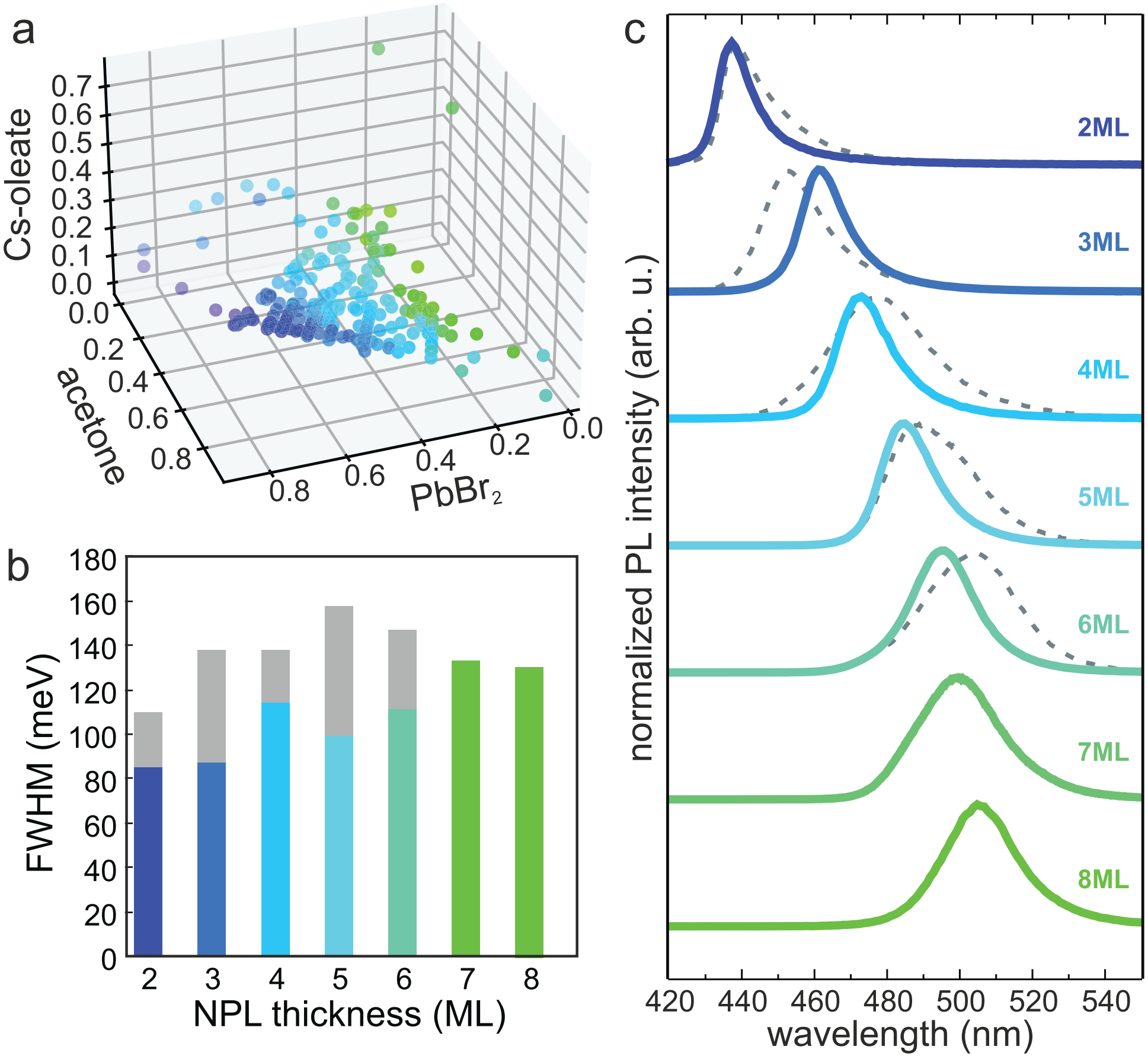

**Figure 3.** a) Results of all synthesized NPL dispersions displayed in the 3D precursor parameter space of precursor ratios, normalized, so that all volumes add to 1. The points are colored according to their respective PL emission maximum. b) The narrowness of NPL spectra was measured by FWHM values (in meV) before optimization (gray bars) and after optimization (colored bars). A clear improvement is observed for all samples. c) Optimized PL spectra for all NPL thicknesses (colored lines) compared to initial, typical PL spectra (dashed gray). As the seven and eight ML NPLs were only obtained through optimization, there are no initial spectra.

**Table 2.** Precursor amounts and FoMs for the optimized and conventional syntheses of different NPL thicknesses are listed.

| | Conventional ratios | | | | Optimized ratios | | | | % Improvement |
| --- | --- | --- | --- | --- | --- | --- | --- | --- | --- |
| NPL | $PbBr_2$ | Cs-oleate | Acetone | FoM | $PbBr_2$ | Cs-oleate | Acetone | FoM | |
| 2 ML | 0.58 | 0.029 | 0.38 | 0.330 | 0.680 | 0.016 | 0.304 | 0.987 | 198 |
| 3 ML | 0.411 | 0.041 | 0.548 | 0.727 | 0.488 | 0.024 | 0.488 | 0.560 | No improvement |
| 4 ML | 0.358 | 0.045 | 0.597 | 0.711 | 0.472 | 0.127 | 0.401 | 0.794 | 11 |
| 5 ML | 0.294 | 0.059 | 0.647 | 0.721 | 0.299 | 0.084 | 0.617 | 0.439 | No improvement |
| 6 ML | 0.247 | 0.062 | 0.691 | 0.394 | 0.218 | 0.020 | 0.762 | 0.917 | 132 |
| 7 ML | – | – | – | – | 0.302 | 0.132 | 0.566 | 0.459 | – |
| 8 ML | – | – | – | – | 0.096 | 0.0030 | 0.814 | 0.469 | – |

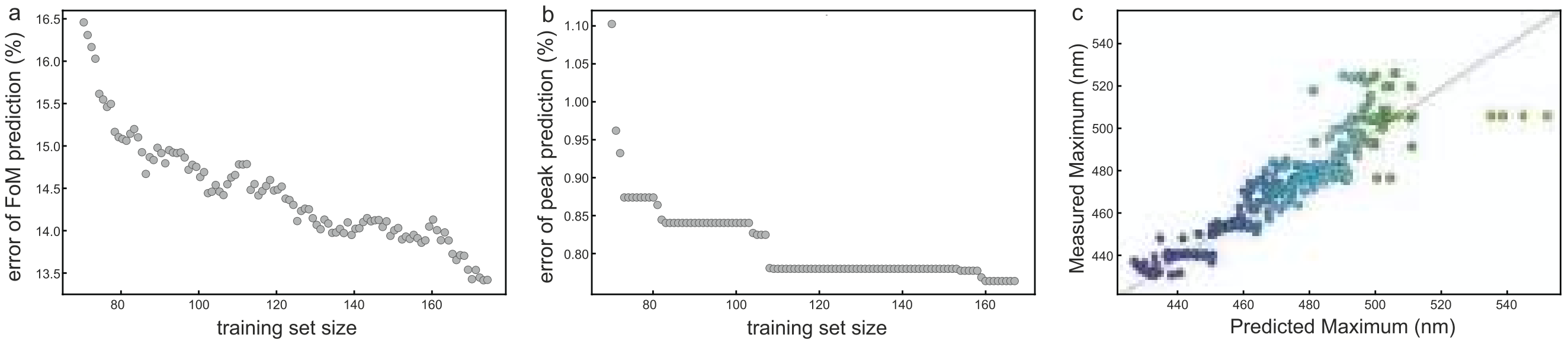

**Figure 4.** a) Evolution of error for the FoM prediction with an increasing number of training samples. The error would likely decrease even further with additional syntheses. b) Evolution of error for the peak position predictor with an increasing number of training samples. The initially low error has almost reached a plateau, confirming the high efficiency of the algorithm in predicting the resulting PL emission maxima. c) The final accuracy of the peak position predictor. The outlier points correspond to rare occurrences in the dataset and hardly decrease the overall evaluation. All results were generated with a 90–10 training validation split and tenfold validation.

## 3. Conclusion

We have implemented a novel machine-learning method to obtain $CsPbBr_3$ NPLs of a given thickness, with high optical quality and a vastly reduced amount of data. The algorithm, comprising three machine-learning models merged with Bayesian optimization, can optimize the spectral quality, thus the monodispersity of the samples and the desired emission wavelength, that is, the thickness of the resulting NPLs. Additionally, predicting and taking into account the purity of the resulting spectrum and incorporating additional heuristic constraints helped decrease the data pressure, meaning that the algorithm was able to rapidly improve the quality of NPL dispersions while requiring only at most three optimization cycles per NLP. In total, only 220 samples were required to obtain these results, which are orders of magnitude less than other, more complex approaches. Moreover, the model was able to identify precursor ratios leading to hitherto unobtainable NPL thicknesses, proving that the models learned correlations beyond the training set bounds, which is of high significance to the prediction certainty. Further, we acquired spectra that hint strongly at the formation of even thicker NCs, some of which are potentially unconfined; however, further investigation will be necessary to confirm these findings. The model can easily be expanded to account for additional synthetic parameters, such as temperature and humidity, and optimize quantum yields or stability. Able to improve a more-known synthesis so substantially, the algorithm should be able to rapidly optimize the synthesis and quality of less-known materials. This also constitutes one of the next steps for the algorithm, besides implementing a high throughput automated synthesis via microfluidics to further speed up the process and ensure higher reliability.

## 4. Experimental Section

*Synthesis*: $Cs_2CO_3$ (cesium carbonate, 99%), $PbBr_2$ (lead(II)bromide, >98%), oleic acid (technical grade 90%), oleylamine (technical grade 70%), acetone (for HPLC, >99.9%), toluene (for HPLC, >99.9%), and hexane (for HPLC, >97.0%, GC) were purchased from Sigma-Aldrich and used without further purification.

The $PbBr_2$ ligand solution and Cs-oleate were prepared according to Bohn et al.[11] The synthesis procedure remained the same for all used synthesis parameters. It is presented in the following: The synthesis was carried out under an ambient atmosphere at room temperature. The synthesis ratios were multiplied by three to get reasonable volumes to work with in the laboratory. A reaction glass was loaded with $PbBr_2$-precursor solution and Cs-oleate was immediately added under vigorous stirring. After 10 s, acetone was added quickly, and the reaction mixture was stirred for 1 min. Afterward, the mixture was centrifuged at 4000 rpm for 3 min, and the precipitate was redispersed in hexane (2 mL). Immediately after synthesis, the samples were optically characterized with a commercial spectrometer (FLOUROMAX-Plus, HORIBA).

*Algorithm Details*: In this chapter, a brief overview of each algorithmic component of the pipeline in order to facilitate its reproduction and reuse is presented. For the purposes of reproducibility of results, the code and data are available in the following repository https://github.com/benkour/Quantum_Dot_optimization.git. All of the information on the required package versions is available in the readme of the repository. Algorithm parameters that are not explicitly mentioned have default values that can be readily found in the documentation. All algorithms were tested with different random seeds and parameters, and without exception, the methods were found to be robust to hyperparameter changes.

*Peak Position Prediction*: A neural network was implemented through the tensorflow library[32] and trained to identify the peak position based on the ratios of the precursor solutions. It consisted of three hidden layers with five neurons and an output layer with one neuron. The layer activations were respectively elu, relu, relu, elu, determined by statistical space search of the available activations, neuron number and layer number. The uniform variance scaling initializer was chosen as the weight initializer. The optimizer used was root mean squared propagation (RMSDrop) with exponential decaying learning rate and the training took 1000 epochs. The network was evaluated employing 30 random 98–2% splits and training for 1000 epochs. The reason for the unusually small test set is the limited amount of data and was compensated by the multiple models trained.

*Quality of Peak Prediction*: The quality of the peak was assessed by combining two metrics, one for symmetry and one for width. The symmetry was defined according to Equation 1 and is reflecting the skewness metric drawn from the realm of statistics.

$$f_{\text{sym}} = 100 \frac{\text{mean} - \text{median}}{\text{mean}} \tag{1}$$

The narrowness $f_{\text{nar}}$ was defined by the full width of the distribution at half minimum (FWHM), as defined routinely, for example ref. [36]

The total objective function was defined by

$$f_{\text{obj}} = \text{normalization}\left(\frac{1}{\text{normalization}(f_{\text{sym}}) + \text{normalization}(f_{\text{nar}})}\right) \tag{2}$$

where normalization() denotes the 0–1 min max normalization that brings both metrics to the same magnitude so that they can be taken into account equally.

A Gaussian process predictor was implemented through the Gpy library and trained to predict the quality of the peak using the ratios of the precursor solutions as inputs. The kernel used was the sum of a Matern32 and RBF kernels and optimized by maximization of the maximum likelihood estimation. The predictor was evaluated employing 30 random 98–2% splits and training for 1000 epochs. The reason for the unusually small test set is the limited amount of data and is compensated by the multiple iterations of the training-test cycle. It must be noted that the intuition behind this algorithm is the modeling of the predictions as normal distributions, whose parameters are optimized. It is therefore a natural result of this method that uncertainty is quantified simultaneously with the prediction and is reflected in the standard deviation of the resulting distributions.

*Formability Prediction*: The prediction of whether a composition will lead to a feasible, pure perovskite was undertaken by a random forest classifier with the maximum depth per tree being 150 and the minimum samples per split 10. The results were evaluated by performing a stratified fivefold validation. Both the stratified fold scheme and the classifier were implemented through the sklearn library.[37]

A brief overview of the methods is given in **Table 3**.

*Bayesian Optimization*: Multiple acquisition functions were tested and the expected improvement was found to perform best for the given configuration. The initial value of the tradeoff between exploration and exploitation was 1 and it slowly decreased until in the final iteration it had the value 0.01. Further, it was suitably constrained with the constraints described in Section 4.

*Confusion Matrix for the Multi-Peak Classifier*: This double peak random forest classifier has an error of ≈15% and the confusion matrix shown in **Table 4**.

*Constraints*: The peak position was introduced through two separate constraining strategies. The first applied hard Lagrange multipliers of the form shown in Equation 3 on the upper and lower limit of the wavelength for each nanoplatelet number.

$$-e^{\Xi * [\nu_{\text{pred}} - \nu_{\text{min}}]} \text{ and } -e^{\Xi * [\nu_{\text{max}} - \nu_{\text{pred}}]} \tag{3}$$

with $\Xi$ being a very large number, $\nu_{\text{max}}$ is the maximum peak wavelength of the respective NPL thickness, and $\nu_{\text{min}}$ the minimum wavelength of the respective NPL thickness. This gave more freedom to the algorithm but made it sensitive to peak prediction errors close to the boundaries. To counter that a second strategy was developed that gave a small advantage to peaks closer to the middle point of the wavelength range. This constraint took the form shown in Equation 4

$$\frac{\nu_{\text{mean}} - \nu_{\text{pred}}}{\nu_{\text{min}} - \nu_{\text{max}}} \times F_{\text{FoM}} \tag{4}$$

with $\nu_{\text{mean}}$ being the mean wavelength of the respective NPL thickness and $F_{\text{FoM}}$ the predicted value for the symmetry and narrowness. In this fashion, a penalty proportional to the objective function was implemented, incentivizing but not constraining the optimizer to search closer to the middle point.

The formability and purity constraint was implemented with a single hard Lagrange multiplier:

$$-e^{\Xi * [1 - F_{\text{class}}]} - 1 \tag{5}$$

where $F_{\text{class}} = 1$ signifying a normal peak and $F_{\text{class}} = 0$ signifying multiple peaks present.

**Table 3.** Method overview.

| Method | Inputs | Outputs |
| --- | --- | --- |
| Deep neural network | Precursor solution ratios | Peak position |
| Gaussian processes | Precursor solution ratios | Narrowness and symmetry metric |
| Random forest | Precursor solution ratios | 0–1 for viable-non viable compositions |

**Table 4.** Confusion matrix for number of peaks prediction.

| | | True behavior | | |
| --- | --- | --- | --- | --- |
| | | One peak | Multiple peaks | Total |
| Predicted behavior | One peak | 167 | 25 | 192 |
| | Multiple peaks | 8 | 20 | 28 |
| | Total | 175 | 45 | 220 |

## Supporting Information

Supporting Information is available from the Wiley Online Library or from the author.

## Acknowledgements

C.L., I.K., and M.H. contributed equally to this work. This project was funded by: the European Research Council Horizon 2020 through the ERC Grant Agreement PINNACLE (759744), by the Deutsche Forschungsgemeinsschaft (DFG) under Germany’s Excellence Strategy EXC 2089/1-390776260, by the Bavarian State Ministry of Science, Research, and Arts through the grant “Solar Technologies go Hybrid (SolTech),” the Project ProperPhotoMile, supported under the umbrella of SOLAR-ERA.NET Cofund 2 by The Spanish Ministry of Science and Education and the AEI under the project PCI2020-112185 and CDTI project number IDI-20210171; the Federal Ministry for Economic Affairs and Energy on the basis of a decision by the German Bundestag project number FKZ 03EE1070B and FKZ 03EE1070A and the Israel Ministry of Energy with project number 220-11-031. SOLAR-ERA.NET is supported by the European Commission within the EU Framework Programme for Research and Innovation HORIZON 2020 (Cofund ERA-NET Action, N 786483), and by the “EXC 2089: e-conversion” DFG-cluster of excellence [project number: 390776260], https://www.e-conversion.de/. “ARTEMIS” - TUM innovation network, Technical University of Munich funded through the German Excellence Initiative and the state of Bavaria.

Open access funding enabled and organized by Projekt DEAL.

## Conflict of Interest

The authors declare no conflict of interest.

## Data Availability Statement

The data that support the findings of this study are available from the corresponding author upon reasonable request.

## 6.2 Synthesizer: Chemistry-Aware Machine Learning for Precision Control of Nanocrystal Growth

The following publication reprinted from ref. 1, *J.Advanced Materials* **2025**, e09472. Copyright 2023, the authors. This is an open access article under the terms of the Attribution 4.0 International Licence.

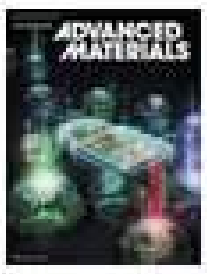

## Synthesizer: Chemistry-Aware Machine Learning for Precision Control of Nanocrystal Growth

**Author:** Nina A. Henke, Leo Luber, Ioannis Kouroudis, et al

**Publication:** Advanced Materials

**Publisher:** John Wiley and Sons

**Date:** Nov 5, 2025

# Synthesizer: Chemistry-Aware Machine Learning for Precision Control of Nanocrystal Growth

*Nina A. Henke, Leo Luber, Ioannis Kouroudis, Jonathan Paul, Alexander Schuhbeck, Lukas M. Rescher, Tizian Lorenzen, Veronika Mayer, Knut Müller-Caspary, Bert Nickel, Alessio Gagliardi, and Alexander S. Urban**

**Precise and reproducible control over nanocrystal synthesis is essential for tailoring optical properties, yet remains a long-standing challenge in halide perovskites. A broadly adoptable machine learning–guided framework, the Synthesizer, is introduced that combines Gaussian Process regression and Bayesian optimization with chemistry-aware molecular encodings and systematic feature engineering. Rather than new algorithms, the advance lies in translating interpretable machine learning tools into a practical, benchtop platform for nanocrystal optimization under ambient conditions. Using $CsPbBr_3$ as a model system, nm-level precision in photoluminescence peak tuning (430 nm to 520 nm) is achieved, along with benchmark narrow linewidths down to 70 meV via lateral confinement control, and robust photoluminescence quantum yield optimization linked to surface trap density. Mapping the two-dimensional parameter space ($Cs/PbBr_2$ and antisolvent/$PbBr_2$ ratios) across multiple antisolvents enables predictive optimization and identifies the antisolvent/$PbBr_2$ ratio as a previously underappreciated mechanistic parameter, offering a quantitative basis for antisolvent-accelerated nanocrystal growth. Transfer tests across distinct chemical spaces, including alcohols and cyclopentanone, confirm generalizability to unseen molecules, while application to $CsPbI_3$ demonstrates extension to new material systems. These results establish an adoption-ready platform for data-efficient, uncertainty-aware synthesis design, providing reproducible pathways to accelerate materials discovery beyond halide perovskites.**

## 1. Introduction

The transition to renewable energies, reduced energy consumption, and greater sustainability are ever more critical issues in light of increasing global temperatures and frequent severe weather events. Nanomaterials, with unique size-dependent properties, already play an important role in this effort, for example, by improving the efficiency and durability of solar cells, batteries, and fuel cells through improved charge transport, light absorption, and catalytic activity.[1–4] Lead halide perovskite nanocrystals have attracted significant interest for photocatalysis and optoelectronic applications, including photovoltaics and lighting, due to a wealth of properties crucial for commercialization.[5–10] This auspicious material class demonstrates color tunability in the entire visible range by adjusting the composition, size, or shape, achieves high photoluminescence quantum yields (PLQY) and allows facile, scalable synthesis and processing methods.[11–14] Moreover, specifically tailoring the geometry to produce 2D nanoplatelets (NPLs) leads to even narrower emission spectra and directional emission, benefitting light

N. A. Henke, L. Luber, J. Paul, A. Schuhbeck, V. Mayer, A. S. Urban
Nanospectroscopy Group and Center for NanoScience (CeNS)
Nanoinstitute Munich Department of Physics
Ludwig-Maximilians-Universität (LMU) München
80539 Munich, Germany
E-mail: urban@lmu.de

I. Kouroudis, A. Gagliardi
Chair of Simulation of Nanosystems for Energy Conversion, Department of Electrical Engineering TUM School of Computation, Information, Technology
Atomistic Modeling Center (AMC) Munich Data Science Institute (MDSI) Technische Universität München (TUM)
85748 Garching, Germany

L. M. Rescher, B. Nickel
Soft Condensed Matter Group and Center for NanoScience (CeNS)
Department of Physics Ludwig-Maximilians-Universität (LMU) München
80539 Munich, Germany

T. Lorenzen, K. Müller-Caspary
Department of Chemistry and Center for NanoScience (CeNS)
Ludwig-Maximilians-Universität (LMU) München
81377 Munich, Germany

The ORCID identification number(s) for the author(s) of this article can be found under https://doi.org/10.1002/adma.202509472

outcoupling and boosting external quantum efficiencies of light-emitting diodes (LEDs).[15–19] However, achieving narrow, bright, and wavelength-tunable emission remains experimentally challenging—particularly for the quantum-confined NPLs—due to their sensitivity to reaction conditions, surface defects, and environmental degradation.[20–23] Complicating the optimization is the fact that perovskite nanocrystal growth is still not sufficiently understood in general, and insights into the reaction mechanism are difficult to obtain due to the rapid reaction kinetics.[24–26]

Although systematic correlations between precursors, synthesis parameters, and the eventual size, shape, crystal structure, and optical properties of resulting nanocrystal ensembles have been established, the absence of mechanistic understanding impairs the fabrication of tailored perovskite nanocrystals. Conventional approaches to material optimization still rely on empirical synthesis strategies and often involve time-consuming synthesis parameter screenings, varying one parameter at a time in a complex parameter space.[27] Machine learning has become an increasingly powerful tool for accelerating materials discovery and synthesis optimization, including in halide perovskites.[27–29] Classical algorithms, neural networks, and random forests have demonstrated good predictive performance, but typically require large datasets and lack intrinsic uncertainty quantification, limiting their effectiveness in data-scarce experimental settings.[30,31] In contrast, Gaussian Processes provide full uncertainty awareness and are particularly well-suited to the low-data regime.

Here, Bayesian optimization has been shown to be the most robust choice in process optimization, as has been showcased in early applications and metamaterials.[32–34] Machine learning has also been applied to nanocrystal synthesis in several forms, including hardware-intensive robotic platforms,[35,36] microfluidic flow systems,[37,38] and low-data GP/BO frameworks,[39] as well as more recent multi-objective optimization of colloidal QDs.[40] While robotic and flow-based approaches achieve impressive autonomy, they require specialized infrastructure, and prior low-data studies typically optimize single objectives such as emission peak position. In this work, we introduce a lightweight, benchtop framework that jointly optimizes peak wavelength, linewidth, and PLQY under ambient conditions and demonstrates adaptability to a new perovskite system. In contrast to autonomous robotic and microfluidic platforms, our framework is deliberately benchtop-compatible and infrastructure-light, enabling rapid adoption in standard labs. While self-driving systems emphasize throughput, “Synthesizer” emphasizes data efficiency, uncertainty-aware decision making, and chemical interpretability, delivering nm-precise control of color with narrow linewidths and strong PLQY under ambient conditions. This positions Synthesizer as a complement to hardware-intensive approaches by providing a broadly accessible pathway to ML-guided synthesis optimization. Such models form the basis of data-efficient synthesis design frameworks, including our previously reported algorithm for thickness-controlled $CsPbBr_3$ NPLs.[39,41–44]

This work builds on our previous efforts to apply machine learning to halide perovskite nanocrystal synthesis. In our former study, we combined multiple machine learning models with Bayesian optimization to improve spectral purity in $CsPbBr_3$ NPLs, primarily targeting peak symmetry and narrowness using precursor ratios as input parameters. While that approach enabled data-efficient optimization within a constrained synthetic space, it lacked structural generality and molecular transferability. Rather than proposing new ML algorithms, we focus on building a synthesis-guiding platform that bridges chemical complexity with data-efficient predictive modeling. Accordingly, our current framework, the Synthesizer, significantly expands both the parameter space and predictive scope by incorporating molecular descriptors via a geometric encoding of antisolvents, allowing synthesis design based on molecular identity, not just composition. We also introduce predictive modeling for multiple optical properties, demonstrate lateral size control, and validate transferability to new systems. This broader, more versatile platform enables guided exploration across synthesis targets and material systems, addressing limitations of prior approaches while maintaining data efficiency. We emphasize that the novelty of this work lies not in proposing a new algorithm, but in creating a generalizable synthesis platform that integrates chemically meaningful encodings with uncertainty-aware optimization. This integration enables reproducible, precise synthesis control under ambient conditions, providing a transferable framework for data-driven materials discovery.

In our new platform, we optimize specified optical properties of a chosen model system, namely $CsPbBr_3$ nanocrystals synthesized under ambient conditions. Specifically, we evaluate the impact of precursor ratios and the use of different antisolvents on the photoluminescence (PL) peak wavelength, peak narrowness, and PLQY of the resulting colloidal nanocrystal solutions. In optoelectronic applications, the PL peak wavelength, spectral width or full width at half maximum (FWHM), and PLQY are the defining parameters for performance. Together, they determine the color, color purity, and brightness of nanocrystal emission—properties that are crucial for achieving the desired spectral response in devices such as LEDs, lasers, and displays. However, optimizing all three simultaneously remains challenging, especially in highly sensitive systems like halide perovskites. Our goal is to develop a synthesis optimization framework that enables precise, data-efficient tuning of these properties, empowering researchers to systematically design nanocrystals with targeted emission characteristics that are reproducible and customizable. In conjunction with chemistry-informed data augmentation and experimental sampling in the reduced two-dimensional parameter space, given by the molar $Cs/PbBr_2$ precursor ratio and the molar antisolvent/$PbBr_2$ ratio, we achieve nanometer-level precision in predicting PL peak wavelength, thereby enabling fine control over emission color between 430-520 nm, a key requirement for applications in displays, lighting, and quantum photonics. Our approach leverages an encoding of the antisolvent geometry as well as an antisolvent-independent baseline to extrapolate the parameter space to unknown antisolvents, thereby drastically reducing the number of syntheses required for accurate predictions. A systematic selection of antisolvents results in a reduced peak narrowness and excellent size homogeneity of blue-green emitting $CsPbBr_3$ nanocrystals. Moreover, the first-ever report of controlled lateral size tuning in the quantum-confined regime yields some of the narrowest PL profiles reported for blue-emitting perovskite NPLs. We find that the PLQY of $CsPbBr_3$ nanocrystals is antisolvent independent and instead shows a strong correlation with the nanocrystal surface-to-volume ratio, providing statistical evidence for the established correlation between surface defects and PLQY in lead halide perovskite materials. Lastly, we highlight how this approach to synthesis optimization can be extended to include additional synthesis parameters or applied to related material systems, such as $CsPbI_3$.

## 2. Results and Discussion

All-inorganic $CsPbBr_3$ nanocrystals were synthesized in ambient conditions, following a facile, scalable approach of ligand-assisted spontaneous crystallization in nonpolar solvents (**Figure 1**a). A precursor containing $PbBr_2$, oleylamine (OAm), and oleic acid (OAc) ligands in toluene is mixed with a Cs-oleate precursor. After 10–15 s, an antisolvent is injected into the reaction mix, promoting perovskite nanocrystal growth and precipitation. The crude reaction mixture is then purified by centrifugation, and $CsPbBr_3$ nanocrystals are redispersed in n-hexane for subsequent analysis. Both nanocrystals in the precipitate (P) and supernatant (S) are characterized and used for analysis. The optical properties of pristine perovskite nanocrystal products were probed immediately after synthesis by measuring the PL spectrum and PLQY of the colloidal solutions (Figure 1b). Then, the PL peak wavelength and full width at half-maximum (FWHM) are extracted from the PL spectra. We deliberately based our machine learning optimization framework on PL properties rather than absorption properties due to the direct relevance of PL peak wavelength, FWHM, and PLQY to emissive performance in optoelectronic applications.[45,46] Previous studies established that strongly quantum-confined perovskite nanocrystals can be obtained by reducing the precursor ratio $Cs/PbBr_2$ in the presented room-temperature synthesis. The specific ratio allows incremental size and color tunability in the spectral range between 430 and 510 nm.[15,16,39] Initially believed to only be necessary to induce crystallization, the selection of antisolvent also strongly influences nanocrystal growth, whereby the shape and size of the nanocrystals $CsPbBr_3$ are primarily determined by the antisolvent polarity, dipole moment, and Hansen solubility parameter.[26,47] Our previous work explored the underlying nanocrystal formation mechanism in the given synthesis approach. We showed that mixing of Cs-oleate and $PbBr_2$ precursors results in the formation of small crystalline intermediate $CsPbBr_3$ nanocrystals.[26] The effect of subsequent antisolvent injection into the reaction mixture, containing said intermediates, is two-fold: First, the polar antisolvent headgroups can interact with weakly bound $OAm^+$ ligands via hydrogen-bonding, thereby exposing the surface of intermediate $CsPbBr_3$ nanocrystals. Second, adding polar antisolvents to the nonpolar reaction mixture in toluene reduces the precursor micelle stability and increases the precursor monomer solubility, promoting a controlled release from micellar precursor reservoirs, similar to the diffusion-mediated synthesis reported recently.[25,48] In combination, this enables the attachment of precursor material to intermediate $CsPbBr_3$ nanocrystals and their growth to larger nanocrystals. However, the quantitative correlation between antisolvent injection and nanocrystal growth and the limits of tunability have not yet been explored. Here, we select methanol (MeOH), ethanol (EtOH), isopropanol (i-PrOH), butanol (n-BuOH), and cyclopentanone (CyPen) as suitable antisolvent candidates based on availability and findings from previous work.[26] As the influence of other synthesis parameters like reaction temperature, ligand concentration, ligand ratio, and ligand chain length have already been investigated elsewhere,[49,50] we kept these constant. Constraints from experimental limitations were introduced to define the accessible parameter space, including minimum and maximum precursor concentrations and precursor and antisolvent volumes (Table S1, Supporting Information). Most importantly, the molar $Cs/PbBr_2$ ratio was limited to 0.0–1.0 to avoid the formation of non-emissive $Cs_4PbBr_6$ or $CsPb_2Br_5$ phases.[50–52]

### 2.1. Synthesizer

The experimental workflow described above produces a data set containing synthesis parameters (independent variables) such as precursor volumes and concentrations, antisolvent type and volume, as well as extracted values for the optimization targets (dependent variables), such as PL peak wavelength, FWHM, and PLQY values. The initial dataset, comprising 79 samples from prior syntheses conducted in our laboratory, provided a representative foundation for initializing the Bayesian optimization framework and was subsequently expanded during the optimization process. For clarity, perovskite nanocrystal products were categorized according to their PL peak wavelength, that is, their emission color (Table S2, Supporting Information).

The available data set was then substantially reduced in size and dimension through a multi-step selection process (Figure 1c). For this, parameter combinations from syntheses that do not produce emissive $CsPbBr_3$ nanocrystals or yield polydisperse samples with multiple PL peaks were omitted. Additionally, data from nanocrystals in the precipitate (P) or supernatant can also be selectively excluded, depending on the specific synthesis request and overall size of the available data set (Figure 1d). Second, the dimensionality of the explored parameter space consisting of all available synthesis parameters is reduced through the calculation of relevant combined quantities (Figure 1e) and feature importance analysis (Figure S1, Supporting Information). This removes uncorrelated parameters and ultimately yields two expressive molar ratios, $Cs/PbBr_2$ and antisolvent (as)/$PbBr_2$, which adequately define perovskite nanocrystal growth in the presented synthesis. Third, the type of antisolvent is included by appending a 5D encoding of the molecule geometry, including its functional group as a one-hot encoding as well as the alkyl chain length, and the alkyl chain structure. We deliberately chose this low-dimensional geometric encoding over more complex molecular fingerprints or physicochemical descriptors, because the limited number of available antisolvents renders high-dimensional encodings prone to overfitting. Moreover, using specific molecular properties (e.g., Hansen parameters, dipole moment) would introduce bias toward assumed interaction mechanisms, whereas our geometry-based encoding remains agnostic and flexible, while still capturing all relevant structural features. This encoding acts as a robust similarity measure between the respective antisolvent molecules. As such, it represents a low-dimensional identifier capturing all relevant features of the antisolvents used in this work yet can easily be extended to more complex molecular geometries. For example, other functional groups might be included by simply extending the length of the corresponding one-hot encoding. Since the selection of suitable antisolvents does not include arbitrary levels of complexity, a more general and therefore high-dimensional identifier is not required. Finally, a set of Gaussian Process regressors is trained on the reduced data set, with each one mapping the parameter space onto a single target (PL peak wavelength, FWHM, PLQY), thereby modeling the underlying chemical and physical processes. An exponential kernel was chosen to focus on short-distance dependencies, accounting for strongly localized features in the synthesis data, like plateaus and high gradients (Figure 1f). An antisolvent-independent baseline data set was introduced to constrain the model at the parameter space boundaries and to avoid overfitting in areas with fewer data points. The trained predictors, in combination with the data pre-processing and the optimization algorithm, make up the Synthesizer. Based on the input synthesis parameters, this framework can accurately predict the peak wavelength and FWHM of the PL spectrum as well as estimate the PLQY of resulting colloidal $CsPbBr_3$ nanocrystals. The process of a Synthesizer-guided synthesis is shown in Figure 1g. An initial request comprises a desired emission wavelength and additional weighted demands like minimized peak narrowness (FWHM) or maximized emission efficiency (PLQY). These, together with general constraints on the synthesis parameters, define the objective function for optimization. Points in the parameter space are sampled within a predefined maximum number of iterations. The best set of parameters is then denormalized and transformed to the initial parameters, yielding a final, optimized synthesis suggestion. The optical characterization of the resulting perovskite nanocrystal product can then be added to the data set to create a feedback loop and adjust the hyperparameters of the optimization. At submission of this manuscript, the Synthesizer operates on a data set including synthesis parameters and optical characterization results of 287 $CsPbBr_3$ nanocrystal samples (Table S3, Supporting Information).

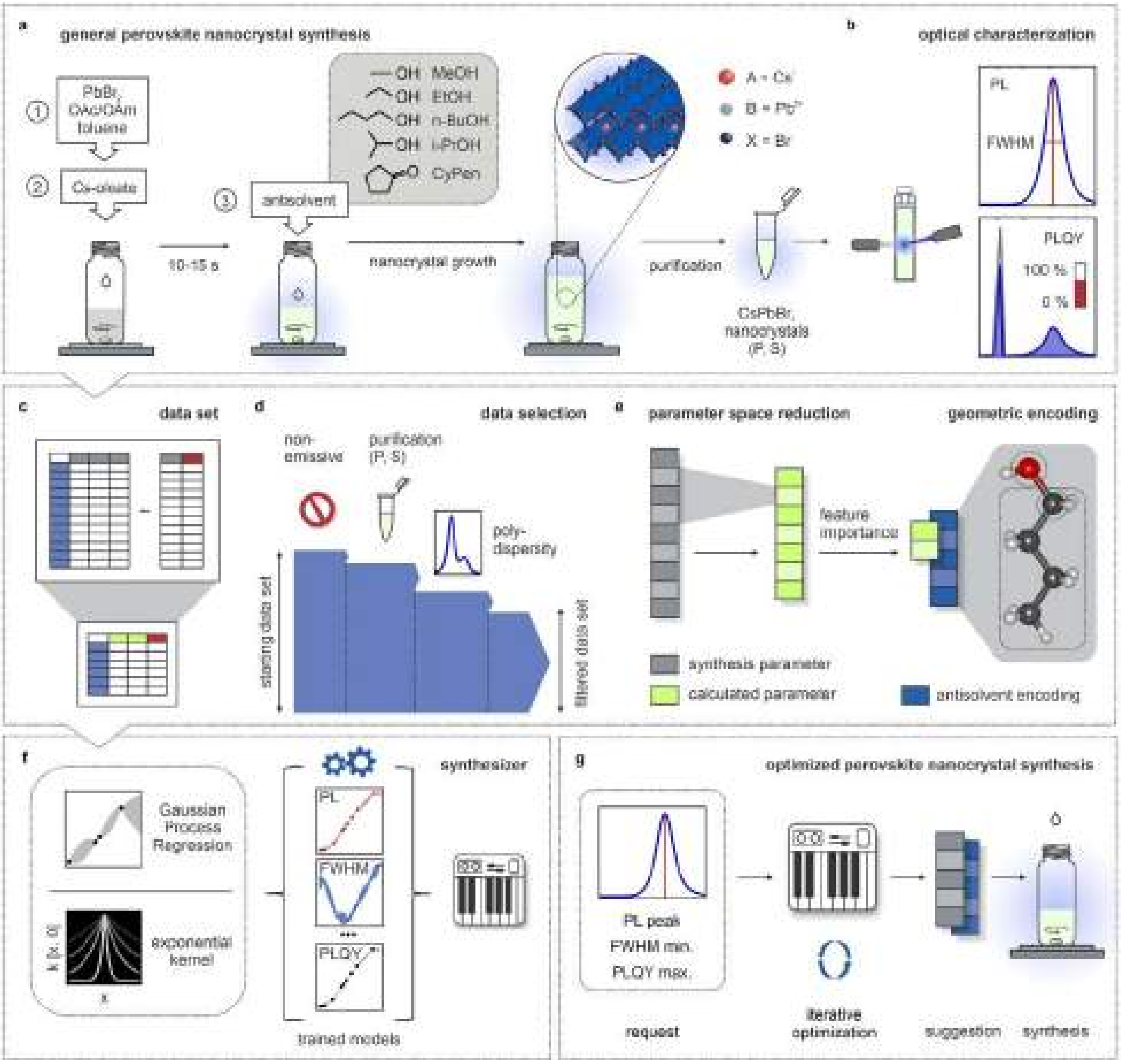

**Figure 1.** Synthesis, optical characterization, and machine-learning workflow. a) Synthesis of $CsPbBr_3$ perovskite nanocrystals by ligand-assisted spontaneous crystallization in nonpolar solvents. Mixing of the $PbBr_2$ and Cs-oleate precursor is followed by the addition of antisolvent and results in the growth and precipitation of perovskite nanocrystals. b) The nanocrystal product in the precipitate (P) and supernatant (S) is characterized by steady-state optical spectroscopy. PL peak wavelength and FWHM are extracted from PL spectra, and the absolute PLQY of each colloidal sample is determined. c) The initial dataset is reduced in dimension and size through a two-step selection process. d) Data that does not meet predefined criteria (emissive product, low polydispersity, P/S-type samples) are excluded, and e) the feature space consisting of all available synthesis parameters is reduced through calculation of relevant quantities and feature importance analysis. Characteristic antisolvent information is included by appending a 5-dimensional encoding of the molecule geometry. f) The reduced dataset is used to train Gaussian Process Regression models with an exponential kernel on a selection of relevant targets (PL peak wavelength, FWHM, PLQY). g) Workflow of the Synthesizer optimization; an initial request contains the requested PL peak wavelength and additional demands, such as low FWHM or high PLQY that fully define the objective function of the following iterative optimization. Ideal synthesis parameters for the particular request are found and returned in the appropriate units for synthesis.

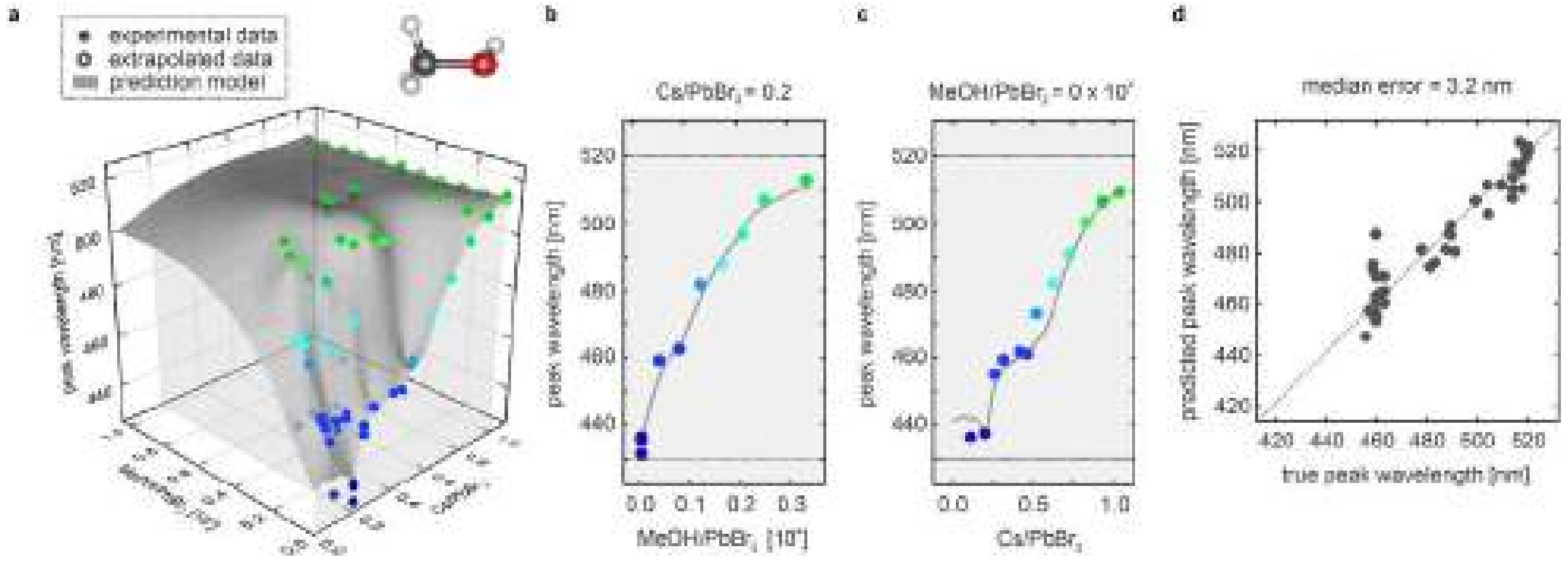

**Figure 2.** Prediction of PL peak wavelength from 2D parameter space. a) 2D parameter space defined by the molar $Cs/PbBr_2$ and $MeOH/PbBr_2$ ratios with corresponding true PL peak wavelengths (colored dots) and the fully trained regression model (dark grey surface) for reference. Antisolvent independent synthesis data points at $as/PbBr_2 = 0$ and extrapolated data points at $Cs/PbBr_2 = 1$ set a frame at the parameter space boundaries to constrain the model in sparse-data regimes. Systematic synthesis screenings at constant b) $Cs/PbBr_2$ ratio and c) constant $MeOH/PbBr_2$ ratio demonstrate excellent control over PL peak wavelength in the range between 430 and 520 nm. d) The Leave-One-Out (LOO) regression plot compares the true and predicted PL peak wavelength, achieving a high precision of $\pm 3$ nm (median error) and $\pm 5$ nm (mean error) that is within the emission range of individual $CsPbBr_3$ nanocrystal products.

## 2.2. Accurate Prediction of Photoluminescence Peak Wavelength

Having established the procedure for nanocrystal synthesis, characterization, data pre-processing, and optimization, we analyze the effects of individual synthesis parameters on the optical properties of the perovskite nanocrystal products. Our previous study revealed the importance of the antisolvent, which we now investigate in more detail.[26] The feature reduction of the Synthesizer produces two new parameters, the molar ratios $Cs/PbBr_2$ and $as/PbBr_2$, resulting in a two-dimensional parameter space. We explored the parameter space for different antisolvents, as shown for the samples synthesized with MeOH in **Figure 2**a. The obtained nanocrystal dispersions exhibit PL peaks centered between 430 and 520 nm, with the emission wavelength redshifting as either one or both ratios increase. While the $Cs/PbBr_2$ ratio is a known synthesis parameter for controlling the nanocrystal dimensions and PL peak wavelength of lead halide perovskites,[53] the herein established molar $as/PbBr_2$ ratio has an equally strong effect on the PL peak wavelength (Figure S1, Supporting Information), as confirmed by the results from two series of syntheses depicted in Figure 2b,c. In combination, these two ratios allow for precise control of $CsPbBr_3$ nanocrystal emission between 430 and 520 nm. For MeOH as the antisolvent, deep-blue emission below 450 nm is only accessible within the no-antisolvent limit. The characteristic shape of the PL peak wavelength mapping depicted in Figure 2a is accurately reproduced by the Gaussian Process Regression. It captures all relevant features in the data, such as the small plateaus found for deep-blue and pure-blue emission between 430 and 440 nm, and 455 and 465 nm, respectively. Plateaus correspond to areas where the nanocrystal product hardly changes as the synthetic parameters vary. Here, they mark distinct populations of 2 monolayer (ML) and 3ML thick NPLs, whereby one ML refers to a single layer of corner-sharing $PbBr_6$ octahedra.[16,26] Employing other alcohols as antisolvents (EtOH, i-PrOH, n-BuOH), the plateau of blue-emitting 3ML NPLs is more strongly pronounced, and the threshold of minimum $as/PbBr_2$ ratio required for obtaining nanocrystal products with redshifted emission is increased (Figures S2 and S3, Supporting Information). We attribute this to a lower antisolvent strength of alcohols with longer or branched alkyl chain lengths.[47,54,55]

To constrain the model in sparse data regimes and set a frame at the parameter space boundaries, antisolvent independent synthesis data points at $as/PbBr_2 = 0$, $Cs/PbBr_2 = 0$–$1$, and extrapolated data points at $Cs/PbBr_2 = 1$, $as/PbBr_2 = 0$–$1$ are added (Figure S4, Supporting Information). Both implementations are based on the assumption that antisolvent addition only results in samples with identical or red-shifted emission compared to a synthesis for a set $Cs/PbBr_2$ ratio without antisolvent. This holds for all experimental data, and these additional data points constitute excellent continuations of the results. We note that a high sensitivity for small local features is generally prone to overfitting, in which case experimental noise and outliers can be mistaken for local features and negatively impact the regression performance. To test for overfitting, Leave-One-Out (LOO) accuracies are determined and monitored for all trained models. Based on the parameter space explored in syntheses, the Synthesizer regression allows for a precise mapping of unknown points in the parameter space to the PL peak wavelength with $\pm 3$ nm accuracy for MeOH as antisolvent (Figure 2d). For EtOH, i-PrOH, n-BuOH, and CyPen antisolvent, equally high prediction accuracies between $\pm 1$ nm and $\pm 4$ nm (median error) or between $\pm 3$ nm and $\pm 5$ nm (mean error) are achieved (Figures S5 and S6, Supporting Information). These results demonstrate the effectiveness of the feature selection and show that these two parameters are sufficient to accurately predict the PL peak wavelength of $CsPbBr_3$ nanocrystals prepared by ligand-assisted spontaneous crystallization. Beyond optimization, these results provide mechanistic insight into the synthesis process. The $Cs/PbBr_2$ ratio has long been recognized as a determinant of emission energy, whereas the $as/PbBr_2$ ratio emerges here as a previously underappreciated but equally critical tuning parameter. Mapping PL peak positions across this two-dimensional space for different antisolvents offers a quantifiable measure of the antisolvent-induced acceleration of nanocrystal growth, establishing a basis for future mechanistic models.

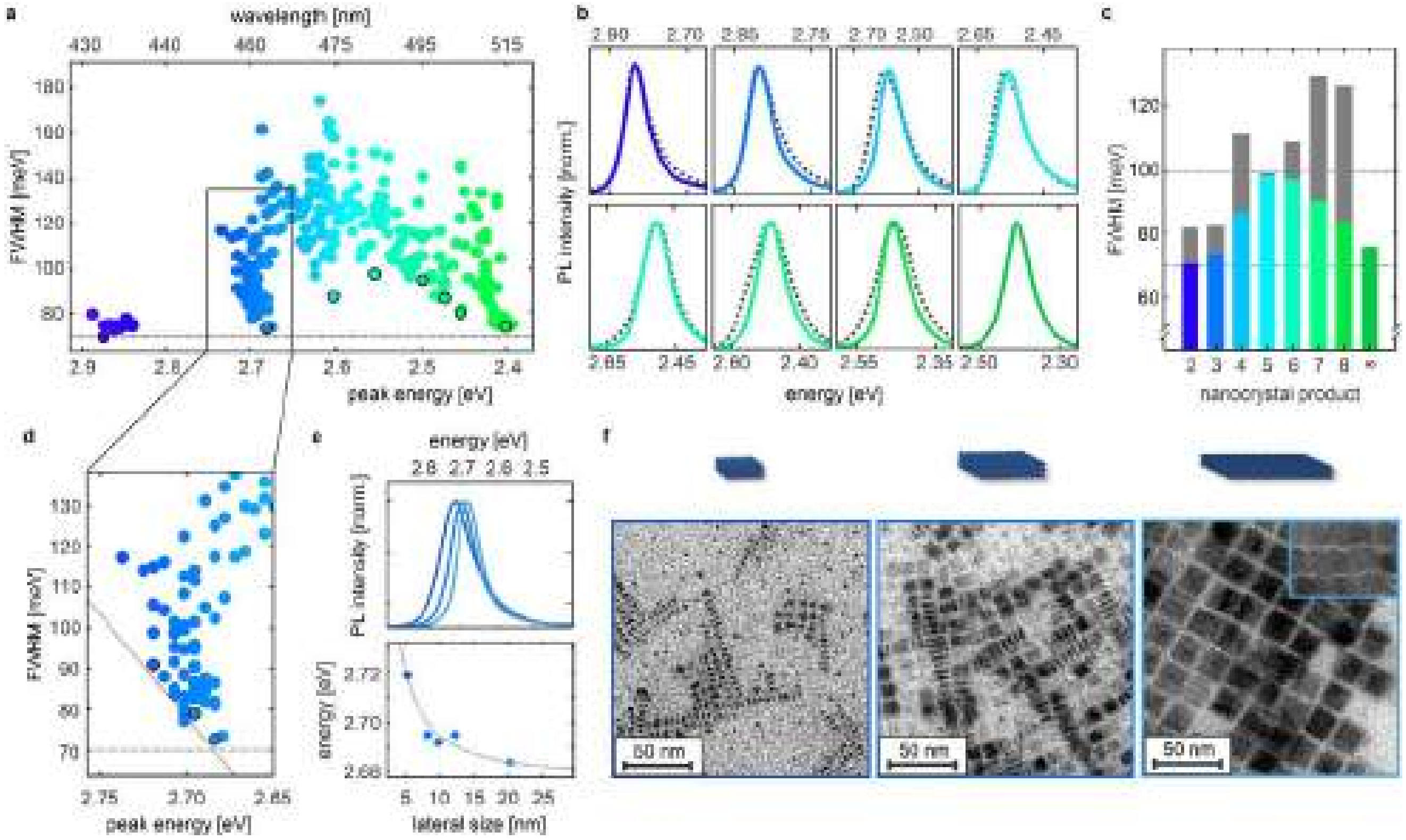

**Figure 3.** Optimization of FWHM in $CsPbBr_3$ nanocrystals. a) Peak narrowness, described by FWHM, of emissive perovskite nanocrystals synthesized in this work. Optimized samples for each nanocrystal product are circled in black. b) Comparison of optimized PL spectra from this work (color) with optimized PL spectra from a similar synthesis approach without antisolvent variation (dashed grey lines). $CsPbBr_3$ nanocrystals with green emission were only achieved through antisolvent variation. c) FWHM of PL spectra shown in (b), a notable improvement is observed for all nanocrystal products, resulting in nanocrystals with extremely narrow (FWHM 70–100 meV) and color-pure emission in the entire blue to green spectral range. d) Enlarged section of the pure blue emission range. The FWHM decreases linearly with the PL peak energy toward an apparent material-specific minimum at 70 meV, indicated by dashed grey lines. e) PL spectra of 3ML $CsPbBr_3$ NPLs, corresponding to the three data points highlighted in d). The emission energy decreases slightly with increasing lateral size, which is adequately described by an inverse power law fit. f) Transmission electron microscopy (TEM) images of nanocrystal samples in **e**, showing $CsPbBr_3$ NPLs with 3ML thickness and varying lateral sizes of $(5.3 \pm 0.9)$ nm, $(12.2 \pm 1.3)$ nm and $(20.2 \pm 1.4)$ nm.

### 2.3. Optimized Photoluminescence Peak Narrowness

With the ability to synthesize nanocrystals with desired emission wavelengths, we now focus on optimizing the color purity of perovskite nanocrystals by analyzing the PL peak narrowness, defined by the FWHM. A low FWHM generally corresponds to a high nanocrystal size uniformity and high emission color purity. **Figure 3**a shows a summary of FWHM values for all emissive samples with respect to their PL peak energy. The synthesized $CsPbBr_3$ nanocrystals possess FWHM values of 70-180 meV, and data points cluster around emission wavelengths ascribed to NPLs of increasing ML thickness.[16,56,57] We extracted the narrowest emission peak for each nanocrystal product (circled data points), and compared the spectra with previously reported best results from a similar synthesis approach (Figure 3b).[39] The specific variation of antisolvent type and as/$PbBr_2$ ratio combined with a variation of Cs/$PbBr_2$ ratio in the synthesis results in significantly narrower emission profiles for all perovskite nanocrystal products. This is evident from a comparison of the FWHM values for each product (Figure 3c). The FWHM was improved by up to 50 meV, especially for light-blue (nanocrystal product 4) and greenish emission (nanocrystal products 7–8). Furthermore, the variation of antisolvent type allows for the preparation of weakly confined nanocrystals with narrow green emission and good size homogeneity, which was impossible in the previous synthesis approach.[39]

Overall, the narrowest PL spectra were achieved for the highest and lowest PL peak energies, whereas PL spectra centered between 480-500 nm exhibit higher average FWHM values. Interestingly, within a specific energy range, for example, the pure blue emission range (nanocrystal product 3), the minimal FWHM shows a direct linear anticorrelation with decreasing PL peak energy (Figure 3d,e). To understand this behavior, we employed transmission electron microscopy (TEM) on different nanocrystal samples emitting in this region (Figure 3f). We confirm that these are 3ML-thick NPLs. However, their lateral sizes vary from ($5.3 \pm 0.9$) nm to ($20.2 \pm 1.4$) nm (Figure S7, Supporting Information). Larger 3ML NPLs emit at slightly longer wavelengths and possess narrower PL spectra. This could be due to their lateral size significantly exceeding the exciton Bohr radius of $CsPbBr_3$.[5,53] While the NPLs are monodisperse in thickness, they exhibit a minor polydispersity in the lateral dimension, significantly impacting the inhomogeneous broadening of the PL spectrum of laterally smaller NPLs. Alternatively, the ligands might have a pronounced effect on the crystal structure and thereby the energetic band structure as seen for small halide perovskite nanocubes.[58] Regardless of the origin, the smaller the NPLs are laterally, the further the PL spectrum is shifted to higher energy. Therefore, we can exploit the PL peak prediction of the Synthesizer to achieve extremely narrow pure blue emission. We find that a straightforward prediction of the FWHM from a given set of synthesis parameters is possible with the Synthesizer when trained throughout the entire wavelength range, and an accurate prediction of the PL peak wavelength is guaranteed (Figure S8, Supporting Information). This allows for a direct FWHM optimization, either via a synthesis suggestion for the respective emission range of each nanocrystal product or by a targeted prediction aimed at the upper wavelength limit. We find that slightly increasing the Cs/$PbBr_2$ ratio and decreasing the overall concentration in the synthesis yields 3ML NPLs with large lateral sizes that exhibit extremely narrow pure blue spectra with FWHM = 74 meV. To underline the generality of the approach, we also demonstrate the lateral size tuning for the FWHM optimization of 2ML NPLs (nanocrystal product 2, Figure S9, Supporting Information) and 4ML NPLs (nanocrystal product 4, Figure 10, Supporting Information), resulting in the narrowest blue perovskite emission spectra ever reported.[59,60]

Similarly, the size and shape of nanocrystals emitting in the spectral range between 480 and 510 nm (nanocrystal products 5-8) were also analyzed with TEM. Here, images show cuboid particles with excellent size uniformity and dimensions of ($4.3 \pm 0.5$) nm, ($5.4 \pm 0.5$) nm, ($6.3 \pm 0.7$) nm, and ($8.7 \pm 0.8$) nm, respectively (Figure S14, Supporting Information). Since TEM imaging can be ambiguous in distinguishing platelets and cubes, depending on the observed nanocrystal orientation, we also confirm the nanocrystal shape and size with small-angle X-ray scattering (SAXS) in solution (Figure S15, Supporting Information). We note that SAXS indeed hints at a minor anisotropy of $CsPbBr_3$ nanocrystal samples with sky-blue emission (nanocrystal product 5) that is undiscernible in TEM images. Based on these results, the slightly increased FWHM is attributed to the difference in the nanocrystal shape. This is due to inhomogeneous broadening of the PL profiles being affected by size polydispersity in three dimensions for the nanocubes. Compared to similar, isotropic $CsPbBr_3$ nanocrystals, the PL spectra of optimized $CsPbBr_3$ nanocrystals with blue-green and green emission presented in this work are also among the narrowest ever reported.[61–63] Interestingly, there appears to be a material-specific minimal linewidth broadening at room temperature, likely of homogeneous origin, such as exciton-phonon-coupling.[64] Overall, the experimental data collected in this project enable the optimization of individual nanocrystal products due to an understanding of the synthesis and resulting nanocrystal morphology. Obtaining monodisperse samples of large anisotropic NPLs with 5-8ML thickness should further reduce FWHM values throughout the blue-green spectral range. However, this will require a variation of additional parameters in the synthesis protocol, i.e., the reaction temperature, the ligand system, or the usage of still untested antisolvents to promote anisotropic growth.[57,65]

## 2.4. Optimization Through Antisolvent Choice

The data in Figure 3 includes syntheses with different antisolvents, and the question remains how the selection of antisolvent affects the PL peak narrowness of the resulting nanocrystals. As shown in **Figure** 4a, the minimum FWHM achieved for different nanocrystal products varies significantly from one antisolvent to another. Alcohols and toluene yield ensembles of 2ML NPLs, 3ML NPLs, and weakly confined nanocrystals with narrow FWHM, while ensembles of other nanocrystal products only achieve a FWHM of 100–120 meV or above. Very broad PL spectra are likely caused by polydisperse ensembles containing multiple different perovskite nanocrystal products. In contrast, syntheses with CyPen produce $CsPbBr_3$ nanocrystal ensembles with a narrow PL peak at any given wavelength between 470 and 510 nm. To analyze this in detail, we derive a two-dimensional map of the parameter space spanned by the Cs/$PbBr_2$ and as/$PbBr_2$ ratios that indicates the PL peak wavelength for each antisolvent. Notably, the PL peak wavelength mappings correlate strongly with the previous results, as shown in Figure 4b for n-BuOH and CyPen.

In steep-gradient regions, such as between 480 and 500 nm, even a minute variation of the Cs/$PbBr_2$ or as/$PbBr_2$ ratio results in a significant shift of the resulting PL peak, and therefore a different nanocrystal product. Consequently, isolated perovskite nanocrystal ensembles obtained in this region of the parameter space are often polydisperse, exhibiting either severely broadened or multiple PL peaks. The step function of the PL peak wavelength map of n-BuOH is also found for EtOH and i-PrOH, leading to equally polydisperse nanocrystal products in steep-gradient regions between 480 and 500 nm (Figure S11, Supporting Information). In regions with a shallower gradient, a slight variation of $Cs/PbBr_2$ or $as/PbBr_2$ ratio yields an identical nanocrystal product. It thus enables a reproducible synthesis of uniform perovskite nanocrystal ensembles with narrow PL spectra. Estimating the map profile for unknown antisolvents is enabled by the transfer capabilities of the Synthesizer. While the antisolvent independent baseline sets constraints at the limits of the 2D parameter space, the geometric encoding contains an array of structural information about the specific molecule. This allows the model to draw information about gradients, plateaus, and step-function-like features of the PL peak wavelength map from geometrically similar antisolvents in the training data. These geometric similarities, in turn, translate to a similar effect on the NC growth as seen from the consistent, slightly shifted mapping of linear alcohols (Figure 4b; Figure S11a,b, Supporting Information) compared to i-PrOH (Figure S11c, Supporting Information).

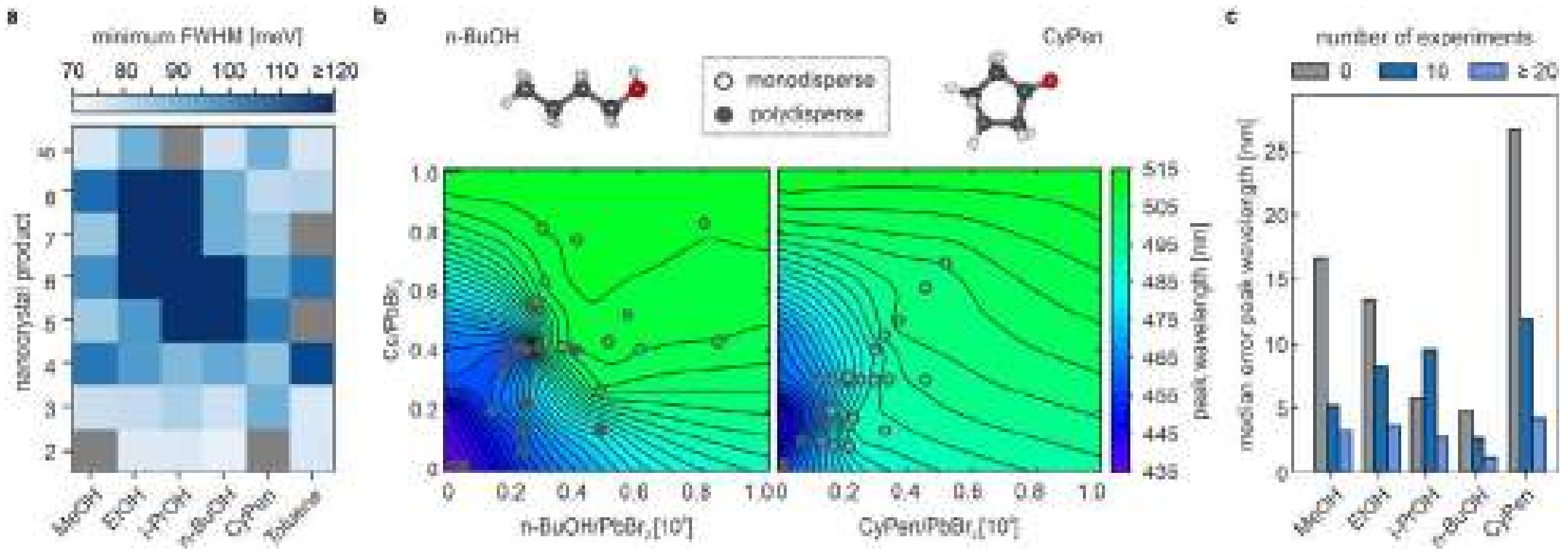

**Figure 4.** FWHM optimization through antisolvent selection. a) A heatmap of minimal FWHM values obtained from syntheses with different antisolvents points to inherent differences in the nanocrystal growth when introducing antisolvents with different molecular geometries. Grey fields indicate no data for the respective product/antisolvent combination. b) Representative contour plots for nanocrystal syntheses with n-BuOH and CyPen reveal the distinct behavior of the PL peak wavelength. In general, regions of steep gradients typically correlate with polydisperse products, as seen for samples with PL peak wavelengths between 480 and 500 nm when synthesized with n-BuOH. In contrast, the contour plot of CyPen exhibits a shallower gradient in the same spectral region, resulting in monodisperse samples with benchmark FWHM values $< 100$ meV. c) Basic molecular transfer gives a rough estimation of the PL peak wavelength for unknown antisolvents (0 experiments) with an accuracy strongly dependent on overall geometric similarity. However, performing 10–20 syntheses is sufficient to reach a prediction accuracy of $<\pm 5$ nm (median error) or $<\pm 6$ nm (mean error).

To verify the validity of this approach, we excluded all syntheses with a specific antisolvent from the data set and trained the Synthesizer on the remaining data. We then asked the Synthesizer to predict the PL peak wavelength for syntheses with the excluded antisolvent and compared the predictions with the experimental results (Figure 4c). Repeated for all tested antisolvents, the initial median error in the PL peak wavelength is around $\pm 15$ nm for MeOH and EtOH, or even as low as $\pm 5$ nm for i-PrOH and n-BuOH. The initial transfer error (0 syntheses) is much higher for CyPen because there are no structurally similar molecules in the data set to draw information from. However, if we incorporate experiments with the chosen antisolvent, simulating a couple of syntheses, the median error rapidly decreases to less than $\pm 10$ nm (10 syntheses), and ultimately to less than $\pm 5$ nm ($\geqslant$ 20 syntheses), regardless of the geometry. The mean transfer errors amount to similar values, as illustrated in Figure S12 (Supporting Information), and the general evolution of PL peak wavelength and FWHM prediction accuracy is included in Figure S13 (Supporting Information). Because the geometric encoding was established prior to resolving any antisolvent-specific trends, the leave-one-antisolvent-out regressions in Figure 4c constitute true transfer tests to unseen chemical spaces. The inclusion of structurally diverse molecules, such as the cyclic ketone cyclopentanone versus the linear alcohols, further underscores the robustness of this validation. We note, however, that expanding the antisolvent set to cover a broader range of molecular motifs would strengthen transferability even further, and this is a focus of our ongoing work.

While the functional group of the antisolvent is crucial for the successful synthesis of $CsPbBr_3$ nanocrystals, knowledge of the geometric similarity factor is advantageous to reduce experimental efforts.[26] It can be exploited for an accelerated screening of new antisolvents. Ultimately, the PL peak narrowness of a targeted nanocrystal product, i.e., a requested emission wavelength, can be optimized through the selection of the antisolvent. Our results show that nanocrystals with narrower emission profiles are obtained with antisolvents that possess a shallower emission wavelength gradient. Here, the Synthesizer can be applied to efficiently select promising antisolvents from a minimal number of syntheses or, in the case of geometrically similar molecules, without any additional data. Accordingly, 2ML, 3ML NPLs, and weakly confined nanocrystals (nanocrystal products 2,3, and $\infty$) are best synthesized with alcohols as antisolvents. All other remaining nanocrystal products 4-8 are best obtained with CyPen (Table S4, Supporting Information). A comparison of relevant antisolvent properties (Table S5, Supporting Information) reveals significant differences between MeOH, EtOH, i-PrOH, n-BuOH, and CyPen. We hypothesize that, unlike alcohol-based antisolvents, where substantial hydrogen-bond donation facilitates rapid ligand desorption[66] and less-controlled, burst-like growth of $CsPbBr_3$ nanocrystals, weaker hydrogen-bonding of CyPen enables slower, more uniform growth in nanocrystal syntheses, regulated by dynamic ligand binding. Moreover, the higher capacity of CyPen for dipolar interactions is expected to improve precursor solubilization, and stronger dispersive interactions with OAm and OAc ligands guarantee sufficient colloidal stability of the growing $CsPbBr_3$ nanocrystals, overall contributing to a narrow nanocrystal size distribution and PL profile. Syntheses without antisolvent require considerably longer reaction times of many hours, limiting practical utility.

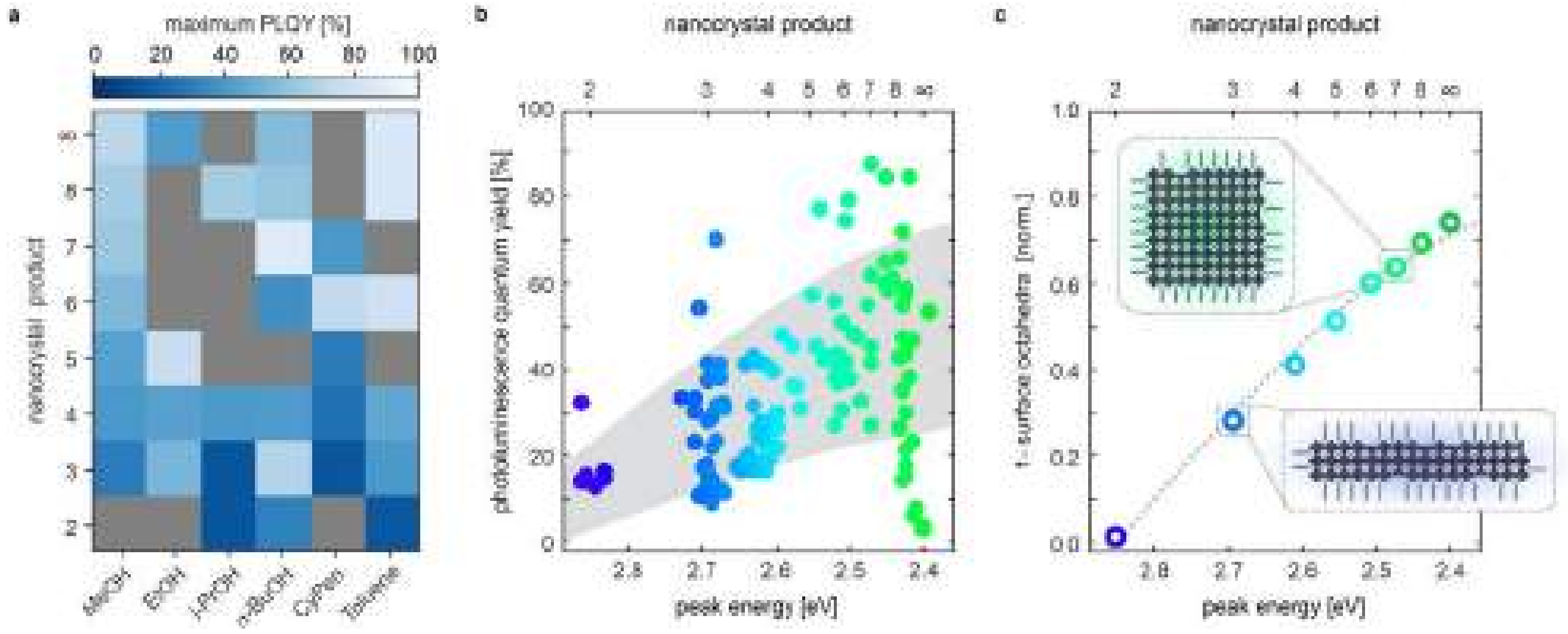

**Figure 5.** PLQY of $CsPbBr_3$ nanocrystals. a) Maximum PLQY of pristine perovskite nanocrystals synthesized with MeOH, EtOH, i-PrOH, n-BuOH, toluene, and CyPen. The PLQY increases with a redshifted PL peak energy of the nanocrystal product for each antisolvent. Grey fields indicate no PLQY data for the respective product and antisolvent combination. b) Photoluminescence quantum yield (PLQY) of pristine perovskite nanocrystals with different PL peak energies, resulting from quantum confinement in up to three dimensions. c) Share of non-surface $PbBr_6$ octahedra in $CsPbBr_3$ nanocrystals for a given PL peak energy and product, calculated based on nanocrystal dimensions determined by TEM and SAXS. The share of non-surface $PbBr_6$ octahedra follows the same trend as PLQY values in b). Insets show approximate dimensions of anisotropic 3ML NPLs and isotropic nanocubes.

### 2.5. Photoluminescence Quantum Yield

With the knowledge that the selection of the antisolvent is crucial for obtaining desired nanocrystal products with narrow PL spectra, we examined whether this can be extended to the PLQY of pristine perovskite nanocrystals (**Figure 5**a). Generally, the PLQY values increase with the size and emission wavelength of the perovskite nanocrystals. This is especially evident for $CsPbBr_3$ nanocrystals synthesized with MeOH and toluene, whereby the former represents the most polar and the latter the least polar antisolvent tested. We confirm these observations by plotting the PLQY of all monodisperse samples in dependence on the PL peak energy (Figure 5b).

On average, the PLQY gradually increases from 15% for deep blue-emitting 2ML NPLs to 60–70% for cube-shaped nanocrystals with greenish emission. Despite the broader distribution of data points, this trend is also well reflected by the minimum and maximum PLQY values. PLQY predictions by the Synthesizer are in good agreement with experimental values, yet also rely on the accurate prediction of the PL peak wavelength (Figure S16, Supporting Information). We theorize that PLQY is independent of antisolvent and instead attribute the trend observed in Figure 5a,b to the size and shape-dependent fraction of surface $PbBr_6$ octahedra in different $CsPbBr_3$ nanocrystal products obtained with this synthesis approach. As discussed before, TEM imaging and SAXS reveal a steady evolution from anisotropic to isotropic shape for $CsPbBr_3$ nanocrystals with PL peak energies between 2.85 and 2.40 eV, i.e., from 2ML NPLs with large lateral sizes and smaller 3ML NPLs to approximately isotropic nanocubes (Figures S14 and S15, Supporting Information). The theoretical share of non-surface $PbBr_6$ octahedra is calculated based on experimentally derived dimensions for each nanocrystal product and depicted in Figure 5c, showing a strong correlation with the determined PLQY in Figure 5a. Together with the linewidth–lateral size relation, these trends constitute general design rules—maximize non-surface octahedra fraction to raise PLQY and increase lateral extent at fixed thickness to minimize inhomogeneous broadening. In highly anisotropic $CsPbBr_3$ NPLs, up to 100% of $PbBr_6$ octahedra are located on the surface, while weakly confined nanocrystals possess merely 20–40% surface octahedra. $CsPbBr_3$ nanocrystals with a higher fraction of surface octahedra likely exhibit more surface defects per volume. We purposely disregarded internal (bulk) defects, as their low densities will render most of the nanocrystals investigated here, with the possible exception of the largest nanocubes synthesized, void of them.[67,68] Here, halide vacancies are the most common type of defects; they promote non-radiative over radiative recombination pathways and thereby result in a lower PLQY for defective nanocrystals.[69,70] The results from numerous syntheses in this project provide substantial statistical evidence, supporting the correlation between surface defects and PLQY as has been suggested for anisotropic perovskite nanocrystals.[15] For weakly confined nanocrystals (nanocrystal product $\infty$), experimental PLQY values deviate more strongly from the expected values based on the share of non-surface $PbBr_6$ octahedra. This may be attributed to an increased likelihood of containing additional bulk defects that also enable non-radiative recombination and lower PLQY values. Moreover, we note that the established two-precursor synthesis approach employs $PbBr_2$ as a single source of Pb and Br ions, inherently generating Br-deficient growth conditions with a Pb/Br ratio of 1:2, compared to the approximate 1:3 stoichiometry in the emissive, 3D $CsPbBr_3$ perovskite phase, or even Br-rich conditions in other three-precursor synthesis approaches.[60,62,71] Nevertheless, slightly Br-deficient syntheses still enable the formation of stable $CsPbBr_3$ perovskite, and resulting surface halide vacancies can be effectively passivated with facile post-synthesis treatments. To verify this, we employed the commonly used enhancement of pristine $CsPbBr_3$ nanocrystal samples with a solution of $PbBr_2$, OAm, and OAc.[39,72] All samples showed remarkably improved PLQY values (Figure S17, Supporting Information) and larger nanocrystal products even approach near-unity values while maintaining the characteristic peak wavelength and narrow emission profile. Overall, the results here show an unprecedented, simultaneous control of emission wavelength and narrow PL profiles, while exhbiting good to excellent quantum yields.[73–75]

### 2.6. Extension to $CsPbI_3$ Nanocrystals

Lastly, we highlight the potential of the Synthesizer for synthesis optimization in other materials by demonstrating the transferability of our approach to a related perovskite system. For this, we synthesized and characterized $CsPbI_3$ nanocrystals in ambient conditions by following a similar procedure of ligand-assisted spontaneous crystallization in non-polar solvents.[76] In this material system, we also varied the molar $Cs/PbI_2$ precursor ratio in the range between 0.0- 1.0 but omitted the subsequent addition of antisolvent to avoid phase transformation to the non-emissive $\delta$-$CsPbI_3$ phase.[77]

These preliminary syntheses produced different $CsPbI_3$ nanocrystal products with tunable orange to deep-red emission between 583-695 nm, as shown by the representative PL spectra in **Figure 6**a,b. Similar to $CsPbBr_3$, the PL peak wavelength of $CsPbI_3$ redshifts with increasing $Cs/PbI_2$ precursor ratio, allowing for reasonable emission control beyond what has been established for other iodide-based perovskite materials.[78] There is a noticeable clustering of the PL peak wavelength (or energy) of the synthesized $CsPbI_3$ nanocrystals around characteristic values, which we assign to nanocrystal products 3, 4, 5, and $\infty$, as defined in Table S6 (Supporting Information). FWHM values of optimized $CsPbI_3$ nanocrystals in Figure 6c,d are narrow, ranging from 82 to 139 meV, with a thickness dependence exhibiting high similarity to the $CsPbBr_3$ results. Accordingly, the narrowest linewidths are obtained for the lowest and highest PL peak energy, i.e., nanocrystal products 3 and $\infty$. These observations suggest that the underlying nanocrystal morphology is similar, implying a shared nanocrystal formation mechanism. Indeed, TEM analysis of representative samples for nanocrystal products 3, 4, and $\infty$—shown in Figure 6e—reveals an anisotropic 3ML, 4ML NPL morphology for orange- and red-emitting samples, whereas deep red-emitting nanocrystals have a cuboid shape. Further optimization is likely achievable via lateral size control, as demonstrated for $CsPbBr_3$ NPLs; however, these $CsPbI_3$ NPLs already satisfy the Rec.2020 standard.[79] Synthesis parameters for optimized $CsPbI_3$ nanocrystals are given in Table S7, Supporting Information.

Even based on a limited data set of 35 syntheses, the Synthesizer regression allows for a precise prediction of the PL peak wavelength with overall $\pm 5$ nm (median error) or $\pm 8$ nm (mean error) accuracy, as confirmed by the LOO regression plot in Figure 6f. This forms an ideal and reliable foundation for the targeted optimization of $CsPbI_3$ nanocrystals concerning peak narrowness and PLQY, employing the Synthesizer to identify ideal synthetic parameters. Beyond halide perovskites, the principle-based design of Synthesizer is readily adaptable to chemically distinct systems, for example, I–III–VI semiconductor quantum dots, where it could accelerate identification of key synthetic parameters and guide optimization.

## 3. Conclusion

In this work, we introduced the Synthesizer, a machine learning-guided framework for optimizing the optical properties of colloidal $CsPbBr_3$ nanocrystals synthesized under ambient conditions. By systematically varying precursor ratios and incorporating a geometric encoding scheme for antisolvent molecules, we achieve nanometer-level precision in tuning PL peak wavelength across the 430–520 nm range—a critical range for color-specific optoelectronic applications. Our methodology further enables predictive control over spectral linewidths (FWHM reduced to 70–100 meV) and PLQY, revealing design principles that link synthesis parameters to surface defect densities. Together, these three properties—color, color purity, and emission efficiency—define the functional performance of perovskite emitters. The values achieved here are among the most finely tuned and reproducible reported to date for blue-to-green perovskite nanocrystals synthesized under ambient conditions. This high accuracy, joint optimization represents a significant advance toward rational synthesis design. In addition, by identifying the $as/PbBr_2$ ratio as a novel and critical tuning parameter alongside the established $Cs/PbBr_2$ ratio, our study provides mechanistic handles that enable a more quantitative discussion of antisolvent-accelerated nanocrystal growth.

Synthesizer also demonstrated robust reproducibility across different experimenters and local conditions (temperature, humidity), yielding nearly identical optical properties. This underscores its practical usability and paves the way for broader implementation by other groups, enabling both reproduction and innovation in nanocrystal design. Unlike autonomous robotic or microfluidic systems, Synthesizer requires no specialized hardware, making ML-guided optimization immediately deployable in typical academic and industrial labs. We therefore view it as a complementary path that broadens access to data-driven materials discovery. Beyond halide perovskites, the Synthesizer offers a generalizable, data-efficient platform for guided synthesis exploration. We demonstrate its adaptability by accurately predicting outcomes for untested antisolvents and for a new material system ($CsPbI_3$). Its flexibility in incorporating additional synthesis variables, such as temperature, ligand composition, and reaction dynamics, positions it as a foundational tool for automated, high-throughput synthesis pipelines. Although the machine learning methods employed are well established, their integration with chemically meaningful encodings and physical synthesis constraints results in a framework that is both practically usable and adaptable to new material systems. While we demonstrate this with $CsPbI_3$, the principle-based design of Synthesizer allows straightforward extension to other nanocrystal families, for example I–III–VI quantum dots, thereby underscoring its broader potential. With publicly available code and datasets, this framework can serve as a starting point for collaborative development and deployment across material classes. Ultimately, we envision the Synthesizer accelerating the targeted optimization of next-generation nanomaterials for renewable energy, photonics, and beyond.

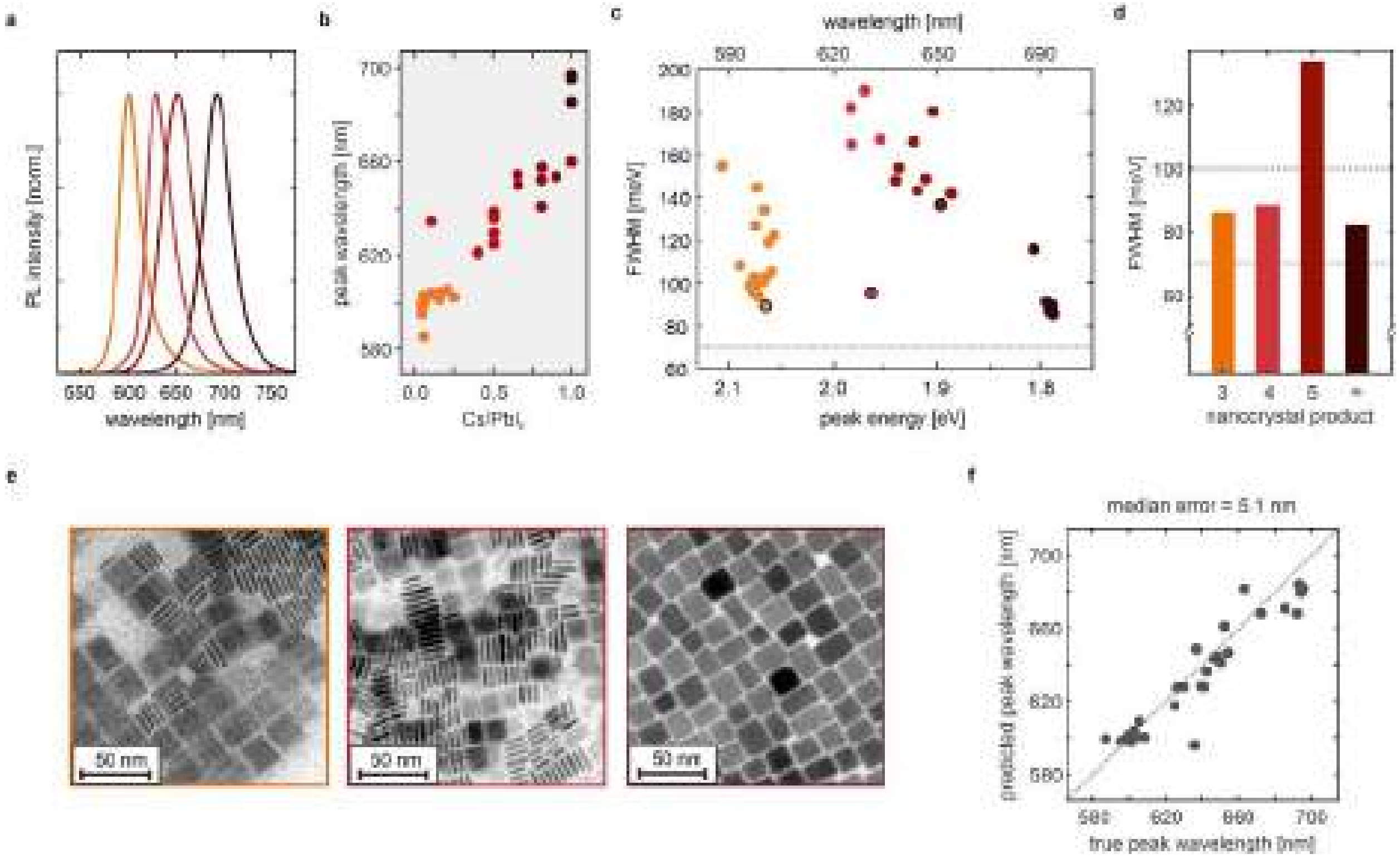

**Figure 6.** Application of the Synthesizer to the synthesis $CsPbI_3$ nanocrystals. a) PL spectra of isolated $CsPbI_3$ nanocrystal ensembles, synthesized by ligand-assisted spontaneous crystallization in nonpolar solvents and ambient conditions. The depicted spectra with PL peak wavelengths at 598, 630, 650, and 695 nm are representative of nanocrystal products 3, 4, 5, and $\infty$. b) Variation of the molar $Cs/PbI_2$ precursor ratio enables the synthesis of $CsPbI_3$ nanocrystals with tunable emission, covering the orange to deep-red spectral range between 583 and 695 nm. c) Distribution of FWHM values concerning the PL peak energy (wavelength). The narrowest PL spectra were observed at the lowest and highest PL peak energies, whereas nanocrystals with intermediate PL peak energies exhibit broader spectra on average. d) Optimized $CsPbI_3$ nanocrystals exhibit narrow PL profiles, with FWHM values between 82 and 139 meV. e) Exemplary TEM images of $CsPbI_3$ nanocrystal products 3, 4, and $\infty$, to which we assign to 3ML, 4ML NPL, and cube-shaped morphologies. Edge lengths amount to $(20.9 \pm 2.4)$ nm, $(24.9 \pm 2.7)$ nm, and $(18.4 \pm 2.7)$ nm, respectively. f) LOO regression plot for the PL peak wavelength prediction of $CsPbI_3$ nanocrystals, based on the molar $Cs/PbI_2$ precursor ratio in the synthesis. Even for a limited data set, a comparison between true and predicted PL peak wavelength yields a low median error of $\pm 5$ nm and a mean error of $\pm 8$ nm, confirming a good prediction accuracy by the Synthesizer.

## 4. Experimental Section

*Cs-Oleate Precursor*: A Cs-oleate precursor (0.02 M) was prepared by dissolving $Cs_2CO_3$ (0.1 mmol, 32.6 mg) in OAc (10 mL) while stirring at 85 °C for up to 3 h until a clear solution was obtained. A higher concentration Cs-oleate precursor (0.2 M) was prepared by dissolving $Cs_2CO_3$ (1.0 mmol, 326 mg) in OAc (10 mL) while stirring at 85 °C for up to 3 h until a clear solution was obtained. Depending on the synthesis parameters, the Cs-oleate precursor was used as prepared or diluted with additional oleic acid to adjust the Cs-oleate concentration as required.

*$PbX_2$ Precursor*: Similarly, the $PbBr_2$ precursor (0.01 M) was prepared by dissolving $PbBr_2$ (0.1 mmol, 36.7 mg) in toluene (9.8 mL), oleic acid, and oleylamine (100 µL each) under stirring at 85 °C for up to 3 h until a clear solution was obtained. A higher concentration $PbBr_2$ precursor (0.1 M) was prepared by dissolving $PbBr_2$ (1.0 mmol, 367 mg) in toluene (8 mL), OAc, and OAm (1 mL each) while stirring at 85 °C for up to three hours until a clear solution was obtained. A $PbI_2$ precursor (0.01 M) was prepared by dissolving $PbI_2$ (0.1 mmol, 46.1 mg) in toluene (9.8 mL), OAc, and OAm (100 µL each) under stirring at 85 °C for up to three hours until a clear solution was obtained. Depending on the synthesis parameters, the $PbX_2$ precursor was used as prepared or diluted with additional toluene to adjust the $PbX_2$ concentration as required. Precursors were stored in ambient conditions.

*Synthesis of $CsPbBr_3$ Nanocrystals*: Syntheses were carried out in ambient conditions (air, 20-40% humidity, $T$ = 20–25 °C). A glass vial was charged with $PbBr_2$ precursor, and Cs-oleate was injected while stirring vigorously. Then, the antisolvent was added after 10–15 s. The reaction mixture was stirred until precipitation of perovskite nanocrystals occurred and was then centrifuged (3 min, 2097 × *g*). The precipitate (P), which contains $CsPbBr_3$ nanocrystals, was redispersed in 1 mL n-hexane and kept for further characterization. The supernatant (S) was discarded if non-emissive and kept for further characterization if emissive. In this case, the perovskite nanocrystals in the supernatant can be precipitated with the addition of 2:1 methyl acetate and isolated by centrifugation (3 min, 2097 × *g*), followed by redispersion in 1 mL of n-hexane. Insoluble byproducts or bulk perovskite material in redispersed samples were removed in an additional centrifugation step (3 min, 2097 × *g*), if necessary.

*Synthesis of $CsPbI_3$ Nanocrystals*: A glass vial was charged with $PbI_2$ precursor, and Cs-oleate was injected while stirring vigorously. The reaction mixture was stirred until perovskite nanocrystal precipitation occurred and then centrifuged (3 min, 15856 × *g*). The supernatant (S) was discarded if non-emissive and kept for further characterization if emissive. The red precipitate (P), which contains $CsPbI_3$ nanocrystals, was redispersed in 1 mL n-hexane and kept for further characterization. Unsoluble byproducts in redispersed samples were removed in a second centrifugation step (3 min, 2097 × g), if necessary.

*Photoluminescence Spectroscopy*: Optical characterization was performed immediately after synthesis and purification. PL spectra of pristine colloidal $CsPbX_3$ nanocrystals were measured with a commercial FluoroMax-4Plus spectrometer equipped with a xenon arc lamp and an F-3031 transmission accessory (HORIBA Scientific). For $CsPbBr_3$ nanocrystals, the excitation wavelength was set to 380 nm, and spectra were recorded in the range between 400 and 600 nm. Absolute PLQY was determined in a Quanta-Phi F-3029 integrating sphere (HORIBA Scientific) with direct excitation. The optical density of the colloidal samples was adjusted to ⩽ 0.1 at the excitation wavelength of 380 nm. For $CsPbI_3$ nanocrystals, the excitation wavelength was set to 480 nm, and spectra were recorded in the range between 500 and 800 nm.

*Transmission Electron Microscopy*: TEM images were recorded on a JEOL JEM-1100 microscope operated at an acceleration voltage of 80 kV. Specimen preparation was carried out by dropcasting 5–10 μL of colloidal perovskite solutions on TEM grids (Electron Microscopy Sciences, Cu with 10/1 nm Formvar/carbon). Nanocrystal structures were drawn using VESTA.[80]

*Data Classification and Analysis*: Subsequent to optical characterization, the PL data were classified based on three criteria: emissivity, purification, and monodispersity. First, PL profiles were analyzed to confirm the presence of a peak with a signal-to-noise ratio (SNR) ⩾ 5:1, comparing maximum PL intensity in the emission region to baseline noise from a non-emissive region. Samples below this threshold were labeled non-emissive (0), otherwise as emissive (1). Second, each sample was labeled based on whether $CsPbBr_3$ nanocrystals were isolated from the supernatant (S) or precipitate (P) following the purification step by centrifugation. Third, PL profiles were assessed using the built-in *PeakAnalyzer* tool of the spectrometer software (FluorEssence V3.8.01, constant baseline, local maximum method). Samples were labelled as monodisperse (1) if they exhibited a single, well-defined peak with FWHM ⩽30 nm, based on practical spectral purity standards for narrowband emission.[45,46] If multiple peaks or excessive peak broadening (FWHM >30 nm) were observed, the sample was classified as polydisperse (0). All assigned labels were added to the central dataset and served as filters in the Synthesizer code to enable adequate data selection.

For data analysis, the PL peak wavelength was extracted as the global maximum of the respective PL spectrum, given in wavelength units. To obtain accurate and comparable FWHM values across the entire wavelength range, PL spectra were converted from wavelength to eV via Jacobian conversion, and the FWHM was determined by performing linear interpolation of the experimental data points.[81]

*Machine Learning*: The machine learning models used in this study (GP regression, Bayesian optimization) are well established; however, our contribution lies in adapting them to a real synthesis space–chemically meaningful, noisy, low-data, and constrained. Domain knowledge, such as antisolvent geometry encodings and synthesis heuristics, was incorporated and validated against physical experimental outcomes.

*Data Selection*: Different data selection requirements were applied to the starting data set, depending on the specific synthesis request. For prediction and optimization of PL peak wavelength, peak narrowness or FWHM, and PLQY, non-emissive samples and polydisperse samples with multiple PL peaks were standardly excluded from the data set. If emissive $CsPbBr_3$ perovskite nanocrystals were found both in the precipitate (P-type) and the supernatant (S-type) of a synthesis, a comparison revealed minor differences in the peak PL wavelength of the $CsPbBr_3$ nanocrystals in each fraction. Therefore, P-type and S-type data were treated separately for PL peak wavelength predictions (Figure 2). For FWHM minimization (Figure 3) and PLQY analysis (Figure 5), both S- and P-type data were included.

*Feature Selection*: The initial data set contained a large number of synthesis parameters, of which only a subset was actually correlated with any given regression target. In general, low-level features such as volumes and concentrations were not very expressive parameters for nanocrystal synthesis. Instead, calculated quantities, such as molar amounts of substance and precursor ratios, defined the chemical reaction processes more accurately. The approach chosen in this work consisted of alternately removing uncorrelated synthesis parameters and calculating high-level features from the remaining parameters to arrive at a small set of expressive and strongly correlated parameters.

*Gaussian Processes*: Based on the high-level synthesis parameters, all target predictions were made using Gaussian Processes implemented through the GPRegression model from the GPy library.[82] This nonparametric, probabilistic type of model did not require any predefined functional form and therefore no initial information about the underlying dependencies or physical mechanisms. Contrary to more complex models, such as neural networks, Gaussian Processes generally exhibited much better performance on small datasets as well as uncertainty awareness, and naturally account for noise in the data. In this case, there was no reason for the system to exhibit variable noise, and therefore, this was accounted for by using a standard noise kernel with a fixed variance and trainable mean. Additionally, the fully trained and optimized models, as well as their kernel and hyperparameters, were highly interpretable and allow visualization of the learned mapping, which can give valuable insights into the underlying chemical and physical processes.

*Gaussian Process Parameters*: The parameters required for the GP model were a kernel, or covariance function, and a mean functional, which fully defined the covariance and consequently the prior in this framework. The kernel acted as a similarity measure between points in parameter space and thus encoded how correlation decays over distance. The mean was defining a logical value around which the predictions loosely fluctuate. In this work, the data exhibited a variety of sharp changes and small, localized features like plateaus and steps. As the estimated function in a Gaussian Process typically reflected the smoothness properties of the chosen kernel, the commonly used RBF (radial basis function) kernel failed to capture these sharp features due to its infinite differentiability. In contrast, the non-differentiable exponential kernel with a sharp decay over distance was particularly well-suited for modeling the step-like behavior observed here. Its standard implementation in the GPy library was used as:

$$k(x, x', \sigma, l) = \sigma^2 \exp\left(-\frac{|x - x'|}{l}\right) \tag{1}$$

with amplitude $\sigma$, length scale $l$ and metric $|x - x'|$. The GPy library offered a choice between an isotropic and anisotropic implementation, where the length scale $l$ was either the same for all dimensions or was optimized independently for each dimension. Here, the isotropic version has shown better performance, possibly because of the reduced number of trainable parameters. The kernel parameters were determined by optimizing the marginal logarithmic likelihood. The mean was chosen as the zero mean, as the one providing the least bias.

*Iterative Optimization*: To find the ideal synthesis parameters, points in a predefined search space, set by the box constraints in Table S1 (Supporting Information) were sampled and evaluated by a set of predictors and assigned a quality score through an objective function. Additionally, the molar ratios $Cs/PbBr_2$ and $as/PbBr_2$ were constrained to a reasonable search space of (0.0,1.0) and $(0.0,10^4)$, respectively. The quality score then informed the next sampling step in a Bayesian framework implemented through the GPyOpt library.[83] Initially, the focus was the acquisition of points that inject the most amount of information into our model. This resulted in data-efficient training and reduced the experimental effort before achieving a well behaving model. This can be realized by sampling points whose prediction exhibited the highest uncertainty and therefore were the most agnostic for the model. Once the overall uncertainty had decreased, the authors were free to sample in areas of promising material property prediction, trusting that the sampled points capture the entire physical space. It must be noted that the objective switch between exploration of points and exploitation of knowledge is gradual. In practice, GP uncertainty estimated guided this balance: early sampling prioritized high-uncertainty regions to improve global model accuracy, while later iterations shifted toward expected improvement in promising regions. This ensured that the resulting predictor was both globally reliable and sample-efficient, rather than narrowly tuned to a single optimum. In practice, acquisition prioritized max-uncertainty candidates early to de-risk extrapolation and reduce overfitting, before shifting to expected-improvement in regions meeting multi-objective constraints (PL peak wavelength, FWHM, PLQY). LOO calibration and transfer errors were reported alongside predictions to quantify decision risk during acquisition.

*Baseline Data*: Data efficiency was crucial when designing a predictor in this framework, where the main challenge lies in constraining the Gaussian Process at the parameter space boundaries, even with sparse data. Specific antisolvent-independent data points at the boundaries were identified on the basis of chemical models and experimental data and were added to every individual data set. Specifically, the experimental no-antisolvent data and extrapolated bulk perovskite limit at $Cs/PbBr_2 = 1.0$ ratio formed the ideal limits for every antisolvent and strongly reduced the necessary data for accurate predictions. They were strictly excluded from the test data for LOO accuracy scores.

## Supporting Information

Supporting Information is available from the Wiley Online Library or from the author.

## Acknowledgements

N. A. H., L. L. and I. K. contributed equally to this work. This project was supported by the European Research Council Horizon 2020 through the ERC Grant Agreement PINNACLE (759744), by the Deutsche Forschungsgemeinschaft (DFG) under Germany's Excellence Strategy EXC 2089/1-390776260 (Excellence Cluster 'e-conversion') and No. 443153421, by the Bavarian State Ministry of Science, Research and Arts through the grant 'Solar Technologies go Hybrid (SolTech)' and by the Bundesministerium für Bildung und Forschung (BMBF) via the project 05K22WMA. Furthermore, the authors acknowledge funding from the ProperPhotoMile project, supported under SOLAR-ERA.NET Cofund 2 by the Spanish Ministry of Science and Education and the AEI under the project PCI2020-112185 and CDTI project number IDI–20210171; the Federal Ministry of Economic Affairs and Energy based on a decision by the German Bundestag (FKZ 03EE1070B, FKZ 03EE1070A); and the Israel Ministry of Energy (220-11-031). SOLAR-ERA.NET is supported by the European Commission within the EU Framework Program for Research and Innovation HORIZON 2020 (Cofund ERA-NET Action, 786483). The project also received financial support from the TUM Innovation Network for Artificial Intelligence-Powered Multifunctional Material Design (ARTEMIS).

Open access funding enabled and organized by Projekt DEAL.

## Conflict of Interest

The authors declare no conflict of interest.

## Data Availability Statement

The code, documentation, and instructions for adaptation to other use cases, as well as the data set for this project, are available from github.com/leoluber/synthesizer.

## Keywords

## 6.3 Utilizing Data-Driven Optimization to Automate the Parametrization of Kinetic Monte Carlo Models

The following publication is reprinted with permission from ref. **?** , *J. Phys. Chem. A* **2023**, *127 (28)*, 5967-5978. Copyright 2023 American Chemical Society (ACS).

ACS Publications
Most Trusted. Most Cited. Most Read.

## Utilizing Data-Driven Optimization to Automate the Parametrization of Kinetic Monte Carlo Models

**Author:** Ioannis Kouroudis, Manuel Gößwein, Alessio Gagliardi

**Publication:** The Journal of Physical Chemistry A

**Publisher:** American Chemical Society

**Date:** Jul 1, 2023

### PERMISSION/LICENSE IS GRANTED FOR YOUR ORDER AT NO CHARGE

This type of permission/license, instead of the standard Terms and Conditions, is sent to you because no fee is being charged for your order. Please note the following:

- Permission is granted for your request in both print and electronic formats, and translations.
- If figures and/or tables were requested, they may be adapted or used in part.
- Please print this page for your records and send a copy of it to your publisher/graduate school.
- Appropriate credit for the requested material should be given as follows: "Reprinted (adapted) with permission from {COMPLETE REFERENCE CITATION}. Copyright {YEAR} American Chemical Society." Insert appropriate information in place of the capitalized words.
- One-time permission is granted only for the use specified in your RightsLink request. No additional uses are granted (such as derivative works or other editions). For any uses, please submit a new request.

If credit is given to another source for the material you requested from RightsLink, permission must be obtained from that source.

# Utilizing Data-Driven Optimization to Automate the Parametrization of Kinetic Monte Carlo Models

*Published as part of The Journal of Physical Chemistry A virtual special issue “Machine Learning in Physical Chemistry Volume 2”.*

Ioannis Kouroudis,[‡] Manuel Gößwein,[*,‡] and Alessio Gagliardi

**ABSTRACT:** Kinetic Monte Carlo (kMC) simulations are a popular tool to investigate the dynamic behavior of stochastic systems. However, one major limitation is their relatively high computational costs. In the last three decades, significant effort has been put into developing methodologies to make kMC more efficient, resulting in an enhanced runtime efficiency. Nevertheless, kMC models remain computationally expensive. This is in particular an issue in complex systems with several unknown input parameters where often most of the simulation time is required for finding a suitable parametrization. A potential route for automating the parametrization of kinetic Monte Carlo models arises from coupling kMC with a data-driven approach. In this work, we equip kinetic Monte Carlo simulations with a feedback loop consisting of Gaussian Processes (GPs) and Bayesian optimization (BO) to enable a systematic and data-efficient input parametrization. We utilize the results from fast-converging kMC simulations to construct a database for training a cheap-to-evaluate surrogate model based on Gaussian processes. Combining the surrogate model with a system-specific acquisition function enables us to apply Bayesian optimization for the guided prediction of suitable input parameters. Thus, the amount of trial simulation runs can be considerably reduced facilitating an efficient utilization of arbitrary kMC models. We showcase the effectiveness of our methodology for a physical process of growing industrial relevance: the space-charge layer formation in solid-state electrolytes as it occurs in all-solid-state batteries. Our data-driven approach requires only 1–2 iterations to reconstruct the input parameters from different baseline simulations within the training data set. Moreover, we show that the methodology is even capable of accurately extrapolating into regions outside the training data set which are computationally expensive for direct kMC simulation. Concluding, we demonstrate the high accuracy of the underlying surrogate model via a full parameter space investigation eventually making the original kMC simulation obsolete.

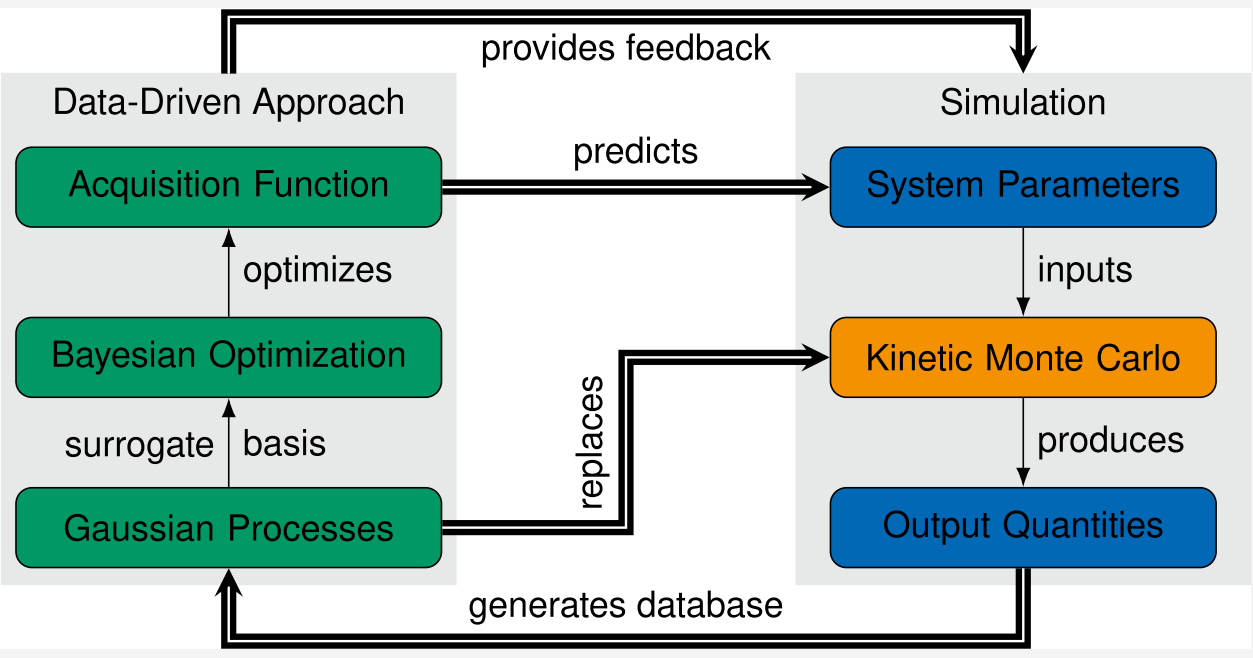

## INTRODUCTION

The term *Monte Carlo method* denotes a variety of different computer-aided algorithms which apply random numbers to obtain a numerical solution for real-world problems. A particular relevant subclass is kinetic Monte Carlo (kMC) simulations. They have been used extensively to model the dynamic behavior of a broad range of nondeterministic processes and systems such as crystal growth,[1,2] vacancy diffusion,[3–5] charge transport in disordered materials,[6–9] catalysis,[10–12] organic solar cells,[13–16] and electrochemical devices.[17–20] The popularity of kMC is due to several favorable intrinsic properties: (1) As a mesoscopic approach, kMC often provides a good trade-off in spatio–temporal resolution. (2) Individual particle-based processes can be included to investigate their time/frequency-dependent behavior. (3) Arbitrarily complex morphologies/geometries can be incorporated without facing potential convergence issues. (4) kMC simulations are no mean-field approximations but inherently discrete and therefore enable to take into account local structural effects and the influence of particle–particle interactions.

However, one major limitation of kMC models is their comparatively high computational costs. Due to the stochastic nature of the kMC algorithm, a sufficient number of independent simulation runs is required to make reliable statements about the average time evolution of output quantities. For stationary quantities, this issue is at least partially alleviated as it is sufficient to perform block-averaging over steady-state configurations of a single simulation run.[14] Another potential computational bottleneck arises from the inclusion of particle−particle interactions as their algorithmic complexity inherently scales as $\mathcal{O}(N^2)$, where $N$ is the number of particles. In the literature, there are numerous different approaches for the efficient treatment of particle−particle interactions ranging from the classical Ewald summation[21,22] with $\mathcal{O}(N^{3/2})$ to more advanced strategies such as the fast multipole method[23,24] with $\mathcal{O}(N)$. Additional improvements in runtime efficiency can be achieved by applying precalculations[14] and local caching schemes.[25] Finally, large computational costs occur in kMC models which feature large time-scale disparities between two or more implemented processes.[26] The kMC algorithm naturally favors the execution of fast processes due to their higher relative probabilities. Consequently, a system with fast processes on time scale $t_f$ and slow processes on time scale $t_s \gg t_f$ requires approximately $t_s/t_f$ kMC steps to sample the slow process only once. The insufficient sampling of slow processes is in particular problematic if they represent the critical transition to obtain certain system properties. The most common approach to bridge time-scale disparities is so-called temporal acceleration schemes.[27−30] In essence, such algorithms define (heuristic) criteria to artificially scale down the transition rates of fast processes to enable a more frequent sampling of the crucial slow processes.

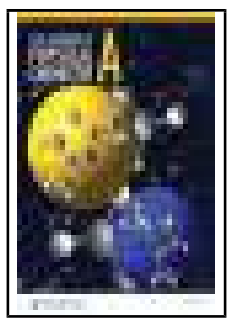

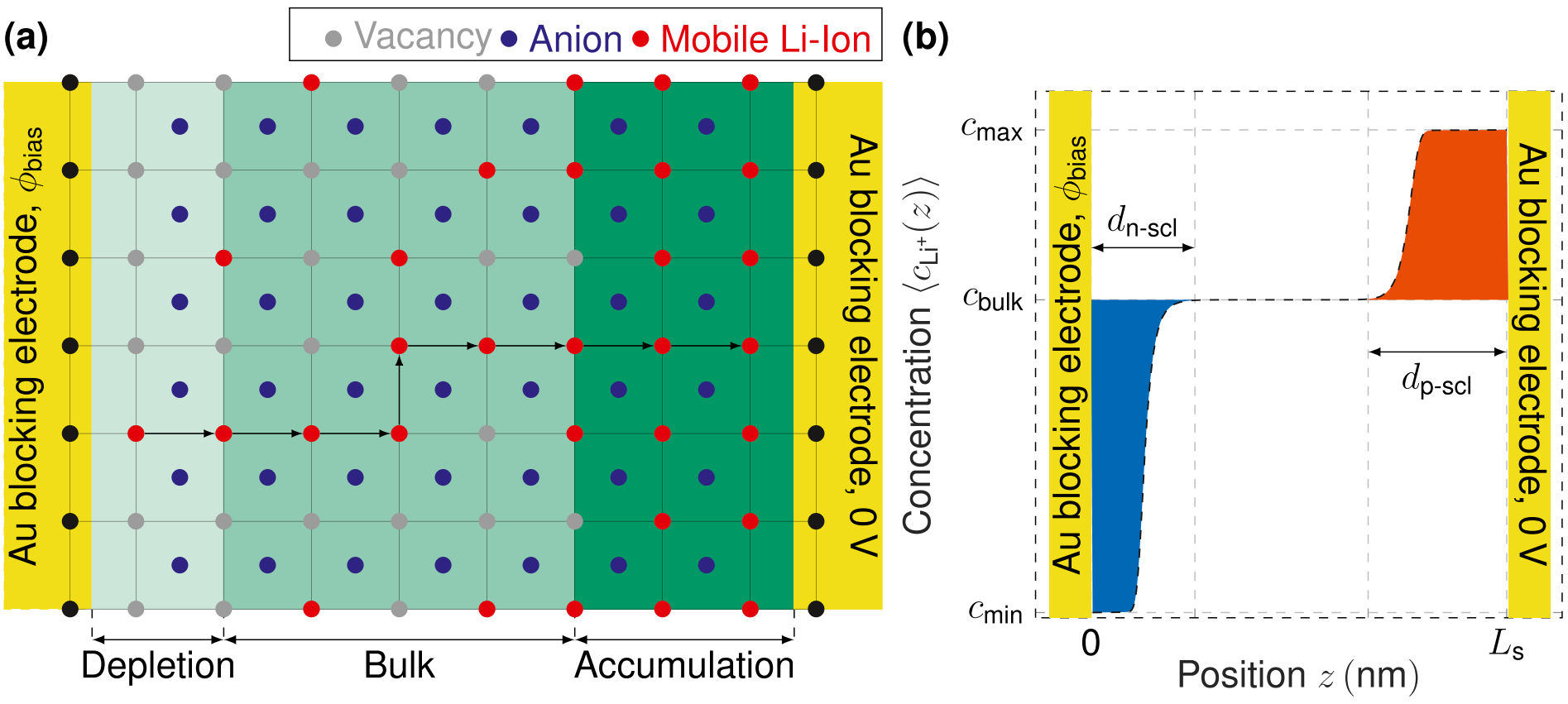

**Figure 1.** (a) Schematic representation of the kMC model for SCL formation in SSEs: Mobile Li ions are migrating toward the blocking electrode with a lower bias potential as indicated by the arrows. The mass transport is described by a thermally activated hopping mechanism between unoccupied vacancies. An immobile anionic background ensures the charge neutrality of the setup. The application of a bias potential, $\phi_{bias}$, eventually leads to the formation of a depletion and accumulation layer at the respective electrodes and a charge-neutral bulk region. (b) Schematic representation of a spatially averaged concentration profile to clarify the physical meaning of all input parameters and output quantities. The thicknesses of the depletion and accumulation are denoted as $d_{n\text{-}scl}$ and $d_{p\text{-}scl}$, respectively.

Despite the aforementioned improvements and optimizations, kMC simulations remain computationally expensive. This is especially an issue when kMC models require systematic input parametrization. In particular, complex systems with several unknown input parameters would highly profit from a data-efficient parametrization scheme. Otherwise, kMC models remain restricted to a basic mechanistic analysis of the system dynamics. Exact reproduction of experimental results, device optimization, and material screening require streamlined guidance in input parameter search to become feasible.

So far, different methodologies have been proposed to parametrize kMC models. The most common choice in the research community is still the straightforward parameter sweep[31,32] supported by a literature review for existing parameters.[33] Other methods automate parametrization via the utilization of a random walk[34,35] or a genetic algorithm such as particle swarm optimization.[36] More advanced approaches are based on replacing the kMC simulation by a corresponding surrogate model. For instance, Sestito et al. applied multiobjective Bayesian optimization (BO) in the context of a dimensionality reduction scheme for kMC diffusion models to calibrate the parameters of a simplified one-dimensional kMC diffusion model.[37] Another surrogate-assisted kinetic Monte Carlo method utilizes Gaussian processes (GPs) to predict the stationary shape in kinetically controlled copper electrodeposition.[38] However, the combination of BO and GPs in terms of a strong, data-driven surrogate model is yet relatively unexplored. It has been proven to be powerful in the field of compositional engineering,[39,40] for high throughput laboratories,[41] for the optimization of quantum cascade detectors,[42] and in kMC models for structural prediction.[43]

In this work, we present an innovative data-driven optimization pipeline to enable an automated parametrization of kinetic Monte Carlo models. Our methodology couples kinetic Monte Carlo simulations with a feedback loop consisting of Gaussian processes and Bayesian optimization, which enables a prediction-guided and data-efficient selection of input parameters. We generate a database from the output of fast-converging kMC simulations to train a cheap-to-evaluate surrogate model based on Gaussian processes. By combining the surrogate model with a system-specific acquisition function, we may apply Bayesian optimization for the systematic prediction of appropriate input parameters. Establishing a data-driven feedback loop considerably reduces the amount of trial simulations required for system parametrization and therefore facilitates an efficient utilization of kMC in particular for complex systems. The effectiveness of our data-driven kMC method is showcased via a process of growing industrial relevance: the formation of space-charge layers in solid-state electrolytes as it can be observed in all-solid-state batteries. Relying on an efficient parametrization framework, we require only 1−2 iterations to accurately reconstruct the input parameters from different baseline simulations within the training data set. Further, we demonstrate that our methodology has remarkable extrapolation capabilities for regions outside the training data set. This feature is particularly relevant when the direct kMC simulation of such regions is computationally expensive. Finally, we perform a full parameter space investigation to emphasize the high accuracy of the underlying surrogate model which eventually may fully replace the original kMC simulation in many practical use cases. We are highly convinced that equipping kMC with a data-driven feedback loop provides a direct pathway for an efficient utilization of kinetic Monte Carlo models independent of the considered system.

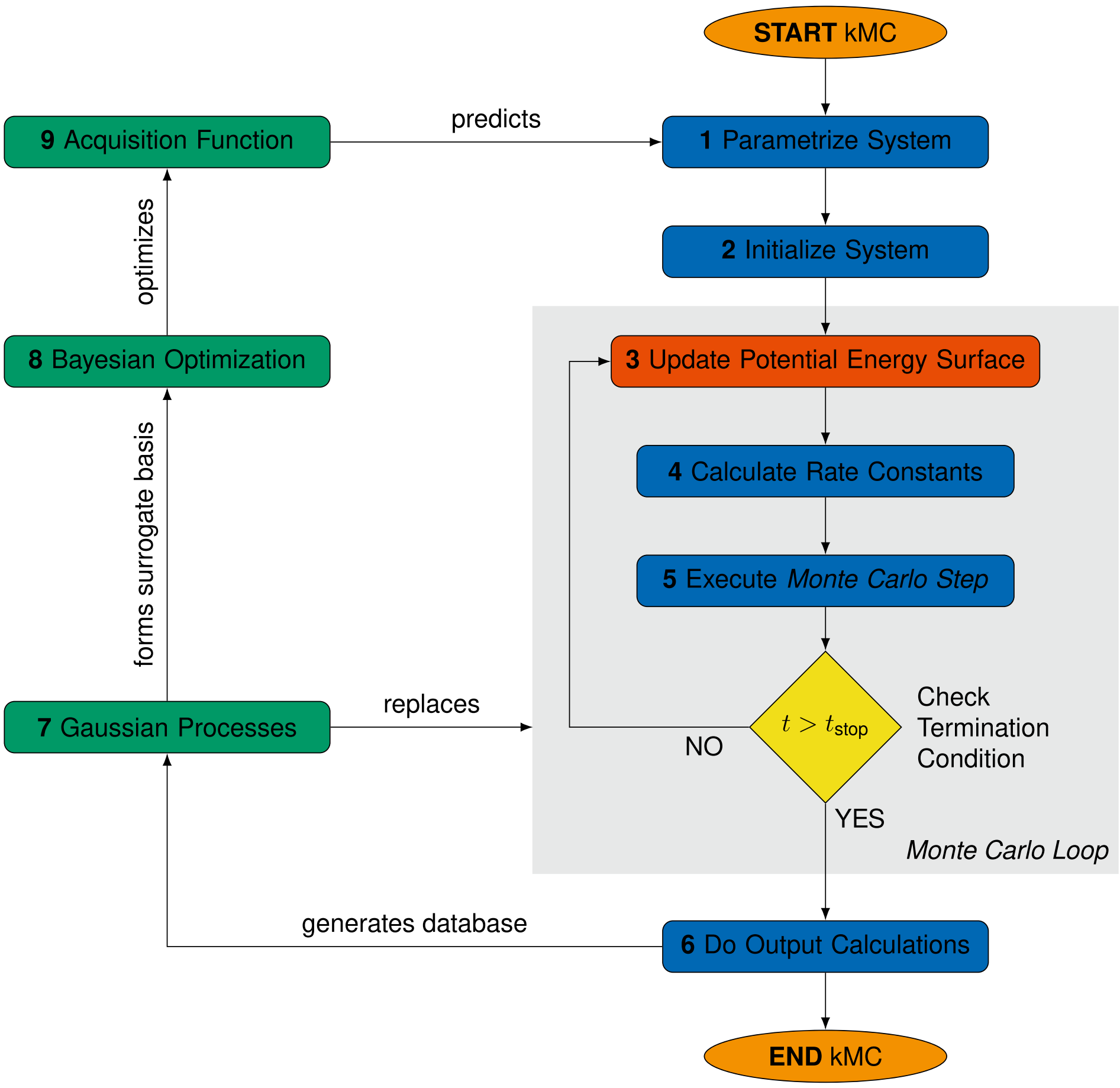

**Figure 2.** Schematic representation of the proposed computational pipeline including the original kinetic Monte Carlo algorithm on the right hand side as well as Gaussian processes and Bayesian optimization on the left hand side. Fast-converging kMC simulations are used to generate a database to train a cheap-to-evaluate surrogate model based on Gaussian processes. The surrogate model and a system-specific acquisition function form the two main components of Bayesian optimization, which is utilized to predict the system parametrization for the next simulation run. Depending on its accuracy the surrogate model may fully replace the original kMC simulation.

## ■ METHODS

To demonstrate the capabilities of our methodology, we consider a physically intuitive process from the field of electrochemistry: the space-charge layer (SCL) formation in solid-state electrolytes (SSEs) under blocking conditions as it occurs in all-solid-state batteries (ASSB). In recent years, ASSBs have gained increasing attention as a promising substitute for traditional Li-ion batteries due to their potentially longer lifespan, higher energy density, and enhanced safety.[44,45] We have recently developed a simple yet predictive kMC model to simulate the mass-transport phenomenon occurring in SSEs under blocking conditions;[46] see Figure 1a for a schematic representation of the simulation setup. The model was able to reproduce the quantitative trends in SCL thicknesses (accumulation and depletion layer) as previously determined by electrochemical impedance spectroscopy[47] and spectroscopic ellipsometry.[48]

First, a compact summary of our kMC model for SCL formation in SSEs is provided to clarify the physical meaning of all input parameters and output quantities. Then, we outline successively the complete computational pipeline of our data-driven kMC approach: (1) the standalone kMC algorithm, (2) Bayesian optimization, and (3) Gaussian processes. Each step of the pipeline is first described in an abstract fashion and subsequently concretized by means of our electrochemical showcase. A flowchart of the complete computational pipeline is illustrated in Figure 2.

**Space-Charge Layer Formation in Solid-State Electrolytes.** In general, the mass transport of Li ions in SSEs can be captured by a thermally activated hopping mechanism between unoccupied vacancies in a crystal lattice.[49,50] The crystal structure itself consists of *immobile* anions, cations, and vacancies as well as *mobile* cations. The kMC simulation only considers the transport of mobile $Li^+$ within a three-dimensional regular grid of vacancies with lattice constant $a_L$; see Figure 1a for a schematic representation. Note that the implemented grid does not resemble the actual morphology of the SSE sample but rather must be regarded as a simple lattice gas model. In this framework, SCL formation is caused by the mere redistribution of mobile Li ions driven by an applied bias potential, $\phi_{\text{bias}}$. Immobile Li ions and their respective counteranions are neglected due to local electrostatic neutrality. Mobile Li ions are electrostatically compensated by a corresponding homogeneous anionic background. The local concentration of mobile cations, $c_{\text{Li}}^{+}(x, y, z)$, including its physical boundary values, strongly impacts the thicknesses of the resulting accumulation and depletion layer. In this context, the model distinguishes three different cases (*cf.* Figure 1b):

1. The *bulk concentration*, $c_{\text{bulk}}$, corresponding to the equilibrium state encountered in an electroneutral lattice where all mobile cations are compensated by their respective immobile anions.
2. The *maximum concentration*, $c_{\text{max}}$, which defines the upper limit of mobile cations in a fully occupied lattice as encountered in the accumulation layer.
3. The *minimum concentration*, $c_{\text{min}}$, which defines the lower limit of mobile cations in a fully depleted lattice as encountered in the depletion layer.

Therefore, $c_{\text{Li}}^{+}(x, y, z)$ may vary between $c_{\text{min}}$ and $c_{\text{max}}$ reaching the equilibrium value $c_{\text{bulk}}$ within the bulk of the SSE. The upper and lower concentration limits determine the degree of asymmetry with respect to accumulation and depletion layer thickness. In the scope of this model, the maximum concentration is imposed by the reciprocal volume of a unit cell, $c_{\text{max}} = a_{\text{L}}^{-3}$, whereas the minimum concentration is naturally set to $c_{\text{min}} = 0$. Analogously to the liquid electrolyte (*cf.* Debye length), the strength of electrostatic screening also impacts the thicknesses of the resulting SCLs. Here, we control the magnitude of this effect by the relative permittivity of the bulk SSE, $\varepsilon_{\text{r}}$. Note that our model does not include spatial variations in permittivity induced by either depletion or accumulation of Li ions. For a detailed discussion of the model, see ref 46.

Overall, our kMC model requires 4 physically consistent input parameters: $c_{\text{bulk}}$, $c_{\text{max}}$, $\varepsilon_{\text{r}}$, and $\phi_{\text{bias}}$. For a given input parametrization, the kMC simulation generates a stationary three-dimensional concentration profile, $c_{\text{Li}}^{+}(x, y, z)$, from which the depletion and accumulation layer thicknesses ($d_{\text{n-scl}}$ and $d_{\text{p-scl}}$, respectively) as well as their ratio, $\mathcal{D} = d_{\text{n-scl}}/d_{\text{p-scl}}$, may be extracted. Additionally, Poisson's equation is utilized to transform $c_{\text{Li}}^{+}(x, y, z)$ into a corresponding potential profile to determine the potential within the bulk of the SSE, denoted as $\phi_{\text{bulk}}$. To ensure comparability between different parametrizations, we rather consider the potential ratio $\mathcal{V} = \phi_{\text{bulk}}/\phi_{\text{bias}}$ than absolute values. A summary of all input parameters and output quantities is presented in Table 1.

**Table 1. Summary of Input Parameters and Output Quantities**

| input parameters | | output quantities | |
| --- | --- | --- | --- |
| $c_{\text{bulk}}$ | bulk concentration | $d_{\text{n-scl}}$ | depletion layer thickness |
| $c_{\text{max}}$ | maximum concentration | $d_{\text{p-scl}}$ | accumulation layer thickness |
| $\varepsilon_{\text{r}}$ | bulk permittivity | $\mathcal{V}$ | potential ratio |
| $\phi_{\text{bias}}$ | bias potential | $\mathcal{D}$ | thickness ratio |

**Kinetic Monte Carlo Method.** The kinetic Monte Carlo method is a numerical algorithm to sequentially propagate a system through different states within its configuration space. Fundamental contributions to the modern kMC algorithm have been made by Bortz et al.[51] and Gillespie.[52,53] In general, the kMC method is based on *coarse-graining* the system dynamics into a set of long-term states $\{i\}$, which are interconnected by discrete transitions. Given an arbitrary initial state $i$, the system may transition into a set of potential final states $\{j\}$. Each transition $i \rightarrow j$ is linked to a transition rate, $k_{ij}$, which is proportional to the relative execution probability, $p_{ij}$, of the underlying physical process

$$p_{ij} = \frac{k_{ij}}{k_{\text{tot}}} = \frac{k_{ij}}{\sum_j k_{ij}} \tag{1}$$

where $k_{\text{tot}}$ is the cumulative transition rate. The transition rates are a subset of the input parameters required by the kMC model. Usually, they are taken from experimental measurements or underlying physical models. The stochastic time evolution of the system is computed in the so-called *Monte Carlo step*. In each simulation step, two uniform random numbers $r_1$, $r_2 \in (0,1)$ are drawn to determine which transition, $\mu$, is executed and how much simulated time, $\tau$, is elapsed before the execution of the transition. In the *n*-fold or direct method as outlined in ref 53, we may use $r_1$ to pick $\mu$ from the set $\{p_{ij}\}$ via

$$\sum_{j=1}^{\mu-1} p_{ij} < r_1 \leq \sum_{j=1}^{\mu} p_{ij} \tag{2}$$

and $r_2$ to calculate a corresponding time step

$$\tau = -\frac{\log(r_2)}{k_{\text{tot}}} \tag{3}$$

Based on (2) and (3), the system state $i \rightarrow j$ and the simulated time $t_i \rightarrow t_j = t_i + \tau$ are updated. To perform the next Monte Carlo step, the transition rates must be recomputed in the new system state. The stochastic time evolution of the investigated system results from repeated execution of the outlined procedure often denoted as the so-called *Monte Carlo loop*. The simulation is terminated when a user-defined condition is fulfilled, *e.g.*, a stationary state is reached or the simulated time exceeds a certain predefined threshold, $t \geq t_{\text{stop}}$.

To simulate the SCL formation in SSEs, the general kMC algorithm has to be adjusted accordingly; see the right hand side of Figure 2 for a detailed flowchart, which results in 6 fundamental steps:

1. *System Parametrization:* Selection of appropriate input parameters to generate given output quantities.
2. *System Initialization:* Generation of a discrete grid with geometrical and physical information (*e.g.*, positions and static energies); population of the grid with mobile $Li^+$ according to $c_{\text{bulk}}$.
3. *Update of the Potential Energy Surface:* Recalculation of Coulomb interactions of each Li ion with all other mobile cations according to current system configuration.
4. *Calculation of Transition Rates:* Computation of the local hopping rates of each Li ion to all unoccupied nearest-neighbor vacancies based on the updated potential energy surface.
5. *Execution of the Monte Carlo Step:* Generation of two uniform random numbers to select an $Li^+$-hopping

transition via (2) and a corresponding time step via (3). Return to **3** if simulated time $t$ is less than steady-state time $t_{\text{stop}}$.

6. *Output Calculation:* Calculation of output quantities (*cf.* Table 1) from the raw tracking data of the kMC simulation.

For the given system, the regular update of the potential energy surface (step **3**) may impose a computational bottleneck. The crucial factor is the number of mobile Li ions, $N$, imposed by the chosen value for $c_{\text{bulk}}$. While the computational effort connected to the recalculation of Coulomb energies can be optimized to $\mathcal{O}(N)$ (*cf.* ref 46), the simulation times for $c_{\text{bulk}} > 10^{19}\ \text{cm}^{-3}$ become practically unfeasible. For $c_{\text{bulk}} \in [10^{17}\ \text{cm}^{-3}, \cdots, 10^{20}\ \text{cm}^{-3}]$, the corresponding linearly increasing simulation times $t_{\text{sim}} \in [1\ \text{h}, \cdots, 1000\ \text{h}]$ can be obtained. Thus, it would be highly desirable to replace simulations with high particle densities by an accurate surrogate model, which has been trained via a data set generated from the output of fast-converging kMC runs.

In the scope of this work, we constructed a data set from the output of 279 kMC simulations from which 153 were conducted in our reference study.[46] Table 2 presents a summary of the input parameters to generate this original data set. From the additional data points, 106 were gained from fast-converging simulations with $c_{\text{bulk}} \leq 4 \times 10^{18}\ \text{cm}^{-3}$ and another 5 for $c_{\text{bulk}} = 1 \times 10^{19}\ \text{cm}^{-3}$. The remaining 15 data points were generated for $c_{\text{bulk}} = 1 \times 10^{20}\ \text{cm}^{-3}$ to assess the extrapolative qualities of the surrogate model.

**Table 2. Summary of the Input Parameters Used to Generate the Original Data Set[a]**

| input parameter | values |
| --- | --- |
| $c_{\text{bulk}}$ ($\text{cm}^{-3}$) | $5 \times 10^{17}$, $3 \times 10^{18}$, $10^{19}$ |
| $c_{\text{max}}$ ($c_{\text{bulk}}$) | 1.25, 1.5, 2 |
| $\varepsilon_{\text{r}}$ | 100, 677, 1400 |
| $\phi_{\text{bias}}$ (V) | 0.05, 0.1, 0.2, 0.25, 0.5, 0.75, 1, 1.5, 2.5, 3.5, 4.5 |

[a] Note that only a subset of the possible parameter permutations was simulated.

**Bayesian Optimization.** In a majority of cases, the parametrization of kMC models relies on a combination of literature review, physical intuition, and brute force (*e.g.*, parameter sweeps). The main goal of this work is to make the process of input parametrization *prediction-guided* via an efficient Bayesian optimization scheme; see step **8** in Figure 2. BO is a global optimization pipeline, which has proven to be both data-efficient and robust in non-covex/concave problems. Considering an arbitrary optimization problem with a costly-to-query target quantity such as time-consuming experimental measurements or computationally expensive *ab initio* simulations, Bayesian optimization is among the most suitable algorithms as it requires only a minimal amount of target querying and may reach a *global* minimum. The two main components of BO are a surrogate model and an acquisition function; see steps **7** and **9** in Figure 2. The surrogate model can be any probabilistic algorithm that provides a prediction and an uncertainty quantification, for instance, Gaussian processes (GPs), deep GPs, or Bayesian neural networks. The acquisition function defines the function that will be directly optimized. It should be as convex/concave as possible, computationally efficient to evaluate and incorporate both the prediction of the original process and the uncertainty of the model on this point. A very intuitive example of an acquisition function is given by the so-called upper confidence bound (UCB)

$$\mathbf{x_{opt}} = \underset{\mathbf{x_{opt}}}{\arg\max}\, \mu(\mathbf{x_{opt}}) + \epsilon\sigma(\mathbf{x_{opt}}) \tag{4}$$

where $\mu$ and $\sigma$ are the predictions for the mean and standard deviation, respectively, of the predictor on the corresponding point $\mathbf{x}_{\text{opt}}$ and $\epsilon$ is a trade-off parameter. The parameter $\epsilon$ is directly linked to the *exploration* and *exploitation* phase of the optimization process. In the beginning of the process, the model does not have enough information about the whole parameter space. Thus, it is more important to acquire observations which improve the model than to optimize the original problem. This initial stage is denoted as exploration and becomes manifest in high values of $\epsilon$. As the model improves progressively, the focus of the optimization process begins to shift on optimal points. This stage is denoted as exploitation and reflected by decreasing values of $\epsilon$. In general, there are numerous potential acquisition functions with different convexity properties and prioritizations. In this work, the so-called expected improvement acquisition function was utilized

$$EI(x) = \mathbb{E} \max(f(\mathbf{x}) - f(\mathbf{x}^{+}),\ 0) \tag{5}$$

where the superscript + denotes the best point so far and the function $f$ is the trained surrogate model based on Gaussian processes. A complete derivation of eq (5) can be found in ref 54 along with resources on additional acquisition functions. For completeness, we note that other acquisition functions such as probability of improvement and UCB were also implemented but yielded inferior results compared to expected improvement.

The generic acquisition function outlined above has to be modified to match with the requirements of the investigated electrochemical process. Our goal is to reconstruct the depletion layer thickness as a function of the applied bias potential, that is, $d_{\text{n-scl}}(\phi_{\text{bias}})$. For this purpose, we define the objective function

$$\mu_{\text{obj}} = -\frac{1}{N_{\phi_{\text{bias}}}} \sum_{\phi_{\text{bias}}} \frac{|d^{*}_{\text{n-scl}}(\phi_{\text{bias}}) - d_{\text{n-scl}}(\phi_{\text{bias}})|}{d_{\text{n-scl}}(\phi_{\text{bias}})} \tag{6}$$

where the superscript * denotes the mean of the predicted values and $N_{\phi_{\text{bias}}}$ is the number of investigated potential points. In principle, we are considering a minimization problem, as we wish to minimize the distance between the predicted values and a baseline. However, in the context of Bayesian optimization, it is more intuitive to reformulate the task as a maximization problem indicated by the negative sign in (6). The corresponding standard deviation is given by

$$\sigma_{\text{obj}} = \frac{1}{N_{\phi_{\text{bias}}}} \sum_{\phi_{\text{bias}}} \frac{\sigma(\phi_{\text{bias}})}{d_{\text{n-scl}}(\phi_{\text{bias}})} \tag{7}$$

where $\sigma(\phi_{\text{bias}})$ corresponds to the standard deviation of a prediction with respect to a specific value of $\phi_{\text{bias}}$. The final form of the acquisition function can be constructed by combining (6) and (7) with (5)

$$EI = \begin{cases} (f_{\text{obj}}(\mathbf{x}) - f(\mathbf{x}^+) - \xi)\Phi(\mathbf{Z}) & \text{if} \quad \sigma_{\text{obj}}(\mathbf{x}) \geq 0 \\ \quad + \sigma_{\text{obj}}(\mathbf{x})(\mathbf{Z}) & \\ 0 & \text{if} \quad \sigma_{\text{obj}}(\mathbf{x}) = 0 \end{cases} \tag{8}$$

where

$$f(x) = \begin{cases} \dfrac{f_{\text{obj}}(\mathbf{x}) - f(\mathbf{x}^+) - \xi}{\sigma_{\text{obj}}(\mathbf{x})} & \text{if} \quad \sigma_{\text{obj}}(\mathbf{x}) \geq 0 \\ 0 & \text{if} \quad \sigma_{\text{obj}}(\mathbf{x}) = 0 \end{cases} \tag{9}$$

with $\phi$ and $\Phi$ denoting the probability and the cumulative distribution functions, respectively. The optimization of the acquisition function is accomplished by generating 100 000 random points and selecting those which maximizes the acquisition function. To further ensure accuracy and efficiency, the values of these random points were constrained through physical intuition. The trade-off factor was initially set to 1 and gradually decreased. Note that this procedure is orders of magnitude faster than a kMC simulation and, thus, even high numbers of points can be processed in a few seconds on a single core.

**Gaussian Processes.** As outlined above, Bayesian optimization requires a robust and computationally efficient surrogate model. In the scope of this work, we selected Gaussian processes—a data-driven stochastic prediction algorithm that models predictions as Gaussian distributions whose parameters are determined by the distance to already measured samples. Therefore, the algorithm inherently provides an uncertainty quantification for its predictions, which can be crucial in applications with small data sets. Gaussian processes rely on the fundamental assumption that a true process $\mathbf{y}$ can be modeled by a model $\mathbf{f}$ on a set of points $\mathbf{X}$ using a multivariate Gaussian distribution centered around zero, denoted as the so-called prior distribution

$$\mathbf{f}|\mathbf{X} \sim \mathcal{N}(0, \mathbf{K}_{\mathbf{x},\mathbf{x}}) \tag{10}$$

where $\mathbf{K}_{\mathbf{x},\mathbf{x}}$ is the covariance matrix which encodes the correlation between two points and is defined by a user-chosen kernel function. Additionally, the likelihood of the observations given by the model can be represented as a noisy normal distribution around the model predictions

$$\mathbf{y}|\mathbf{f} \sim \mathcal{N}(\mathbf{f}, \boldsymbol{\sigma}^2 I) \tag{11}$$

Equations (10) and (11) can be manipulated to create the so-called posterior distribution, which will be used for prediction and is given by

$$P(\theta|\mathbf{D}) = \frac{P(\mathbf{D}|\theta)P(\theta)}{P(\mathbf{D})} \tag{12}$$

where $\mathbf{D}$ corresponds to the acquired observations and $\theta$ denotes the model parameters. Solving the above process analytically yields

$$\boldsymbol{\mu}_{x^*} = \mathbf{K}^{-1}_{\mathbf{x}^*,\mathbf{x}[K_{x,x}+\sigma^2 I]}\mathbf{y} \tag{13a}$$

$$\boldsymbol{\sigma}_{\mathbf{x}^{*2}} = \mathbf{K}_{\mathbf{x}^*,\mathbf{x}^*} - \mathbf{K}^{-1}_{\mathbf{x}^*,\mathbf{x}[K_{x,x}+\sigma^2 I]}\mathbf{K}_{\mathbf{x},\mathbf{x}^*} \tag{13b}$$

where the points for prediction and training are denoted with and without the superscript *, respectively. One crucial aspect is given by the parameter values, $\theta$, of the kernel function $\mathbf{K}$. In principle, the prior distribution must be defined in such a way that it is uncorrelated with the observations. However, in practice, better results are achieved if the kernel parameters are chosen to maximize the log marginal likelihood (LML)

$$\begin{aligned} \log p(\mathbf{y}|\mathbf{X}, \boldsymbol{\theta}) = -\frac{1}{2}\mathbf{y}^T \Big[ \mathbf{K}_{\mathbf{x},\mathbf{x}} + \boldsymbol{\sigma}^2\mathbf{I}]^{-1}\mathbf{y} - \frac{1}{2} \\ \log[\mathbf{K}_{\mathbf{x},\mathbf{x}} + \boldsymbol{\sigma}^2\mathbf{I}] - \frac{N}{2}\log(2\pi\Big) \end{aligned} \tag{14}$$

for a given number of points $N$. Here, the first term captures the quality of the model fit, the second term indicates that complex models are less probable, and the third term expresses that points become less probable in larger data sets. In essence, the LML maximization attempts to define the simplest model that describes the observations. Note that a complete mathematical analysis of Gaussian processes and their derivation is beyond the scope of this work. A comprehensive description can be found in ref 55.

In this work, the kernel was the sum of two multilayer perceptron (MLP) kernels[56] whose parameters were trained by maximizing the LML. Note that the kernel itself is *not* a neural network. However, it has been shown that—under certain conditions—certain covariance functions can cause the GPs to converge to the limit of a neural network with an infinite number of layers. Our particular implementation of the kernel mimicks rectified linear activations (ReLU), but the method family is not limited to it. Unfortunately, the detailed theory of the method is beyond the scope this paper. A complete treatment can be found in a pertinent literature;[56] further publications covering the topic are given by refs 57−60. There is no immediate reason to assume that this kernel outperforms other kernel functions such as the radial basis kernel (RBF). Nevertheless, trial and error showed that in this problem the results were superior both in accuracy and physicality of results.

## RESULTS AND DISCUSSION

If not stated otherwise, we evaluate the effectiveness of our data-driven kMC method exemplarily by optimizing for the thickness of the depletion layer, $d_{\text{n-scl}}$, as it is a crucial quantity for ASSB performance. First, we demonstrate the importance of data preprocessing for the predictor quality. Then, we analyze the data efficiency of our approach by discussing the evolution of the mean and median relative error as a function of the training sample number. Subsequently, we consider different scenarios of *inverse problem solution*, and specifically, we utilize our method to reconstruct the input parameters from different baseline simulations inside *and* outside of the training data set. By accurately solving the inverse problem outside of the training data set, we showcase the remarkable and computationally inexpensive extrapolation capabilities of our data-driven optimization approach. With the accuracy and efficiency of the method proven, we proceed by performing a full parameter space investigation of different output quantities for a wide range of $c_{\text{bulk}}$ and $c_{\text{max}}$. The results of the parameter space investigation clearly indicate that expensive kMC simulations can be replaced readily by a cheap-to-evaluate surrogate model based on Gaussian processes. Concluding, we outline potential routes for future improvements.

**Data Preprocessing.** To emphasize the importance of data preprocessing, we first analyze the effect of target normalization on the predictor quality; see Figure 3. It is important to note that *input* normalization is necessarily required as an un-normalized input result in nonpositive definite covariance matrices. Apparently, un-normalized target data induce a strongly underperforming predictor; see Figure 3a. The large range of output values causes the gradients to take vastly different values, which in turn skews the actual error. As a direct consequence, the algorithm implicitly prioritizes certain ranges over others. This effect can be mitigated by normalizing the target data. A straightforward solution is a simple min−max normalization to constrain all target values between 0 and 1. The normalization of target quantities results in excellent predictor accuracy which becomes manifest in almost vanishing error characteristics; see Figure 3b.

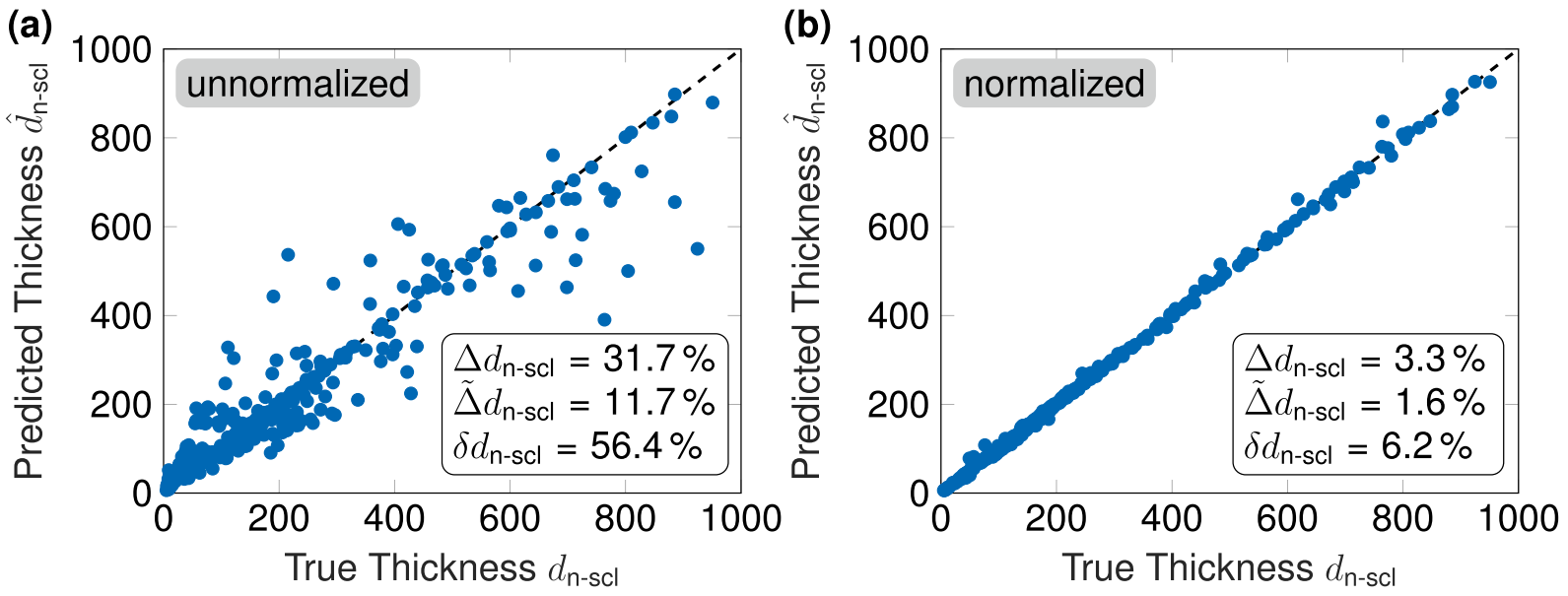

**Figure 3.** Effect of target normalization on the predictor quality: (a) un-normalized and (b) normalized target quantities. All predictions were generated by a 270-fold validation to guarantee a high predictor quality. Strong deviations from $x = y$ indicate a diminishing predictor quality. The insets quantify the mean relative error $\Delta d_{\text{n-scl}}$, the median relative error $\tilde{\Delta} d_{\text{n-scl}}$, and the relative standard deviation $\delta d_{\text{n-scl}}$ with respect to the full data set.

**Data Efficiency.** A high predictor quality is ultimately only a necessary criterion for the effectiveness of any data-driven approach. Simultaneously, we require that high predictor accuracy comes along with sufficiently high data efficiency. Therefore, it is crucial to increase the impact of every newly added point to the data set. For instance, in the current system, the effect of the applied bias potential, $\phi_{\text{bias}}$, is almost trivially learned by the algorithm. Consequently, we can considerably reduce the data load by undersampling $\phi_{\text{bias}}$. As a matter of fact, this strategy leads to a significant increase of the predictor accuracy over the naive sampling; see Table 3. Apparently, changes in the other input parameters ($c_{\text{bulk}}$, $c_{\text{max}}$, and $\varepsilon_{\text{r}}$) have a more complex effect on the depletion layer thickness (*e.g.*, linear vs nonlinear behavior). Thus, a more efficient algorithm training can be achieved by putting the focus of data acquisition on the latter input parameters. As an additional metric for the model quality, we calculated the so-called model calibration; see Table 3. The calibration of a model shows how many predicted points fall within $2\sigma$ of the true value. Fewer than 95% of the test points falling within this credible interval is a sign of overfitting or overconfident predictions. Vice versa, more than 95% of the test points falling within the $2\sigma$ interval is a sign of underconfident predictions. The model calibration strongly supports our previous statement that undersampling $\phi_{\text{bias}}$ leads to an increase in predictor quality and a simultaneous decrease in data load.

**Table 3. Comparison of Full and Refined Potential Exploration in Terms of the Relative Mean and Median Errors as well as Model Calibration $\Delta d_{\text{n-scl}}$, $\tilde{\Delta} d_{\text{n-scl}}$, and $\Delta_{95}\, d_{\text{n-scl}}$, Respectively, for Different Training Sample Numbers $N_{\text{s}}$[a]**

| | full exploration (naive sampling) | | | refined exploration (undersampling) | | |
|---|---|---|---|---|---|---|
| $N_{\text{s}}$ | $\Delta d_{\text{n-scl}}$ (%) | $\tilde{\Delta} d_{\text{n-scl}}$ (%) | $\Delta_{95}\, d_{\text{n-scl}}$ (%) | $\Delta d_{\text{n-scl}}$ (%) | $\tilde{\Delta} d_{\text{n-scl}}$ (%) | $\Delta_{95} d_{\text{n-scl}}$ (%) |
| 10 | 198.35 | 53.24 | 40.86 | 164.61 | 49.23 | 80.93 |
| 20 | 121.10 | 41.85 | 55.55 | 80.58 | 40.23 | 87.41 |
| 50 | 76.74 | 22.74 | 84.22 | 27.07 | 11.84 | 89.2 |
| 70 | 42.21 | 16.53 | 86.73 | 12.26 | 5.8 | 91.37 |
| 100 | 33.5 | 11.25 | 91.75 | 9.35 | 4.35 | 94.24 |
| 150 | 19.12 | 7.21 | 90.68 | 5.71 | 2.81 | 96.01 |
| 200 | 17.55 | 4.99 | 92.11 | 4.95 | 2.36 | 96.04 |
| 250 | 12.83 | 4.15 | 93.18 | 3.84 | 1.77 | 96.4 |

[a] Both evaluations were performed multiple times with different random splits to generate a realistic view of accuracy.

To further rationalize the data efficiency of our methodology, we analyze the mean and median relative errors $\Delta d_{\text{n-scl}}$, and $\tilde{\Delta} d_{\text{n-scl}}$, respectively, as a function of the training sample number $N_{\text{s}}$; see Figure 4. The full error progression in Figure 4a illustrates that $\Delta d_{\text{n-scl}}$ exhibits strong fluctuations for $N_{\text{s}} \leq 50$ (up to over 300%), whereas $\tilde{\Delta} d_{\text{n-scl}}$ steadily decreases in the same region. From a practical point of view, it is of high relevance to know for which amount of training samples the relative error falls below a certain predefined threshold, *e.g.*, 10%, as illustrated in Figure 4b. In the present study, the median and mean relative errors remain consistently below 10% for only 50 and 100 training samples, respectively. Remarkably, the original data set as generated in ref 46 would have been sufficient to achieve the given level of accuracy. Further, please note that the presented errors relate to the *entire* parameter space, that is, constraining the investigation to a smaller parameter subset would have decreased the number of required training samples even more.

**Inverse Problem Solution.** With the predictor quality and data efficiency proven, we may proceed our analysis by considering different scenarios of so-called inverse problem solution. In general, an inverse problem describes the process of reconstructing system input from observed output. We may transfer this universal concept to the present case study by recovering a set of input parameters ($c_{\text{bulk}}$, $c_{\text{max}}$, $\varepsilon_{\text{r}}$) from a given output quantity (*e.g.*, $d_{\text{n-scl}}$). In the following, we will demonstrate the capabilities of our pipeline by reconstructing suitable input parameters for three different baseline simulations of $d_{\text{n-scl}}$. For the first two test cases, the input parameters of the baseline were chosen to reside inside the training set. On the other hand, the baseline for the third test case was generated with input parameters *outside* the training set. We show that for all three test cases, the algorithm accurately and efficiently reproduces the baseline for the complete range of potential values. For all three test cases, the baseline values were removed from the data set to avoid biasing the pipeline.

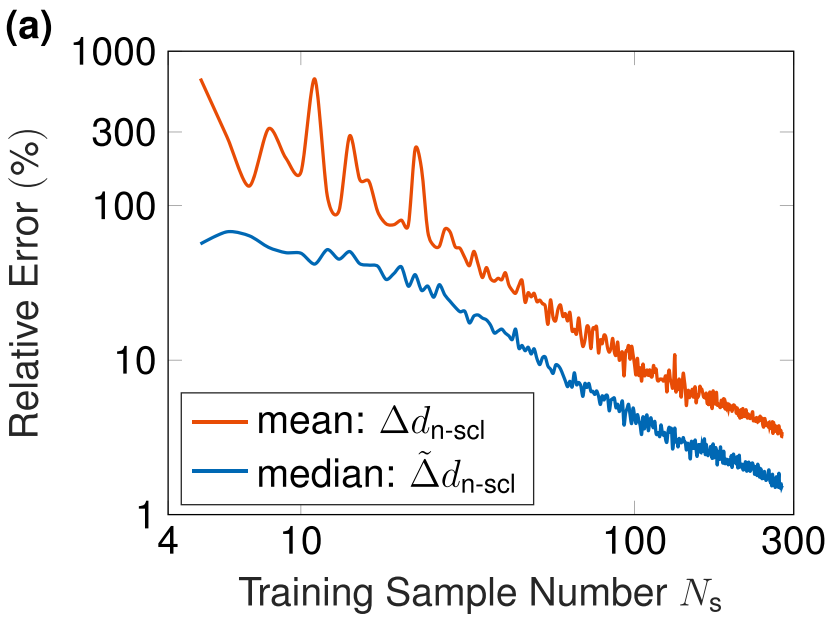

**Figure 4.** Mean and median relative errors $\Delta d_{\text{n-scl}}$ and $\tilde{\Delta} d_{\text{n-scl}}$, respectively, as a function of the training sample number $N_s$: (a) full error progression on a log−log scale and (b) the threshold region for which both errors fall below 10%. The median and mean relative errors require only 50 and 100 training samples, respectively, to remain consistently below the threshold of 10%.

*Fitting Inside the Training Set.* First, we showcase the validity of our method by reconstructing the reference parametrization determined in ref 46 via a heuristic parameter sweep; see the first row in Table 4 for a parameter comparison and Figure 5a for the corresponding $d_{\text{n-scl}}(\phi_{\text{bias}})$ profiles. In this scenario, the model was trained on the full data set of 279 points. Without any human intuition, we require only 2 prediction-guided iterations to obtain perfectly overlapping $d_{\text{n-scl}}(\phi_{\text{bias}})$ profiles, which are quantified by an average relative deviation of approximately of 1%.

**Table 4. Comparison of Parametrizations for the Baseline and the Prediction-Guided Simulation Runs Denoted as B|$n$ = 0 and P|$n$ = $x$ with $x$ = 1, 2, Respectively**[a]

| input parameter | baseline (B\|$n$ = 0) | prediction (P\|$n$ = 2) | rel. deviation $\langle \Delta d_{\text{n-scl}} \rangle$ (%) |
| --- | --- | --- | --- |
| $c_{\text{bulk}}$ ($cm^{-3}$) | $4.5 \times 10^{18}$ | $2.9 \times 10^{18}$ | |
| $c_{\text{max}}$ ($c_{\text{bulk}}$) | 1.54 | 1.62 | 1.05 |
| $\varepsilon_r$ | 677 | 695 | |
| input parameter | baseline (B\|$n$ = 0) | prediction (P\|$n$ = 1) | rel. deviation $\Delta d_{\text{n-scl}}$ (%) |
| $c_{\text{bulk}}$ ($cm^{-3}$) | $2 \times 10^{18}$ | $3 \times 10^{18}$ | |
| $c_{\text{max}}$ ($c_{\text{bulk}}$) | 2 | 2.13 | 0.83 |
| $\varepsilon_r$ | 400 | 593 | |
| input parameter | baseline (B\|$n$ = 0) | prediction (P\|$n$ = 1) | rel. deviation $\Delta d_{\text{n-scl}}$ (%) |
| $c_{\text{bulk}}$ ($cm^{-3}$) | $1 \times 10^{20}$ | $1.15 \times 10^{20}$ | |
| $c_{\text{max}}$ ($c_{\text{bulk}}$) | 1.25 | 1.6 | 4.59 |
| $\varepsilon_r$ | 50 | 49 | |

[a] The first two rows correspond to baseline fitting inside the full and reduced training data set (*cf.* Figure 5a,b, respectively), whereas the third row corresponds to baseline fitting outside the reduced training data set (*cf.* Figure 5c). $\langle \Delta d_{\text{n-scl}} \rangle$ denotes the average relative deviation of the potential-dependent mean values of $\Delta d_{\text{n-scl}}$.

Next, we demonstrate the strength of our data-driven pipeline by training the model on a subset of the complete data set, specifically only 165 of 279 data points and $c_{\text{bulk}} \leq 3 \times 10^{18}$ $cm^{-3}$. Here, low values of $c_{\text{bulk}}$ guarantee that the data set was generated solely from *fast-converging* kMC runs. Further, we apply the sparse potential sampling method as outlined in the previous section about data efficiency. To test the reduced data set, we generated an artificial baseline with a parametrization summarized in the second row of Table 4. After only one round of optimization, baseline and prediction-guided $d_{\text{n-scl}}(\phi_{\text{bias}})$ profiles perfectly match; see Figure 5b. These findings underline that meaningful results can be obtained from quick and strategic sampling. The simulation results for baseline fitting inside the full and reduced training data set are summarized in Tables S1 and S2 in the Supporting Information, respectively.

*Fitting Outside the Training Set.* The results from baseline fitting within the training data set prove the effectiveness and validity of our methodology. However, the crucial feature of our data-driven methodology is its capability to accurately extrapolate into regions outside of the training data set. In the present case study, we selected a corresponding baseline with a very large particle density, $c_{\text{bulk}} = 10^{20}$ $cm^{-3}$; see third row in Table 4 for the full parametrization. This results in a simulation setup containing several thousand mobile Li ions (≈8000).

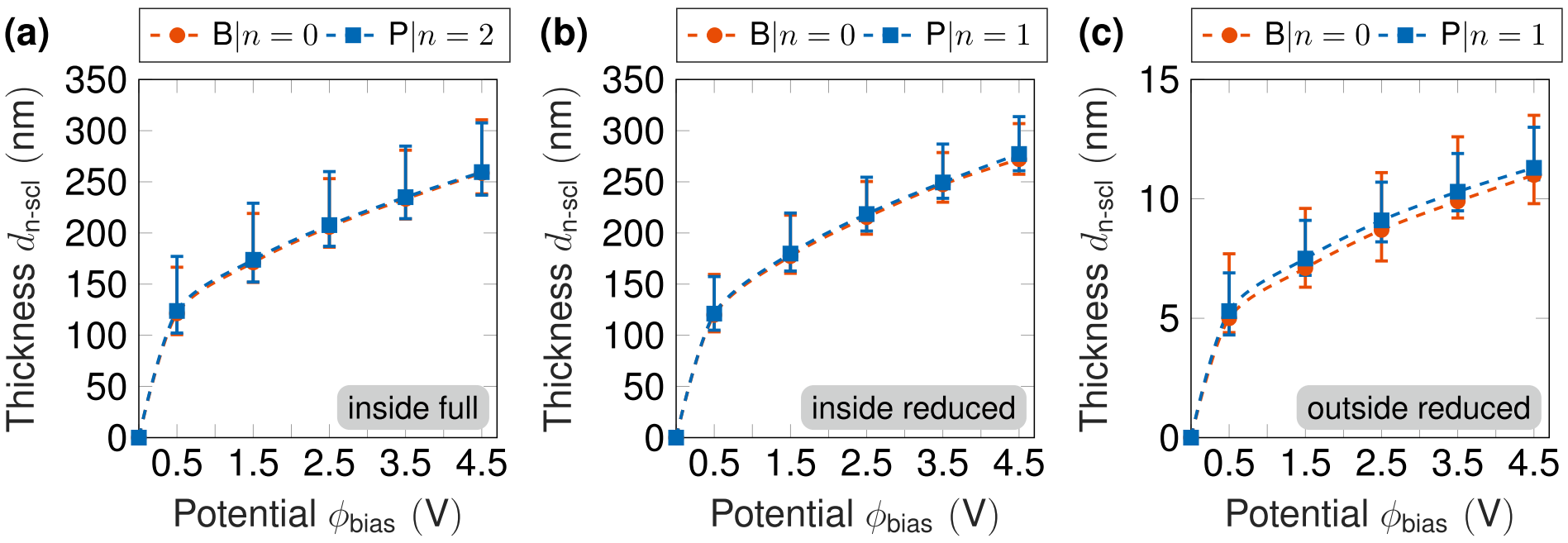

**Figure 5.** Results of baseline fitting (a) inside the full training data set, (b) inside the reduced training data set, and (c) *outside* the reduced training data set. In each case, we obtain perfect overlap with respect to the calculated error bars after a maximum of 2 iterations. B|$n$ = 0 corresponds to the baseline simulations, whereas P|$n$ = $x$ with $x$ = 1, 2 denotes the first/second iteration of the prediction-guided simulation runs, respectively.

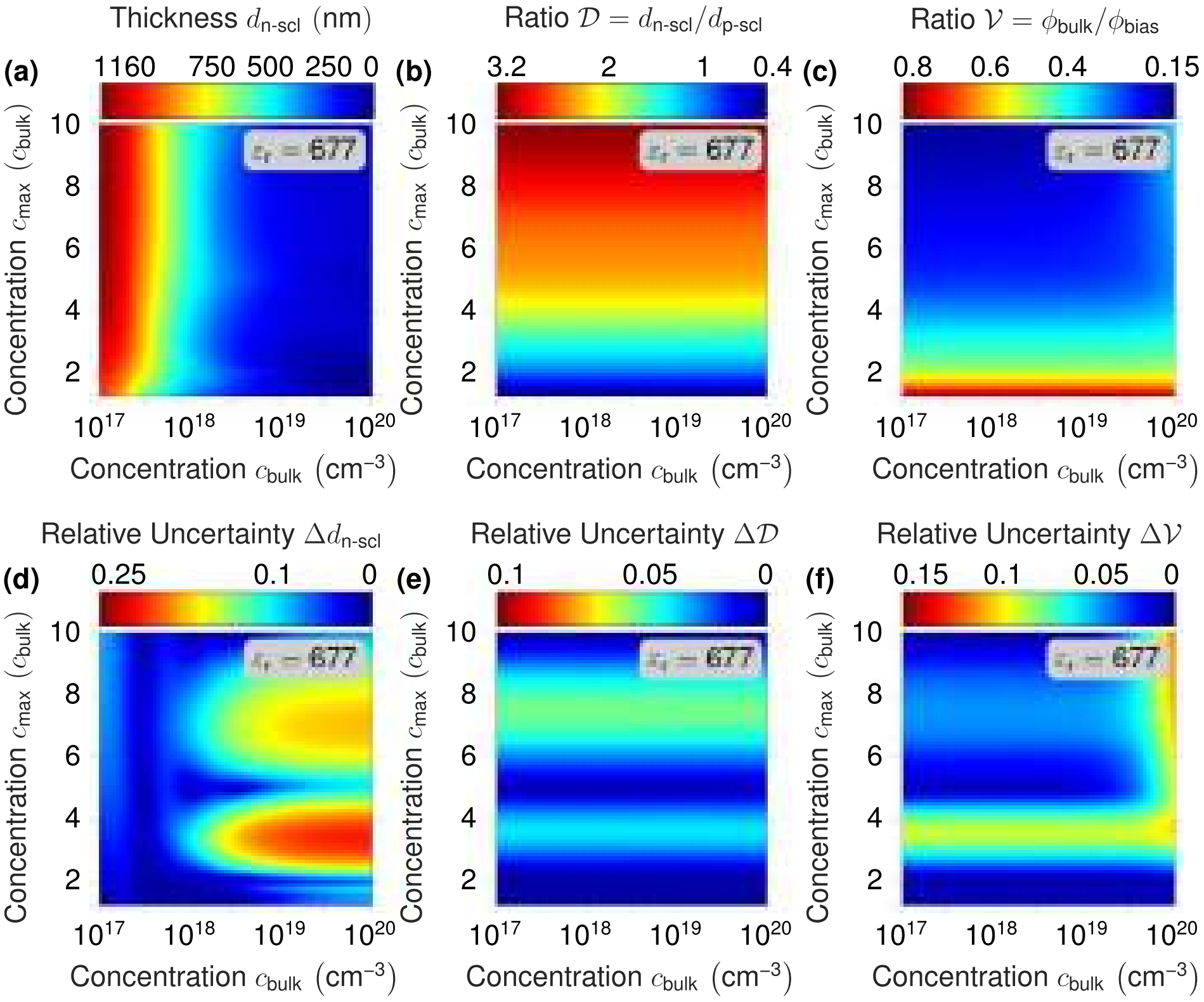

**Figure 6.** Full parameter space investigation for a fixed permittivity of $\varepsilon_r = 677$ and a fixed potential of $\phi_{\text{bias}} = 2.5$ V: (a) depletion layer thickness, $d_{\text{n-scl}}$, (b) thickness ratio $\mathcal{D}$, and (c) potential ratio $\mathcal{V}$. The corresponding relative uncertainty $\Delta d_{\text{n-scl}}$, $\Delta\mathcal{D}$, and $\Delta\mathcal{V}$ are shown in (d), (e), and (f), respectively. Regions with $c_{\text{bulk}} > 10^{19}$ $\text{cm}^{-3}$ were fully extrapolated by the surrogate model.

Simulations with such high particle numbers usually take 5−6 weeks to fully convergence even with an optimized code framework. Thus, it is crucial to minimize the amount of trial simulations required for finding a suitable set of input parameters.

The results of the corresponding baseline and prediction-guided simulations are shown in Figure 5c. Note that we applied the same reduced data set as in the previous scenario to train the model. Remarkably, we obtain good agreement with respect to the calculated error bars after only one prediction-guided simulation run. The average relative deviation between the two $d_{\text{n-scl}}(\phi_{\text{bias}})$ profiles is given by 4.6%. In this context, it is particularly noteworthy that the data points in the training set closest to the baseline are at least two orders of magnitude smaller than the baseline. Accordingly, the computational effort required to sample them was orders of magnitude lower than for the predicted baseline. This finding alone can prove to be crucial in future studies as a high level of understanding for the physical phenomenon can be generated with minimal effort and strategic sampling. The simulation results for baseline fitting outside the reduced training data set are summarized in Table S3 in the Supporting Information.

**Full Parameter Space Investigation.** The hitherto analysis demonstrates the high accuracy of the constructed surrogate model inside *and* outside of the training data set. Therefore, we may utilize the surrogate model for a full parameter space investigation to visualize the influence of several input parameters on the output quantities presented in Table 1. Here, we consider the depletion layer thickness $d_{\text{n-scl}}$, the thickness ratio $\mathcal{D}$, and the potential ratio $\mathcal{V}$ for a wide range of $c_{\text{bulk}}$ and $c_{\text{max}}$ as well as fixed $\varepsilon_r$ and $\phi_{\text{bias}}$; see Figure 6. In general, the presented results are physically consistent, which indicates that the algorithm has gained enough information about the process to interpolate inside and to extrapolate outside the training data set. $d_{\text{n-scl}}$ is increasing with increasing $c_{\text{max}}$ and decreasing with increasing $c_{\text{bulk}}$; see Figure 6a. The former dependency can be rationalized by a growing number of available vacancy sites, whereas the latter dependency arises from a more effective electric-field screening for higher Li-ion densities (*cf.* Debye length for liquid electrolytes). In contrast, the thickness and potential ratios (*cf.* Figure 6b,c, respectively) are essentially independent of $c_{\text{bulk}}$ as the depletion as well as the accumulation layer respond similarly to changes in $c_{\text{bulk}}$. Further, $\mathcal{D}$ increases with increasing $c_{\text{max}}$, while $\mathcal{V}$ exhibits a reverse dependency on $c_{\text{max}}$. This behavior can be rationalized by considering $d_{\text{p-scl}}$ (see Figure S1, Supporting Information), which naturally decreases with increasing $c_{\text{max}}$. The simultaneous increase and decrease of $d_{\text{n-scl}}$ and $d_{\text{p-scl}}$, respectively, with increasing $c_{\text{max}}$ leads to a corresponding increase in the thickness ratio $\mathcal{D}$. Finally, the decrease of $\mathcal{V}$ as a function of $c_{\text{max}}$ can be explained by the decreasing potential drop over the accumulation layer for increasing $c_{\text{max}}$ as the accumulation layer capacitance becomes the bigger component in a series connection with the depletion layer capacitance. Additionally, we have performed similar parameter space investigations for variable permittivity (see Figures S2 and S3, Supporting Information), specifically $\varepsilon_r = 100$ and $\varepsilon_r = 1400$ for $\phi_{\text{bias}} = 2.5$ V. It can be observed that $d_{\text{n-scl}}$ and $d_{\text{p-scl}}$ increase with increasing permittivity due to an enhanced screening of electrostatic interactions.

It is noteworthy that the surrogate model based on GPs has a built-in uncertainty quantification; see the relative uncertainties in Figure 6d−f for $d_{\text{n-scl}}$, $\mathcal{D}$, and $\mathcal{V}$, respectively. In general, higher relative uncertainties correspond to rather undersampled regions. However, considering the overall level of uncertainty (maximum of 25%), the constructed surrogate model can be considered to be sufficiently accurate even in unsampled areas—another indicator for the remarkable extrapolation capabilities of our methodology. On the other hand, if a higher resolution is required, the uncertainty quantification enables an informed decision on subsequent sampling.

In summary, the surrogate model is well-suited to replace expensive kMC simulations in many practical cases when a local resolution of output quantities is not required. The substitution is threefold: (1) The outputs of fast-converging kMC runs, here, corresponding to low particle densities, are generated. (2) These outputs are utilized to train the GP surrogate model, which in turn substitutes the whole parameter space. (3) Depending on the required accuracy and application, additional simulation runs can be performed in a selective and automated fashion. However, please note that the kMC method itself is a stochastic method and exhibits corresponding statistical fluctuations. Therefore, it is important not to oversample regions in which the dominant uncertainty arises from the physical and not the data-driven model. In this sense, physical intuition still plays an important role even though it can be compensated for by additional data points.

**Future Improvements.** Concluding, we want to provide some routes for additionally improving the proposed data-driven pipeline. In general, we advise to fully exploit the physical intuition present for the investigated system. For instance, in the present case study, it is apparent that $d_{\text{n-scl}}(\phi_{\text{bias}})$ grows nonlinearly for $\phi_{\text{bias}} \leq 0.5$ V and linearly otherwise; see Figure 5. Hence, a further increase in data efficiency can be achieved if the potential range is restricted to $\phi_{\text{bias}} > 0.5$ V. Further, a lot of qualitative physical insight exists for the given application. In particular, the monotonicity of the space-charge layer formation with respect to the input parameters is well-established; see ref 46. This knowledge can be directly included in the form of gradient classification as outlined in ref 61. Additionally, we may incorporate a quantification for the kMC-inherent statistical fluctuations via a noise kernel. In this way, not only a realistic estimation of the prediction with respect to the kMC model can be added but also with respect to innately error-prone real-world measurements. By combining the uncertainty of the data-driven and the physics-based model, a multifidelity model can be implemented in which a data-driven model trained on kMC simulations will provide predictions. The uncertainty of this model will then determine whether an additional simulation or a real-world experiment is necessary.

**Conclusions.** In conclusion, we have presented an innovative and robust data-driven approach to automate the parametrization of kinetic Monte Carlo models. Our method couples the original kMC algorithm with a feedback loop consisting of a surrogate model based on Gaussian processes, a system-specific acquisition function, and Bayesian optimization. The surrogate model and the acquisition function operate as the two main components of Bayesian optimization, which enables the guided prediction of suitable input parameters for a given output/target quantity. The surrogate model is cheap to evaluate and trained via a database generated from the outputs of *fast-converging* kMC simulations. In contrast to intuition-based parameter searching, we require only 1 to 2 iterations to reconstruct appropriate sets of input parameters. Remarkably, the latter statement holds inside and *outside* the bounds of the training data set demonstrating the extrapolation capabilities of our data-driven approach. Featuring accurate extrapolation is of high relevance when the direct kMC simulation of such regions is connected to large computational costs. Moreover, a sufficiently accurate surrogate model with a well-quantifiable error margin may fully replace potentially expensive kMC simulations, which is a viable option in many practical use cases.

The effectiveness of our data-driven optimization pipeline has been demonstrated by means of a highly significant electrochemical process for all-solid-state battery operation—the space-charge layer formation in solid-state electrolytes. The investigated process showcases a system with several open input parameters, which extremely profits from a guided and data-efficient parametrization scheme. We demonstrate that the applied predictor is not only highly accurate but to the same degree also data-efficient. Further, we consider different scenarios of inverse problem solution inside and outside the training data set and recover suitable sets of input parameters for given values of depletion layer thickness $d_{\text{n-scl}}$. Finally, a full parameter space investigation is performed for all output quantities ($d_{\text{n-scl}}$, $d_{\text{p-scl}}$, $\mathcal{D}$, and $\mathcal{V}$) to highlight the accuracy of the constructed surrogate model.

The main innovation of our data-driven optimization pipeline for kMC models is its capability to extrapolate into regions outside of the training data set with a remarkably low error margin. Thus, an efficient parametrization of potentially expensive kMC simulations is enabled. Notably, the underlying surrogate model based on Gaussian processes relies solely on the output of *fast-converging* kMC simulations. Hence, our data-driven methodology opens a pathway for the efficient treatment of complex arbitrary systems via kMC simulations.

## COMPUTATIONAL DETAILS

The simulation code of the space-charge layer formation in solid-state electrolytes has been implemented in C++ in our in-house kinetic Monte Carlo framework.[6] Each kMC simulation was run on eight cores of an AMD Ryzen Threadripper 3990X @2.9 GHz with 64 hardware cores. The source code is not yet open accessible as it is part of a larger software project which is going to be published separately at a later time. Bayesian optimization for parameter searching and the surrogate model based on Gaussian processes have been implemented in-house in Python. For the surrogate model, the GPY library[62] has been utilized. The corresponding source code and the complete data set are accessible via GitHub https://github.com/benkour/Utilizing-Data-Driven-Optimization-to-Automate-the-Parametrization-of-Kinetic-Monte-Carlo-Models.

## ASSOCIATED CONTENT

### Supporting Information

The Supporting Information is available free of charge at https://pubs.acs.org/doi/10.1021/acs.jpca.3c02482.

Tabulated values of baseline fitting within the training data set; tabulated values of baseline fitting outside the training data set; full parameter space investigation of $d_{\text{p-scl}}$ for $\varepsilon_{\text{r}} \in [100, 677, 1400]$ and $\phi_{\text{bias}} = 2.5$ V; full parameter space investigation of $d_{\text{n-scl}}$, $\mathcal{D}$, and $\mathcal{V}$ for $\varepsilon_{\text{r}} = 100$ and $\phi_{\text{bias}} = 2.5$ V; and full parameter space investigation of $d_{\text{n-scl}}$, $\mathcal{D}$, and $\mathcal{V}$ for $\varepsilon_r = 1400$ and $\phi_{\text{bias}} = 2.5$ V (PDF)

## AUTHOR INFORMATION

### Corresponding Author

**Manuel Gößwein** − *Department of Electrical and Computer Engineering, Technical University of Munich, 85748 Garching bei München, Germany;* Email: manuel.goesswein@tum.de

### Authors

**Ioannis Kouroudis** − *Department of Electrical and Computer Engineering, Technical University of Munich, 85748 Garching bei München, Germany*

**Alessio Gagliardi** − *Department of Electrical and Computer Engineering, Technical University of Munich, 85748 Garching bei München, Germany;* orcid.org/0000-0002-3322-2190

Complete contact information is available at:
https://pubs.acs.org/10.1021/acs.jpca.3c02482

### Author Contributions

[‡]I.K. and M.G. contributed equally to this work.

### Notes

The authors declare no competing financial interest.

## ACKNOWLEDGMENTS

J.K. acknowledges funding from the Project ProperPhotoMile, supported under the umbrella of SOLAR-ERA.NET Cofund 2 by the Spanish Ministry of Science and Education and the AEI under the project PCI2020-112185 and CDTI project number IDI-20210171; the Federal Ministry for Economic Affairs and Energy on the basis of a decision by the German Bundestag project number FKZ 03EE1070B and FKZ 03EE1070A, and the Israel Ministry of Energy with project number 220-11-031. SOLAR-ERA.NET is supported by the European Commission within the EU Framework Programme for Research and Innovation HORIZON 2020 (Cofund ERA-NET Action, No. 786483). Further, M.G. acknowledges funding from the European Union’s Horizon 2020 FETOPEN 2018−2020 program “LION-HEARTED” under grant agreement no. 828984. Finally, A.G. acknowledges financial support from TUM Innovation Network for Artificial Intelligence powered Multifunctional Material Design (ARTEMIS) and funding in the framework of Deutsche Forschungsgemeinschaft (DFG, German Research Foundation) under Germany’s Excellence Strategy—EXC 2089/1—390776260 (e-conversion).

## 6.4 AUGUR, a flexible and efficient optimization algorithm for identification of optimal adsorption sites

The following publication reprinted with permission from ref. 98, *Nature Computational material.* **2025**, *11 (1)*, 136. This article is licensed under a Creative Commons Attribution 4.0 International License.[¶]

[¶] https://creativecommons.org/licenses/by/4.0/

# AUGUR, a flexible and efficient optimization algorithm for identification of optimal adsorption sites

**Ioannis Kouroudis[1,2] ✉, Poonam[1,2], Neel Misciasci[1], Felix Mayr[1], Leon Müller[1], Zhaosu Gu[1] & Alessio Gagliardi[1] ✉**

In this paper, we propose a novel flexible optimization pipeline for determining the optimal adsorption sites, named AUGUR (Aware of Uncertainty Graph Unit Regression). Our model combines graph neural networks and Gaussian processes to create a flexible, efficient, symmetry-aware, translation, and rotation-invariant predictor with inbuilt uncertainty quantification. This predictor is then used as a surrogate for a data-efficient Bayesian Optimization scheme to determine the optimal adsorption positions. This pipeline determines the optimal position of large and complicated clusters with far fewer iterations than current state-of-the-art approaches. Further, it does not rely on hand-crafted features and can be seamlessly employed on any molecule without any alterations. Additionally, the pooling properties of graphs allow for the processing of molecules of different sizes by the same model. This allows the energy prediction of computationally demanding systems by a model trained on comparatively smaller and less expensive ones.

Novel, functional structures at the nanoscale could be crucial for transforming a broad spectrum of economically significant processes into greener and more sustainable solutions. For instance, nanostructured materials hold the potential to significantly enhance the cost-effectiveness of fuel-cell devices[1], enable the creation of highly efficient quantum-dot LEDs[2], and pave the way for generating atom-precise efficient nanocatalysts for studying novel catalytic pathways in electrochemical applications[3,4].

As performance is highly dependent on specific structural characteristics which often can not easily be resolved in lab experiments, computational chemistry - most often by using Density Functional Theory (DFT) based approaches - can be used to generate in-silico insights. Typical questions range from elucidating which feature of a given nanoparticle might improve catalytic performance to mechanistic explanations for key synthesis procedures, allowing tailored experiments to drive up experimental yields for optimal structures.

Commonly, these questions are associated with finding energetically favorable configurations for the potential energy surface (PES) of a system, which is a property relevant to solving a wide range of problems in computational chemistry.

The established methodology allows finding “docking” mechanisms between small molecules and large biomolecules, which is relevant for drug development[5]. Additionally, a large area of research revolves around the sensing of harmful gases by novel nanomaterials chosen according to their strength of interactions. In the field of catalysis, identifying and maximizing relevant catalytic sites with the lowest number of atoms results in highly efficient and financially viable catalysts[6].

For the latter, the primary approach starts by finding symmetry points of a surface crystal plane and sampling a small area of the configuration space around them[7] to find a minimal energy configuration. All system constituents are usually kept rigid in this approach, and only the final configurational pick is subject to a relaxation procedure and further study. Over time, several physics-based optimization techniques have evolved to allow for a more elaborate study of the PES moving beyond simple sampling of enumerated configurations: the Nudged Elastic Band (NEB) method allows the description of catalysis pathways[8]. With Minima-Hopping and genetic algorithms, new stable material conformations can be explored[9,10], and metadynamics could be used to examine the thermodynamics of a given system[11,12]. Despite these methodological improvements, the high number of necessary energy evaluations has relegated those to niche and specialist applications. At the same time, the original sampling-based workflows for configurational search are still in everyday use and can be performed in a highly automated fashion[13,14]. However, when applied to novel systems incorporating irregularly shaped nanostructures or more complex adsorbents, exhaustive sampling quickly reaches the computational limits of the average project. Here, data-driven machine learning techniques such as neural networks have been highly utilized[15] and could be used to describe the PES and subsequently allow for more efficient exploration. While early research showed that this approach could successfully reproduce even complex PES[16,17], the practical application requires that this can be achieved without exhaustively sampling the PES of the system under examination for data generation.

[1]Chair of Simulation of Nanosystems for Energy Conversion, Department of Electrical Engineering, TUM School of Computation, Information and Technology, Atomistic Modeling Center (AMC), Munich Data Science Institute (MDSI), Technical University of Munich, Garching, Germany. [2]These authors contributed equally: Ioannis Kouroudis, Poonam. ✉ e-mail: ioannis.kouroudis@tum.de; alessio.gagliardi@tum.de

One approach is using a large, pre-trained model describing the system and using that to significantly speed up an exhaustive sampling and relaxation procedure, as has been done to model adsorption dynamics[18,19]. However, this relies on the availability of a large-scale dataset to create a model with suitable generalization power towards the research problem. Without such prerequisites, one can also iteratively build up an uncertainty-quantifying model for the PES of a specific system using techniques such as active learning (AL) or Bayesian optimization (BO). The “classic” approach to this problem would be a Gaussian-process (GP) based regression model for the PES. The inputs would be features extracted from the atomistic structure[20,21], with newer research suggesting the usage of end-to-end-trained graph-neural-network models[22]. These kinds of machine-learning models have been used to find stable crystal structures[23–25], learn adsorbate-surface PES[26] and have been integrated into techniques like NEB[27,28] or minima-hopping[29] resulting in significant computational speedup.

The basic problem of finding energetically minimal configurations for a variety of systems using BO has been extensively studied under the BOSS-handle using problem-specific features and Gaussian process-based PES surrogates. Starting by demonstrating that energetical minimal molecular structures can be found by optimizing a model based on dihedral angles[30], the method was further demonstrated for adsorption problems by finding the optimal placement of large, rigid molecules on inorganic surfaces[31,32] and has been refined to determine optimal adsorption structures for partly-flexible molecules on gold-clusters[33]. They, however, rely on hand-crafted feature extraction functions, which can restrict the potential expressibility of the model and require a high level of prior physical understanding that might not be present in more complex systems. Further, this approach isn’t transferable as it relies on a fixed, molecule-dependent size of input features.

Our method encodes the cluster-adsorbate system as a graph. This is processed by a state-of-the-art Graph Neural Network (GNN), which allows the representation to be symmetry, rotation, and translation invariant. Given the pooling properties of the graph, this output has the same dimensionality independently of the molecule used for input. The output of the GNN is used as input to a Gaussian Processes (GP) model which creates the final predictions along with quantification of their uncertainty. Finally, a Bayesian Optimization (BO) scheme produces suggestions for optimal adsorption sites.

We demonstrate the robustness of the AUGUR framework on four systems. The first is the family of the chini clusters that have been exhaustively studied as a precursor to generating atom-precise nanoclusters using Molecular Organic Framework as a template in our previous study[3]. The atom-precise nanoclusters are crucial in developing the next generation of highly tailored, efficient, and economically viable nanocatalysts. The DFT simulations of $Zn^{2+}$ - Chini cluster interactions found in literature allow us to know, a priori, the energetic behavior of all chemically distinct sites. This, in turn, allows the validation of our algorithm. Second, we selected ZnO clusters that are well-known experimentally to be used in semiconductor companies for chips, sensors, and electrodes due to their observed high catalytic activity and stability[34]. In our study, the focus lies on the gas adsorption capability of the $(ZnO)_{78}$ cluster, as it is one of the “magic clusters”[35]. However, due to the large size of the cluster, the conventional approach of exhaustive DFT investigation, covering the entire surface of the cluster, is computationally infeasible. The third and fourth use cases involve extended 2D surfaces with single and multiple defects, respectively. The third case investigates a hydrogen-deficient Covalent Organic Framework (COF), TpBD-FF, whose reactivity arises from this structural deficiency. Examining its interactions with Zn ions from the electrolyte provides valuable insights into its potential as an anode coating material in zinc-ion batteries[36]. Our fourth case study explores a multi-atom substituted Silicene, a 2D allotrope of Silicon whose enhanced electronic structure properties make it a promising candidate for many catalytic applications[37,38]. In this work, we specifically focus on formaldehyde adsorption on the defective Silicene layer.

The AUGUR pipeline has proven itself robust, transferable, and highly efficient in all case studies, identifying the optimal sites with approximately ten simulation runs and without the need for hand-crafted features.

## Results

To show the generalizability of the method, we investigate two different adsorption scenarios, featuring both atomic and molecular adsorbates, along with four nanosystem adsorbents of varying complexity. The adsorbate distance was chosen based on the explicit literature survey of the optimal interaction distance between different atomic species. Nevertheless, AUGUR offers the functionality of determining these distances as the sum of the van der Waals radii. This is a less efficient approach as it places adsorbates further from the cluster/surface than necessary, increasing DFT times. It however, adds another level of abstraction allowing AUGUR to be used in an even more problem-agnostic manner.

### Cluster adsorption optimization

**Chini clusters.** Chini clusters are a unique class of organometallic compounds known for their unusual bonding and electronic properties. These clusters serve as precursors for synthesizing atomically precise nanoclusters, with their model structures illustrated in Fig. 1. Understanding the interaction between Chini clusters and $Zn^{2+}$ ions is crucial for unraveling the encapsulation process of platinum nanoparticles (Pt NPs) within the Zn-based ZIF-8 Metal-Organic Framework (MOF)[3] template. The precise understanding and control of this interaction will aid the creation of highly efficient and specialized electrocatalysts that minimize the usage of rare earth elements.

For generating suggestions for the optimal adsorption positions of Zn ions on the Chini clusters, point generation was guided by the following physical principles: The Zn atom was positioned on the surface of a sphere centered on either Pt or O atoms. Carbon atoms were excluded as potential adsorption sites since they are unavailable for interaction on the cluster’s surface. A mixture of initial simulations and physical intuition determined the sphere's radius. It must be noted that this constraint can err on the high side, as the only effect will be an increase in the computational time, with the final energy remaining constant. After evaluating these points, our pipeline suggested the optimal adsorption sites, which were then simulated using DFT.

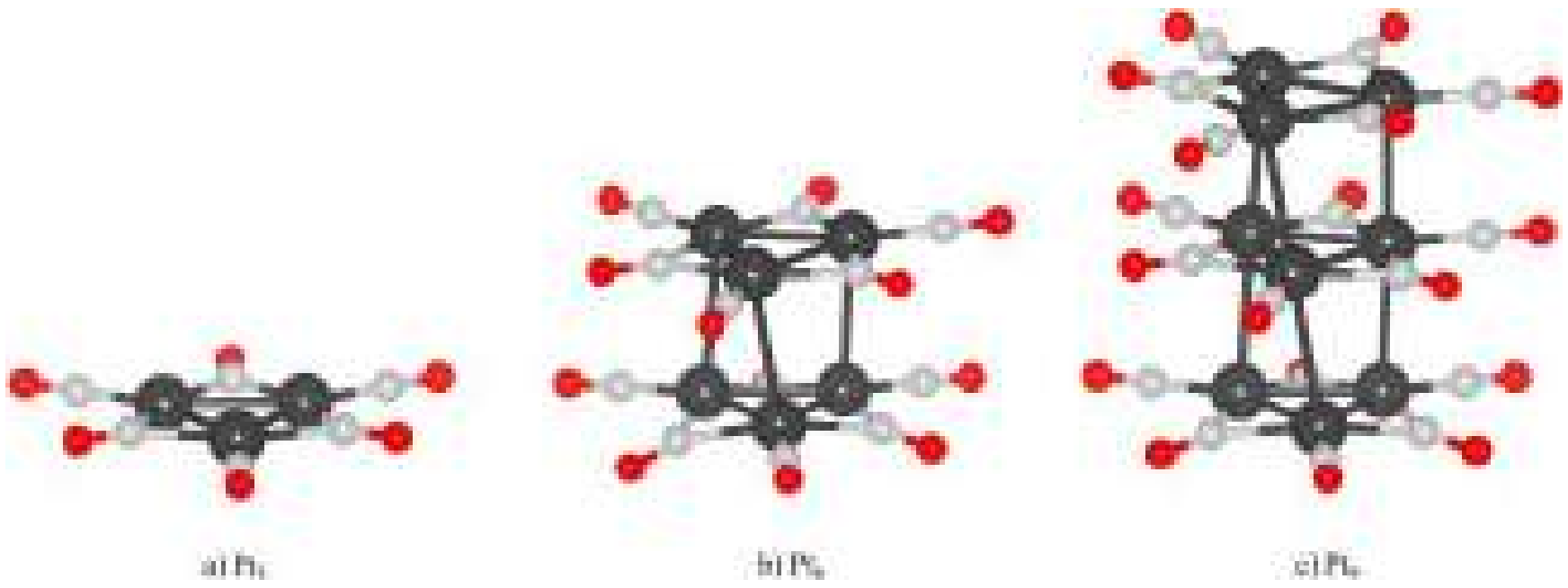

**Fig. 1 | Case Study 1: Chini clusters $[Pt_{3n}(CO)_{6n}]^{2-}$ ($n = 1–3$); These nanoclusters comprise of three Pt-Pt bonds forming a triangle and laterally protected with CO ligands.** As $n$ increases, layers are progressively added, as seen in (**a–c**). The color scheme used is as follows: Pt (black); O (red); C (light grey).

The interaction energies at these suggested sites were compared with those obtained from Monte Carlo (MC) sampling. As shown in Table 1, the lowest interaction energy predicted by AUGUR is consistently lower than that predicted by the MC approach, a trend that becomes more pronounced with increasing cluster size-from an improvement of 8.73 % in $Pt_3$ to 142.62 % in $Pt_9$. This demonstrates that our framework is more robust in finding the global minima than the random MC sampling approach, ultimately saving both time and resources.

**Table 1 | Lowest interaction energies for $Pt_3$, $Pt_6$, and $Pt_9$ nanoclusters as determined by the Monte Carlo sampling approach and their comparison with the AUGUR pipeline**

| | Best Monte Carlo (4 Samples) [eV] | Best AUGUR (1 Sample & 2 initial) [eV] | Improvement [%] |
|---|---|---|---|
| $Pt_3$ | −5.32 | −5.79 | 8.73 |
| $Pt_6$ | −4.38 | −5.31 | 21.19 |
| $Pt_9$ | −1.62 | −3.92 | 142.62 |

**Table 2 | Mean Square Error (MSE) for models trained and tested on $Pt_3$ and $Pt_6$ clusters**

| | Tested | | |
|---|---|---|---|
| Trained | MSE | $Pt_3$ | $Pt_6$ |
| | $Pt_3$ | 0.26 | 0.66 |
| | $Pt_6$ | 0.05 | 0.07 |

In addition to the optimization process, the high level of symmetry allows for fairly accurate energy predictions. This was evaluated using Leave One Out (LOO) cross-validation. Although the uncertainty was relatively high due to the limited number of points required, the Mean Square Error (MSE), as shown in Table 2, was seen to be remarkably low. A more detailed representation of the LOO can be seen in the SI.

Given the accuracy showcased in Table 2, our model can be leveraged to reconstruct the entire energy surface and quantify uncertainties in unexplored regions. This approach offers a more holistic understanding of the system as compared to the traditional trial-and-error sampling, which lacks an underlying model for further system interpretation.

Prior literature knowledge of the electronic structure of Chini clusters allows us to verify the results. These clusters have three distinct chemical sites: the “Top,” “Bridged,” and “Terminal”. Our study shows that the “Top” is the most energetically favorable for Zn ion binding. This is due to the formation of the strong Zn-Pt bonds at the exposed Pt atoms in the outer layer of the cluster, as concluded by our previous study[3]. Additionally, the “Bridged” and the “Terminal” positions show considerably less strong interaction energies due to the carbonyl ligands inhibiting the direct Metal-Metal (M-M) bonding[3]. AUGUR successfully recreates these findings, accurately identifying the optimal and relative energetics of Zn-chini cluster interactions.

In Fig. 2, the energy surface and optimal site for $Pt_3$ are presented and verified with the predictions. Of note is that although the predictions are fairly accurate, the uncertainty is relatively high. This can be attributed to the low number of points, as well as to the different distances of Zn ion placement in the training and prediction sets. For a more detailed view of the energy surface and standard deviation, refer to the SI.

In Fig. 3, the energy surface and optimal site for $Pt_6$ are presented. The uncertainty is equivalent to that in Fig. 2 despite the larger size. This is because $Pt_6$ exhibits a strong symmetry, which reduces the number of unique sites to those of $Pt_3$. For a more detailed visualization of the energy surface and standard deviation, refer to the SI.

The $Pt_9$ cluster introduces two additional distinct sites due to the existence of the middle layer. These are the “Bridged Middle” and “Terminal Middle”. According to the prior analyses[3], these sites are expected to be less energetically favorable but follow the same energy relationships as those in the upper and lower layers. In the SI, a detailed view of the energy surface and standard deviation is provided. Of note is that this prediction was generated with only one simulation from $Pt_9$ included in the training set, alongside $Pt_3$ and $Pt_6$. This finding is of potentially high importance as it suggests that our model could be trained on comparatively inexpensive simulations supplemented by a few strategic points from the more computationally intensive cases to achieve physically consistent and time-efficient results. These models could then be deployed for the prediction and optimization of larger structures of the same family and related systems with higher nuclearity, which would otherwise be computationally infeasible to simulate as seen in Fig. 4.

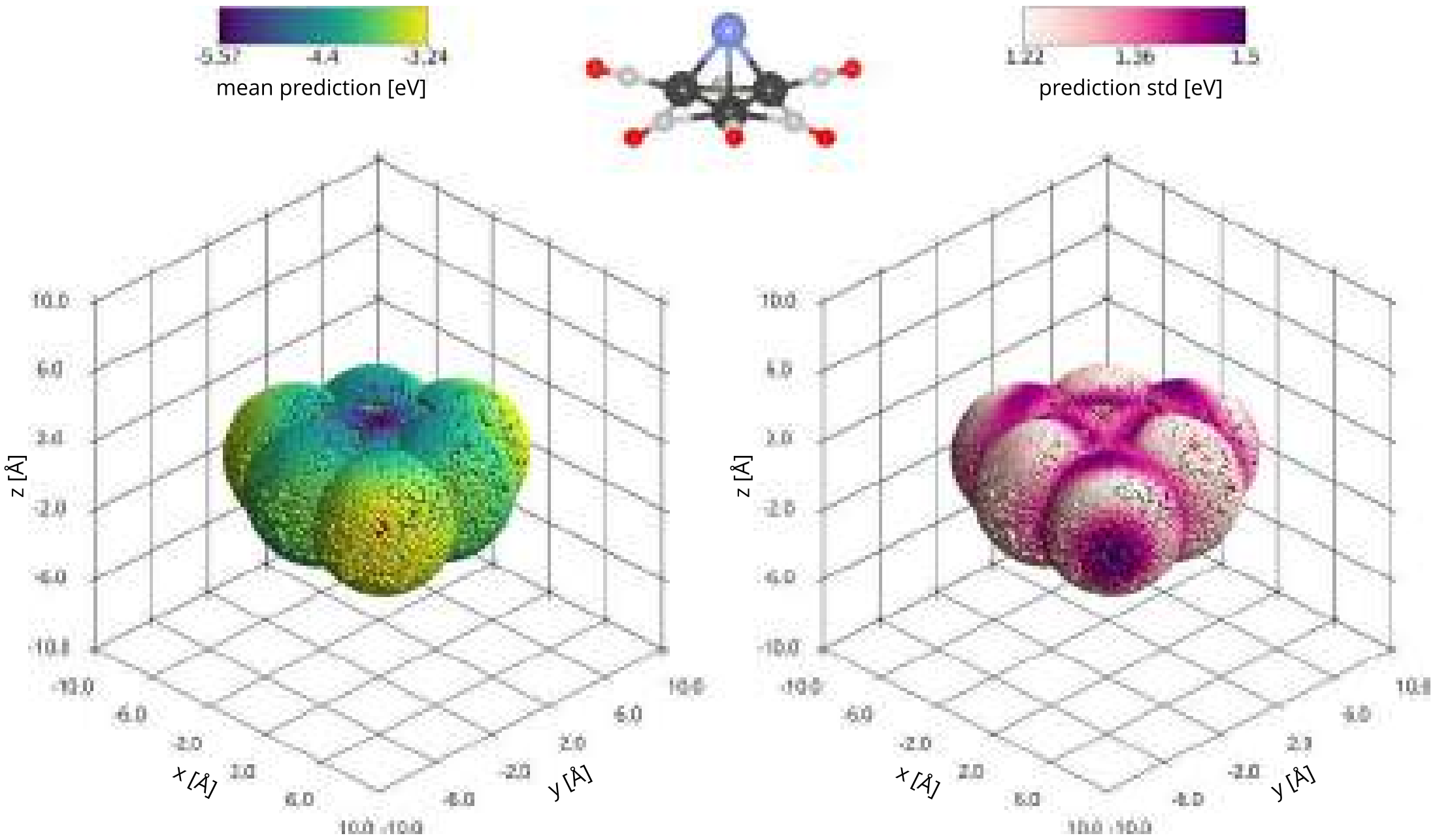

**Fig. 2 | Predicted energy surface for the $Pt_3$-Zn cluster in [eV] (left).** The cluster figure depicts the most favorable adsorption position as predicted by AUGUR in the $Pt_3$ cluster (middle up). Uncertainty quantification of the prediction (right). The color scheme used is as follows: Pt (black); O (red); C (light grey), Zn (Blue).

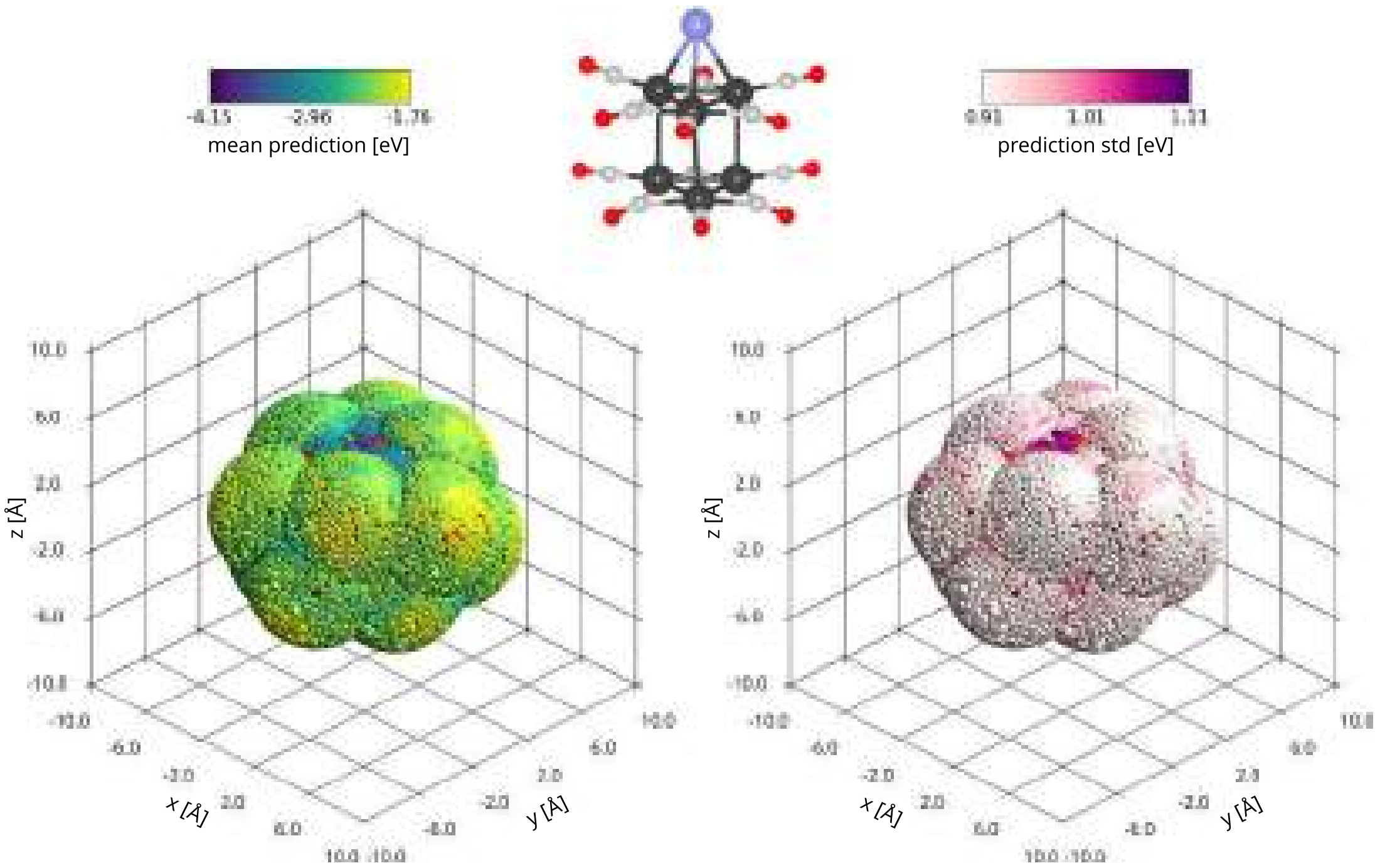

**Fig. 3 | Predicted energy surface for the $Pt_6$-Zn cluster in [eV] (left).** The cluster figure depicts the most favorable adsorption position as predicted by AUGUR in the $Pt_6$ cluster (middle up). Uncertainty quantification of the prediction (right). The color scheme used is as follows: Pt (black); O (red); C (light grey); Zn (Blue).

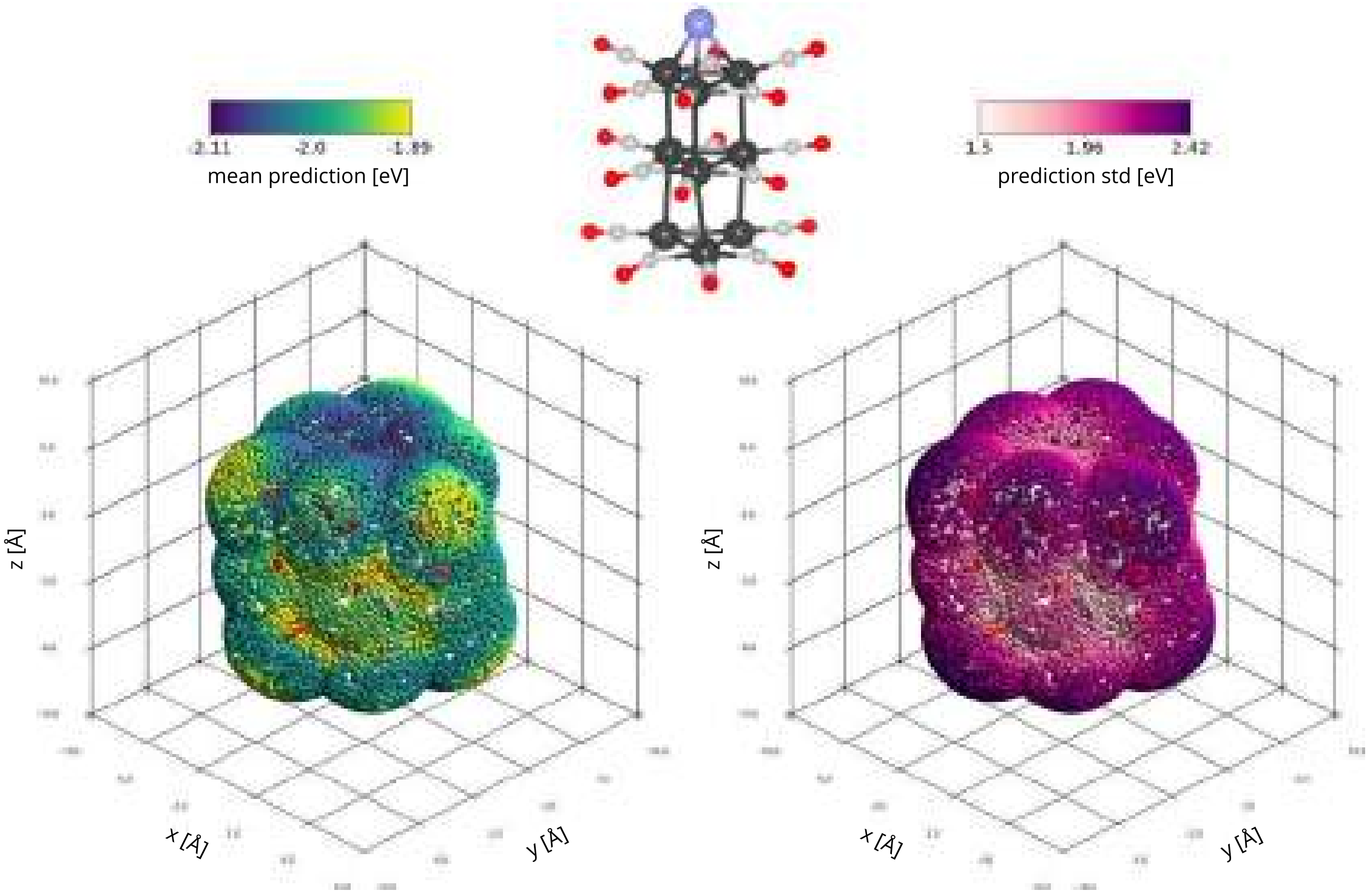

**Fig. 4 | Predicted energy surface for the $Pt_9$ - Zn cluster in [eV] (left).** The cluster figure depicts the most favorable adsorption position as predicted by AUGUR in the $Pt_9$ cluster (middle up). Uncertainty quantification of the prediction (right). The color scheme used is as follows: Pt (black); O (red); C (light grey); Zn (blue).

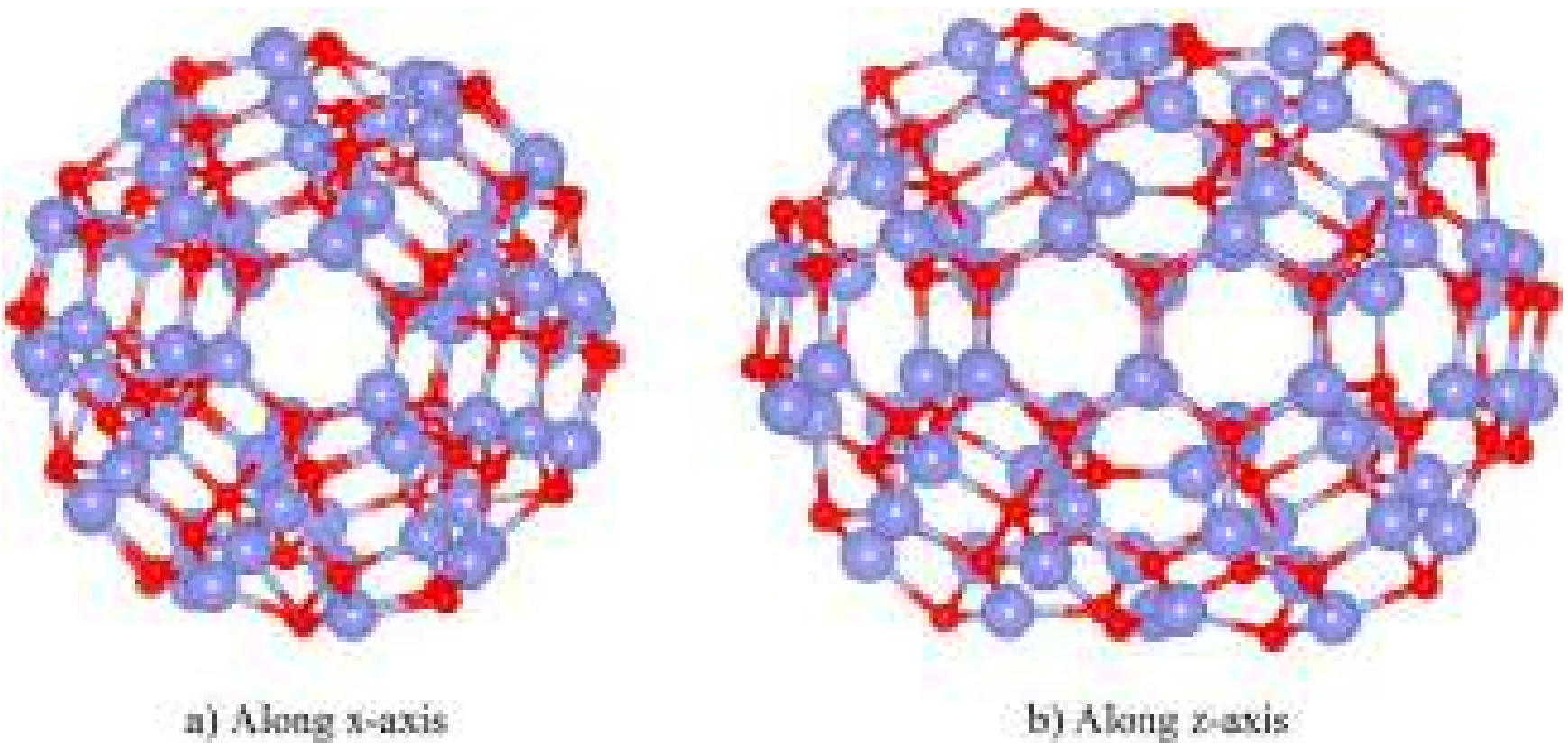

**Fig. 5 | Configuration of the Zinc Oxide Nanocluster (ZnO)78.** This figure depicts the relaxed structure of the bare $(ZnO)_{78}$ cluster along (**a**) x-axis and **b** z-axis. It can be noted that no visible symmetries are seen in the whole cluster. The color scheme used is as follows: O (red); C (light grey); Zn (Blue).

**Table 3 | Lowest interaction energies and Mean Square Error (MSE) results of the $(ZnO)_{78}$ clusters as determined by the Monte Carlo (MC) sampling approach and their comparison with the AUGUR pipeline**

| | Monte Carlo (19 samples) [eV] | AUGUR (13 samples) [eV] | Improvement [%] |
| --- | --- | --- | --- |
| Lowest energy | − 0.81 | − 0.90 | 11.30 |
| Model cross-validation MSE | 1.77 | 0.63 | 180.10 |

Nevertheless, it is important to note that the Chini clusters system is relatively simple, and intuition alone would have converged to the optimal site in a reasonable number of iterations. Therefore, our pipeline was subsequently tested on a much more complex system, lacking obvious symmetries.

**Zinc Oxide Cluster**. Our second case study involves the Zinc oxide ($(ZnO)_{78}$) cluster depicted in Fig. 5, with carbon monoxide (CO) as the adsorbate molecule. ZnO clusters are used experimentally and industrially in semiconductor companies for chips, sensors, and electrodes due to their observed high catalytic activity and stability[34]. Our study aims to aid the exploration of the gas adsorption potential of the large Zn oxide clusters, which would otherwise be very computationally expensive to pursue. The $(ZnO)_{78}$ was mainly selected because it is one of the “magic clusters”[39], yet remains relatively unexplored in the literature. Given the complexity and asymmetry of such an extensive system, manually identifying all the chemically distinct adsorption sites on the potential energy surface (PES) to begin the exploration is impractical. Through our investigation, we discovered two distinct sites in what appeared to be nearly identical locations. However, the adsorption energies varied significantly between these sites, with one being the optimal adsorption position and the other showing only half the absolute adsorption energy.

The point generation in this study was done by positioning the carbon atom of the adsorbate on the surface of a sphere centered on a randomly selected atom within the cluster, with a radius of 1.40 Å. Subsequently, the oxygen atom of the adsorbate was placed on the surface of a sphere centered on the carbon atom, with a radius of 1.12 Å, corresponding to a triple bond between the C and O atoms of carbon monoxide. The placement was further constrained to maintain a minimum distance of 1.40 Å between the oxygen atom and the Zinc oxide cluster so that it does not coincide with the cluster atoms. Additionally, the carbon atom was positioned first as it shows a higher chemical affinity for the cluster. In this way, we ensure that our method does not preclude placements of the adsorbate where the O atom is closer to the cluster, but makes it less likely.

We present the comparison of energy optimization results obtained using both Monte Carlo (MC) sampling and the AUGUR framework in Table 3. In total, 19 samples were evaluated with the MC approach, compared to 13 with AUGUR. Despite the lower number of samples, the AUGUR framework consistently outperformed the MC method in both energy optimization and data efficiency. To ensure that the optimum identified by AUGUR is indeed the global minimum, approximately 70 additional simulations were conducted. After thoroughly investigating the structure, we are confident that the identified optimum is the global minimum.

An additional advantage of this approach is its ability to generate data points that train an accurate model in the most data-efficient manner. To demonstrate this, we present the cross-validation results from both approaches in 3. Each AUGUR step involved two suggestions: one focused on extreme exploration (with a tradeoff of 100) and the other on extreme exploitation (with a tradeoff of 0.5). This method could be further refined by gradually decreasing the tradeoff and generating only one suggestion per step. However, the combined approach enabled rapid convergence-not in terms of the total number of simulations but in terms of the number of suggestion steps-by allowing the two extremes to be evaluated in parallel.

In Fig. 6, we show the predicted energy surfaces and associated uncertainties of the investigated cluster by predictions made at 5000 points. The prediction of those suggested points required approximately 150 seconds. In addition, the average simulation duration for one suggestion of this case study is approximately two days. Therefore, performing an exhaustive energy surface investigation using traditional means would have taken multiple years.

For a more detailed view of the energy surface and standard deviation, refer to the SI. This case study, more than anything, highlights the advantages of the AUGUR framework. Our pipeline not only determines the best energy site with minimal data cost, it also gathers points efficiently for the model’s training which can be seamlessly used to gain physical insight that would have otherwise taken years to achieve.

## Surface adsorption optimization

In this section, we investigated 2D surface adsorption. The molecule’s placement was adjusted to prevent unphysical configurations, such as penetrating the surface, with periodic boundaries accounted for using the minimum image convention[40]. This new distance calculation was used to both calculate the edge attributes of the graphs, as well as assure that the adsorbate was placed within the allowed distance to the cluster, accounting for periodicity. Geometric constraints, avoiding unphysical overlaps or piercing of the surface, were further implemented.

**Defective COF surface**. For our third case study, we examined the TpBD-FF Covalent Organic Framework (COF), a two-dimensional porous periodic system known for its use as a coating material for zinc-ion battery (ZIB) anodes. The structure of TpBD-FF is illustrated in Fig. 7 a. TpBD-FF enhances cell efficiency by promoting the formation of well-defined ion transport channels[36]. Our goal is to understand this by studying the interaction of electrolytic $Zn^{2+}$ ions with a single defective layer of TpBD-FF. We aim to identify the optimal adsorption site and its strength, which is essential for evaluating which specific functional groups in the COF layer influence its protective role in ZIB performance.

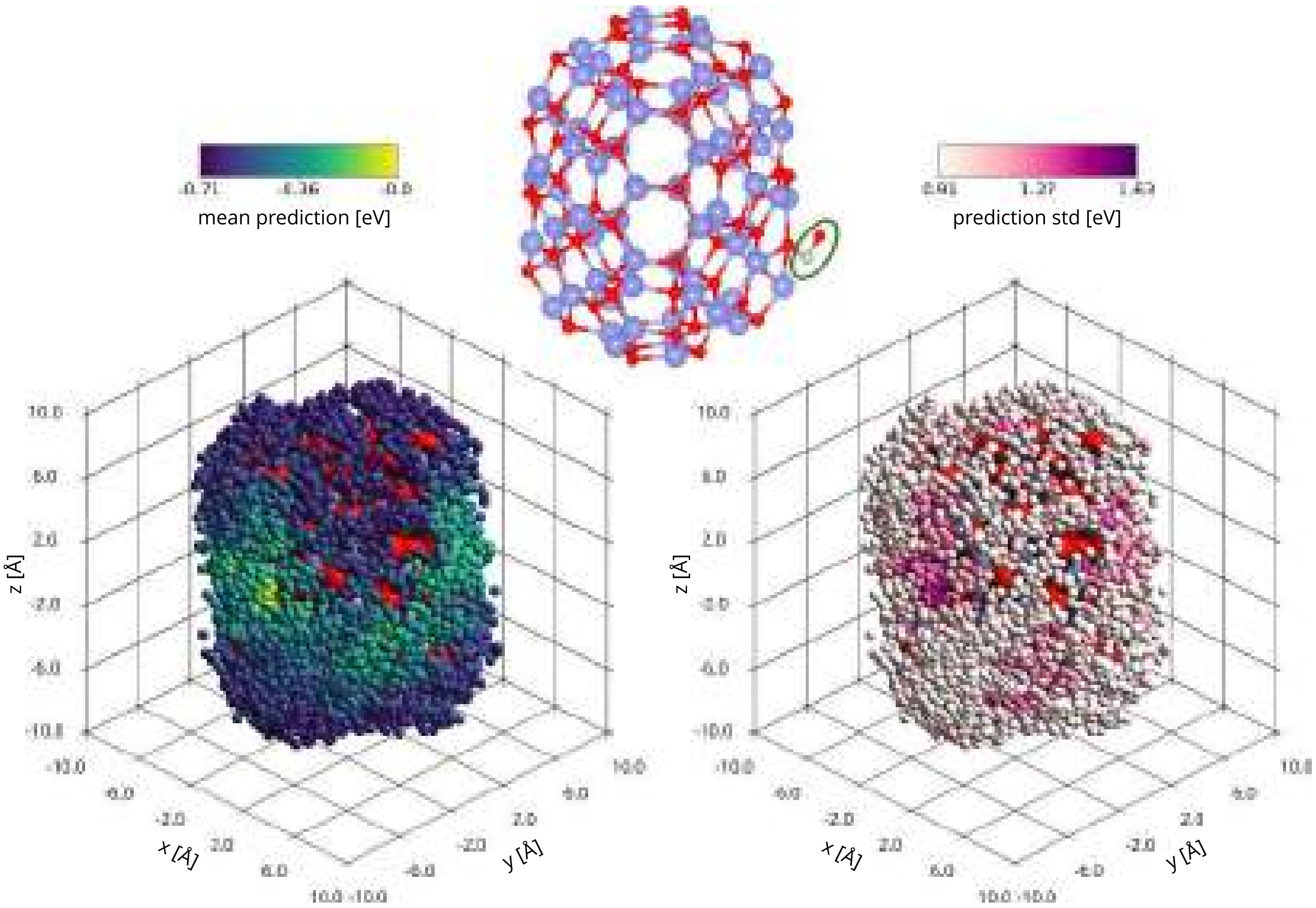

**Fig. 6 |** Results for the energy surface of the $(ZnO)_{78}$ cluster (left), the most favorable adsorption position (middle up), and the corresponding uncertainty (right).

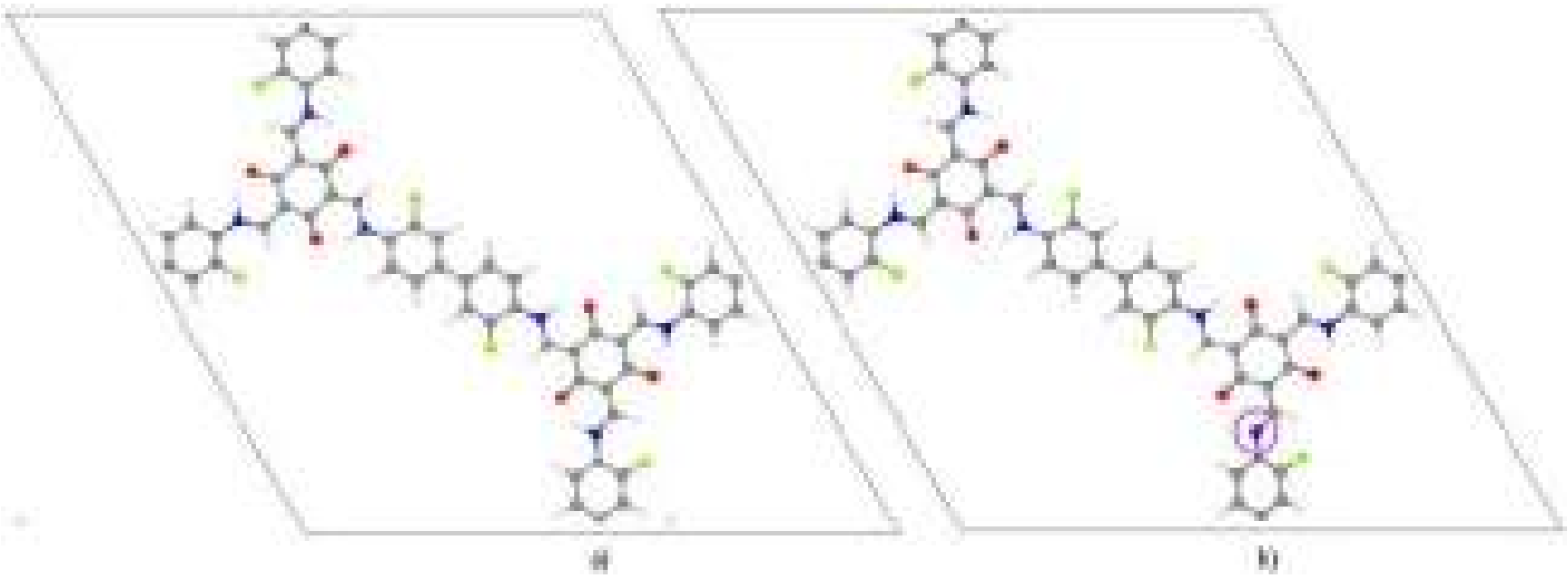

**Fig. 7 | Configuration of defective Covalent Organic Frameworks (COFs) (TpBD−FF).** This figure depicts the relaxed structure of the (**a**) Bare TpBD-FF COF and (**b**) H-deficient TpBD-FF COF, viewed along the z-axis. The pink encircling in **b** shows the position where the H-deficiency defect was introduced. The color scheme used is as follows: O (red); C (light grey); N (Blue), F(Fluorine), H(light pink).

**Table 4 | Lowest interaction energies and Mean Square Error (MSE) results of a single TpBD-FF COF layer as determined by the Monte Carlo (MC) sampling approach and their comparison with the AUGUR pipeline**

| | Monte Carlo (10 samples) [eV] | AUGUR (1 samples) [eV] | Improvement [%] |
|---|---|---|---|
| Lowest energy | −6.44 | −8.00 | 22.10 |
| Model cross-validation MSE | 3.75 | 0.73 | 413.70 |

To test the robustness of the AUGUR framework in defective periodic systems, we introduced a hydrogen deficiency defect, a commonly observed imperfection in COFs[41]. Specifically, a hydrogen atom was removed from one of the chemically reactive N-H bonds of TpBD-FF, as illustrated in Fig. 7b. Introducing such a defect not only mimics realistic conditions but also allows us to test the more accurate applicability of the TpBD-FF COF to be used as an anode coating.

To systematically determine the optimal interacting site, $Zn^{2+}$ ions were initially placed at three random positions on the TpBD-FF surface. The point generation process was performed similarly to the case study described in Section “Cluster adsorption optimization”, where a single-atom adsorbate was considered, too. Specifically, $Zn^{2+}$ ions were positioned at distances ranging from 1.6–2.4 Å from all the surface available atomic species (H, O, and F) within TpBD-FF, ensuring sufficient sampling of the potential energy surface. This range was considered from the various existing experimental and computational distances - Zn-H[42], Zn-O[43], Zn-F[44]) reported in the existing literature.

The energy optimization results comparing the Monte Carlo (MC) sampling approach and the AUGUR framework are summarized in Table 4. A total of 10 candidate configurations were evaluated using MC sampling, whereas the AUGUR framework converged in just 1 iteration. The most optimal binding site has the lowest energy −8.00 eV as compared to −6.44 eV in MC samples. Despite the significantly reduced number of samples, AUGUR consistently outperformed MC sampling in terms of energy optimization and computational efficiency.

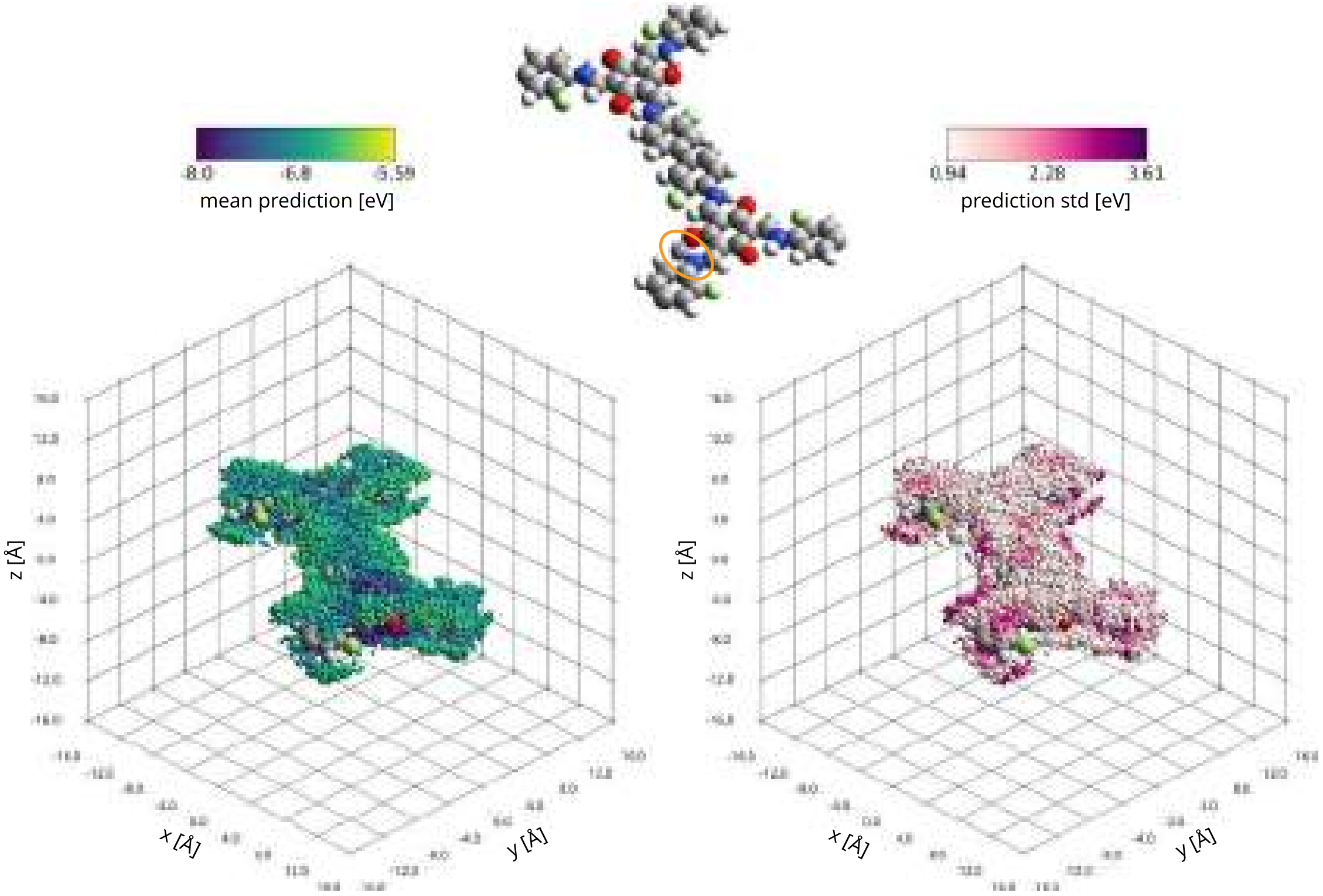

**Fig. 8 | Results for the energy surface of the TpBD-FF COF layer (left), the most favorable adsorption position (middle up), and the corresponding uncertainty (right). The orange circle pinpoints the site of the most stable interaction.** The color scheme used is as follows: O (red); C (light grey); N (Blue), F(Fluorine), H(light pink), Zn(Steal Blue).

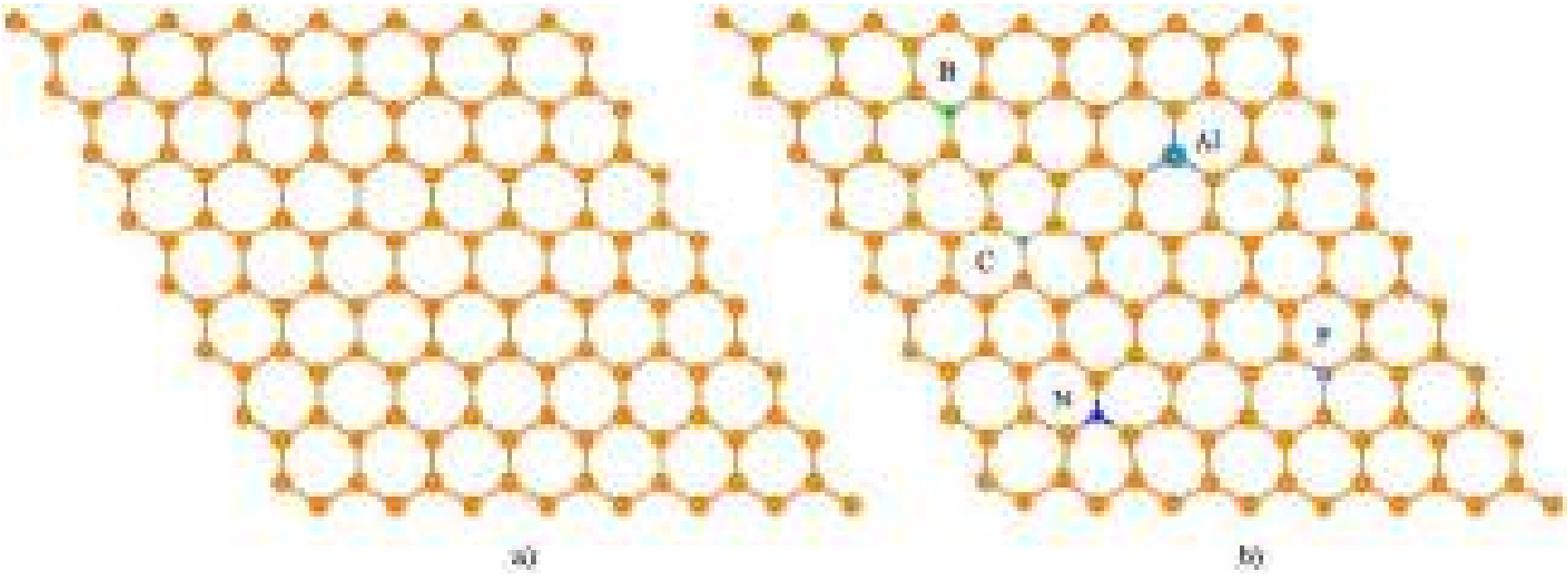

**Fig. 9 | Configuration of Multi-point defective Silicene.** This figure depicts the relaxed structure of the (**a**) bare Silicene layer and **b** Defective Silicene along the z-axis. Note: A higher number of defects ensures more distinct sites. The color scheme used is as follows: Si (Orange); B (Green); C (light grey); N (Blue); Al (Turquoise); P (Lavender).

To validate that the site identified by AUGUR corresponds to the global energy minimum, we exhaustively evaluated all unique adsorption sites on the TpBD-FF surface. This exhaustive search, as shown in Fig. 8, confirmed that AUGUR's prediction aligns with the true global minimum, further demonstrating the robustness and reliability of the AUGUR framework in handling adsorption problems within complex 2D periodic systems. For a more detailed view of the energy surface and standard deviation, refer to the SI.

**Defective silicene.** Our final case study focuses on Silicene, a 2D periodic material, visualized in Fig. 9a), that exemplifies the broad applicability and robustness of the AUGUR pipeline. Silicene features a buckled structure arising from the $sp^2$-$sp^3$ hybridization of silicon atoms. This structural corrugation endows Silicene with unique electronic properties and an active surface, making it a promising candidate for various chemical applications[37,38]. Additionally, its defect engineering has been extensively studied to enhance chemical reactivity for specific purposes[45]. These attributes render Silicene an ideal test case for validating the effectiveness of AUGUR in handling periodic systems, especially with multiple defects.

To demonstrate AUGUR's capability in such challenging use case scenarios, we introduced five distinct point defects into the Silicene lattice, all of which have been previously characterized separately in the literature[46–50]. Specifically, we replaced five randomly selected silicon atoms with boron (B), aluminum (Al), carbon (C), nitrogen (N), and phosphorous (P). This defective Silicene structure was then employed as an adsorbent substrate to evaluate whether AUGUR could efficiently and accurately converge to the most favorable adsorption site for an incoming adsorbent molecule.

We selected formaldehyde ($CH_2O$) as the adsorbate for two key reasons. First, formaldehyde is a well-known carcinogen, and studying its interaction with defective Silicene could offer insights into its potential use as a sensor for its atmospheric or biological detection[51]. Second, formaldehyde serves as a sufficiently complex test case, with its four constituent atoms allowing us to assess AUGUR's efficacy in cases where higher-dimensional adsorbates are involved.

To address the complexity of the adsorption process, we implemented an enhanced placement strategy that positioned the entire adsorbate molecule in a single step, followed by a random rotational adjustment. This approach allowed for systematic exploration of adsorption configurations while maintaining computational efficiency. Furthermore, the placement methodology prioritized the aldehydic oxygen atom in formaldehyde, ensuring its alignment towards the defective Silicene surface, as it is the most reactive functional group in formaldehyde. To achieve this, the oxygen atom was initially positioned near a randomly selected Silicene surface atom at specific distances informed by the experimentally and computationally established bond lengths in the literature cited. The selected placement distance ranges were: O-Si (1.57–1.73 Å)[52,53], O-B (1.28–1.46 Å)[54,55], O-C (1.13–1.48 Å)[56,57], O-N (1.1–1.44 Å)[58], O-P (1.43–1.52 Å)[59,60], and O-Al (1.68–2.1 Å)[61,62]. While these ranges were considered for completeness, placement was consistently performed at the lower bound of each range to ensure uniformity across configurations. Subsequently, the formaldehyde molecule was rotated randomly along its three principal axes. This rotation was carefully designed to preserve the proximity of the oxygen atom to the substrate, ensuring that it remained the closest point of interaction with the defective surface.

As can be seen from Table 5, AUGUR significantly outperformed the MC benchmark, with the lowest interaction energy being $-2.19$ eV as compared to $-1.80$ with MC sampling.

Lastly, the energy surface along with the optimal adsorption position are presented in Fig. 10. For more details about the energy surface and standard deviation, refer to SI.

**Table 5 | Lowest interaction energies and Mean Square Error (MSE) results of the multi-point defect Silicene Layer as determined by the Monte Carlo (MC) sampling approach and their comparison with the AUGUR pipeline**

| | Monte Carlo (15 samples) [eV] | AUGUR (10 samples) [eV] | Improvement [%] |
|---|---|---|---|
| Lowest energy | −1.80 | −2.19 | 21.50 |
| Model cross-validation MSE | 0.28 | 0.05 | 460.00 |

## Discussion

In summary, we have presented a novel deep kernel learning framework for automatically determining the optimal adsorption sites on molecules, minimizing the number of DFT simulations required. It seamlessly combines graph neural networks and Gaussian processes. In this way, we achieve rotation, symmetry, and translation invariance for the inputs of the Gaussian processes. Additionally, because of the properties of graphs, we also allow for the same model to be used across different molecules regardless of their size. This alleviates the need for crude techniques such as padding or hand-crafted features that require a high level of physical intuition. Further, this allows for significant dimensionality reduction to the inputs of the Gaussian processes, which famously scale poorly with increasing feature dimensions. This composite model will enable us to fully investigate the energetic structure of the molecule as well as selectively refine areas of high uncertainty if deemed necessary. The model is then used as the surrogate to a Bayesian Optimization scheme that iteratively refined both the model and the suggested sites for optimal adsorption till it converges to the global optimum.

It is shown that this algorithm performs robustly and efficiently, determining both the optimal sites as well as predicting the energy surface with a limited number of data points. The natural next step is to deploy this algorithm for cases of highly complex adsorbents and leverage AUGUR to further our chemical understanding of hitherto computationally prohibitive systems.

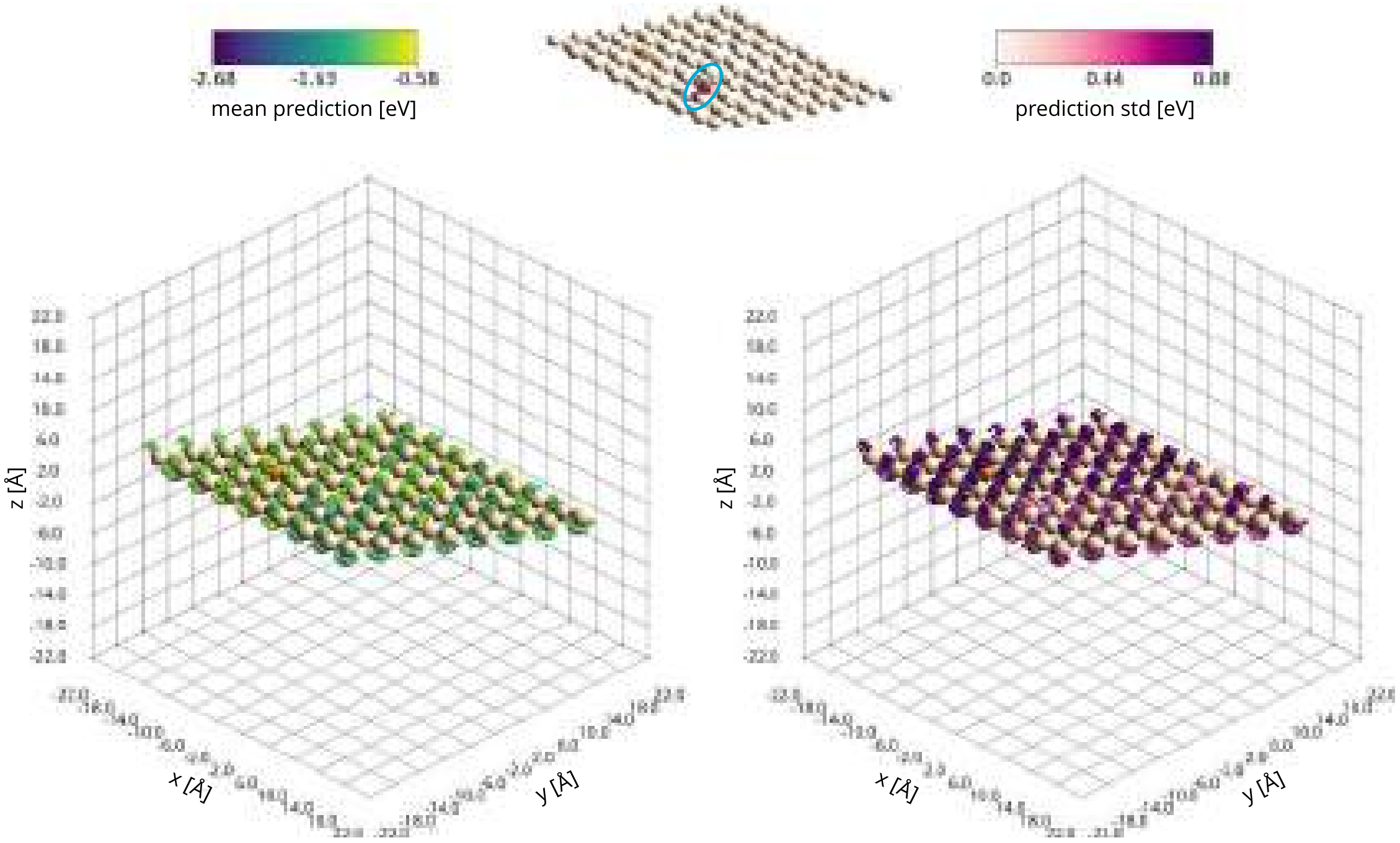

**Fig. 10 | Results for the energy surface of the defective silicene surface (left), the most favorable adsorption position (middle up), and the corresponding uncertainty (right).** The blue circling pinpoints the site of the lowest interaction energy. The color scheme used is as follows: Si (Orange); B (Green); C (light grey); N (Blue); Al (Turquoise); P (Lavender); O (red).

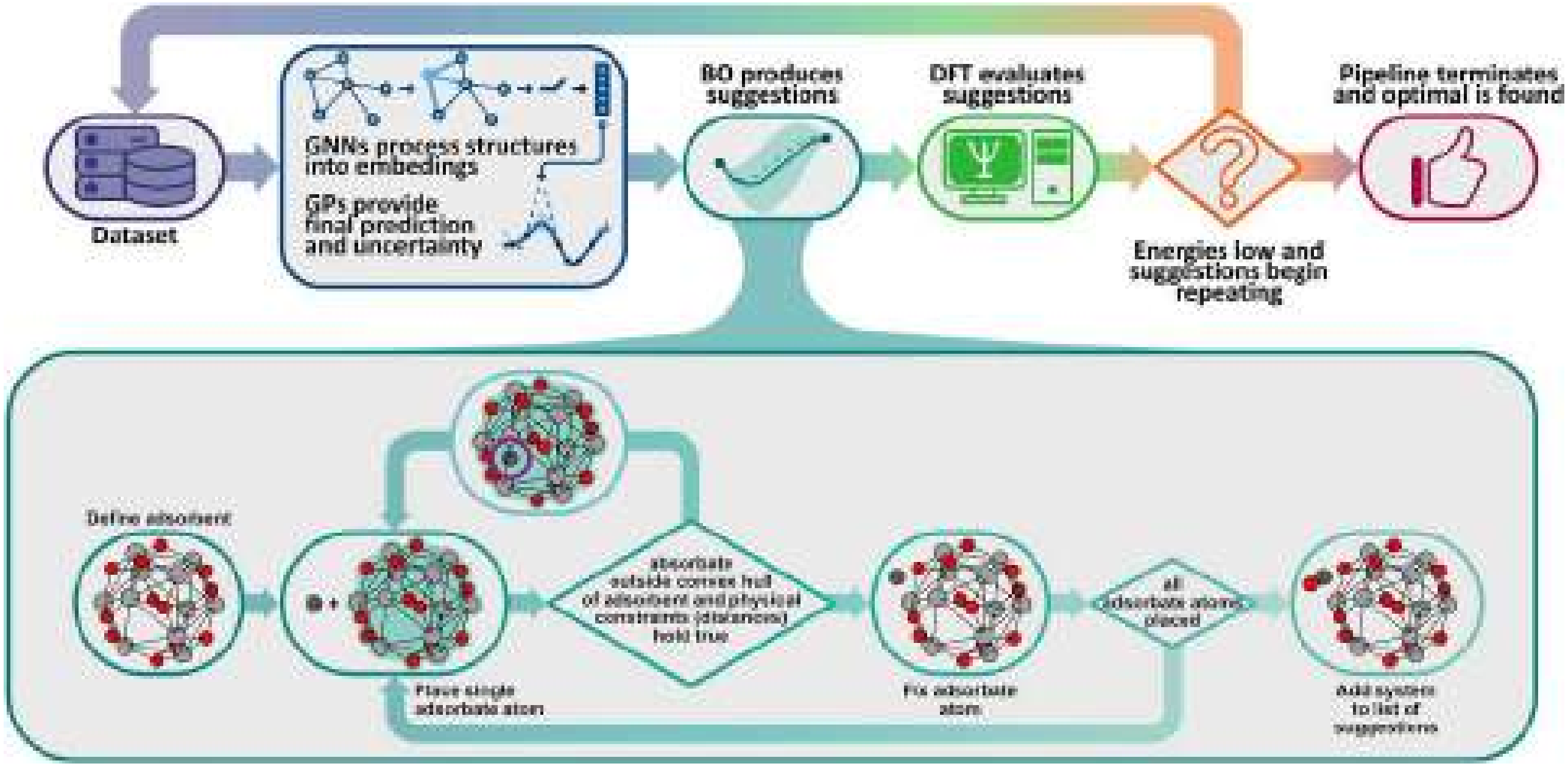

**Fig. 11 | AUGUR pipeline summary.** The top line is the optimization pipeline, from left to right, training the GNNs and the GPs, using them as surrogates for BO, evaluating the BO suggestions with DFT, adding the new results into the dataset, and repeating them. The bottom line is the point generation for BO, from left to right, defines the cluster, place the first adsorption atom at a physically consistent distance and outside the convex hull of the molecule, and repeats this process with all atoms of the adsorbant molecule.

## Methods

### AUGUR pipeline

Our pipeline consists of four major components, also visualized in Fig. 11:

- A graph neural network that is responsible for extracting a meaningful, rotation, translation, and symmetry invariant representation of the molecule. The output dimension of the graph is fixed regardless of the molecule's size and, therefore, can be used across various molecules.
- A Gaussian Process that receives as input the output of the graph and predicts the system's interaction energy along with the corresponding uncertainty in the prediction
- A Bayesian Optimizer that uses the above two models as a combined surrogate and generates suggestions for adsorption positions. These are simulated by the simulation model.
- A Density Functional Theory model that provides a physically accurate but computationally expensive evaluation of the interaction energy of the suggestions.

It must be noted that the exact model architecture will be less relevant with the number of samples going to infinity. Since we are operating on a limited dataset, however, we need to decide on the most efficient architecture parameters. There are some broad guidelines that can be followed. The number of convolution layers for example, can be chosen to roughly correspond to the maximum number of n-hop neighbors that affect each atom's interaction. The GP kernel can be chosen to reflect the perceived smoothness or discontinuity of the interaction energy surface, and if we standardize the data, the zero mean can be chosen as the prior mean. These guidelines, however, are not guaranteed to yield optimal results, not to mention the lack of specific knowledge for these specifications. To this end, we perform a model parameter sweep and choose the one that yields the lowest test set MSE. Lastly, the pipeline provides a prediction for the overall interaction energy surface and its corresponding uncertainty. The combination of those will allow the user to decide on an individual basis whether the predictions are sufficiently accurate for the desired application.

### Density Functional Theory

Density Functional Theory (DFT) is an approximation method used to solve the Schrödinger equation for many-body systems.

The total energy (functional of density) of the system is given by:

$$E[\rho] = T_{\mathrm{s}}[\rho] + E_{\mathrm{H}}[\rho] + E_{\mathrm{ext}}[\rho] + E_{\mathrm{xc}}[\rho] \tag{1}$$

where $T_{\mathrm{s}}[\rho]$ is the kinetic energy of the non-interacting electrons, $E_{\mathrm{H}}[\rho]$ is the Hartree energy representing the electron-electron repulsion, $E_{\mathrm{ext}}[\rho]$ is the external potential energy from the nuclei, and $E_{\mathrm{xc}}[\rho]$ is the exchange-correlation energy that includes all complex quantum mechanical effects.

The variational principle used to determine the ground-state energy is given by:

$$E_0 = \min_{\rho} \left\{ E[\rho] \right\} \tag{2}$$

Density Functional Theory (DFT) is particularly valued for its computational efficiency as, unlike traditional ab-initio methods, DFT scales more favorably at $N^3$. In this context, N represents the system size, encompassing the number of atoms, electrons, or basis functions. Consequently, if the system size doubles, it increases only by a factor of 8. This more favorable scaling allows DFT to perform calculations faster and handle larger systems more effectively than traditional ab-initio methods like Hartree Fock (HF). Furthermore, DFT inherently accounts for electron correlation effects, which are often neglected by HF. This capability makes DFT especially useful for systems where electron correlation is significant, such as in transition metal chemistry, which is central to many chemical reactions and the use cases in our study.

Despite the advantages, DFT does have limitations, particularly in terms of system size. Although DFT simplifies the many-body problem of N electrons to a dependency on the electronic density (reducing the complexity to three spatial coordinates), it is generally constrained to handling systems with a few hundred atoms. The computational effort still scales approximately as $N^3$, making the study of electronic structure properties of large systems resource-intensive and time-consuming.

To mitigate these limitations, our study leverages AUGUR, a framework that guides the experimental process using Bayesian Optimization (BO) enhanced by graph-based Gaussian Processes. This approach reduces the number of required DFT simulations, significantly lowering the computational burden.

### Bayesian Optimization

Bayesian Optimization (BO) is an optimization algorithm that has proven itself to be both data efficient and accurate even in non-convex/concave optimization problems. In principle, let us consider a costly optimization problem, such as one relying on expensive simulations or arduous experimental work for the evaluation of the objective function. The natural solution to cases such as these is the training of a surrogate model that will provide sufficient accuracy at a fraction of the required time. Nevertheless, data-driven models typically require a lot of data to be trained sufficiently, which in turn invalidates the main motivation of the surrogate model, i.e., the minimization of the requirement of the time-consuming part of the pipeline. Bayesian optimization is particularly suited to this kind of problem because it simultaneously trains a surrogate model efficiently and identifies hopeful query points. It relies on two components. The first is a stochastic predictor, i.e., a predictor that can provide uncertainty quantification, typically Gaussian Processes (GP), Bayesian Neural Networks (BNN), or others. The second is a function that evaluates each possible point on a) how optimal it is and b) how much new information it injects into the model. This function shall be referred to as the acquisition function. For the remainder of the chapter, we will describe a minimization process, but everything can be applied without loss of generality to any optimization problem. In the present work, we seek to find the position of adsorption that will result in the lowest possible energy. To this end, we can generate a number of random positions and evaluate their respective energies using the uncertainty-aware predictor. The energy value is an indicator of the site’s optimality. The standard deviation reflects how uncertain the prediction is. Choosing to focus on the points of high standard deviation will lead to the most efficient injection of new information and, therefore, the fastest training of the surrogate model. This is called exploration and is typically the focus of the first queries of the ground truth process. As the surrogate improves, the focus shifts to determining the optimal points, and therefore, the choice is increasingly being determined by the prediction and less by the standard deviation. To accommodate both exploration and exploitation efficiently, we have simulated a point with tradeoff 0.5 and a point with tradeoff 100. The first point prioritized areas of strong interactions and the second areas of high uncertainty. This phase is called exploitation. A more detailed derivation can be found in SI.

Note that there are multiple, much more efficient ways of optimizing the acquisition functions, including gradient-based and evolutionary algorithms. Nevertheless, the complexity of the constraints of this problem made their application non-trivial. In comparison, random point generation proved very efficient, especially given that the deep kernel method allows for the fast and parallel processing of thousands of points in mere seconds. More information about how the points were generated can be found in Section “Point generation”.

### Point generation

The convergence of Bayesian Optimization can be significantly sped up if we introduce a layer of physical understanding of the problem. The simplest way is to generate a number of points (in our case, 10,000) that adhere to a set of constraints. A random atom of the cluster is chosen. The adsorbing atom is placed on the surface of a sphere with a radius determined by the physical limits of the interaction distance between the two atom types. Then, the adsorbate is tested for being placed inside the cluster or outside. This is done by performing a Delaunay tessellation on the cluster coordinates and determining the location of the adsorbent with respect to the resultant convex hull. If the adsorbent is found inside the hull, it is discarded, and the process starts anew. If this constraint is not violated, the adsorbent distance to the remaining cluster atoms is determined. If it was not positioned closer than the acceptable limits for any atom, then the new adsorbent position is accepted into the sample set and evaluated through the acquisition function. Otherwise, it is discarded, and the process starts anew. The sample generation process can be summarized as follows:

1. Choose a random atom of the cluster, provided adsorption is physically possible on it.
2. Place the adsorbent on the surface of a sphere with a radius determined by physical knowledge of the maximum and minimum interaction distance of these two atoms.
3. Test if the adsorbent falls inside the convex hull of the cluster or goes through the adsorbate surface.
4. If the above constraint is not violated, test if the adsorbent is closer than a distance of tolerance to the other atoms.
5. If the above constraint is not violated, the sample is admitted into the list of viable samples.

If the adsorbent consists of more than one atom, we place every subsequent atom on a sphere with a radius chosen based on the expected bond length and repeat steps 3 and 4 until all the adsorbent atoms have been placed. Then, the total system is accepted into the list of viable samples. A concise flowchart of the process can be found in Fig. 11.

### Gaussian processes

In the current project, the surrogate model chosen was Gaussian processes, as it combines robustness to overfitting and the well-documented accuracy of global kernel methods. It is a data-driven stochastic algorithm that models predictions as the posterior of the Bayes formula. The prior and the likelihood are modeled as Gaussian distributions whose parameters are optimized based on the already measured samples. In this way, the algorithm elegantly provides an inherent uncertainty quantification, which in data sets of small size can be crucial. A more detailed description can be found in SI or in ref. 63.

It must be noted that AUGUR aims at providing predictions and optimization with a limited dataset. If the complexity of the system rises significantly, one must resort to the so-called batch GP[64] or fully Bayesian neural networks[65]. These algorithms should be able to handle large datasets, though at the cost of somewhat decreased performance. However, with state-of-the-art algorithms implemented in gpytorch[66,67] Gps can easily handle datasets of a million samples with very limited approximations.

### Graph Neural Networks

Gaussian processes are a versatile family of algorithms. Nevertheless, they suffer significantly with feature spaces of large dimensionality. Further, meaningfully representing a molecular structure using a set of scalar features is non-trivial. One data-driven algorithm, however, that provides a natural encoding for molecules is Graph Neural Networks (GNNs).

The inputs of this architecture are graph structures, which consist of nodes, edges, and edge attributes. Each node is a mathematical representation of an atom. Node features that are used in this work are the atomic radius, atomic mass, and electronegativity of each atom. Edges are tuples that describe which nodes are connected. Lastly, the edge attributes contain information about the strength of interaction between two nodes. In the present study, the relevant entry of the coulomb matrix and the pairwise distance between two atoms were used as edge features.

The resulting representations are processed with graph convolution layers. These layers operate in two steps. Initially, all the nodes connected to a specific node create messages that codify the effect of these nodes on the receiving one. The messages can be generated by a variety of algorithms, but in the present work, we chose a neural network inspired by ref. 68. This process is repeated for every node.

The second step is the aggregation process, where all the messages directed at one node are condensed into one update that is then applied to the node features. Typically, this can be done by averaging or selecting the maximum message values, but more involved strategies like transformers can be applied. The updated node features now contain information about their neighboring nodes, thus giving more context to the representation.

Finally, once sufficient context has been applied, the graph representation is pooled down to a fixed dimension vector. Typically, this can be done by averaging or selecting the maximum value of every feature across the entire graph. This step condenses a graph of arbitrary size down into a fixed number of representations. In this way, the same algorithm can process different molecules of various sizes without relying on suboptimal techniques.

Graph neural networks can naturally encode molecules but lose the stochastic nature of the Gaussian processes. To this end, we have used a GNN as a feature extractor from the molecules, and these features are used as inputs to the GP. The parameters of the full pipeline are trained simultaneously towards the goal of minimizing the marginal log likelihood. In this way, we combine the advantages of both algorithms.

## Data availability

Data are available at https://github.com/benkour/AUGUR.

## Code availability

Code are available at https://github.com/benkour/AUGUR.

## Acknowledgements

The authors acknowledge funding from the project ProperPhotoMile, supported under the umbrella of SOLAR–ERA.NET Cofund 2 by The Spanish Ministry of Science and Education and the AEI under the project PCI2020-112185 and CDTI project number IDI–20210171; the Federal Ministry for Economic Affairs and Energy on the basis of a decision by the German Bundestag project number FKZ 03EE1070B and FKZ 03EE1070A; and the Israel Ministry of Energy with project number 220-11-031. SOLAR-ERA.NET is supported by the European Commission within the EU Framework Program for Research and Innovation HORIZON 2020 (Cofund ERA-NET Action, 786483). Further, A.G. acknowledges financial support from TUM Innovation Network for Artificial Intelligence powered Multifunctional Material Design (ARTEMIS) and funding in the framework of Deutsche Forschungsgemeinschaft (DFG, German Research Foundation) under Germany’s Excellence Strategy - EXC 2089/1 - 390776260 (e-conversion). Lastly, we wish to express our gratitude to Dr. Inigo Iribarren for creating the flowcharts for this work.

## Author contributions

I.K.: Conceptualization, Formal Analysis, Data Curation, Validation, Investigation, Methodology, Project Administration, Software, Supervision, Writing P: Conceptualization, Data Curation, Validation, Formal Analysis, Software Investigation, Methodology, Visualization, Writing N.M.: Data

Curation, Formal Analysis, Investigation, Software, Methodology FM: Software, Methodology, Validation, Visualization, Writing (original draft) L.M.: Data Curation, Formal Analysis, Investigation, Methodology, Writing Z.G.: Data Curation, Formal Analysis, Software, Investigation A.G.: Resources, Funding, Supervision.

## Funding

Open Access funding enabled and organized by Projekt DEAL.

## Competing interests

The authors declare no competing interests.

## Additional information

**Supplementary information** The online version contains supplementary material available at https://doi.org/10.1038/s41524-025-01630-5.

**Correspondence** and requests for materials should be addressed to Ioannis Kouroudis or Alessio Gagliardi.

## 6.5 Artificial intelligence-based, wavelet-aided prediction of long-term outdoor performance of perovskite solar cells

The following summary is adapted and in parts reprinted with permission from ref. 21, *ACS Energy Letters* **2024**, *9 (4)*, 51581-1586. Copyright © 2024 The Authors. Published by American Chemical Society. This publication is licensed under CC-BY 4.0 .

Cite | Share | Jump to | Expand

# Artificial Intelligence-Based, Wavelet-Aided Prediction of Long-Term Outdoor Performance of Perovskite Solar Cells

Ioannis Kouroudis, Kenedy Tabah Tanko, Masoud Karimipour, Aziz Ben Ali, D. Kishore Kumar, Vediappan Sudhakar, Ritesh Kant Gupta, Iris Visoly-Fisher*, Monica Lira-Cantu*, and Alessio Gagliardi*

Open PDF

Supporting Information (1)

## Abstract

The commercial development of perovskite solar cells (PSCs) has been significantly delayed by the constraint of performing time-consuming degradation studies under real outdoor conditions. These are necessary steps to determine the device lifetime, an area where PSCs traditionally suffer. In this work, we demonstrate that the outdoor degradation behavior of PSCs can be predicted by employing accelerated indoor stability analyses. The prediction was possible using a swift and accurate pipeline of machine learning algorithms and mathematical decompositions. By training the algorithms with different indoor stability data sets, we can determine the most relevant stress factors, thereby shedding light on the outdoor degradation pathways. Our methodology is not specific to PSCs and can be extended to other PV technologies where degradation and its mechanisms are crucial elements of their widespread adoption.

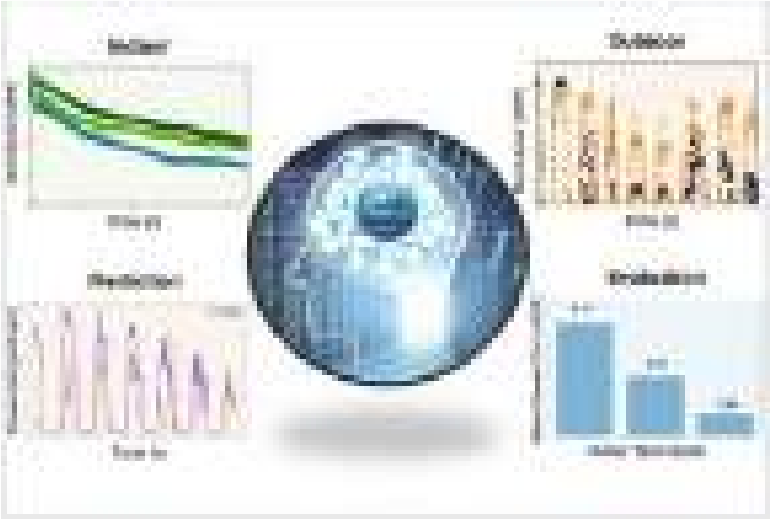

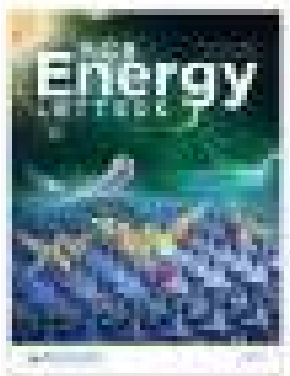

## Recommended Articles

**Diurnal Changes and Machine Learning Analysis of Perovskite Modules Based on Two Years of Outdoor Monitoring**
September 26, 2024 | *ACS Energy Letters*
Vasiliki Paraskeva*, Matthew Norton, Andreas Livera, Andreas Kyprianou,...

**Mimicking Outdoor Ion Migration in Perovskite Solar Cells: A Forward Bias, No-Light Accelerated Aging Approach**
March 5, 2025 | *ACS Energy Letters*
Ulas Erdil, Mark Khenkin*, Marko Remec, Quiterie Emery, Vediappan Sudhak...

Show more +

# Artificial Intelligence-Based, Wavelet-Aided Prediction of Long-Term Outdoor Performance of Perovskite Solar Cells

Ioannis Kouroudis,[||] Kenedy Tabah Tanko,[||] Masoud Karimipour, Aziz Ben Ali, D. Kishore Kumar, Vediappan Sudhakar, Ritesh Kant Gupta, Iris Visoly-Fisher,[*] Monica Lira-Cantu,[*] and Alessio Gagliardi[*]

**ABSTRACT: The commercial development of perovskite solar cells (PSCs) has been significantly delayed by the constraint of performing time-consuming degradation studies under real outdoor conditions. These are necessary steps to determine the device lifetime, an area where PSCs traditionally suffer. In this work, we demonstrate that the outdoor degradation behavior of PSCs can be predicted by employing accelerated indoor stability analyses. The prediction was possible using a swift and accurate pipeline of machine learning algorithms and mathematical decompositions. By training the algorithms with different indoor stability data sets, we can determine the most relevant stress factors, thereby shedding light on the outdoor degradation pathways. Our methodology is not specific to PSCs and can be extended to other PV technologies where degradation and its mechanisms are crucial elements of their widespread adoption.**

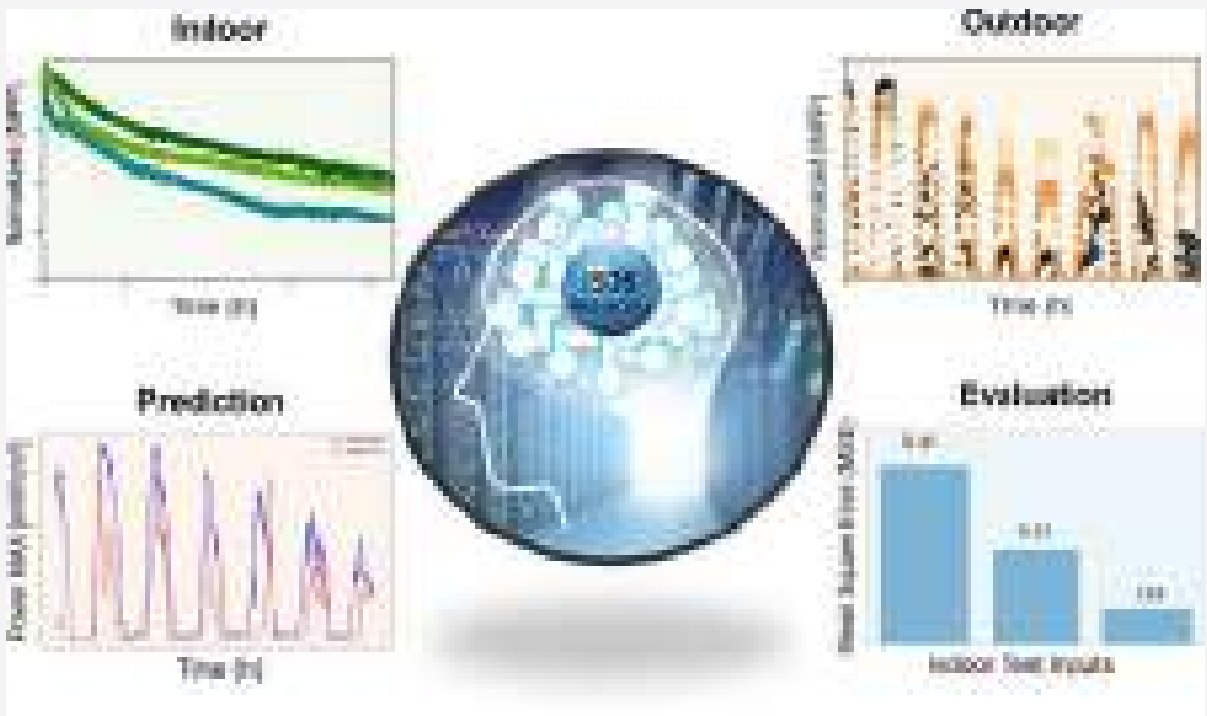

Single-junction perovskite-based solar cells (PSCs) have demonstrated certified power conversion efficiencies (PCEs) above 26%.[1] With PCEs on par with those of well-established commercial PV technologies, the research focus is now aimed at improving PSCs’ operational stability, which is approximately 20 years for commercial silicon PV. Although a consensus on accelerated stability tests including various stress factors has been published,[2] a strategy that permits the prediction of the PSCs’ outdoor performance and lifetime from accelerated indoor aging tests is currently missing. Operational conditions outdoors include diurnal light/dark cycling and varying temperatures, illumination intensity, and spectrum during sunlight hours. While the PSC performance dependence on each of these factors was determined, it is highly sensitive to combinations of them,[3] making predictions of outdoor daily energy yield rather complex.[4] Further complication arises from well-known PSC transient performance variations on time scales from seconds to days, superimposed on nonreversible, long-term degradation.[5–7]

Several attempts to predict PSC lifetimes based on indoor tests have been published, such as testing under constant illumination,[8] a combination of continued 1 sun illumination (ISOS-L1 protocol) tests and dark storage (ISOS-D protocol) tests,[9] or damp heat testing at 85 °C and 85% relative humidity.[10] These works predicted lifetimes of 5–20 years for PSCs of various architectures, demonstrating the need for accelerated testing. A recent publication described good correlation between modeling based on PSC indoor tests of light intensity and temperature-dependent performance dynamics and its long-term, nonreversible outdoor degradation.[11] Several studies simulated outdoor conditions in lab tests.[12,13] However, direct predictions of the detailed time- and climate conditions- dependent outdoor PSC performance including both daily power output and nonreversible degradation, based on accelerated indoor tests, are currently lacking.

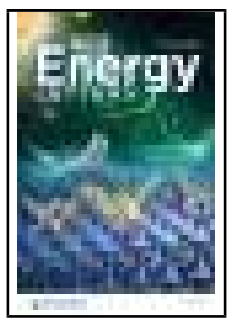

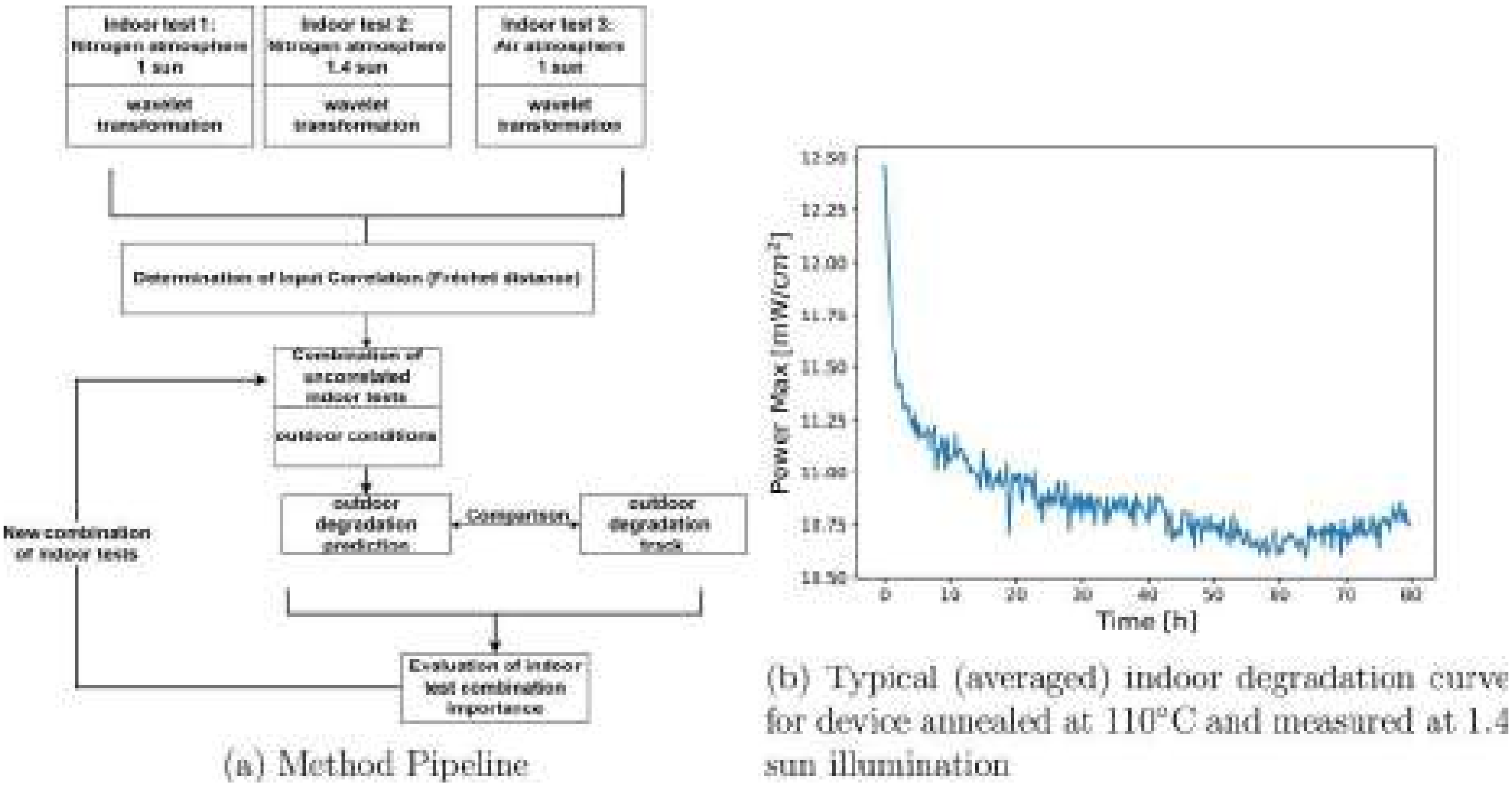

**Figure 1. Methodology (a) and typical input (b).**

Machine learning (ML) is a specialized area within artificial intelligence that focuses on the development of algorithms that acquire knowledge and make predictions or decisions by discerning patterns and insights within the data used for their training. ML can be applied to the development of solar cells, including PSCs, in predicting material composition−properties relations, optimization of device structure and fabrication processes, and reconstruction of measurement data.[14−23] Few published works utilized ML tools to study factors affecting PSC stability.[24,25,25] Herein we apply multiple ML algorithms for correlating indoor and outdoor performance testing of PSCs, successfully predicting outdoor time- and weather-dependent PCE patterns based on indoor constant illumination (ISOS-L) tests. The crucial aspect of the pipeline lies in training the algorithm with a different combination of indoor tests. Thus, we provide a robust way of determining the relevant outdoor degradation factors from specialized indoor accelerated tests.

The experimental data are generated from devices similarly fabricated and aged indoors and outdoors in two different laboratories: BGU and ICN2. PSCs were fabricated in the *nip* configuration of FTO/c-$TiO_2$/m-$TiO_2$/CsMAFAPb(IBr)3/Spiro-OMeTAD/Au, and the solar cells were subjected to indoor (constant illumination, in Air or $N_2$) and outdoor photostability tests at maximum power point (MPP, encapsulated) conditions using an MPP tracker. The details of device fabrication and testing are provided in the Supporting Information. Photographs of the devices are shown in Figure S1. Further, herein we present the results of the best performing machine learning algorithms. The results of additional algorithms can be found in the Supporting Information.

The core of our method is the prediction of the outdoor behavior given the outdoor environmental conditions and a set of indoor accelerated degradation tests, at different light intensities and environments (Figure 1a). Each indoor test contains a level of relevance to the outdoor behavior, as well as a level of overlap with other indoor tests. This is not always trivial to determine, which hinders the analysis of real-world degradation through accelerated tests. Our pipeline attempts to account for both effects. Initially, the prediction algorithm was trained using a single type of indoor test as input. This was repeated for all indoor tests. The test that produced the lowest error, i.e., the difference between the predicted and actual outdoor performance tracks, bears the most relevance to the outdoor degradation mechanisms. As a second step the algorithm was trained using combinations of indoor tests as input. Training a machine learning algorithm with data that are strongly correlated leads to either inefficiency or at worse an accuracy decrease in the prediction. However, viable combinations of uncorrelated inputs can significantly enhance the quality of the predictions. To this end, we have implemented a Frechet distance metric[26] that determines whether two curves are correlated or not. This is achieved taking into account both the positions and the ordering of the curve points to account for stretching effects. The prediction errors and their relation to the errors of the previous step allowed us to determine dependencies between indoor tests. The entire pipeline is summarized in Figure 1a. This pipeline has two major outcomes. The first is a robust prediction of outdoor behavior based on indoor tests, combined with the actual environmental conditions of the area the panels were deployed. The second is the determination of the most relevant indoor tests for outdoor behavior prediction and their interdependence.

The measurements of maximum power output versus time (see Figure 1b for a representative curve) were performed on devices fabricated with six different annealing temperatures. Since annealing temperature has been shown to affect the final PCE and by extension the maximum power output,[27] altering this value provides a natural data set that allows for different behaviors. Four identical devices were fabricated per annealing temperature to ensure the reproducibility of results. The performance tracks (maximum power output vs time) of PSCs devices with the same fabrication process were averaged to decrease the noise to signal ratio as much as possible. This process was applied both to the outdoor and indoor curves. This allowed us to capture the average trend but entirely discards the intrinsic deviations that are present in the perovskite fabrication process. To mitigate this, a follow-up work will include uncertainty quantification of predictions as well as the predictions themselves. Six unique data points present a challenging start for any machine learning endeavor, while using all 24 would involve highly noisy measurements. To ensure that the algorithm was fairly tested despite the limited numbers of samples, we implemented a 6-fold validation strategy as outlined in Figure S2. Additionally, during the measurements of the outdoor conditions (irradiance and temperature), the sensor failed for some hours. To fill the data gaps, a K-nearest neighbor data imputation method was employed, along with a classification that determined the night and day cycle and set the irradiance values to zero during the night. Lastly, to extract more concentrated information from the data, we transformed the time series using the Daubechies 2 wavelet. The wavelet transformation was favored over the Fourier one as the time series in question show a degrading character which would not be present at the pure frequency domain. Short-time Fourier transform was also considered over wavelets, but the wavelet’s flexibility of representation ultimately proved a crucial advantage that enhanced predictions significantly. Multiple wavelets were tested, and the final choice of the specific wavelet was done based on the k-fold test set prediction error.

At present, the best performing method was proven to be Kernel Ridge Regression (KRR).[28] It combines the kernel trick and L2 regularization with a linear regression algorithm. The kernel trick is the process of projecting the data into a more informative data space by means of a kernel function. An additional term is added to the error expression, specifically, the euclidean norm of the model parameters, to counter overfitting. The parameters of the models were optimized using Bayesian optimization, which outperformed the next best hyperparameter tuning method by at least 20%. This optimization provides a very efficient way of determining the hyperparameter values as it learns from previous hyperparameters and makes a more educated guess after every iteration. This ensures both faster convergence and higher probability at finding a better optimum point. The loss function chosen was the Mean Square Error. This can be interpreted as the average squared distance of every true point from its predicted relevant value. The methods have been implemented in Python with the sklearn library.[29] Multiple additional algorithms were tested, notably Gaussian Processes,[30] bidirectional Long Short-term Memory Networks,[31] and Transformers.[32] The results can be seen in the SI in Figures S3−S5. After the Frechet distance is calculated, the results can be seen in Table 1. As a cut-off we have chosen 0.95 and will therefore not test the combinations of 1.4 sun and 1 sun as they are considered highly correlated and therefore redundant.

**Table 1. Frechet Distance Denoting Curve Similarity**[a]

| | 1.4 sun in $N_2$ | 1 sun in $N_2$ | 1.0 sun in air |
| --- | --- | --- | --- |
| 1.4 sun in $N_2$ | 1 | 0.96 | 0.86 |
| 1 sun in $N_2$ | 0.96 | 1 | 0.89 |
| 1 sun in air | 0.86 | 0.89 | 1 |

[a]1 indicates identical curves.

Since we expect a certain smoothness from the results, they have been denoised using Impulse Response (IIR) filter. The first half of the core results are shown in Figure 2, reflecting the relative relevance of the indoor tests in relation to the outdoor behavior. Specifically, encapsulated devices were tested outdoors, while nonencapsulated devices were tested in the indoor setup in air or $N_2$ atm. Therefore, it is natural to expect that the indoor tests performed in air have the least relevance to the outdoor tests. This is indeed verified with the air measurements (indoor test 3 in Figure 1a) generating predictions that are more than twice worse than the best ones. Further, the light intensity of 1 sun is expected to be the most relevant indoor tests. This is consistent with the results presented, with the 1 sun in nitrogen (indoor test 1) results outperforming the next best by 30%. As is evident, our pipeline provides not only qualitative evaluations but also quantitative ones, which allows for the precise determination of the stress factor importance. Using the conformity of the results to our expectations as proof of concept, we can now expand the algorithm to tests that are nontrivially correlated with the outdoor behavior in a future work. Compounding on this, if tests of combined different stress factors provide better accuracy than separate ones, then we can assume that the degradation paths are nontrivially intertwined, which will affect our rationalization of the mechanism.

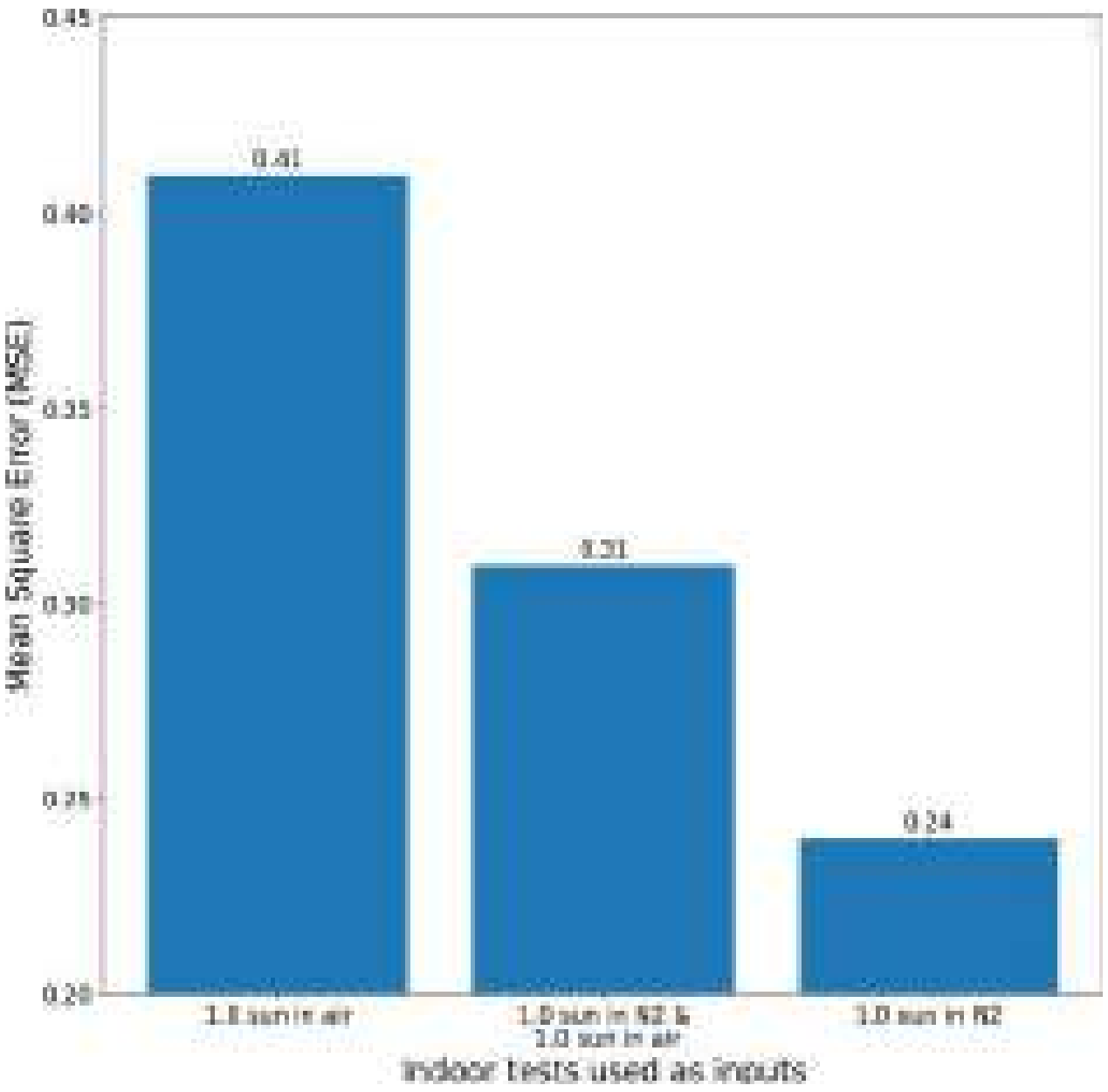

**Figure 2. Comparative accuracy of predictions with different indoor tests as inputs.**

The second half of the core results are shown in Figure 3a and provide a strong proof that the algorithm has learned the real device behavior. The algorithm reconstruction of the outdoor behavior is quite remarkably accurate with an average mean square error of 0.24, and the reconstructed curve fits almost perfectly the measured one, in data that is not used during training. Further, as can be seen in Figure 3b, when the trained algorithm was presented with test data generated from another lab, without UV protection during aging (see the Supporting Information) and with significantly different environmental conditions (Mediterranean and desert climates at ICN2 and BGU, respectively), the prediction was accurate

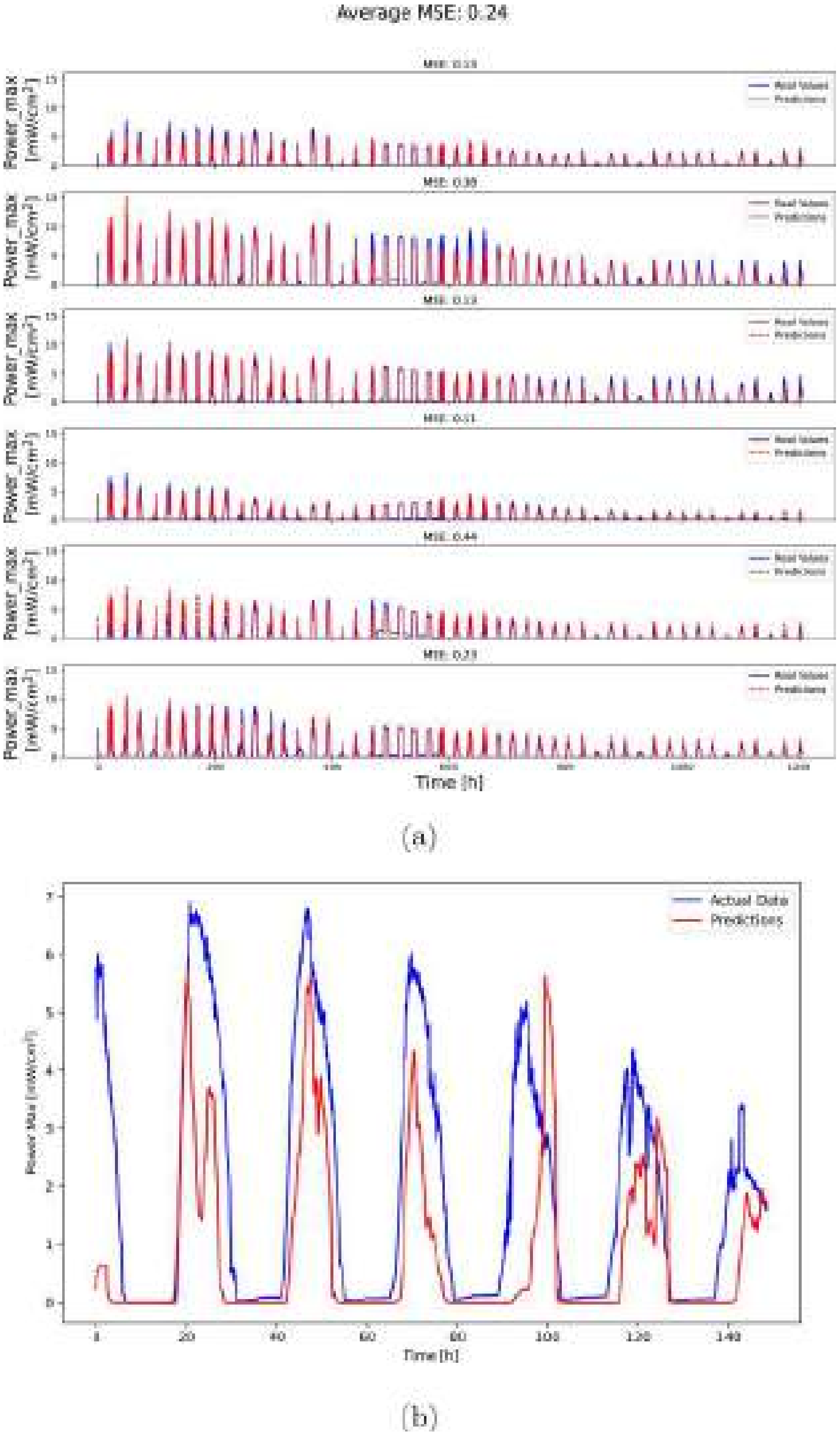

**Figure 3. Predictions (red) and true (blue) performance tracks of maximum power evolution in outdoor conditions. The true tracks are generated by averaging over the measured curves of all the devices with the same fabrication procedure. (a) Tracks measured in Barcelona, Spain, and (b) tracks measured in Sede Boqer, Israel**

within 1 order of magnitude. In fact, the discrepancy could be credibly attributed to the differences in aging protocols, especially the lack of UV protection. This is despite the fact that the indoor measurements at ICN2 were conducted without UV light. The existence of double peaks in the prediction curve of Figure 3b can be attributed to the existence of a high-frequency noise component from the wavelet decomposition due to the difference in measuring frequencies across laboratories. This part of the pipeline not only verifies the results of the first part shown in Figure 2 but also provides important value in the form of predicting outdoor PCE evolution. It further proves that so long as the indoor and outdoor measurements are consistent with each other, a generally well-behaving prediction can be expected. By utilizing this functionality, the stability of new device types can be evaluated in a matter of days rather than months.

In conclusion, we have presented a robust pipeline that identifies the relevant stress factors of perovskite solar cell degradation in a qualitative and quantitative fashion. Further, it allows direct predictions of outdoor solar cell stability based on accelerated indoor stability tests without further modeling. Subsequently, the same pipeline is used to reconstruct the outdoor behavior based only on the relevant indoor tests. These findings are extremely important, as they can rationalize outdoor degradation mechanisms from relatively quick tests as well as provide insight into the degradation mechanisms as a whole. Further, given the quantitative nature of our factor importance, the laboratories can choose to test a device with a less relevant indoor test if they judge that the accuracy loss is sufficiently compensated by the decreased test duration. Further, by identifying the relevant stress factors, the syntheses can move toward the direction that mitigates these specific effects. The pipeline's results were achieved using only six different device types to train the algorithms. Nevertheless, with an expanded data set, we could have efficiently utilized more complex algorithms such as Transformers and bidirectional Long Short-Term Memory (bLSTM) networks. These algorithms have proven robust and accurate when trained with large data sets. In a data set of the size that we are currently investigating, the additional complexity is proven to decrease the quality of the prediction. In contrast, the kernel methods have a lower parametric load and are therefore better suited to our case study. Our pipeline can be applied without loss of generality both to low-throughput and high-throughput laboratories by choosing a suitable method. Since our pipeline is general and can be applied across technologies and laboratories, it can be used to provide general intuition that will combine the findings of many independent and disjoint laboratories.

## ASSOCIATED CONTENT

### Supporting Information

The Supporting Information is available free of charge at https://pubs.acs.org/doi/10.1021/acsenergylett.4c00328.

Experimental Methods (preparation of triple cation perovskite precursor solution, perovskite solar cell fabrication, encapsulation, and indoor and outdoor photostability studies) and Algorithms and Data Processing Methods (algorithm testing strategy and results of different algorithms) (PDF)

## AUTHOR INFORMATION

### Corresponding Authors

**Iris Visoly-Fisher** − *Ben-Gurion Solar Energy Center, Swiss Inst. for Dryland Environmental and Energy Research, The Jacob Blaustein Institutes for Desert Research (BIDR), Ben-Gurion University of the Negev, Midereshet Ben-Gurion 84990, Israel;* orcid.org/0000-0001-6058-4712; Email: irisvf@bgu.ac.il

**Monica Lira-Cantu** − *Catalan Institute of Nanoscience and Nanotechnology (ICN2), CSIC and The Barcelona Institute of Science and Technology, 08193 Barcelona, Spain;* orcid.org/0000-0002-3393-7436; Email: monica.lira@icn2.cat

**Alessio Gagliardi** − *Department of Electrical Engineering, School of Computation, Information and Technology, Technical University of Munich, 85748 Garching bei Munich, Germany; Munich Data Science Institute, TUM, 85748 Garching, Germany;* orcid.org/0000-0002-3322-2190; Email: alessio.gagliardi@tum.de

### Authors

**Ioannis Kouroudis** − *Department of Electrical Engineering, School of Computation, Information and Technology, Technical University of Munich, 85748 Garching bei Munich, Germany*

**Kenedy Tabah Tanko** − *Catalan Institute of Nanoscience and Nanotechnology (ICN2), CSIC and The Barcelona Institute of Science and Technology, 08193 Barcelona, Spain*

**Masoud Karimipour** − *Catalan Institute of Nanoscience and Nanotechnology (ICN2), CSIC and The Barcelona Institute of Science and Technology, 08193 Barcelona, Spain*

**Aziz Ben Ali** − *Department of Electrical Engineering, School of Computation, Information and Technology, Technical University of Munich, 85748 Garching bei Munich, Germany*

**D. Kishore Kumar** − *Ben-Gurion Solar Energy Center, Swiss Inst. for Dryland Environmental and Energy Research, The Jacob Blaustein Institutes for Desert Research (BIDR), Ben-Gurion University of the Negev, Midereshet Ben-Gurion 84990, Israel*

**Vediappan Sudhakar** − *Ben-Gurion Solar Energy Center, Swiss Inst. for Dryland Environmental and Energy Research, The Jacob Blaustein Institutes for Desert Research (BIDR), Ben-Gurion University of the Negev, Midereshet Ben-Gurion 84990, Israel*

**Ritesh Kant Gupta** − *Ben-Gurion Solar Energy Center, Swiss Inst. for Dryland Environmental and Energy Research, The Jacob Blaustein Institutes for Desert Research (BIDR), Ben-Gurion University of the Negev, Midereshet Ben-Gurion 84990, Israel*

Complete contact information is available at: https://pubs.acs.org/10.1021/acsenergylett.4c00328

### Author Contributions

[∥]I.K. and K.T.T. contributed equally.

### Notes

The authors declare no competing financial interest.

## ACKNOWLEDGMENTS

The authors acknowledge funding from the project Proper-PhotoMile, supported under the umbrella of SOLAR-ERA.NET Cofund 2 by The Spanish Ministry of Science and Education and the AEI under project PCI2020-112185 and CDTI project number IDI-20210171; the Federal Ministry for Economic Affairs and Energy on the basis of a decision by the German Bundestag project number FKZ 03EE1070B and FKZ 03EE1070A; and the Israel Ministry of Energy with project number 220-11-031. SOLAR-ERA.NET is supported by the European Commission within the EU Framework Programme for Research and Innovation HORIZON 2020 (Cofund ERA-NET Action, N° 786483). Further, A.G. acknowledges financial support from TUM Innovation Network for Artificial Intelligence powered Multifunctional Material Design (ARTEMIS) and funding in the framework of Deutsche Forschungsgemeinschaft (DFG, German Research Foundation) under Germany's Excellence Strategy − EXC 2089/1-390776260 (e-conversion). D.K.K. is grateful for the Blaustein postdoctoral fellowship at BGU. V.S. is grateful for the Krietman Postdoctoral fellowship at BGU. R.K.G. is grateful for the Swiss Inst. for Dryland Environmental and Energy Research postdoctoral fellowship at BGU. Part of this work is under Materials Science Ph.D. degree for K.T.T. of the Universitat Autonoma de Barcelona (UAB, Spain). ICN2 is supported by the Severo Ochoa Centres of Excellence programme (grant no. SEV-2017-0706) and was funded by the CERCA Programme/Generalitat de Catalunya, Grant CEX2021-001214-S, funded by MCIN/AEI/10.13039.501100011033.